\documentclass[11pt]{article}
\usepackage{amsthm}
\usepackage{amsmath,enumitem}
\usepackage{amssymb}
\usepackage[utf8]{inputenc} 
\usepackage[T1]{fontenc}    
\usepackage{hyperref}       
\usepackage{url}            
\usepackage{booktabs}       
\usepackage{amsfonts}       
\usepackage{nicefrac}       
\usepackage{microtype}      
\usepackage{xcolor}         
\usepackage{float}
\usepackage{tikz}
\usetikzlibrary{matrix,decorations.pathreplacing}
\usetikzlibrary{positioning,fit,arrows.meta,calc,matrix}

\usepackage{pgfplots}
\usepackage{booktabs}
\usepackage{wrapfig}
\usepackage{fullpage}

\newtheorem{theorem}{Theorem}[section]
\newtheorem{lemma}[theorem]{Lemma}
\newtheorem{proposition}[theorem]{Proposition}

\usepackage[numbers]{natbib}

\usepackage{comment}
\usepackage{cleveref}
\usepackage{color}
\usepackage[dvipsnames]{xcolor}
\usepackage{mathtools}
\usepackage{todonotes}

\theoremstyle{definition}

\theoremstyle{definition}
\newtheorem{definition}{Definition}
\newtheorem{assumption}{Assumption}

\usepackage{algorithmic}
\usepackage[ruled,vlined]{algorithm2e}
\allowdisplaybreaks

\newcommand{\Input}{\STATE \textbf{Input}}
\newcommand{\Output}{\STATE \textbf{Output}}

\renewcommand{\epsilon}{\varepsilon}
\newcommand{\eps}{\varepsilon}

\DeclareMathOperator*{\argmax}{arg\,max}
\DeclareMathOperator*{\argmin}{arg\,min}
\title{Locally Private Multi-Sampling}
\author{
Bonwoo Lee$^{1}$ \qquad
Hrad Ghoukasian$^{2}$ \qquad
Shahab Asoodeh$^{3}$ \\[0.8em]
\small $^{1}$Department of Mathematical Sciences, KAIST \\
\small $^{2}$Department of Electrical and Computer Engineering,
University of Toronto \\
\small $^{3}$Department of Computing and Software,
McMaster University \\[0.5em]
\small \texttt{righthim@kaist.ac.kr, hrad.ghoukasian@mail.utoronto.ca, asoodeh@mcmaster.ca}
}\date{}

\begin{document}
\maketitle
%

%

\begin{abstract}
Locally private sampling enables synthetic data generation under local differential privacy (LDP) and has shown promise for tasks such as unit testing and generative modeling. However, existing approaches are limited to single-sample release under pure LDP. Extending them to multiple samples via basic composition leads to severe utility degradation and suboptimal privacy–utility tradeoffs.
We develop a principled framework for locally private multi-sampling under approximate and R\'enyi-LDP. First, we solve the single-sample problem by deriving closed-form expressions for exactly minimax-optimal samplers. Second, we construct multi-samplers via tight composition of these optimal single-samplers. Leveraging the notion of privacy loss random variables, we obtain an exact characterization of the privacy curve of our multi-samplers, avoiding the numerical approximations required by state-of-the-art composition methods. 
Experiments on synthetic and real-world datasets show that our methods generally outperform locally private distribution learning and existing sampling baselines across the evaluated settings, both in synthetic data quality and downstream tasks such as top-k selection and rare-mode coverage.
\end{abstract}

\section{Introduction}\label{sec:intro}

Local differential privacy (LDP) enables data release without a trusted curator by requiring users to randomize their data locally \citep{LDP,rappor,prochlo,team2017learning,analyticsexposure}. Most of the LDP literature, however, is designed for \emph{distribution learning}: the curator seeks to estimate an entire population distribution from privatized user reports. This objective is often stronger than what many downstream applications require. In settings such as model debugging, unit testing, synthetic data generation, and private fine-tuning, the goal is not necessarily to learn the full distribution, but rather to release a small number of representative samples that preserve the salient structure of a user data distribution. For example, a hospital may wish to share synthetic samples for downstream model evaluation without revealing the underlying distribution of its patient data. In such settings, LDP allows the data owner to release representative samples without relying on a trusted curator.

This motivates the problem of \emph{private sampling under LDP}: given a data distribution $P$, generate a small number of synthetic samples that preserve its key statistical properties while satisfying privacy constraints. Private sampling was first introduced in the central model of DP, where a trusted curator has access to the data and releases private samples \citep{NEURIPS2021_f2b5e92f,NEURIPS2023_f4eaa4b8,kamath_sampling,tasnim2025reveal,MultiSampling}.
In the LDP setting, the problem is much less understood. Early work by \citet{husain2020local} proposed heuristic mechanisms, while the recent work of \citet{park2024exactly} gave the first exact minimax theory for generating a \emph{single} private sample under pure $\varepsilon$-LDP. Their analysis showed that the optimal sampler is obtained by \emph{clipping the density of $P$}. Other recent studies have investigated locally private sampling with public data and under a local minimax formulation (see \citet{zamanlooy2024} and \citet{ghoukasian2025locally}, respectively). In contrast, our work focuses on private multi-sampling under approximate-LDP. We provide a more detailed comparison in Appendix A.

\begin{figure}[t]
    \centering
\includegraphics[width=\columnwidth]{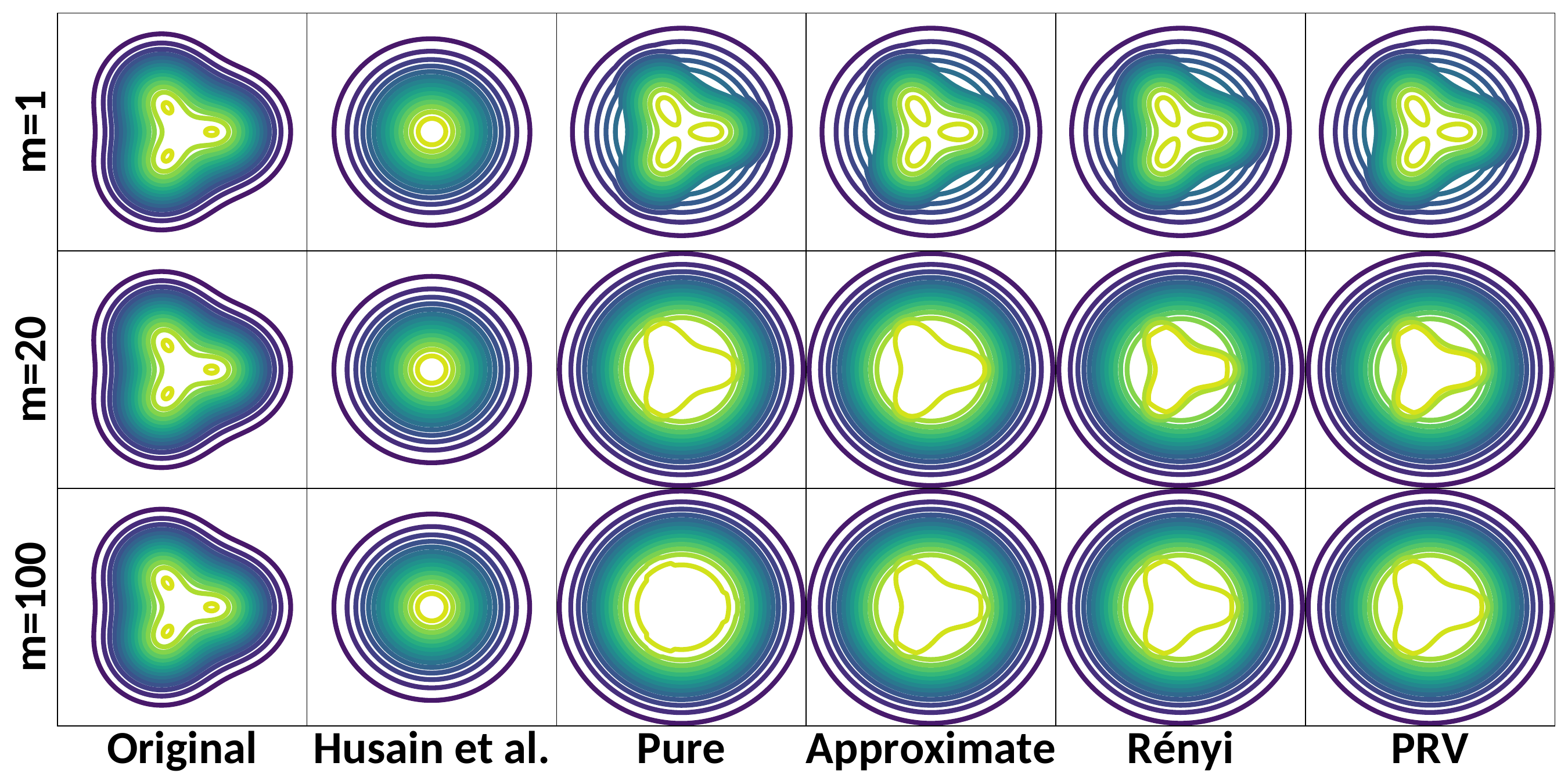}
    \caption{\small Gaussian ring distribution and the sampling distributions for generating $m$ samples using the baselines under $1$-LDP, namely, \citet{husain2020local} and \citet{park2024exactly} (labeled as ``Pure''), and our proposed methods for $(1,10^{-4})$-LDP. See Appendix~\ref{subsec:ring_gauss1} for details.}
    \label{fig:ring_Gauss}
\end{figure}

However, this framework is fundamentally limited to producing a \emph{single} sample, while many applications require multiple samples. A natural solution is to repeatedly apply the optimal single-sampler and rely on basic composition. This strategy is fundamentally suboptimal: empirically, it leads to rapid degradation in sample quality, failing to preserve key structural properties such as multimodality (see Fig.~\ref{fig:ring_Gauss}). 
Another tempting approach is to first convert the optimal pure $\varepsilon$-LDP sampler into an approximate $(\varepsilon,\delta)$-LDP sampler via interpolation (that is, by outputting a private sample with probability $1-\delta$ and a sample from the data distribution itself with probability $\delta$) and then apply tighter composition techniques (such as advanced composition). While this construction satisfies approximate LDP, we show that it is \emph{not} optimal. 
This indicates that a plug-in solution based on the pure-LDP framework in \citet{park2024exactly} does not yield effective private sampling. 
The limitation is structural: Their analysis relies on a decomposability condition to rule out degenerate samplers under pure LDP. Under approximate-LDP, this condition breaks down: the allowed $\delta$-slack introduces pathological examples that are not excluded, particularly for restrictive distribution classes (see Appendix~\ref{appendix:example} for details). 

We develop a principled framework for locally private \emph{multi}-sampling that resolves these limitations. Our approach is simple and exact: we first fully solve the single-sample problem under approximate $(\varepsilon,\delta)$-LDP, and then construct multi-samplers via state-of-the-art tight composition of these optimal single-samplers.

We introduce a new analytical framework for private sampling under approximate-LDP and derive exact characterizations of minimax-optimal single-samplers for classes of distributions whose densities are uniformly bounded relative to a reference density. For general probability spaces, we introduce a strengthened structural condition, which we call strong decomposability, that ensures sufficient richness of the input distribution class for establishing minimax lower bounds. This condition is satisfied in many standard continuous and discrete settings and is not required for the privacy guarantees of our samplers. These results yield closed-form optimal samplers and precisely characterize how the clipping structure of pure-LDP must be modified in the approximate setting. We then lift these results to multi-sampling via composition. Leveraging the notion of privacy loss random variables (PRV) \citep{FourierComp},  
we show that the optimal single-sampler admits a simple expression for its PRV, enabling an \emph{exact} characterization of the privacy curve of the resulting multi-sampler. This avoids  numerical approximations required by the state-of-the-art composition methods. We also develop a moments-accountant-based construction \citep{9336023,abadi}, which achieves comparable performance.

Finally, we validate our framework on synthetic and real-world datasets. Across privacy regimes and sample sizes, our multi-samplers generally outperform state-of-the-art private histogram estimation and sampling baselines on both downstream top-$k$ selection and rare-mode coverage tasks across the evaluated settings.

\textbf{Contributions.} Our main contributions are as follows:
\begin{itemize}[leftmargin=*]
    \item We formulate private sampling under $(\varepsilon,\delta)$-LDP with $f$-divergence utility as a minimax problem, and derive closed-form expressions for \emph{exactly minimax-optimal} single-samplers. Our results show that the optimal samplers admit a simple clipping structure and are independent of the choice of $f$-divergence. We further extend the minimax analysis to general probability spaces under a strengthened decomposability condition, called \textit{strong decomposability}.

    \item We construct multi-samplers by composing our optimal single-samplers using PRV-based and moments-accountant techniques (Algorithms~\ref{alg:rdp_multi} and \ref{alg:opt_multi}). We show that the resulting multi-samplers admit a simple characterization of the \emph{exact privacy curve}, avoiding the numerical approximations required in prior work (Theorem~\ref{thm:prvs}). We also derive lower and upper bounds on the utility gap in multi-sampling for generating $m$ private samples and establish a tight $\Theta(\sqrt{1/m})$ scaling in the large $m$-regime, achieved by our proposed multi-samplers.

    \item We evaluate the proposed samplers on synthetic and real-world datasets using distributional fidelity via $f$-divergence, downstream top-$k$ selection, and rare-mode coverage. The proposed methods generally outperform pure-LDP sampling and private distribution-learning baselines across the evaluated settings. These results support private sampling as a useful approach to private synthetic data generation.
\end{itemize}

\noindent\textbf{Notation.} 
Let $\mathcal{X}$ denote the data space, and let $\mathcal{P}(\mathcal{X})$ denote the set of all probability measures on $\mathcal{X}$. For a positive integer $m$ and $P \in \mathcal{P}(\mathcal{X})$, we write $P^{\otimes m}$ for the product distribution over $\mathcal{X}^m$, i.e., the joint distribution of $(X_1, \ldots, X_m)$ where each $X_i$ is independently drawn from $P$. Finally, for real-valued functions $p$, $h$, and $g$ defined on $\mathcal{X}$, we define $\mathrm{clip}(p; h, g)(x) \coloneqq \min\{\max\{p(x), h(x)\}, g(x)\}$. 

For a convex function $f:(0,\infty)\rightarrow\mathbb{R}$ satisfying $f(1)=0$, the $f$-divergence between distributions $P,Q\in\mathcal{P}(\mathcal{X})$ satisfying $P\ll Q$ is given by $D_f(P||Q)\coloneqq  \mathbb{E}_Q\big[f\big(\tfrac{dP}{dQ}\big)\big].$
This is a broad class of divergences including commonly used metrics for evaluating sampling quality, such as the total variation distance (TV), Kullback–Leibler (KL) divergence, and squared Hellinger distance. For convenience, we define $f(0)\coloneqq\lim_{x\rightarrow0}f(x)$.

\section{Preliminaries and Problem Formulation}\label{sec:pre}

Given a positive integer $m$, our goal is to generate $m$ i.i.d.\ private samples that resemble draws from the single data distribution. To this end, let $\mathcal{P}_{\mathrm{input}}\subset\mathcal{P}(\mathcal{X})$ denote a family of candidate data distributions. We define a \emph{single-sampling} algorithm (or single-sampler) as a map $\mathbf Q:\mathcal P_{\mathrm{input}}\to \mathcal P(\mathcal X),$ which assigns to each data distribution $P$ a privatized sampling distribution $\mathbf Q(P)$. The associated \emph{$m$-sampler} releases $m$ i.i.d.\ samples from $\mathbf Q(P)$, equivalently inducing the product distribution $\mathbf Q(P)^{\otimes m}$ on $\mathcal X^m$. Thus, a multi-sampler is specified by a single-sampler together with the number of samples $m$. This formulation assumes a data owner who locally holds a dataset, empirical distribution, or probabilistic model and releases only privatized synthetic samples. In particular, $P$ need not be an analytically known population distribution; it may be a distribution estimated by the owner. We discuss this data-access model and the effect of estimating $P$ in Appendix~\ref{sec:practical_applicability}.
\subsection{Differential Privacy}
We consider two relaxed notions of differential privacy: approximate-LDP and R\'enyi-LDP.
\begin{definition}
    Consider the $m$-sampler induced by a single-sampler $\mathbf{Q}:\mathcal{P}_{\textrm{input}}\rightarrow\mathcal{P}(\mathcal{X})$. 
    We say that 
    \begin{itemize}
        \item The $m$-sampler satisfies $(\epsilon,\delta)$-LDP if for every $P,P^\prime\in\mathcal{P}_{\textrm{input}}$
        $$\sup_{A\subset \mathcal{X}^m}\mathbf{Q}(P)^{\otimes m}(A)-e^\epsilon \mathbf{Q}(P^\prime)^{\otimes m}(A)\leq\delta.$$
    When $\delta=0$, the sampler is said to be $\epsilon$-LDP (also known as pure-LDP). Let $\mathcal{Q}_{m,\epsilon,\delta}$ denote the family of all $(\epsilon,\delta)$-LDP $m$-samplers. 
    \item The $m$-sampler satisfies $(\alpha,\beta)$-RLDP with $\alpha>1$ if  for every $P,P^\prime\in\mathcal{P}_{\textrm{input}}$  \begin{equation*}D_\alpha(\mathbf{Q}(P)^{\otimes m}||\mathbf{Q}(P^\prime)^{\otimes m})\leq\beta,
    \end{equation*}
    where $D_\alpha$ is the R\'enyi divergence of order $\alpha$ given by $D_{\alpha}(P||Q)\coloneqq\frac{1}{\alpha-1}\log\mathbb{E}_Q\big[\big(\frac{dP}{dQ}\big)^\alpha\big]$.
    \end{itemize}
\end{definition}

In our setting, the induced private $m$-sampler is the $m$-fold composition of the underlying private single-sampler. 
Thus, its privacy guarantee can be analyzed through composition of the underlying single-sampler.
We use two popular composition frameworks: moments-accountant composition (based on R\'enyi LDP) and the PRV-based composition that leverages the notion of privacy loss random variables (PRV).  
 \begin{theorem}[\citep{mironov}]\label{thm:rdp_comp}
The $m$-fold composition of an $(\alpha,\beta)$-RLDP algorithm is $(\alpha,m\beta)$-RLDP. 
Moreover, if an algorithm is $(\alpha,\beta)$-RLDP, then it is also $(\varepsilon,\delta)$-LDP for any $\varepsilon>0$ and $\delta = e^{-(\alpha-1)(\varepsilon-\beta)}.$
\end{theorem}
The moments accountant \citep{abadi} exploits this result to show that the $m$-fold composition of an $(\alpha,\beta(\alpha))$-RLDP algorithm satisfies $(\varepsilon,\delta)$-LDP with $\varepsilon>0$ and $\delta=\min_{\alpha>1} e^{-(\alpha-1)(\varepsilon-m\beta(\alpha))}.$
A sharper RDP-to-DP conversion was later developed in \citep{9336023,DiscreteGaussian}, yielding the improved bound
\begin{equation}\label{eq:RDP-to-DP}
    \delta=\min_{\alpha>1} ~\alpha^{-\alpha}(\alpha-1)^{\alpha-1}e^{-(\alpha-1)(\varepsilon-m\beta(\alpha))}.
\end{equation}

The second composition framework is based on the privacy curve and the privacy loss random variable (PRV) of an algorithm $M$. 

\begin{definition}[Privacy curve]
    A function $\boldsymbol{\delta}:\mathbb{R}\rightarrow[0,1]$ is a privacy curve of $M$ if $M$ is $(\epsilon,\boldsymbol{\delta}(\epsilon))$-LDP for every $\epsilon$.
\end{definition}
Exact characterization of privacy curves under composition is computationally challenging in general \citep{P-hard-composition}. 
However, accurate approximation, and in some cases exact computation, is possible via PRVs.
\begin{definition}[\citep{FourierComp}]
    Given a privacy curve $\boldsymbol{\delta}$, a pair of random variables $(X,Y)$ supported on $\mathbb{R}\cup\{-\infty,+\infty\}$ is a pair of PRVs for $\boldsymbol{\delta}$ if
$$\boldsymbol{\delta}(\varepsilon)=\sup_{S}\mathbb{P}(Y\in S)-e^\epsilon\mathbb{P}(X\in S),$$
and furthermore $p_Y(t)=e^tp_X(t)$ for all $t\in \mathbb R$ and $p_Y(-\infty)=p_X(\infty)=0$, where $p_X$ and $p_Y$ are probability density/mass functions of $X$ and $Y$, respectively.
\end{definition}
\begin{theorem}[\citep{FourierComp}]\label{thm:PRVs_comp}
    Let $M$ be a private algorithm with the privacy curve $\boldsymbol{\delta}$ and PRVs $(X,Y)$. Then the privacy curve $\boldsymbol{\delta}^{\otimes m}$ of the $m$-fold composition of $M$ is given as
    \begin{align}\label{eq:PRVs_comp}
        \boldsymbol{\delta}^{\otimes m}(\varepsilon)=\mathbb{E}\big[\max\{1-e^{\epsilon-(Y_1+\cdots+Y_m)},0\}\big],
    \end{align}
where \(Y_1,\ldots,Y_m\) are i.i.d. copies of \(Y\).
\end{theorem}
Approximating the expectation in \eqref{eq:PRVs_comp} has led to a large literature on numerical privacy accounting, including FFT-based methods \citep{Koskela2020,FourierComp,Doroshenko2022ConnectTD,wang2023a,OptimalAccounting_Characteristic} and saddlepoint approximations \citep{alghamdi23Saddle}. 
In contrast, we show that the PRVs of our optimal single-samplers take a particularly simple form, enabling the exact evaluation of the expectation in \eqref{eq:PRVs_comp}. This yields closed-form expressions for the \emph{exact} privacy curves of our multi-samplers, eliminating the need for numerical approximation.

\subsection{Problem Formulation}\label{subsec:formul}
We now formulate locally private sampling as a minimax problem under an $f$-divergence utility measure. Let $\mathcal Q$ denote a class of $m$-samplers satisfying a specified privacy requirement for the induced $m$-sampler, such as $(\varepsilon,\delta)$-LDP or $(\alpha,\beta)$-RLDP. 

For an $m$-sampler $\mathbf{Q}_m\in\mathcal{Q}$, let $\mathbf{Q}_1$ be the associated single-sampler. We define the worst-case $f$-divergence risk of $\mathbf{Q}_m$ as
\begin{equation*}
\mathcal{R}_f(\mathbf{Q}_m)\coloneqq  \sup_{P\in\mathcal{P}_{\textrm{input}}}D_f(P||\mathbf{Q}_1(P)).
\end{equation*}
The minimax risk over the class $\mathcal{Q}$ is then defined as 
\begin{equation*}
    \mathcal{R}_f(\mathcal{Q})\coloneqq  \inf_{\mathbf{Q}_m\in\mathcal{Q}}\mathcal{R}_f(\mathbf{Q}_m),
\end{equation*}
which characterizes the smallest achievable worst-case risk among all samplers in  $\mathcal{Q}$. We say that a sampler $\mathbf{Q}_m$ is \emph{exactly minimax-optimal} if $\mathcal{R}_f(\mathbf{Q}_m)=\mathcal{R}_f(\mathcal{Q})$.

\section{Main Results: Optimal Single-Samplers}\label{sec:main}
Following \citet{park2024exactly}, we consider two canonical classes of input distributions $\mathcal{P}_{\mathrm{input}}$. The first consists of continuous distributions over $\mathbb{R}^n$ whose densities are uniformly bounded relative to a reference density $p_0$, namely 
\begin{equation*}
    \mathcal{P}_{c_1,c_2,p_0}\coloneqq  \left\{P\in\mathcal{P}(\mathbb{R}^n):c_1p_0(x)\leq p(x)\leq c_2p_0(x)\,\forall x\right\},
\end{equation*}
for some $0\leq c_1<1<c_2$. It is a common class of distributions in the literature on sampling and generative modeling \citep{rejection_sampling,likelihood_ref2,likelihood_ref,husain2020local}, and includes important distribution families such as Gaussian mixtures. The second class is the finite-alphabet simplex $\mathcal P([d])$ for $d\geq2$, where $[d]\coloneqq\{1,\ldots,d\}$. This class can be viewed as a finite-alphabet analogue of $\mathcal{P}_{c_1,c_2,p_0}$ by noticing that $\mathcal{P}([d]) =\mathcal{P}_{0,d,u_d}$, where $u_d$ is the uniform distribution over $[d]$.
Accordingly, we first analyze the optimal single-sampling problem for $\mathcal{P}_{\mathrm{input}}=\mathcal{P}_{c_1,c_2,p_0}$ and subsequently specialize the results to the discrete case.
Throughout, we assume $c_2>c_1e^\eps$ and $0\leq\delta<\frac{(c_2-c_1e^\epsilon)(1-c_1)}{c_2-c_1}$, since otherwise the identity sampler $\mathbf Q(P)=P$ is $\eps$-LDP and $(\epsilon, \delta)$-LDP, respectively. Define 
$$l_{\epsilon,\delta}\coloneqq\frac{(1-c_1)e^\epsilon+(c_2-1)\delta}{(1-c_1)e^\epsilon+c_2-1},~\quad\text{and}\quad ~ \gamma\coloneqq\frac{1-c_1}{c_2-c_1}.$$
\begin{theorem}\label{thm:approx_priv}
Define the sampler $\mathbf{Q}_{\epsilon,\delta}:\mathcal{P}_{c_1,c_2,p_0}\rightarrow\mathcal{P}(\mathbb{R}^n)$ by letting $\mathbf{Q}_{\epsilon,\delta}(P)$ have density 
\begin{align*}
    \mathrm{clip}\Big(\frac{1}{r_P}\frac{p(x)}{p_0(x)};\frac{1-l_{\epsilon,\delta}}{1-\gamma},\frac{l_{\epsilon,\delta}}{\gamma}\Big)p_0(x),
\end{align*}
where $p$ is the density of $P$ and $r_P$ is a normalizing constant. Then, $\mathbf{Q}_{\epsilon,\delta}$ is $(\epsilon,\delta)$-LDP.
\end{theorem}
While the privacy guarantee in Theorem~\ref{thm:approx_priv} holds for any $\gamma\in(0,1)$, for minimax optimality we assume $\gamma\leq1/2$ throughout the remainder of the paper. This restriction is necessary in general: Appendix~\ref{appendix:example} provides a counterexample with $\gamma>1/2$ for which the proposed clipping sampler is not minimax-optimal. The restriction is mild in many common settings, as it is automatically satisfied whenever $c_2\geq2$. Under this assumption, the next theorem establishes the exact minimax optimality of the proposed sampler for every $f$-divergence. Define
$$g(l)\coloneqq lf\Big(\frac{c_2\gamma
}{l}\Big)+(1-l)f\Big(\frac{c_1(1-\gamma)}{1-l}\Big).$$
\begin{theorem}\label{thm:approx_minimax}
For any $f$-divergence, the minimax risk over $\mathcal{Q}_{1,\epsilon,\delta}$ is achieved by $\mathbf{Q}_{\epsilon,\delta}$, that is, 
\begin{equation*}
\mathcal{R}_f(\mathcal{Q}_{1,\epsilon,\delta})=\mathcal{R}_f(\mathbf{Q}_{\epsilon,\delta})=g(l_{\epsilon,\delta}).
\end{equation*}
\end{theorem}
Setting $\delta=0$ recovers the exactly minimax-optimal $\varepsilon$-LDP single-sampler of \citet{park2024exactly}. 
Theorem~\ref{thm:approx_minimax} therefore gives the approximate-LDP analogue of their result. 
Beyond minimax optimality, $\mathbf{Q}_{\epsilon,\delta}$ also pointwise dominates other samplers in $\mathcal{Q}_{1,\epsilon,\delta}$. 
\begin{lemma}\label{lem:proj}
Let $\mathbf{Q}:\mathcal{P}_{c_1,c_2,p_0}\rightarrow\mathcal{P}(\mathbb{R}^n)$ be a sampler such that, for every $P\in\mathcal{P}_{c_1,c_2,p_0}$, the density $q$ of $\mathbf{Q}(P)$ satisfies
\begin{equation}\label{eq:projectionspace}
    \frac{1-l_{\varepsilon,\delta}}{1-\gamma}
    \;\le\;
    \frac{q(x)}{p_0(x)}
    \;\le\;
    \frac{l_{\varepsilon,\delta}}{\gamma}, 
\end{equation}
for all $x\in \mathbb{R}^n$. Then $\mathbf{Q}$ satisfies $(\varepsilon,\delta)$-LDP and, moreover, for all $P\in\mathcal{P}_{c_1,c_2,p_0}$,
\begin{equation*}
    D_f\!\left(P \,\middle\|\, \mathbf{Q}_{\varepsilon,\delta}(P)\right)
    \;\le\;
    D_f\!\left(P \,\middle\|\, \mathbf{Q}(P)\right).
\end{equation*}
\end{lemma}
This lemma shows that the sampler $\mathbf{Q}_{\epsilon,\delta}$ acts as a projection map, that is $\mathbf{Q}_{\epsilon,\delta}(P)$ is the projection of $P$ onto the subclass of $(\epsilon,\delta)$-LDP samplers with $f$-divergence as a measure of distance. As a consequence, $\mathbf{Q}_{\varepsilon,\delta}$ pointwise dominates a broad family of
$(\varepsilon,\delta)$-LDP samplers, not merely in the worst case. This also explains why the naive interpolation sampler
$\mathbf{Q}^{\mathrm{naive}}(P)\coloneqq(1-\delta)\mathbf{Q}_{\epsilon,0}(P)+\delta P\in \mathcal{Q}_{1,\epsilon,\delta}$
is generally suboptimal: Appendix~\ref{Approx:ProofLemmaProj} shows that it satisfies condition \eqref{eq:projectionspace}, and thus it is pointwise dominated by $\mathbf{Q}_{\varepsilon,\delta}$ and  furthermore not exactly minimax-optimal under a mild condition. 

We now turn to the discrete case. The results for continuous distributions extend directly to the discrete case by taking $p_0=u_d$ and setting $c_1=0$ and $c_2=d$. 
Therefore, for $\mathcal P_{\mathrm{input}}=\mathcal P([d])$, the following sampler is $(\epsilon,\delta)$-LDP and exactly minimax-optimal.
\begin{align*}
    \mathbf{Q}_{\epsilon,\delta}(P):=\mathrm{clip}\Big(\frac{1}{r_P}P;\frac{1-l_{\epsilon,\delta}}{d-1},l_{\epsilon,\delta}\Big).
\end{align*}

Although this section focuses on continuous and discrete distributions, our analysis extends to general probability spaces under a structural condition that we call strong decomposability (see Appendix~\ref{sec:proofs}). Under approximate-LDP, the minimax lower-bound argument of \citet{park2024exactly} cannot be directly extended because the additive $\delta$ terms accumulate when privacy inequalities are applied separately to multiple measurable sets. Strong decomposability allows us to construct disjoint measurable sets and apply the privacy inequality directly to their unions, thereby avoiding this accumulation.

The condition consists of the restriction $\gamma\leq1/2$ and a regularity condition on the reference measure concerning its partition into sets of equal mass. The latter is automatically satisfied in both the continuous and discrete settings considered above. For single-sampling, strong decomposability is only required for establishing the minimax lower bound, not for constructing the sampler or guaranteeing its privacy. Examples of distribution classes satisfying strong decomposability include densities on $[0,1]^n$ bounded above by $c\geq2$, with the uniform reference density and $c_1=0$. Another example arises from finite mixture models with fixed component densities $p_1,\ldots,p_K$. Taking $p_0=K^{-1}\sum_{i=1}^K p_i$, any mixture $p=\sum_{i=1}^K w_i p_i$ with $w_i\geq0$ and $\sum_{i=1}^K w_i=1$ satisfies $0\leq p\leq Kp_0$. Thus, for $K\geq2$, this mixture class is contained in $\mathcal{P}_{0,K,p_0}$, to which our minimax results apply.

\section{Private Multi-Samplers}\label{sec:priv_multi}
We now construct private $m$-samplers from the optimal single-samplers in Section~\ref{sec:main}. We first derive minimax rates for private $m$-samplers under pure and approximate-LDP, and then develop practical multi-samplers based on moments-accountant and PRV-based privacy composition.
\begin{algorithm}[t]
\caption{$\epsilon$-LDP $m$-sampler}\label{alg:pure_multi}
\begin{algorithmic}
\Input: Distribution $P$, number of samples $m$, privacy parameter $\epsilon$.
\Output: $\epsilon$-LDP samples $X_1,\ldots,X_m$.

\Return $X_1,\ldots,X_m\overset{\textrm{i.i.d.}}{\sim}\mathbf{Q}_{\epsilon/m,0}(P)$.
\end{algorithmic}
\end{algorithm}
\vspace{-8pt}


\subsection{Private $m$-Samplers}\label{subsec:multi}
We begin with the $\eps$-LDP setting. A natural pure-LDP multi-sampler draws all $m$ samples from the optimal pure-LDP single-sampler with privacy budget $\varepsilon/m$; see Algorithm~\ref{alg:pure_multi}.

As $m\rightarrow\infty$, the sampling distribution $\mathbf{Q}_{\epsilon/m,0}$ converges to the uninformative reference distribution. Also, the $f$-divergence risk of $\mathbf{Q}_{\epsilon/m,0}$ converges to $g(\gamma)$ by Theorem~\ref{thm:approx_minimax}.
The next theorem formalizes this behavior and shows that the resulting utility gap scales as $\epsilon/m$.
\begin{theorem}\label{thm:pure_multi}
Algorithm~\ref{alg:pure_multi} satisfies $\epsilon$-LDP and is exactly minimax-optimal. Moreover, if $g(\gamma)>0$, for all $m\geq \epsilon$, we have 
\begin{equation*}    \frac{\epsilon}{m}\lesssim g\left(\gamma\right)-\mathcal{R}_f(\mathbf{Q}_{m,\eps})=g\left(\gamma\right)-\mathcal{R}_f(\mathcal{Q}_{m,\epsilon,0}) \lesssim \frac{\epsilon}{m},\end{equation*}
up to constant factors depending on $f,c_1$ and $c_2$ where $\mathbf{Q}_{m,\epsilon}$ is the $m$-sampler defined by Algorithm~\ref{alg:pure_multi}.
\end{theorem}
Theorem~\ref{thm:pure_multi} reveals a fundamental limitation of pure-LDP multi-sampling: under a total privacy budget $\eps$, the optimal improvement over the uninformative solution  is only of order $\eps/m$. 
Approximate-LDP overcomes this limitation by allowing a sharper privacy--utility tradeoff. We construct an $(\eps,\delta)$-LDP $m$-sampler in Algorithm~\ref{alg:approx_multi} using the optimal composition theorem for approximate-LDP \citep{kairouz2015composition} with its performance characterized next.


\begin{theorem}\label{thm:approx_multi}Algorithm~\ref{alg:approx_multi} satisfies $(\epsilon,\delta)$-LDP. Moreover, if $g(\gamma)>0$, for given $\epsilon>0$ and $\delta\in(0,1)$ there exists $m_0>0$ such that, if $m\geq m_0$ then 
{\small\begin{align*}
\frac{1}{\sqrt{m}}\lesssim g\left(\gamma\right)-\mathcal{R}_f(\mathbf{Q}_{m,\epsilon,\delta})\leq g\left(\gamma\right)-\mathcal{R}_f(\mathcal{Q}_{m,\epsilon,\delta})\lesssim \frac{1}{\sqrt{m}},\end{align*}}
up to constant factors independent of $m$, where $\mathbf{Q}_{m,\epsilon,\delta}$ is the $m$-sampler defined by Algorithm~\ref{alg:approx_multi}.
\end{theorem}
A non-asymptotic version with explicit dependence on $\epsilon$ and $\delta$ is given in Theorem~\ref{thm:approx_multi_formal}. Theorem~\ref{thm:approx_multi} shows that approximate-LDP improves the utility gap from $\Theta(m^{-1})$ under pure LDP to $\Theta(m^{-1/2})$. 
This contrasts with the central-DP setting, where the gaps remain between the upper and lower bounds on the sample complexity of multi-sampling under approximate privacy \citep{MultiSampling}.


\begin{algorithm}[t]
\caption{$(\epsilon,\delta)$-LDP $m$-sampler via optimal composition}\label{alg:approx_multi}
    \begin{algorithmic}
        \Input: \textrm{   }Distribution $P$, number of samples $m$, privacy parameters $\epsilon$ and $\delta$.

        \Output: $(\epsilon,\delta)$-LDP samples $X_1,\ldots,X_m$.
        \begin{enumerate}
        \item Initialize $\boldsymbol{\epsilon}_0=\boldsymbol{\delta}_0=\boldsymbol{l}=[0,\ldots,0]\in\mathbb{R}^{\lceil m/2\rceil}$.
            \item For $0\leq i\leq\lceil m/2\rceil-1$, let $\boldsymbol{\epsilon}_0(i) \coloneqq \epsilon/(m-2i)$, 
             \begin{align*}                 \boldsymbol{\delta}_0(i)& \coloneqq 1-\Big(\frac{1-\delta}{1-\delta_i}\Big)^{1/m},\\
                 \boldsymbol{l}(i)& \coloneqq \frac{(1-c_1)e^{\boldsymbol{\epsilon}_0(i)}+(c_2-1)\boldsymbol{\delta}_0(i)}{(1-c_1)e^{\boldsymbol{\epsilon}_0(i)}+c_2-1},
             \end{align*}
            if $\delta_i\leq\delta$ where $\delta_i \coloneqq (1+e^{\boldsymbol{\epsilon}_0(i)})^{-m}\sum_{j=0}^{i-1}\binom{m}{j}(e^{(m-j)\boldsymbol{\epsilon}_0(i)}-e^{(m-2i+j)\boldsymbol{\epsilon}_0(i)})$.
            \item Find $i^\star \coloneqq \argmax_{i} \boldsymbol{l}(i)$.
        \end{enumerate}
        \Return $X_1,\ldots,X_m\overset{\textrm{i.i.d.}}{\sim}\mathbf{Q}_{\boldsymbol{\epsilon}_0(i^\star),\boldsymbol{\delta}_0(i^\star)}(P)$.
    \end{algorithmic}
\end{algorithm}
\vspace{-10pt}
\subsection{Practical Multi-Sampling Algorithms}\label{sec:RLDP_sampling}
The optimal-composition sampler above establishes the minimax risk, but practical implementations require sharper and more flexible privacy accounting methods that enable computation of the entire privacy curve of the resulting $m$-samplers. We therefore develop two practical multi-samplers: one using moments-accountant composition and one using exact PRV composition. 
We first characterize the R\'enyi privacy curve $\alpha\mapsto\beta(\alpha)$ of our single-samplers, and then combine this characterization with Theorems~\ref{thm:rdp_comp} and~\ref{thm:PRVs_comp} to certify the privacy of the resulting multi-samplers.

Recall that our optimal single-samplers have the form
\begin{align*}
    \mathrm{clip}\Big(\frac{1}{r_P}\frac{p(x)}{p_0(x)};\frac{1-l}{1-\gamma},\frac{l}{\gamma}\Big)p_0(x),
\end{align*}
for some $l\in(\gamma,c_2\gamma]$, where $r_P$ is a normalizing constant. For convenience, denote the corresponding sampler by $\mathbf{Q}_l$. We first characterize the R\'enyi-LDP guarantee of $\mathbf Q_l$.

\begin{theorem}\label{thm:rdp_guarantee}
    For $\alpha>1$, $\mathbf{Q}_l$ is $(\alpha,\frac{1}{\alpha-1}\log h(\alpha,l))$-RLDP, where $ h(\alpha,l)$ is defined as
    \begin{align*}
 \frac{(1-l)\gamma}{1-\gamma}\left[\Big(\frac{l(1-\gamma)}{(1-l)\gamma}\Big)^\alpha+\Big(\frac{l(1-\gamma)}{(1-l)\gamma}\Big)^{1-\alpha}-2\right]+\frac{1-l}{1-\gamma}.\end{align*}
\end{theorem}
This theorem, together with the refined RDP-to-DP conversion \eqref{eq:RDP-to-DP}, implies that drawing $m$ samples from $\mathbf{Q}_l$ satisfies $(\alpha,\frac{m}{\alpha-1}\log h(\alpha,l))$-RLDP. Thus, the sampler is $(\epsilon,\delta)$-LDP with 
\begin{align}\label{eq:rdp_criteria}
    \delta \geq\min_{\alpha>1}~\alpha^{-\alpha}(\alpha-1)^{\alpha-1} e^{-(\alpha-1)\epsilon+m\log h(\alpha,l)}.
    \end{align}
Intuitively, larger values of $l$ correspond to sampling distributions that are closer to the original data distribution. Consequently, our goal is to identify the largest value of $l$ that satisfies the privacy constraint in \eqref{eq:rdp_criteria}. Since $h(\alpha,l)$ is monotone increasing in $l$, this value can be efficiently determined via a binary search. This gives the moments-accountant multi-sampler in Algorithm~\ref{alg:rdp_multi}; implementation details for the binary search are deferred to Appendix~\ref{sec:impl}. 


        

\begin{theorem}\label{thm:rdp_multi_priv}
    Algorithm~\ref{alg:rdp_multi} satisfies $(\epsilon,\delta)$-LDP.
\end{theorem}
The moments accountant is known to yield conservative privacy guarantees. To address this, we next exploit a PRV-based accounting method to construct an alternative multi-sampler, presented in Algorithm~\ref{alg:opt_multi}, whose privacy curve can be characterized analytically. As a key ingredient of this approach, we require the privacy curve and the corresponding PRVs of $\mathbf{Q}_l$ for all $l\in(\gamma,c_2\gamma]$, established in the following theorem.
\begin{theorem}\label{thm:prv_sampling}
For $l\in (\gamma, c_2\gamma]$, the privacy curve $\boldsymbol{\delta}_l$ of $\mathbf{Q}_l$ is given by 
\begin{align*}
        \boldsymbol{\delta}_l(\epsilon) \coloneqq\begin{cases}
        1-e^\epsilon,&\textrm{ if }\epsilon\leq-\log\frac{l(1-\gamma)}{\gamma(1-l)},\\
        1-\frac{\gamma(1-l)}{1-\gamma}-(1-l)e^\epsilon,&\textrm{ if }-\log\frac{l(1-\gamma)}{\gamma(1-l)}<\epsilon<0,\\
        l-\frac{\gamma(1-l)}{1-\gamma}e^\epsilon,&\textrm{ if }0\leq\epsilon< \log\frac{l(1-\gamma)}{\gamma(1-l)}\\
        0,&\textrm{ if }\epsilon\geq \log\frac{l(1-\gamma)}{\gamma(1-l)}.    
        \end{cases}
\end{align*}
Moreover, the corresponding PRVs are ternaries $X$ and $Y$ taking values in $\{-\log\tfrac{l(1-\gamma)}{\gamma(1-l)},0, \log\tfrac{l(1-\gamma)}{\gamma(1-l)}\}$ with the following distributions: 
$\mathbb{P}(X=-\log\tfrac{l(1-\gamma)}{\gamma(1-l)})=\mathbb{P}(Y=\log\tfrac{l(1-\gamma)}{\gamma(1-l)})=l$ and $\mathbb{P}(X=\log\tfrac{l(1-\gamma)}{\gamma(1-l)})=\mathbb{P}(Y=-\log\tfrac{l(1-\gamma)}{\gamma(1-l)})=\frac{\gamma(1-l)}{1-\gamma}$.
\end{theorem}
Combining this theorem with Theorem~\ref{thm:PRVs_comp} gives an exact expression for the privacy curve of the $m$-sampler induced by $\mathbf{Q}_l$. Notice that since $Y$ is a ternary random variable, the expectation in \eqref{eq:PRVs_comp} is analytically computable. Let $Y_1,\ldots,Y_m$ be i.i.d.\ copies of $Y$.
\begin{theorem}\label{thm:prvs}
    For a given $\epsilon\geq0$, drawing $m$ i.i.d. samples from $\mathbf{Q}_l$ is $(\epsilon,\delta_{m,l}(\epsilon))$-LDP with 
    \begin{equation}\label{eq:delta_PRV}
       \delta_{m,l}(\epsilon)\coloneqq \sum_{k\geq k_0}\mathbb{P}\left(N_1-N_2=k\right)c_k,
    \end{equation}
        where $k_0\coloneqq \lceil\epsilon\big(\log\tfrac{l(1-\gamma)}{\gamma(1-l)}\big)^{-1}\rceil$, $c_k \coloneqq 1-\big(\frac{\gamma(1-l)}{l(1-\gamma)}\big)^ke^{\epsilon}$, $N_1=\sum_{i=1}^m\mathbf{1}(Y_i=\log\frac{l(1-\gamma)}{\gamma(1-l)})$, and $N_2=\sum_{i=1}^m\mathbf{1}(Y_i=-\log\frac{l(1-\gamma)}{\gamma(1-l)})$
\end{theorem}

\begin{algorithm}[t]
\caption{$(\epsilon,\delta)$-LDP $m$-sampler via moments accountant}
\label{alg:rdp_multi}
\begin{algorithmic}
    \Input: \textrm{   }Distribution $P$, number of samples $m$,
    privacy parameters $\epsilon$ and $\delta$.

    \Output: $(\epsilon,\delta)$-LDP samples $X_1,\ldots,X_m$.

    \begin{enumerate}
        \item Find $l^\star$, the largest $l$ satisfying
        \eqref{eq:rdp_criteria} by Algorithm~\ref{alg:rdp_multi_better}.
    \end{enumerate}

    \Return $X_1,\ldots,X_m\overset{\textrm{i.i.d.}}{\sim}\mathbf{Q}_{l^\star}(P)$.
\end{algorithmic}
\end{algorithm}

\begin{algorithm}[t]
\caption{$(\epsilon,\delta)$-LDP $m$-sampler via PRVs}
\label{alg:opt_multi}
\begin{algorithmic}
    \Input: \textrm{   }Distribution $P$, number of samples $m$,
    privacy parameters $\epsilon$ and $\delta$.

    \Output: $(\epsilon,\delta)$-LDP samples $X_1,\ldots,X_m$.

    \begin{enumerate}
        \item Find
        $l^\star\coloneqq\max\{l\in(\gamma,c_2\gamma]:\delta_{m,l}(\epsilon)\leq\delta\}$
        with $\delta_{m,l}(\epsilon)$ given in \eqref{eq:delta_PRV}, using binary search.
    \end{enumerate}

    \Return $X_1,\ldots,X_m\overset{\textrm{i.i.d.}}{\sim}\mathbf{Q}_{l^\star}(P)$.
\end{algorithmic}
\end{algorithm}


        

The exact privacy curve allows us to choose the largest utility parameter $l$ satisfying the target privacy constraint, leading to Algorithm~\ref{alg:opt_multi}.
\begin{theorem}\label{thm:opt_multi_priv}
    Algorithm~\ref{alg:opt_multi} satisfies $(\epsilon,\delta)$-LDP.
\end{theorem}


\section{Experiments}\label{sec:exp}
In this section, we evaluate the utility of the proposed $m$-samplers (Algorithms~\ref{alg:approx_multi}--\ref{alg:opt_multi}) on both synthetic and real-world datasets. Specifically, our evaluation focuses on three complementary criteria: (i) the worst-case $f$-divergence risk between the target distribution and the induced sampling distribution, (ii) performance of the released samples on a downstream top-$k$ selection task in real-world datasets, and (iii) preservation of low-probability categories through rare-mode coverage. As a baseline for the $f$-divergence experiments, we use a multi-sample extension of the optimal $\epsilon$-LDP single-sampler of \citet{park2024exactly} (Algorithm~\ref{alg:pure_multi}). Throughout the figures, this baseline is labeled \emph{Pure}; Algorithms~\ref{alg:approx_multi}--~\ref{alg:opt_multi} are labeled \emph{Approximate}, \emph{R\'enyi}, and \emph{PRV}, respectively. Note that Algorithms~\ref{alg:pure_multi}--~\ref{alg:opt_multi} share the same clipping-based sampling structure and differ only in how the clipping parameter $l$ is calibrated. Thus, the comparison between Pure and the proposed samplers illustrates the combined benefit of relaxing the privacy requirement and using tighter privacy accounting. In contrast, comparisons among the proposed samplers illustrate the effect of different privacy accounting methods under the same overall $(\epsilon,\delta)$-LDP budget. As an ablation study, we measure the sensitivity of the worst-case $f$-divergence risk when $c_1$ and $c_2$ are misspecified in Appendix~\ref{sec:misspec}. The experimental results suggest that the utility of the proposed samplers is reasonably robust to moderate errors in the density-ratio bounds. We also isolate the effect of relaxing the privacy requirement of the underlying single-sampler by comparing samplers calibrated using the same composition theorem in Appendix~\ref{sec:privacy_relaxation}. Finally, we provide a computational complexity analysis, a numerical stability analysis, and a runtime comparison of the proposed methods in Appendix~\ref{appendix:comp}.


\begin{figure}[t]
    \centering
    \includegraphics[width=\columnwidth]{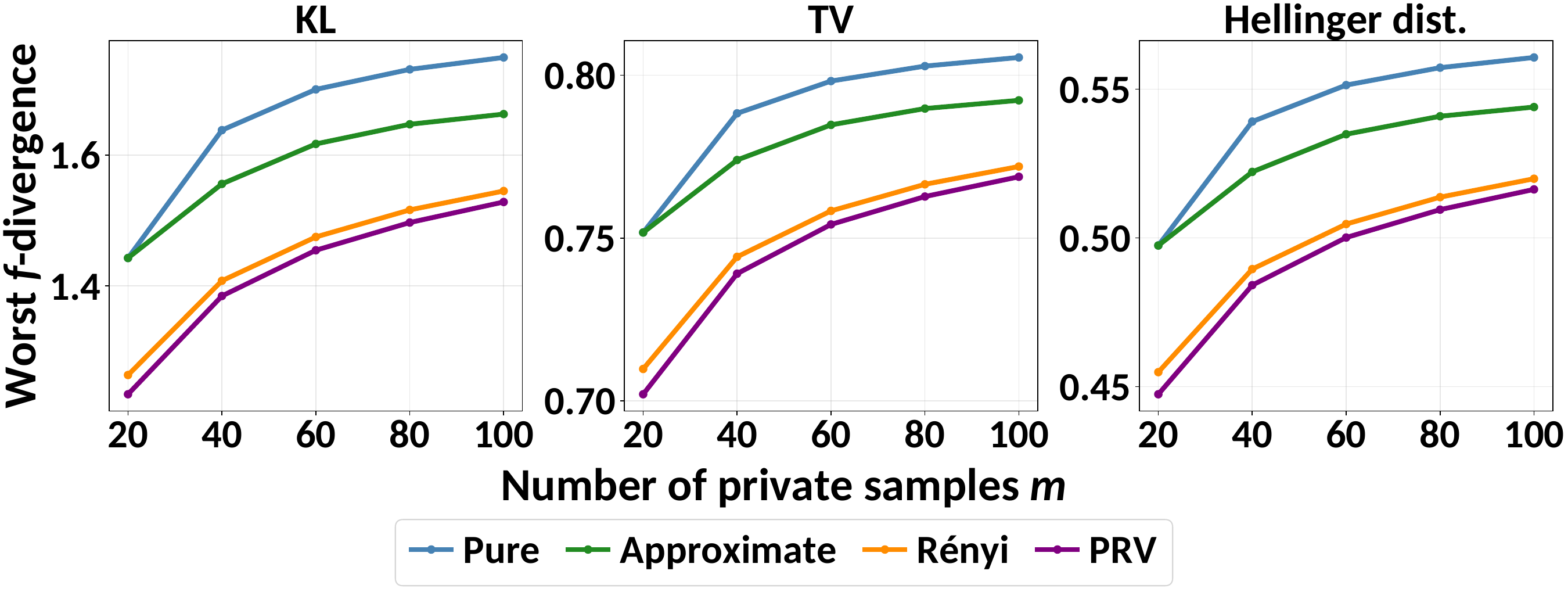}
    \caption{\small Worst-case $f$-divergence risks under $(10,10^{-4})$-LDP for continuous distributions.}
    \label{fig:f_div_gauss}
\end{figure}

\subsection{Synthetic Data Experiments}\label{subsec:synth}
We first compare the empirical worst-case $f$-divergence risks of \emph{Approximate}, \emph{R\'enyi}, and \emph{PRV} against the baseline on synthetic continuous distribution classes. Each experiment is repeated over 100 randomly generated input distributions, and we report results for three divergences: KL divergence, total variation distance, and squared Hellinger distance.

Figure~\ref{fig:f_div_gauss} reports the largest observed $f$-divergence risk for randomly generated continuous distributions under $(10,10^{-4})$-LDP. Across all three divergences, the proposed samplers outperformed the \emph{Pure} baseline, with \emph{R\'enyi} and \emph{PRV} samplers achieving the lowest risks. These results demonstrate that the proposed samplers yield sampling distributions that more closely match the target distributions than the \emph{Pure} baseline. Detailed experimental setups and additional experiments with different distribution and privacy parameters are provided in Appendices~\ref{app:synthetic-setup} and~\ref{app:f-div}.


\begin{figure}[t]
    \centering
    \includegraphics[width=\columnwidth]{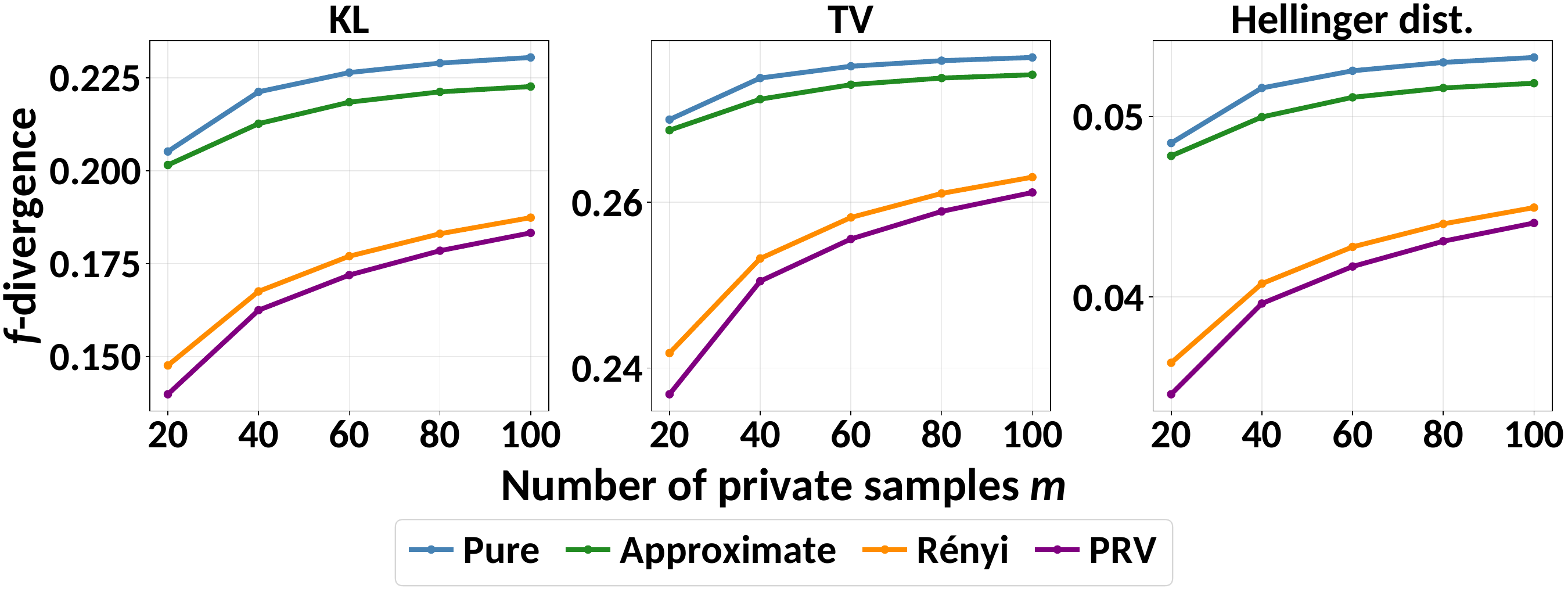}
    \caption{\small $f$-divergence risks under $(10,10^{-4})$-LDP on \textsc{Sentiment140}.}
    \label{fig:sentiment_f_div}
\end{figure}




\subsection{Real-World Data 
Experiments}\label{subsec:real}

\textbf{$f$-divergence.}
We validate our theoretical findings on a real-world text dataset. We use \textsc{Sentiment140}, which contains 1.6 million tweets. We extract the top 50 most frequent words and treat their normalized frequencies as a $50$-ary input distribution. 
Figure~\ref{fig:sentiment_f_div} reports the resulting $f$-divergences between the input distribution and the induced sampling distribution under $(10,10^{-4})$-LDP.  
Consistent with the synthetic results, \emph{PRV} and \emph{Rényi} substantially outperform \emph{Pure} on this dataset, with \emph{PRV} achieving the best overall performance and \emph{Rényi} closely following.

\textbf{Top-$k$ selection.}
In the experiments in Section~\ref{subsec:synth}, we evaluated the distributional similarity of the private samples using the worst-case $f$-divergence risk. However, downstream task utility is also an important criterion for evaluating synthetic data. That is, we ask whether the released samples retain sufficient information for downstream tasks. We consider top-$k$ selection, a standard objective in private histogram analysis \citep{topk1,topk4}. The goal is, given an input distribution over a finite domain, to identify the $k$ most frequent items.


\begin{figure}[t]
    \includegraphics[width=\columnwidth]{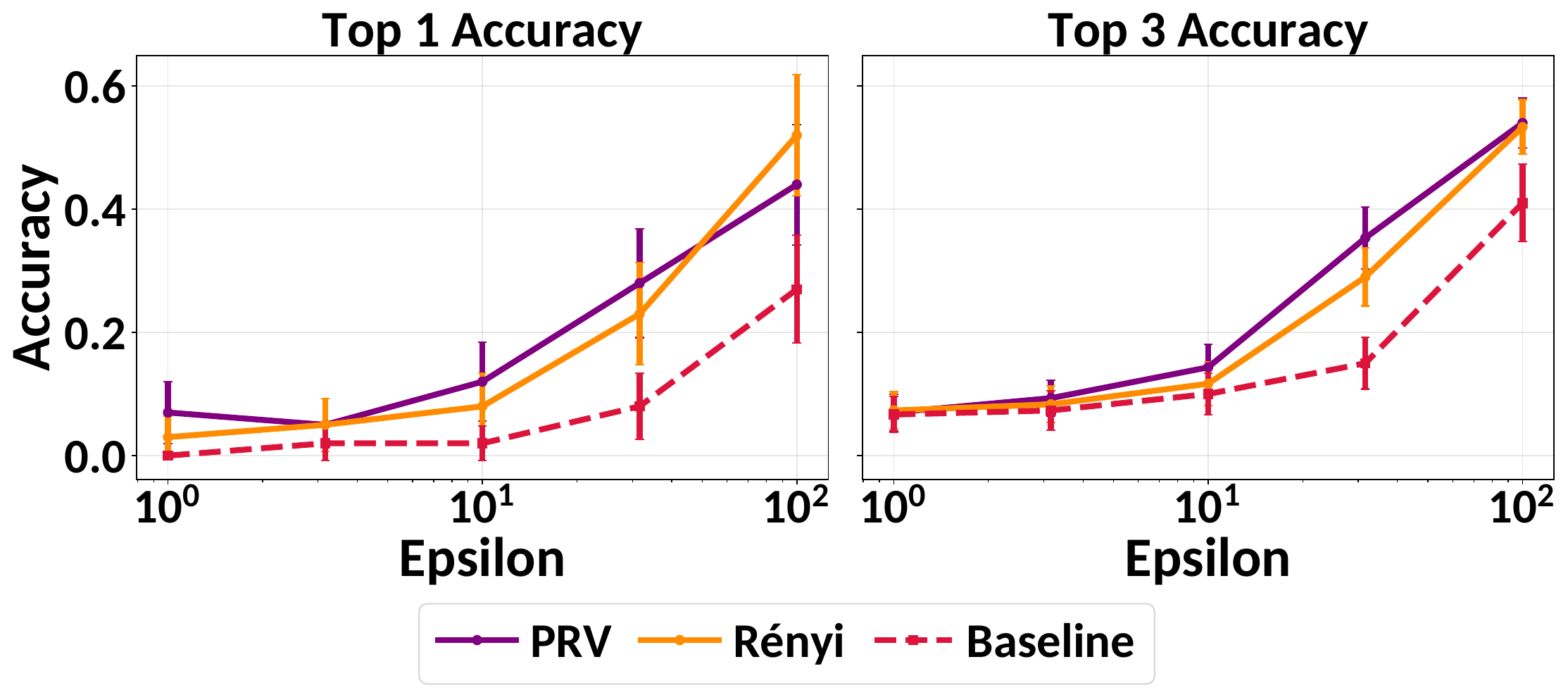}
    \centering
    \caption{\small Top-$k$ selection on \textsc{Sentiment140} with $k=1$ (left), $k=3$ (right), $\delta=10^{-5}$, and $m=200$.}
    \label{fig:top-k-sentiment} 
\end{figure}

\begin{figure}[t]
   \centering
\includegraphics[width=\columnwidth]{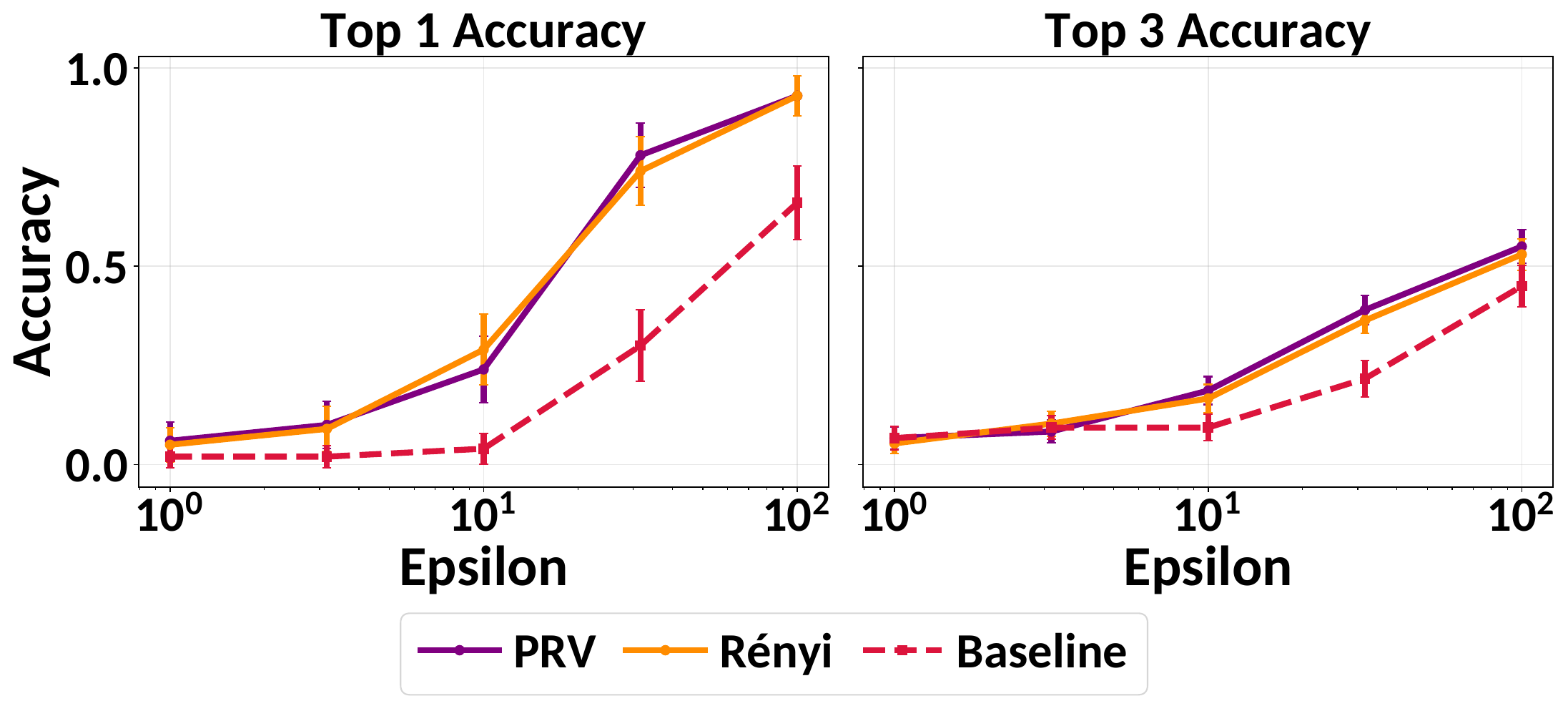}
   \caption{\small Top-$k$ selection on \textsc{Brightkite} with $k=1$ (left), $k=3$ (right), $\delta=10^{-5}$, and $m=200$.}
   \label{fig:top-k-brightkite}
\end{figure}
As a baseline, we use an approximate-LDP distribution learning approach based on private histogram estimation \citep{liu2023algorithms}. It estimates the full distribution and then extracts top-$k$ items.  
For ease of presentation, we focus on our strongest sampling methods, \emph{Rényi} and \emph{PRV}, and compare them against this baseline; results for Algorithms~\ref{alg:pure_multi} and~\ref{alg:approx_multi} are deferred to the appendix.
For our methods, we generate $m=200$ private samples and perform top-$k$ selection by selecting the $k$ most frequent sampled items. For the baseline, we directly compute the top-$k$ elements from the privately estimated histogram. Following prior work \citep{topk2,topk3}, we measure accuracy as the fraction of true top-$k$ items correctly recovered. We evaluate the algorithms on \textsc{Sentiment140} and three location check-in datasets (\textsc{Gowalla}, \textsc{Brightkite}~\citep{cho2011friendship}, and \textsc{Foursquare}~\citep{yang2014modeling}). For the location check-in datasets, the goal is to identify the top-$k$ most visited locations under LDP. Detailed experimental setups are provided in Appendix~\ref{app:realworld-setup}.

Results for \textsc{Sentiment140} and \textsc{Brightkite} with $k\in\{1,3\}$ are shown in Figures~\ref{fig:top-k-sentiment} and~\ref{fig:top-k-brightkite}, respectively
. Experiments are conducted under $(\epsilon,\delta)$-LDP with $\epsilon\in\{1,10^{0.5},10,10^{1.5},10^2\}$ and $\delta=10^{-5}$.
Each reported point is averaged over 100 independent trials, and error bars indicate 95\% confidence intervals. Additional experimental details are provided in Appendix~\ref{app:realworld-setup}, with results for the remaining datasets and additional settings in Appendix~\ref{app:top-k}.

Across the reported datasets and privacy budgets, \emph{R\'enyi} and \emph{PRV} consistently outperform the locally private histogram-estimation baseline in top-$k$ recovery.
These results show that when the data owner aims to release a small synthetic dataset for downstream use rather than to construct the full distribution, private sampling can provide substantially better downstream utility. This supports private sampling as a useful approach to private synthetic data generation.

\textbf{Rare-mode coverage.}
Finally, we evaluate whether the private sampling distributions preserve
low-probability categories. That is, we examine whether such categories remain represented in synthetic samples, a question closely related to minority-coverage failures in generative modeling
\citep{yu2020inclusive}.

For each check-in dataset, we retain the $d=100$ most frequent locations
and normalize their frequencies to obtain the target distribution $P$.
We define the rare set $\mathcal{R}$ as the bottom $2\%$ of the
positive-probability categories among these retained locations.
For a sampling distribution $Q$ and sample size $m$, define the
rare-mode coverage as
$\operatorname{RMC}(Q,m)
=
\frac{1}{|\mathcal{R}|}
\sum_{j\in\mathcal{R}}
\left[1-(1-Q_j)^m\right]$.
Here, $1-(1-Q_j)^m$ is the probability that rare category $j$
appears at least once among $m$ i.i.d.\ samples.
This is the classical support-coverage functional
\citep{acharya2017unified,hao2020data}, restricted to the rare set
$\mathcal{R}$.

We measure preservation of rare-mode coverage using the relative
rare-mode coverage error
\[
\operatorname{RRMCE}(Q,P,m)
=
\frac{
\left|
\operatorname{RMC}(Q,m)
-
\operatorname{RMC}(P,m)
\right|
}{
\operatorname{RMC}(P,m)
}.
\]
RRMCE measures how far the expected rare-mode coverage under the private
sampler is from that of the target distribution, relative to the target
coverage; smaller values indicate better preservation.


We compare \emph{R\'enyi} and \emph{PRV} with the private-histogram baseline of \citet{liu2023algorithms}. For the sampling methods, RRMCE is computed analytically from the induced sampling distribution. For the histogram baseline, we obtain a private histogram, normalize it to a sampling distribution, and evaluate the same coverage functional. The baseline results are averaged over 100 independent privacy-noise trials, and error bars indicate 95\% confidence intervals.

\begin{figure}[t]
    \centering
    \includegraphics[width=\columnwidth]{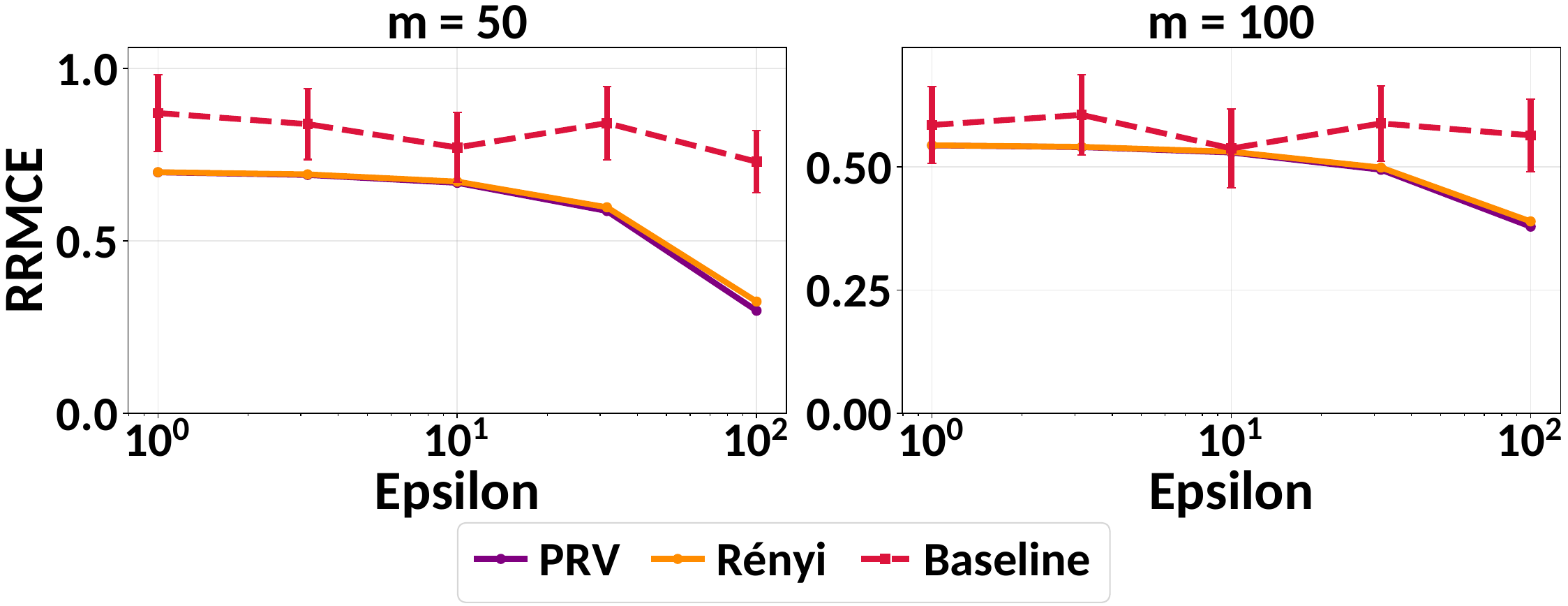}
    \caption{\small Relative rare-mode coverage error on \textsc{Gowalla} for
    $m\in\{50,100\}$ and a $2\%$ rare set.}
    \label{fig:rrmce-gowalla-2-m50-100}
\end{figure}

\begin{figure}[t]
    \centering
    \includegraphics[width=\columnwidth]{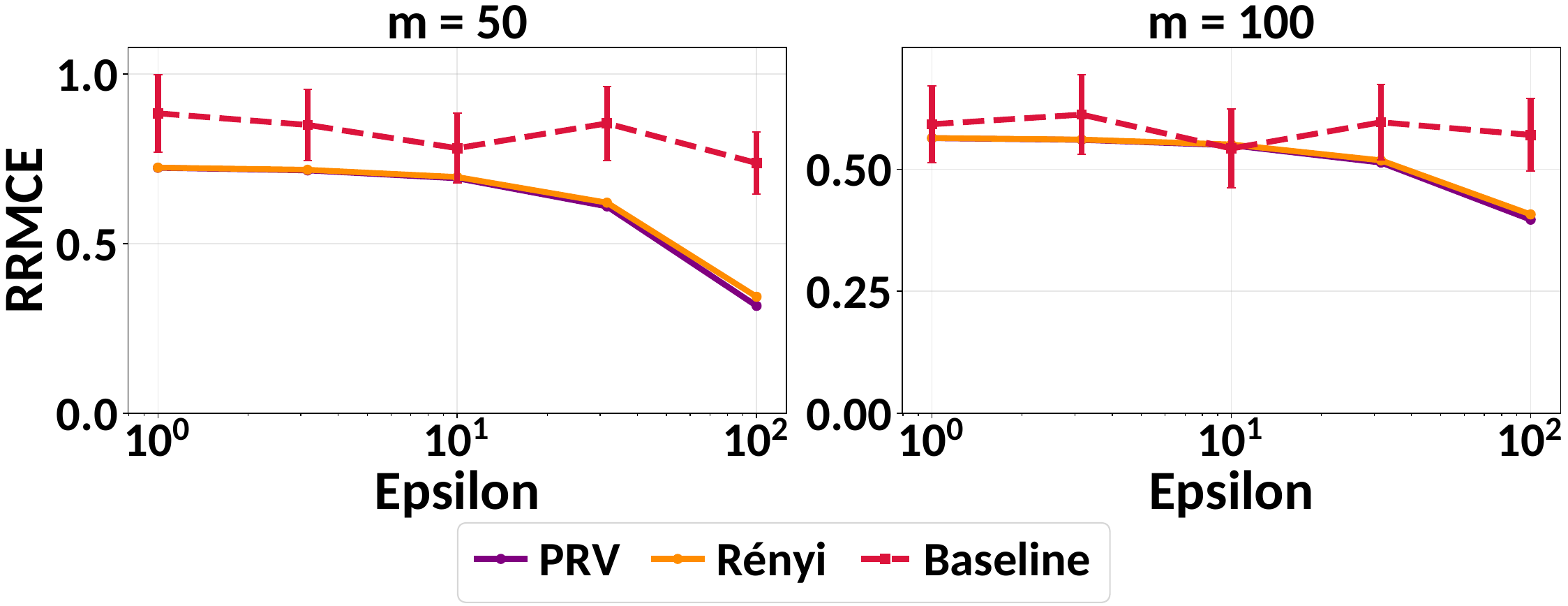}
    \caption{\small Relative rare-mode coverage error on \textsc{Foursquare} for
    $m\in\{50,100\}$ and a $2\%$ rare set.}
    \label{fig:rrmce-foursquare-2-m50-100}
\end{figure}

Figures~\ref{fig:rrmce-gowalla-2-m50-100}
and~\ref{fig:rrmce-foursquare-2-m50-100} report results on
\textsc{Gowalla} and \textsc{Foursquare}, respectively, for
$m\in\{50,100\}$ under $(\epsilon,10^{-4})$-LDP.
Across the reported settings, \emph{R\'enyi} and \emph{PRV} generally achieve
lower RRMCE than the private-histogram baseline. Together with the top-$k$ selection experiment, this indicates that the proposed samplers preserve both task-relevant information and low-probability structure more effectively than the distribution-learning baseline. Results for remaining datasets, sampling algorithms, and additional settings, together with a more detailed discussion, are provided in Appendix~\ref{app:rare-mode}.


\paragraph{Open problems and future directions.}
Our analysis considers private multi-samplers that return i.i.d.\ private samples. An important open question is whether allowing arbitrary dependence among the released samples can improve the privacy--utility tradeoff. Another natural direction is to obtain an exact finite-sample characterization of the minimax risk of private multi-sampling under approximate LDP.
\clearpage

\subsection*{AI use statement}
In this work, we used generative AI tools to assist with checking mathematical proofs for logical and algebraic errors, writing and debugging code used to implement the numerical experiments, and language editing. The tools were not used to design the experiments, formulate mathematical claims, develop the main theoretical arguments, or provide critical ingredients for the proofs. All AI-assisted work was carefully reviewed and verified by the authors, who take full responsibility for the final content of this work.

\bibliographystyle{plainnat}
\bibliography{reference} 
\clearpage

\appendix
\thispagestyle{empty}
\appendix
\paragraph{Roadmap of the appendix.}
The appendix collects additional technical details and extended results omitted from the main text. We first provide additional related work in Appendix~\ref{app:relatedwork} and a detailed practical application scenario in Appendix~\ref{sec:practical_applicability}. Then we provide complete proofs of the main theoretical results in Appendix~\ref{sec:proofs}. Next, we establish supporting technical statements: Appendix~\ref{sec:auxilary} contains proofs of auxiliary lemmas. Next, Appendix~\ref{sec:impl} describes implementation details of the proposed multi-sampling algorithms. We then move to experimental material: Appendix~\ref{sec:setup} provides further details on the full experimental setup (Section~\ref{sec:exp} and Figure~\ref{fig:ring_Gauss}), while Appendices~\ref{app:f-div-discrete} and~\ref{app:f-div-continuous} report additional $f$-divergence results in the discrete and continuous settings, respectively. Appendices~\ref{app:top-k} and~\ref{app:rare-mode} contain additional top-$k$ selection and rare-mode coverage results on real-world datasets, respectively. Appendix~\ref{appendix:ablation} presents the results of two ablation studies: a sensitivity analysis of misspecified density bounds $(c_1,c_2)$ and an experiment isolating the utility gains from relaxing the privacy requirement of the underlying single-sampler. Finally, Appendix~\ref{appendix:comp} provides a computational complexity analysis, a numerical stability analysis, and a runtime comparison of the proposed methods.

\section{Additional Related Work}\label{app:relatedwork}
Private sampling was introduced by \citet{NEURIPS2021_f2b5e92f}, who proposed algorithms for generating a single private sample from discrete distributions and showed that sampling can incur a lower privacy cost than distribution learning in certain regimes. This line of work has been extended to broader distribution families~\citep{NEURIPS2023_f4eaa4b8,kamath_sampling,tasnim2025reveal} and to multi-sample settings~\citep{MultiSampling}. However, all these works operate in the \emph{central} DP model with a trusted curator, and are not applicable in the local setting considered here.

Most prior work on LDP focuses on distribution learning under the assumption that each user contributes a single record. User-level LDP relaxes this by allowing multiple records per user \citep{mcmahan2017learning,learning_userpriv,liu_discrete_dist_user,liu2023algorithms,acharya2023discrete,kent2024rate}, but still targets full distribution recovery and typically assumes identical sample sizes. In contrast, our focus is on generating a small number of representative samples, where full distribution learning is unnecessary and often incurs significant utility loss.

The works most closely related to ours, beyond \citet{park2024exactly}, are \citet{zamanlooy2024} and \citet{ghoukasian2025locally}. The former studies locally private single-sampling with access to public data, while the latter extends the minimax formulation to a local minimax setting. These settings differ fundamentally from ours, which focuses on minimax-optimal multi-sampling under approximate-LDP without auxiliary public data. Additionally, we note that \citet{ghoukasian2025locally} also studied the global minimax single-sampling problem under functional LDP, which includes approximate LDP as a special case. However, their analysis requires $\gamma^{-1}\in\mathbb{N}$ and yields a linear mixture sampler. In contrast, we develop a nonlinear density-clipping sampler under approximate LDP that pointwise dominates the corresponding linear mixture sampler by Lemma~\ref{lem:proj}. Moreover, under our strong decomposability assumption, we relax the integer restriction on $\gamma^{-1}$ and allow any $\gamma\in(0,1/2]$.

\section{Practical application scenario}\label{sec:practical_applicability}
Our formulation treats a data distribution $P$, rather than an individual sample, as the private input. This distribution-input model is appropriate when a single data owner locally holds a collection of data, an empirical histogram, or a probabilistic model, and wishes to release a small synthetic dataset without revealing the underlying local distribution. The released samples may then be used for exploratory analysis, software testing, or downstream model evaluation. This formulation follows the locally private sampling model considered in \citet{husain2020local} and \citet{park2024exactly}, and differs from the conventional item-level LDP setting in which each user holds a single record.

We note that our formulation is not limited to the case where the owner knows the underlying population distribution. In the finite or quantized setting, $P$ may simply be the empirical distribution of the owner’s local dataset, which can be constructed locally without any privacy cost. In continuous settings, $P$ may instead be represented by a density estimator or a locally trained probabilistic model. More generally, suppose the data owner only has samples from $P$ and constructs a local estimate $\widehat P$; this local estimation incurs no additional privacy cost. For our sampler, the additional error from replacing $P$ with $\widehat P$ is controlled by the estimation error. In particular, adapting Proposition 4.1 of \citet{park2024exactly}, our clipping sampler satisfies
    \begin{align*}
        \lVert \mathbf{Q}_{\varepsilon,\delta}(P)-\mathbf{Q}_{\varepsilon,\delta}(\hat{P})\rVert_{TV}\leq \frac{2}{\max\{r_P,r_{\hat{P}}\}}\lVert P-\hat{P}\rVert_{TV},
    \end{align*}
where $\|\cdot\|_{\mathrm{TV}}$ denotes the total variation distance and $r_P$ and $r_{\widehat P}$ are the corresponding normalizing constants. Consequently, by the triangle inequality, the error of the
sampling distribution satisfies
\begin{align*}
    \lVert P-\mathbf{Q}_{\varepsilon,\delta}(\hat{P})\rVert_{TV}
    \leq\lVert P-\mathbf{Q}_{\varepsilon,\delta}(P)\rVert_{TV}+\frac{2}{\max\{r_P,r_{\hat{P}}\}}\lVert P-\hat{P}\rVert_{TV}.
\end{align*}
Thus, when $\widehat P$ is close to $P$, using $\widehat P$ instead of $P$ incurs only a small additional error. 

\section{Proof of Theorems}\label{sec:proofs}
We prove the theorems in the main body under a more general setting. First, we rewrite the theoretical settings in terms of the probability measure. Let $\mu$ be the reference probability measure over $\mathcal{X}$ (this replaces the density function $p_0$ or the uniform probability mass function $u_d$). Then we define the class of input distributions over $\mathcal{X}$ as
\begin{align}\label{eq:formul}
    \mathcal{P}_{c_1,c_2,\mu}=\left\{P\in\mathcal{P}(\mathcal{X}):c_1\leq\frac{dP}{d\mu}\leq c_2\right\}.
\end{align}
In the continuous setting, taking $\mu$ to be the probability measure with density $p_0$, i.e., $d\mu(x)=p_0(x)\,dx$, recovers $\mathcal P_{c_1,c_2,p_0}$. In the discrete setting, taking $\mu=u_d$, $c_1=0$, and $c_2=d$ recovers $\mathcal P([d])$.

Next, we define the sampler $\mathbf{Q}_{\epsilon,\delta}$ in terms of the probability measure as well.
\begin{align*}
    \mathbf{Q}_{\epsilon,\delta}(P)=\mathrm{clip}\left(\frac{1}{r_P}\frac{dP}{d\mu};\frac{c_2-c_1}{c_2-1}(1-l_{\epsilon,\delta}),\frac{c_2-c_1}{1-c_1}l_{\epsilon,\delta}\right)\mu,
\end{align*}
where $r_P$ is a constant such that $\mathbf{Q}_{\epsilon,\delta}(P)$ is a probability measure. The definition is equivalent to that given in the main body. Finally, we assume that $\mu$ satisfies the following condition. As in the main body, denote $\gamma\coloneqq\frac{1-c_1}{c_2-c_1}$.
\begin{assumption}[Strong decomposability]\label{assump:decomp}$\gamma \in (0,1/2]$ and for any $\eta > 0$, there exists an integer $t$ such that $u/t \in [\gamma - \eta, \gamma]$ for some integer $1 \leq u \leq t$, along with disjoint measurable subsets $B_1, \ldots, B_t$ of $\mathcal{X}$ satisfying $\mu(B_i) = 1/t$ for every $i$.
\end{assumption}
The condition consists of two parts. First, $\gamma\leq1/2$ ensures that the input class is sufficiently rich; this restriction is necessary in general, as shown by the counterexample in Appendix~\ref{appendix:example}. The second requirement is essentially a mild regularity condition on $\mu$: it only asks that $\mu$ can be divided into sufficiently fine pieces of equal mass. This property is automatic for any non-atomic probability measure and also holds for the uniform measure $u_d$ in our finite-alphabet setting. For the latter, set $t=d$, $u=1$, $B_i=\{i\}$ for $i=1,\ldots,d$, and $\gamma=1/d$.
\begin{definition}[Non-atomic probability measure]\label{def:nonatomic}
A probability measure $\mu$ is called non-atomic if for every measurable set $A$ satisfying $\mu(A)>0$, there exists a measurable subset $B\subset A$ such that $0<\mu(B)<\mu(A)$.
\end{definition}
Non-atomic measures include not only continuous distributions on Euclidean spaces but also distributions on finite-volume Riemannian manifolds that are absolutely continuous with respect to the uniform measure. The following theorem shows that non-atomic probability measures satisfy the strong decomposability condition:
\begin{theorem}[Theorem 13, \citet{fryszkowski2004fixed}]\label{thm:lapunov}
Given a non-atomic probability measure $\mu$ and a measurable set $A$ with $\mu(A)>0$, for every $b\in (0,\mu(A))$ there exists a measurable set $B\subset A$ satisfying $\mu(B)=b$.
\end{theorem} For any $\eta>0$, choose $t$ sufficiently large so that $1/t\leq\min\{\eta,\gamma\}$ and set $u=\lfloor \gamma t\rfloor$. Then $u/t\in[\gamma-\eta,\gamma]$. By Theorem~\ref{thm:lapunov}, a non-atomic $\mu$ admits a partition $B_1,\ldots,B_t$ with $\mu(B_i)=1/t$.
\subsection{Why strong decomposability is necessary under approximate-LDP}\label{appendix:example}
Under $\epsilon$-LDP, \citet{park2024exactly} showed that the clipping sampler is minimax-optimal under a decomposability assumption on the input distribution class.
\begin{assumption}[Decomposability]\label{assump:decomp1} For any $\eta > 0$, there exists an integer $t$ such that $u/t\in[\gamma,\gamma+\eta)$ for some integer $1\leq u\leq t$, along with $t$ subsets $A_1,\ldots,A_t\subset\mathcal{X}$ such that $\mu(A_i)=\gamma$, and $|\{i:x\in A_i\}|\leq u$ for every $x\in\mathcal{X}$.
\end{assumption}
However, this assumption alone is no longer sufficient to guarantee minimax optimality under $(\epsilon,\delta)$-LDP. In particular, when the class of input distributions is too restricted, approximate-LDP can be satisfied much more easily, allowing alternative samplers to outperform the clipping-based sampler. We illustrate this phenomenon through a concrete example.

We consider the distribution $\mu = [1/3,\, 1/3,\, 1/3] \in \mathcal{P}(\{1,2,3\})$ with parameters $c_1 = 0$ and $c_2 = 3/2$, and let $\mathcal{P}_{0,3/2,\mu}$ denote the corresponding class of input distributions.
It is straightforward to verify that $\mu$ satisfies Assumption~\ref{assump:decomp1} for $\gamma=\frac{1-c_1}{c_2-c_1}=\frac{2}{3}$. Set $A_1=\{1,2\}$, $A_2=\{2,3\}$, and $A_3=\{3,1\}$. Then $\mu(A_i)=2/3$ for $i=1,2,3$ and $|\{i:x\in A_i\}|\leq 2$ for any $x\in\{1,2,3\}$. However, this distribution does not satisfy the strong decomposability condition since $\gamma>1/2$. On this restricted class, it becomes significantly easier to satisfy approximate-LDP.
In particular, for $\delta\in(0,2/3)$, consider the sampler $\mathbf{Q}_0 := \mathbf{Q}_{0,3\delta/2}$. Recall that
\begin{align*}
    \mathbf{Q}_{0,3\delta/2}(P):=\mathrm{clip}\left(\frac{1}{r_P}\frac{dP}{d\mu};1-\frac{3\delta}{2},1+\frac{3\delta}{4}\right)\mu.
\end{align*}
We show that $\mathbf{Q}_0$ satisfies $(0,\delta)$-LDP on $\mathcal{P}_{0,3/2,\mu}$.
Since total variation distance is an $f$-divergence with $f(x)=(x-1)_+$, Proposition~\ref{lem:the_formula} yields
\begin{align*}
    \lVert\mathbf{Q}_0(P)-\mu\rVert_{TV}\leq&\frac{1-r_1}{r_2-r_1}f(r_2)+\frac{r_2-1}{r_2-r_1}f(r_1)\\
    =&\frac{2}{3}\left(1+\frac{3\delta}{4}-1\right)_++\frac{1}{3}\left(1-\frac{3\delta}{2}-1\right)_+\\
    =&\frac{\delta}{2},
\end{align*}
where $r_1=1-3\delta/2$ and $r_2=1+3\delta/4$. Consequently, for any $P,P' \in \mathcal{P}_{0,3/2,\mu}$,
\begin{align*}
    \lVert \mathbf{Q}_0(P)-\mathbf{Q}_0(P^\prime)\rVert_{TV}\leq&\lVert \mathbf{Q}_0(P)-\mu\rVert_{TV}+\lVert \mu-\mathbf{Q}_0(P^\prime)\rVert_{TV}\\
    \leq&\delta,
\end{align*}
implying that $\mathbf{Q}_0$ is $(0,\delta)$-LDP.

Next, define
\begin{align*}
    \widetilde{\mathbf{Q}}(P):=\frac{3\delta}{2}P+\left(1-\frac{3\delta}{2}\right)\mu.
\end{align*}
Then 
\begin{align*}
\frac{1-l_{0,3\delta/2}}{(c_2-1)/(c_2-c_1)}=1-\frac{3\delta}{2}\leq    \frac{d\widetilde{Q}(P)}{d\mu}\leq 1+\frac{3\delta}{4}=\frac{l_{0,3\delta/2}}{(1-c_1)/(c_2-c_1)}
\end{align*}
holds. Thus, we can apply Lemma~\ref{lem:proj} to obtain 
\begin{align*}
    \sup_{P\in\mathcal{P}_{0,3/2,\mu}}\lVert \mathbf{Q}_0(P)-P\rVert_{TV}&\leq\sup_{P\in\mathcal{P}_{0,3/2,\mu}} \lVert \widetilde{\mathbf{Q}}(P)-P\rVert_{TV}\\
    &=\left(1-\frac{3\delta}{2}\right)\sup_{P\in\mathcal{P}_{0,3/2,\mu}} \lVert P-\mu\rVert_{TV}\\
    &=\frac{1}{3}-\frac{\delta}{2}.
\end{align*}
Similarly, the worst-case total variation risk of $\mathbf{Q}_{0,\delta}$
is $\frac{1}{3}-\frac{\delta}{3}$. $\mathbf{Q}_0$ outperforms $\mathbf{Q}_{0,\delta}$ by at least $\delta/6$.

This example highlights the necessity of the strong decomposability condition.
When the class of input distributions is overly restricted, approximate-LDP can be satisfied in a trivial manner, allowing better samplers that would be impossible under richer distribution classes.
In contrast, under strong decomposability, such degeneracies are ruled out, and the clipping sampler $\mathbf{Q}_{\epsilon,\delta}$ is minimax-optimal among all private samplers.
\subsection{Proof of Theorem~\ref{thm:approx_priv}}\label{proof:approx_priv}
In fact, we establish a more general result: For any $t \in (0,1)$, consider a sampling algorithm $\mathbf{Q}: \mathcal{P}(\mathcal{X}) \rightarrow \mathcal{P}(\mathcal{X})$ such that $\mathbf{Q}(P) \in \mathcal{P}_{r_1, r_2, \mu}$, where
\begin{align*}
r_1\coloneqq \frac{1}{1-t}\left(1-\frac{t e^\epsilon+(1-t)\delta}{t e^\epsilon+1-t}\right),\quad 
    r_2\coloneqq \frac{1}{t}\left(\frac{t e^\epsilon+(1-t)\delta}{t e^\epsilon+1-t}\right).
\end{align*}
We show that $\mathbf{Q}$ satisfies the $(\epsilon, \delta)$-LDP condition for $1$-sampling. Specifically, for any measurable set $A \subseteq \mathcal{X}$, we aim to show:
\begin{align*}
e^\epsilon\mathbf{Q}(P)(A)+\delta-\mathbf{Q}(P^\prime)(A)\geq 0.
\end{align*}
We consider two cases:

\textbf{Case 1:} $\mu(A) \leq t$. Then
\begin{align*}
    e^\epsilon\mathbf{Q}(P)(A)+\delta-\mathbf{Q}(P^\prime)(A)&\geq e^\epsilon r_1\mu(A)+\delta-r_2\mu(A)\\
    &=\delta+\frac{-\delta e^\epsilon-(1-t)\delta/t }{t e^\epsilon+1-t}\mu(A)\\
    &=\delta-\frac{\delta}{t}\mu(A)\\
    &\geq 0.
\end{align*}
\textbf{Case 2:} $\mu(A) \geq t$. Then
\begin{align*}
e^\epsilon\mathbf{Q}(P)(A)+\delta-\mathbf{Q}(P^\prime)(A)&\geq e^\epsilon r_1\mu(A)+\delta-(1-\mathbf{Q}(P^\prime)(A^c))\\
    &\geq e^\epsilon r_1\mu(A)+\delta-(1-r_1\mu(A^c))\\
    &= e^\epsilon r_1\mu(A)+\delta-(1-r_1(1-\mu(A)))\\
    &= r_1(e^\epsilon-1)\mu(A)+\delta-1+r_1\\
    &\geq r_1(e^\epsilon-1)t+\delta-1+r_1\\
    &=0.
\end{align*}
Therefore, the $(\epsilon, \delta)$-LDP condition is satisfied for all measurable sets $A$, and the algorithm $\mathbf{Q}$ is $(\epsilon, \delta)$-LDP.

Choosing $t = \frac{1 - c_1}{c_2 - c_1}$ gives
\begin{align*}
\frac{t e^\epsilon+(1-t)\delta}
     {t e^\epsilon+1-t}=
l_{\epsilon,\delta}.
\end{align*}
Thus, we obtain the $(\epsilon, \delta)$-LDP guarantee for $\mathbf{Q}_{\epsilon,\delta}$.

\subsection{Proof of Lemma~\ref{lem:proj}}\label{Approx:ProofLemmaProj}
Although Lemma~\ref{lem:proj} is stated for continuous distributions on a Euclidean space, we prove it under the general theoretical setting in \eqref{eq:formul}; the notation below follows this more general formulation. 

The privacy guarantee follows from the argument in Appendix~\ref{proof:approx_priv}.
For the pointwise optimality claim, the result follows from the proof of Proposition C.8 in \citep{park2024exactly}, where it was shown that for any $r_1<1<r_2$,
\begin{align*}
\inf_{dQ/d\mu\in [r_1,r_2]}D_f(P||Q)=D_f\left(P\Big|\Big|\textrm{clip}\left(\frac{1}{r_P}\frac{dP}{d\mu};r_1,r_2\right)\mu\right).
\end{align*}
Setting $r_1=\frac{c_2-c_1}{c_2-1}(1-l_{\epsilon,\delta})$ and $r_2=\frac{c_2-c_1}{1-c_1}l_{\epsilon,\delta}$ we obtain the desired result.

Next, we show that $\mathbf{Q}^{\textrm{naive}}(P)$ actually satisfies the condition in Lemma~\ref{lem:proj}. Recall that $\mathbf{Q}^{\textrm{naive}}(P):=(1-\delta)\mathbf{Q}_{\epsilon,0}(P)+\delta P$. Then
\begin{align*}
    \frac{d\mathbf{Q}^{\textrm{naive}}(P)}{d\mu}=&(1-\delta)\frac{d\mathbf{Q}_{\epsilon,0}(P)}{d\mu}+\delta\frac{dP}{d\mu}\\
    \leq&(1-\delta)\frac{(c_2-c_1)e^\epsilon}{(1-c_1)e^\epsilon+c_2-1}+\delta c_2\\
    \leq&(1-\delta)\frac{(c_2-c_1)e^\epsilon}{(1-c_1)e^\epsilon+c_2-1}+\delta\frac{(c_2-c_1)e^\epsilon+\frac{(c_2-1)(c_2-c_1)}{1-c_1}}{(1-c_1)e^\epsilon+c_2-1}\\
    \leq&\frac{(c_2-c_1)e^\epsilon+\frac{(c_2-1)(c_2-c_1)}{1-c_1}\delta}{(1-c_1)e^\epsilon+c_2-1}\\
    =&\frac{c_2-c_1}{1-c_1}l_{\epsilon,\delta},
\end{align*}
since
\begin{align*}
    &(c_2-c_1)e^\epsilon+\frac{(c_2-1)(c_2-c_1)}{1-c_1}-c_2((1-c_1)e^\epsilon+(c_2-1))\\
    =&(c_2-1)c_1e^\epsilon+\frac{(c_2-1)^2c_1}{1-c_1}\\
    \geq&0.
\end{align*}
Also,
\begin{align*}
    \frac{d\mathbf{Q}^{\textrm{naive}}(P)}{d\mu}=&(1-\delta)\frac{d\mathbf{Q}_{\epsilon,0}(P)}{d\mu}+\delta\frac{dP}{d\mu}\\
    \geq&(1-\delta)\frac{(c_2-c_1)}{(1-c_1)e^\epsilon+c_2-1}+\delta c_1\\
    \geq&\frac{(c_2-c_1)(1-\delta)}{(1-c_1)e^\epsilon+c_2-1}\\
    =&\frac{c_2-c_1}{c_2-1}(1-l_{\epsilon,\delta}).
\end{align*}
Thus, $\mathbf{Q}^{\textrm{naive}}$ satisfies the condition of Lemma~\ref{lem:proj}, and thus is pointwise dominated by  $\mathbf{Q}_{\epsilon,\delta}$. Next, we show $\mathbf{Q}^{\textrm{naive}}$ is not minimax-optimal if $c_1,\delta>0$ and $g$ is strictly decreasing. Note that $g$ strictly decreases for several standard divergences, including the total variation distance, KL divergence, and squared Hellinger distance. By Assumption~\ref{assump:decomp}, for any $\eta>0$ there exists an integer $t$ such that $u/t\in[\gamma-\eta,\gamma]$ for some integer $1\leq u\leq t$, along with disjoint measurable subsets $B_1,\ldots,B_t$ of $\mathcal{X}$ satisfying $\mu(B_i)=1/t$ for every $i$. Set $A=\cup_{i=1}^u B_i$. Define $P$ so that
\begin{align*}
    \frac{dP}{d\mu}=\begin{cases}
c_2, & \textrm{on }A, \\
c_1^\prime, &  \textrm{on }A^c,
\end{cases}
\end{align*}
where $c_1^\prime=\frac{1-c_2u/t}{1-u/t}$. Since $u/t\leq \gamma$, we have $c_1^\prime\geq c_1$ so $P\in\mathcal{P}_{c_1,c_2,\mu}$. Let $r=\frac{1-c_2u/t}{1-(u/t)(l_{\epsilon,0}/\gamma)}$. We show
\begin{align*}
    \frac{d\mathbf{Q}_{\epsilon,0}(P)}{d\mu}=\begin{cases}
\frac{l_{\epsilon,0}}{\gamma}, & \textrm{on }A, \\
\frac{c_1^\prime}{r}, &  \textrm{on }A^c.
\end{cases}
\end{align*}
$r\leq1$ since $l_{\epsilon,0}/\gamma\leq c_2$. Thus,
\begin{align*}
\frac{1-l_{\epsilon,0}}{1-\gamma}\leq\frac{l_{\epsilon,0}}{\gamma}\leq \frac{c_2}{r}.
\end{align*}
Also,
\begin{align*}
    \frac{1-l_{\epsilon,0}}{1-\gamma}\leq\frac{1-(u/t)(l_{\epsilon,0}/\gamma)}{1-u/t}=\frac{c_1^\prime}{r}\leq 1\leq \frac{l_{\epsilon,0}}{\gamma},
\end{align*}
since $u/t\leq \gamma$ and $(l_{\epsilon,0}/\gamma)\geq1$. Thus,
\begin{align*}
    \frac{d\mathbf{Q}_{\epsilon,0}(P)}{d\mu}=\mathrm{clip}\left(\frac{1}{r}\frac{dP}{d\mu};\frac{1-l_{\epsilon,0}}{1-\gamma},\frac{l_{\epsilon,0}}{\gamma}\right)=\begin{cases}
\frac{l_{\epsilon,0}}{\gamma}, & \textrm{on }A, \\
\frac{c_1^\prime}{r}, &  \textrm{on }A^c.
\end{cases}
\end{align*}
Then
\begin{align*}
    \frac{d\mathbf{Q}^{\textrm{naive}}(P)}{d\mu}=\begin{cases}
\frac{l^{\textrm{naive}}}{\gamma}, & \textrm{on }A, \\
\frac{1-(u/t)(l^{\textrm{naive}}/\gamma)}{1-u/t}, &  \textrm{on }A^c,
\end{cases}
\end{align*}
where $l^{\textrm{naive}}=(1-\delta)l_{\epsilon,0}+\delta c_2\gamma$. Then
\begin{align*}
    D_f(P||\mathbf{Q}^{\textrm{naive}}(P))=\frac{u}{t}\frac{l^{\textrm{naive}}}{\gamma}f\left(\frac{c_2\gamma}{l^{\textrm{naive}}}\right)+\left(1-\frac{u}{t}\frac{l^{\textrm{naive}}}{\gamma}\right)f\left(\frac{1-c_2u/t}{1-(u/t)(l^{\textrm{naive}}/\gamma)}\right).
\end{align*}
Since we can find $1\leq u\leq t$ such that $u/t\in[\gamma-\eta,\gamma]$ for arbitrary $\eta>0$, we obtain the following.
\begin{align*}
    \sup_{P\in\mathcal{P}_{c_1,c_2,\mu}}D_f(P||\mathbf{Q}^{\textrm{naive}}(P))\geq& \lim_{u/t\rightarrow\gamma}\frac{u}{t}\frac{l^{\textrm{naive}}}{\gamma}f\left(\frac{c_2\gamma}{l^{\textrm{naive}}}\right)+\left(1-\frac{u}{t}\frac{l^{\textrm{naive}}}{\gamma}\right)f\left(\frac{1-c_2u/t}{1-(u/t)(l^{\textrm{naive}}/\gamma)}\right)\\
    =&l^{\textrm{naive}}f\left(\frac{c_2\gamma}{l^{\textrm{naive}}}\right)+\left(1-l^{\textrm{naive}}\right)f\left(\frac{1-c_2\gamma}{1-l^{\textrm{naive}}}\right)\\
    =&l^{\textrm{naive}}f\left(\frac{c_2\gamma}{l^{\textrm{naive}}}\right)+\left(1-l^{\textrm{naive}}\right)f\left(\frac{c_1(1-\gamma)}{1-l^{\textrm{naive}}}\right)\\
    =&g(l^{\textrm{naive}}).
\end{align*}
Since $l^{\textrm{naive}}< l_{\epsilon,\delta}$ if $c_1,\delta>0$, we have $g(l^{\textrm{naive}})>g(l_{\epsilon,\delta})=\sup_{P\in\mathcal{P}_{c_1,c_2,\mu}}D_f(P||\mathbf{Q}_{\epsilon,\delta}(P))$ so $\mathbf{Q}^{\textrm{naive}}$ is not minimax-optimal.
\subsection{Proof of Theorem~\ref{thm:approx_minimax}}
\textit{Lower bound.} By Assumption~\ref{assump:decomp}, for any given $\eta > 0$, there exists an integer $t$ such that $u/t \in [\gamma - \eta, \gamma]$ for some integer $1 \leq u \leq t$, along with disjoint measurable subsets $B_1, \ldots, B_t$ of $\mathcal{X}$ satisfying $\mu(B_i) = 1/t$ for all $i$. Denote $I_u \coloneqq \{I \subset [t] : |I| = u\}$, and for each $I \in I_u$ define
\begin{align*}
A_I&\coloneqq  \cup_{i\in I}B_i,\\
    \frac{dP_I}{d\mu}&\coloneqq \begin{cases}
        c_2&\textrm{ on }A_I,\\
        \frac{1-c_2u/t}{1-u/t}&\textrm{ on } A_I^c.
    \end{cases}
\end{align*}
Note that $\frac{1-c_2u/t}{1-u/t}\leq 1<c_2$ and $\frac{1 - c_2 u/t}{1 - u/t} \geq c_1$ since $u/t \leq \gamma$ implies
\begin{align*}
    \frac{1-c_2u/t}{1-u/t}\geq \frac{1-c_2\gamma}{1-\gamma}=c_1.
\end{align*}
Thus, $P_I \in \mathcal{P}_{c_1, c_2, \mu}$. We now use the following lemma:
\begin{lemma}\label{lem:min_prob}
For any $\mathbf{Q}\in\mathcal{Q}_{1,\epsilon,\delta}$ the following holds:
\begin{align*}
\min_{I\in I_u}\mathbf{Q}(P_I)(A_I)\leq\frac{ue^\epsilon+(t-u)\delta}{ue^\epsilon+t-u}.
\end{align*}
\end{lemma}
Let $p_I \coloneqq P_I(A_I) = c_2 u/t$ and $q_I \coloneqq \mathbf{Q}(P_I)(A_I)$ for each $I \in I_u$. Let $I_0 \coloneqq \argmin_{I \in I_u} \mathbf{Q}(P_I)(A_I)$. Then,
\begin{align*}
\inf_{\mathbf{Q}}\sup_{P\in\mathcal{P}_{c_1,c_2,\mu}}D_f(P||\mathbf{Q}(P))&\geq\inf_{\mathbf{Q}}\max_{I\in I_u}D_f(P_I||\mathbf{Q}(P_I))\\
    &\geq\inf_{\mathbf{Q}}\max_{I\in I_u}D_f(B(p_{I})||B(q_{I}))\\
&\geq\inf_{\mathbf{Q}}D_f(B(p_{I_0})||B(q_{I_0})).
\end{align*}
Note that $p_{I_0}\geq q_{I_0}$ since
\begin{align*}
p_{I_0}-q_{I_0}&\geq c_2(u/t)-\frac{(u/t)e^\epsilon+(1-u/t)\delta}{(u/t)e^\epsilon+1-u/t}\\
    &= c_2(u/t)-\frac{(u/t)e^\epsilon+(1-u/t)(c_2-c_1e^\epsilon)\gamma}{(u/t)e^\epsilon+1-u/t}+\frac{((1-u/t)((c_2-c_1e^\epsilon)\gamma-\delta)}{(u/t)e^\epsilon+1-u/t}\\
    &= \frac{(u/t-\gamma)(c_2(u/t)(e^\epsilon-1)+c_2-c_1e^\epsilon)}{(u/t)e^\epsilon+1-u/t}+\frac{((1-u/t)((c_2-c_1e^\epsilon)\gamma-\delta)}{(u/t)e^\epsilon+1-u/t}.
\end{align*}
The fact that
\begin{align*}
    \lim_{u/t\rightarrow\gamma^{-}}  \frac{(u/t-\gamma)(c_2(u/t)(e^\epsilon-1)+c_2-c_1e^\epsilon)}{(u/t)e^\epsilon+1-u/t}& +\frac{((1-u/t)((c_2-c_1e^\epsilon)\gamma-\delta)}{(u/t)e^\epsilon+1-u/t} \\
    & =\frac{(1-\gamma)((c_2-c_1e^\epsilon)\gamma-\delta)}{\gamma e^\epsilon+1-\gamma}>0,
\end{align*}
implies that there exists $\eta_0>0$ such that if $\gamma-u/t<\eta_0$ then
\begin{align*}
\frac{(u/t-\gamma)(c_2(u/t)(e^\epsilon-1)+c_2-c_1e^\epsilon)}{(u/t)e^\epsilon+1-u/t}+\frac{((1-u/t)((c_2-c_1e^\epsilon)\gamma-\delta)}{(u/t)e^\epsilon+1-u/t}>0,
\end{align*}
holds. By setting $\eta\in (0,\eta_0)$, we obtain $p_{I_0}-q_{I_0}>0$.

Therefore,
\begin{align*}
D_f(B(p_{I_0})||B(q_{I_0}))\geq D_f\left(B\left(\frac{c_2u}{t}\right)\Bigg|\Bigg|B\left(\frac{ue^\epsilon+(t-u)\delta}{ue^\epsilon+t-u}\right)\right),
\end{align*}
where $B(p)$ denotes the Bernoulli distribution of parameter $p$. For convenience, denote $l\coloneqq  \frac{ue^\epsilon+(t-u)\delta}{ue^\epsilon+t-u}$. Since $q_{I_0}\le l<p_{I_0}$ and
$D_f(B(p)\|B(q))$ is nonincreasing in $q$ for $q\le p$,
\begin{align*}
D_f(B(p_{I_0})||B(q_{I_0}))&\geq D_f(B(c_2u/t)||B(l))\\
    &= lf\left(\frac{c_2u/t}{l}\right)+(1-l)f\left(\frac{(1-c_2u/t)}{1-l}\right).
\end{align*}
Taking the limit as $u/t \to \gamma$, we obtain the minimax lower bound:
\begin{align*}
\mathcal{R}_f(\mathcal{Q}_{1,\epsilon,\delta})\geq g(l_{\epsilon,\delta}).
\end{align*}
\textit{Upper bound.} We now establish the upper bound. 
\begin{proposition}[Theorem 2.1 in \citet{rukhin1997information}]\label{lem:the_formula}
Let $P,Q\in\mathcal{P}(\mathcal{X})$. If $r_1\leq\frac{dP}{dQ}\leq r_2$ $Q$-almost everywhere then for any $f$-divergence $D_f$, the following inequality holds:
\begin{align*}
D_f(P||Q)\leq\frac{1-r_1}{r_2-r_1}f(r_2)+\frac{r_2-1}{r_2-r_1}f(r_1).
\end{align*}
The equality holds when $\frac{dP}{dQ}\in\{r_1,r_2\}$ $Q$-a.s.
\end{proposition}
We show $\frac{dP}{d\mathbf{Q}_{\epsilon,\delta}(P)}\in \left[\frac{c_1(1-\gamma)}{1-l_{\epsilon,\delta}},\frac{c_2\gamma}{l_{\epsilon,\delta}}\right]$. To do so, we first show $r_P\in\left[\frac{c_1(1-\gamma)}{1-l_{\epsilon,\delta}},\frac{c_2\gamma}{l_{\epsilon,\delta}}\right]$. If $c_1=0$, the lower bound on $r_P$ is immediate. Suppose henceforth that $c_1>0$. Define
\begin{align*}
    F(r):=\int \mathrm{clip}\left(\frac{1}{r}\frac{dP}{d\mu};\frac{1-l_{\epsilon,\delta}}{1-\gamma},\frac{l_{\epsilon,\delta}}{\gamma}\right) d\mu.
\end{align*}
$r_P$ satisfies $F(r_P)=1$. Since $F$ decreases with respect to $r$, it is enough to show $F\left(\frac{c_1(1-\gamma)}{1-l_{\epsilon,\delta}}\right)\geq1\geq F\left(\frac{c_2\gamma}{l_{\epsilon,\delta}}\right)$. The first inequality can be shown as follows.
\begin{align*}
    F\left(\frac{c_1(1-\gamma)}{1-l_{\epsilon,\delta}}\right)=&\int \mathrm{clip}\left(\frac{1-l_{\epsilon,\delta}}{c_1(1-\gamma)}\frac{dP}{d\mu};\frac{1-l_{\epsilon,\delta}}{1-\gamma},\frac{l_{\epsilon,\delta}}{\gamma}\right) d\mu\\
    =&\int \min\left\{\frac{1-l_{\epsilon,\delta}}{c_1(1-\gamma)}\frac{dP}{d\mu},\frac{l_{\epsilon,\delta}}{\gamma}\right\} d\mu,
\end{align*}
where the inequality holds since $\frac{dP}{d\mu}\geq c_1$. The condition
\begin{align*}
    \delta<\frac{(c_2-c_1e^\epsilon)(1-c_1)}{c_2-c_1}
\end{align*}
implies that
\begin{align*}
    l_{\epsilon,\delta}&=\frac{(1-c_1)e^\epsilon+(c_2-1)\delta}{(1-c_1)e^\epsilon+(c_2-1)}\\
    &=\frac{c_2-1}{(1-c_1)e^\epsilon+(c_2-1)}\left(\frac{1-c_1}{c_2-1}e^\epsilon+\delta\right)\\
    &<\frac{c_2-1}{(1-c_1)e^\epsilon+(c_2-1)}\left(\frac{c_2(1-c_1)^2}{(c_2-1)(c_2-c_1)}e^\epsilon+\frac{c_2(1-c_1)}{c_2-c_1}\right)\\
    &=\frac{c_2(1-c_1)}{c_2-c_1}\\
    &=c_2\gamma.
\end{align*}
This implies that
\begin{align*}
    \frac{1-l_{\epsilon,\delta}}{c_1(1-\gamma)}>\frac{l_{\epsilon,\delta}}{c_2\gamma}.
\end{align*}
Then
\begin{align*}
    \min\left\{\frac{1-l_{\epsilon,\delta}}{c_1(1-\gamma)}\frac{dP}{d\mu},\frac{l_{\epsilon,\delta}}{\gamma}\right\} \geq \frac{c_2-dP/d\mu}{c_2-c_1}\frac{1-l_{\epsilon,\delta}}{1-\gamma}+\frac{dP/d\mu-c_1}{c_2-c_1}\frac{l_{\epsilon,\delta}}{\gamma}.
\end{align*}
This holds by the concavity of $t\mapsto \min\left\{\frac{1-l_{\epsilon,\delta}}{c_1(1-\gamma)} t,\frac{l_{\epsilon,\delta}}{\gamma}\right\}$. Denote $\phi(t):=\min\left\{\frac{1-l_{\epsilon,\delta}}{c_1(1-\gamma)} t,\frac{l_{\epsilon,\delta}}{\gamma}\right\}$. Then $\phi(c_1)=\frac{1-l_{\epsilon,\delta}}{1-\gamma}$ since $\frac{1-l_{\epsilon,\delta}}{1-\gamma}\leq \frac{l_{\epsilon,\delta}}{\gamma}$ and $\phi(c_2)=\frac{l_{\epsilon,\delta}}{\gamma}$ since $\frac{1-l_{\epsilon,\delta}}{c_1(1-\gamma)}\geq \frac{l_{\epsilon,\delta}}{c_2\gamma}$. By the concavity of $\phi$,
\begin{align*}
    \phi\left(\frac{dP}{d\mu}\right)\geq \frac{c_2-dP/d\mu}{c_2-c_1}\phi(c_1)+\frac{dP/d\mu-c_1}{c_2-c_1}\phi(c_2).
\end{align*}
Thus,
\begin{align*}
    \int \min\left\{\frac{1-l_{\epsilon,\delta}}{c_1(1-\gamma)}\frac{dP}{d\mu},\frac{l_{\epsilon,\delta}}{\gamma}\right\} d\mu\geq&\int \frac{c_2-dP/d\mu}{c_2-c_1}\frac{1-l_{\epsilon,\delta}}{1-\gamma}+\frac{dP/d\mu-c_1}{c_2-c_1}\frac{l_{\epsilon,\delta}}{\gamma}d\mu\\
    =&\frac{c_2-1}{c_2-c_1}\frac{1-l_{\epsilon,\delta}}{1-\gamma}+\frac{1-c_1}{c_2-c_1}\frac{l_{\epsilon,\delta}}{\gamma}\\
    =&1.
\end{align*}
Therefore, $r_P\geq \frac{c_1(1-\gamma)}{1-l_{\epsilon,\delta}}$. Similarly, we can show $r_P\leq \frac{c_2\gamma}{l_{\epsilon,\delta}}$. Now we show $\frac{dP}{d\mathbf{Q}_{\epsilon,\delta}(P)}\geq \frac{c_1(1-\gamma)}{1-l_{\epsilon,\delta}}$. To this end, we consider the following three cases.

\textbf{Case 1.} If $\frac{1}{r_P}\frac{dP}{d\mu}< \frac{1-l_{\epsilon,\delta}}{1-\gamma}$ then
\begin{align*}
    \frac{dP}{d\mathbf{Q}_{\epsilon,\delta}(P)}=\frac{dP/d\mu}{(1-l_{\epsilon,\delta})/(1-\gamma)}\geq \frac{c_1(1-\gamma)}{1-l_{\epsilon,\delta}}.
\end{align*}
\textbf{Case 2.} If $\frac{1-l_{\epsilon,\delta}}{1-\gamma}\leq \frac{1}{r_P}\frac{dP}{d\mu}\leq \frac{l_{\epsilon,\delta}}{\gamma}$ then
\begin{align*}
    \frac{dP}{d\mathbf{Q}_{\epsilon,\delta}(P)}=r_P\geq \frac{c_1(1-\gamma)}{1-l_{\epsilon,\delta}}.
\end{align*}
\textbf{Case 3.} If $\frac{1}{r_P}\frac{dP}{d\mu}\geq \frac{l_{\epsilon,\delta}}{\gamma}$ then
\begin{align*}
    \frac{dP}{d\mathbf{Q}_{\epsilon,\delta}(P)}=\frac{dP/d\mu}{l_{\epsilon,\delta}/\gamma}\geq r_P\geq \frac{c_1(1-\gamma)}{1-l_{\epsilon,\delta}}.
\end{align*}
Similarly, we can show $\frac{dP}{d\mathbf{Q}_{\epsilon,\delta}(P)}\leq \frac{c_2\gamma}{l_{\epsilon,\delta}}$. Then by Proposition~\ref{lem:the_formula}, we obtain the upper bound.
\subsection{Proof of Theorem~\ref{thm:pure_multi}}
We first establish exact minimax optimality. We then prove
the rate bounds for $m\ge\epsilon$. Let $\mathbf{Q}$ be an $\epsilon$-LDP $m$-sampling algorithm. For any measurable subset $A \subseteq \mathcal{X}$, we have
\begin{align*}
e^\epsilon\geq\frac{\mathbf{Q}(P_1)^{\otimes m}(A^m)}{\mathbf{Q}(P_2)^{\otimes m}(A^m)}=\left(\frac{\mathbf{Q}(P_1)(A)}{\mathbf{Q}(P_2)(A)}\right)^m,
\end{align*}
which implies
\begin{align*}
e^{\epsilon/m}\geq\frac{\mathbf{Q}(P_1)(A)}{\mathbf{Q}(P_2)(A)}.
\end{align*}
Thus, $\mathbf{Q}$ is an $\epsilon/m$-LDP $1$-sampling algorithm. Therefore, every $\epsilon$-LDP $m$-sampler has $f$-divergence risk at least $g(l_{\epsilon/m,0})$. On the other hand, Algorithm~\ref{alg:pure_multi} draws samples from $Q_{\epsilon/m,0}$ and is $\epsilon$-LDP by basic
composition. By Theorem~\ref{thm:approx_minimax}, its risk is
$g(l_{\epsilon/m,0})$. Hence,
\[
R_f(\mathcal Q_{m,\epsilon,0})
=R_f(Q_{m,\epsilon})
=g(l_{\epsilon/m,0}).
\]
Next, we bound the optimality gap $g(\gamma)-\mathcal{R}_f(\mathcal{Q}_{m,\epsilon,0})$. We use the following lemma:
\begin{lemma}\label{lem:useful_lem}
If $g(\gamma)>0$ then there exist constants $C,C^{\prime}>0$ depending on $f,c_1$, and $c_2$ such that for all  $l\in\left[\gamma,c_2\gamma\right]$, the following inequality holds:
\begin{align*}
        C\left(l-\frac{1-c_1}{c_2-c_1}\right) \leq g(\gamma)-g(l)\leq C^{\prime}\left(l-\frac{1-c_1}{c_2-c_1}\right).
    \end{align*}
\end{lemma}
Then we obtain the following bounds:
\begin{align*}
C\left(l_{\epsilon/m,0}-\frac{1-c_1}{c_2-c_1}\right)\leq g(\gamma)-\mathcal{R}_f(\mathcal{Q}_{m,\epsilon,0})\leq C^{\prime}\left(l_{\epsilon/m,0}-\frac{1-c_1}{c_2-c_1}\right).
\end{align*}
Then,
\begin{align*}
l_{\epsilon/m,0}-\frac{1-c_1}{c_2-c_1}&=\frac{(1-c_1)(c_2-1)}{(c_2-c_1)}\frac{e^{\epsilon/m}-1}{(1-c_1)(e^{\epsilon/m}-1)+c_2-c_1}\\
    &\geq \frac{(1-c_1)(c_2-1)}{(c_2-c_1)}\frac{\epsilon}{((1-c_1)\epsilon/m+c_2-c_1)m}\\
    &\geq \frac{(1-c_1)(c_2-1)\epsilon}{2(c_2-c_1)^2m},
\end{align*}
where the second inequality uses $e^x\geq 1+x$ for $x\geq 0$. Also,
\begin{align*}
l_{\epsilon/m,0}-\frac{1-c_1}{c_2-c_1}&=\frac{(1-c_1)(c_2-1)}{(c_2-c_1)}\frac{e^{\epsilon/m}-1}{(1-c_1)(e^{\epsilon/m}-1)+c_2-c_1}\\
    &\leq \frac{(1-c_1)(c_2-1)}{(c_2-c_1)}\frac{(e-1)\epsilon}{((1-c_1)(e-1)\epsilon/m+c_2-c_1)m}\\
    &\leq \frac{(e-1)(1-c_1)(c_2-1)\epsilon}{(c_2-c_1)^2m},
\end{align*}
where the last inequality follows from $e^x\leq 1+(e-1)x$ if $x\in [0,1]$.
Therefore, the result follows.

Finally, we show that the algorithm satisfies $\epsilon$-LDP. This directly follows from the basic composition rule stated in Theorem 1 of \citep{steinke2022composition}, which asserts that the composition of $m$ algorithms satisfying $\epsilon/m$-LDP yields an overall $\epsilon$-LDP guarantee.
\subsection{Proof of Theorem~\ref{thm:approx_multi}}
We first show the algorithm satisfies $(\epsilon,\delta)$-LDP. According to Theorem 3.3 in \citep{kairouz2015composition}, for a given $(\epsilon,\delta)$-DP algorithm $\mathcal{M}$, the $m$-fold composition of $\mathcal{M}$ satisfies $\left((m-2i)\epsilon,1-(1-\delta)^m(1-\delta_i)\right)$-DP for all $i=0,1,\ldots,\lceil m/2\rceil-1$ where $\delta_i$ is defined in Step 2 of Algorithm~\ref{alg:approx_multi}. Thus, Algorithm~\ref{alg:approx_multi} is $(\epsilon,\delta)$-LDP. Next, we show the following.
\begin{theorem}\label{thm:approx_multi_formal}

If $m\geq\max\left\{\frac{\epsilon+\log\frac{1}{1-\delta}}{-\log(1-(1-c_1)^2/2)},\epsilon,8\log(1/\delta),\epsilon^{-1}\right\}$ then there exist constants $C_u,C_l>0$ depending only on $f,c_1$ and $c_2$ such that
\begin{align*}
    C_l\min\left\{\sqrt{\frac{\epsilon}{m}},\sqrt{\frac{\epsilon^2}{8m\log(1/\delta)}}\right\}\leq g(\gamma)-\mathcal{R}_f(\mathbf{Q}_{m,\epsilon,\delta})\leq g(\gamma)-\mathcal{R}_f(\mathcal{Q}_{m,\epsilon,\delta})\leq C_u\sqrt{\frac{\epsilon+\log\frac{1}{1-\delta}}{m}}.
\end{align*}
\end{theorem}
Let $\mathbf{Q}$ be a single-sampler associated with a given $(\epsilon,\delta)$-LDP $m$-sampling algorithm. Let $P_1,P_2\in\mathcal{P}_{c_1,c_2,\mu}$.
Then, for any measurable set $A \subseteq \mathcal{X}^m$,
\begin{align*}
e^\epsilon\mathbb{P}\left(\mathbf{Q}(P_1)^{\otimes m}\in A\right)+\delta\geq\mathbb{P}\left(\mathbf{Q}(P_2)^{\otimes m}\in A\right).
\end{align*}
Lemma 1 in \citep{asoodeh2021local} implies
\begin{align*}
    H^2(\mathbf{Q}(P_1)^{\otimes m}||\mathbf{Q}(P_2)^{\otimes m})\leq 2-2(1-\delta)e^{-\epsilon}.
\end{align*}
Then,
\begin{align*}
     2-2(1-\delta)e^{-\epsilon}&\geq H^2(\mathbf{Q}(P_1)^{\otimes m}||\mathbf{Q}(P_2)^{\otimes m})\\
     &=2-2\left(1-\frac{1}{2}H^2(\mathbf{Q}(P_1)||\mathbf{Q}(P_2))\right)^m.
\end{align*}
Rearranging the inequality, we get:
\begin{align*}
\sqrt{2-2\left((1-\delta)e^{-\epsilon}\right)^{1/m}}\geq
H\!\left(\mathbf{Q}(P_1)\middle\|\mathbf{Q}(P_2)\right)\geq\left\|\mathbf{Q}(P_1)-\mathbf{Q}(P_2)\right\|_{TV}.
\end{align*}
Denote $\delta_m:=\sqrt{2-2\left((1-\delta)e^{-\epsilon}\right)^{1/m}}$. The condition $m\geq \frac{\epsilon+\log\frac{1}{1-\delta}}{-\log(1-(1-c_1)^2/2)}$ implies that $\delta_m\leq 1-c_1=\frac{(c_2-c_1e^0)(1-c_1)}{c_2-c_1}$. Thus, we can apply Theorem~\ref{thm:approx_minimax} to obtain:
\begin{align*}
\mathcal{R}_f(\mathcal{Q}_{m,\epsilon,\delta})\geq g(l_m),
\end{align*}
where $l_m=\frac{(1-c_1)+(c_2-1)\delta_m}{c_2-c_1}$. Then
\begin{align*}
    l_m-\frac{1-c_1}{c_2-c_1}=&\frac{c_2-1}{c_2-c_1}\sqrt{2(1-((1-\delta)e^{-\epsilon})^{1/m})}\\
    \leq&\frac{c_2-1}{c_2-c_1}\sqrt{\frac{2\left(\epsilon+\log\frac{1}{1-\delta}\right)}{m}},
\end{align*}
since $1-e^{-x}\leq x$. By the construction, $l_m\in \left[\frac{1-c_1}{c_2-c_1},\frac{c_2(1-c_1)}{c_2-c_1}\right]$. By Lemma~\ref{lem:useful_lem}, we have
\begin{align*}
\mathcal{R}_f(\mathcal{Q}_{m,\epsilon,\delta})\geq& g(l_m)\\
    \geq&g(\gamma)-C^\prime\left(l_m-\frac{1-c_1}{c_2-c_1}\right)\\
    \geq&g(\gamma)-C^\prime\frac{c_2-1}{c_2-c_1}\sqrt{\frac{2\left(\epsilon+\log\frac{1}{1-\delta}\right)}{m}}.
\end{align*}
Next, we show the upper bound by showing the upper bound for the $f$-divergence risk of Algorithm~\ref{alg:approx_multi}. That is,
\begin{align*}
\sup_{P\in\mathcal{P}_{c_1,c_2,\mu}}D_f(P||\mathbf{Q}_{\epsilon_0(i^\star),\delta_0(i^\star)}(P))\leq g(\gamma)- C_l\min\left\{\sqrt{\frac{\epsilon}{m}},\sqrt{\frac{\epsilon^2}{m\log(1/\delta)}}\right\},
\end{align*}
holds for some constant $C_l>0$. Note that the $f$-divergence risk decreases with respect to $l$. Thus, it is enough to show the following holds for some $i_0\leq\lfloor m/2\rfloor$:
\begin{align*}
    \sup_{P\in\mathcal{P}_{c_1,c_2,\mu}}D_f(P||\mathbf{Q}_{\epsilon_0(i_0),\delta_0(i_0)}(P))\leq g(\gamma)- C_l\min\left\{\sqrt{\frac{\epsilon}{m}},\sqrt{\frac{\epsilon^2}{m\log(1/\delta)}}\right\},
\end{align*}
for some constant $C_l>0$. We show the statement for $i_0:=\lfloor\frac{m}{2}\left(1-\frac{1}{k}\sqrt{\frac{\epsilon}{m}}\right)\rfloor$ where $k=\min\left\{1,\sqrt{\frac{\epsilon}{8\log(1/\delta)}}\right\}$. Then
\begin{align*}
\frac{\sqrt{\epsilon m}}{k}\leq m-2i_0\leq \frac{\sqrt{\epsilon m}}{k}+2.
\end{align*}
Since $m\geq1/\epsilon$, $\sqrt{\sqrt{\epsilon m}}/k\geq 1$. Thus,
\begin{align*}
    \frac{\sqrt{\epsilon m} }{k}\leq m-2i_0\leq \frac{3\sqrt{\epsilon m}}{k}.
\end{align*}
Therefore, the privacy parameter $\epsilon_0(i_0)$ satisfies
\begin{align*}
    \frac{k}{3}\sqrt{\frac{\epsilon}{m}}\leq \epsilon_0(i_0)=\frac{\epsilon}{m-2i_0}\leq k\sqrt{\frac{\epsilon}{m}}.
\end{align*}
Next, we check $i_0$ is indeed a valid choice. That is, we check $\delta_{i_0}<\delta$. Denote $X\sim B(m,q)$ and $q=1/(1+e^{\epsilon_0(i_0)})$. Then
\begin{align*}
    \delta_{i_0}=&(1+e^{\boldsymbol{\epsilon}_0(i_0)})^{-m}\sum_{l=0}^{i_0-1}\binom{m}{l}(e^{(m-l)\boldsymbol{\epsilon}_0(i_0)}-e^{(m-2i_0+l)\boldsymbol{\epsilon}_0(i_0)})\\
    &=\sum_{l=0}^{i_0-1}\binom{m}{l}q^l(1-q)^{m-l}-\sum_{l=0}^{i_0-1}\binom{m}{l}q^{2i_0-l}(1-q)^{m-2i_0+l}\\
    &\leq\sum_{l=0}^{i_0-1}\binom{m}{l}q^l(1-q)^{m-l}\\
    =&\mathbb{P}(X\leq i_0-1).
\end{align*}
By Hoeffding's inequality, for $t>0$,
\begin{align}
    \mathbb{P}\left(X-mq\leq -t\right)\leq e^{-2t^2/m}\label{eq:delta_0_hoef}
\end{align}
holds. Also,
\begin{align}
    mq-i_0=&\frac{m-2i_0}{2}-\frac{m}{2}\mathrm{tanh}\left(\frac{\epsilon_0(i_0)}{2}\right)\notag\\
    \geq&\frac{m-2i_0}{2}-\frac{\epsilon_0(i_0)}{4}\notag\\
    \geq&\frac{\sqrt{\epsilon m}}{2k}-\frac{k\sqrt{\epsilon m}}{4}\notag\\
    \geq&\frac{m}{4k}\sqrt{\frac{\epsilon}{m}}\label{eq:delta_0_mean_diff}.
\end{align}
The last inequality holds since $k\leq 1$ implies $\frac{1}{2k}-\frac{k}{4}=\frac{2-k^2}{4k}\geq\frac{1}{4k}$. Combining \eqref{eq:delta_0_hoef} and \eqref{eq:delta_0_mean_diff} we obtain the following.
\begin{align*}
    \mathbb{P}\left(X\leq i_0-1\right)\leq& \mathbb{P}\left(X\leq i_0\right)\\
    \leq&\mathbb{P}\left(X\leq mq-\frac{m}{4k}\sqrt{\frac{\epsilon}{m}}\right)\\
    \leq&e^{-\epsilon/(8k^2)}\\
    \leq&\delta
\end{align*}
since $k\leq\sqrt{\frac{\epsilon}{8\log(1/\delta)}}$. Note that $D_f(P||\mathbf{Q}_{\epsilon_0(i_0),\delta_0(i_0)}(P))\leq g(l_{\epsilon_0(i_0),\delta_0(i_0)})$. If $c_2>c_1e^{\epsilon_0(i_0)}$ and $0\leq\delta_0(i_0)<\frac{(c_2-c_1 e^{\epsilon_0(i_0)})(1-c_1)}{c_2-c_1}$ then Theorem~\ref{thm:approx_minimax} implies the equality. Otherwise, one can choose the identity sampler which gives the zero $f$-divergence risk. By the construction, $l_{\epsilon_0(i_0),\delta_0(i_0)}\in \left[\frac{1-c_1}{c_2-c_1},\frac{c_2(1-c_1)}{c_2-c_1}\right]$. Thus, we can apply Lemma~\ref{lem:useful_lem} to obtain
\begin{align*}    D_f(P||\mathbf{Q}_{\epsilon_0(i_0),\delta_0(i_0)}(P)) \leq  g(\gamma) -C\left(l_{\epsilon_0(i_0),\delta_0(i_0)}-\frac{1-c_1}{c_2-c_1}\right).
\end{align*}
Note that
\begin{align*}
    l_{\epsilon_0(i_0),\delta_0(i_0)}-\frac{1-c_1}{c_2-c_1}=&\frac{(1-c_1)e^{\epsilon_0(i_0)}+(c_2-1)\delta_0(i_0)}{(1-c_1)e^{\epsilon_0(i_0)}+c_2-1}-\frac{1-c_1}{c_2-c_1}\\
    \geq&\frac{(1-c_1)e^{\epsilon_0(i_0)}}{(1-c_1)e^{\epsilon_0(i_0)}+c_2-1} -\frac{1-c_1}{c_2-c_1}\\
    =&\frac{(1-c_1)(c_2-1)(e^{\epsilon_0(i_0)}-1)}{((1-c_1)e^{\epsilon_0(i_0)}+(c_2-1))(c_2-c_1)}\\
    \geq&\frac{(1-c_1)(c_2-1)\epsilon_0(i_0)}{((1-c_1)e^{k\sqrt{\epsilon/m}}+(c_2-1))(c_2-c_1)}\\
    \geq&\frac{(1-c_1)(c_2-1)k}{3((1-c_1)e+(c_2-1))(c_2-c_1)}\sqrt{\frac{\epsilon}{m}}\\
    =&\frac{(1-c_1)(c_2-1)}{3((1-c_1)e+(c_2-1))(c_2-c_1)}\min\left\{\sqrt{\frac{\epsilon}{m}},\sqrt{\frac{\epsilon^2}{8m\log(1/\delta)}}\right\}
\end{align*}
since $k\sqrt{\epsilon/m}\leq1$ and $e^x-1\geq x$.
\subsection{Proof of Theorem~\ref{thm:rdp_guarantee}}

We begin by invoking the following result.

\begin{proposition}[Proposition 3 in \citep{sason2016f}]\label{prop:sason}
For a twice differentiable convex function $\phi$ such that $\phi(1)=0$, the following holds:
\begin{align*}
    D_\phi(P\|Q)
    =
    \int_1^\infty
    \left[
        \phi''(z)D_z(P\|Q)
        +
        z^{-3}\phi''(z^{-1})D_z(Q\|P)
    \right]dz,
\end{align*}
where
\begin{align*}
D_z(P\|Q) :=    \sup_A \left\{P(A)-zQ(A)\right\}.
\end{align*}
\end{proposition}
We first establish the Rényi-LDP guarantee for the general clipping sampler $\mathbf{Q}_l$.
By the privacy guarantee established in Appendix~\ref{proof:approx_priv}, for every $z\geq 1$ and $P,P'\in\mathcal{P}_{c_1,c_2,\mu}$,
\begin{align*}
D_z\bigl(\mathbf{Q}_l(P)\|\mathbf{Q}_l(P')\bigr)
    \leq
    \delta_l(z),
\end{align*}
where
\begin{align*}
\delta_l(z)
    :=
    \left[
        l-\frac{1-c_1}{c_2-1}(1-l)z
    \right]_+.
\end{align*}
The same bound holds with $P$ and $P'$ interchanged. Define
\begin{align*}
z_{\mathrm{thres}}
    :=
    \frac{c_2-1}{1-c_1}\frac{l}{1-l}.
\end{align*}
Then $\delta_l(z)=0$ for $z\geq z_{\mathrm{thres}}$.

Now let $\phi(x)=x^\alpha-1$. Since
\begin{align*}
D_\phi(P\|Q)
    =
    e^{(\alpha-1)D_\alpha(P\|Q)}-1,
\end{align*}
Proposition~\ref{prop:sason} gives
\begin{align*}
    D_\alpha\bigl(\mathbf{Q}_l(P)\|\mathbf{Q}_l(P')\bigr)
    &=
    \frac{1}{\alpha-1}
    \log\Biggl(
        1+
        \int_1^\infty
        \Bigl[
            \phi''(z)
            D_z\bigl(\mathbf{Q}_l(P)\|\mathbf{Q}_l(P')\bigr)
            \\
    &\hspace{4.4cm}
            +
            z^{-3}\phi''(z^{-1})
            D_z\bigl(\mathbf{Q}_l(P')\|\mathbf{Q}_l(P)\bigr)
        \Bigr]dz
    \Biggr)
    \\
    &=
    \frac{1}{\alpha-1}
    \log\Biggl(
        1+
        \alpha(\alpha-1)
        \int_1^\infty
        \Bigl[
            z^{\alpha-2}
            D_z\bigl(\mathbf{Q}_l(P)\|\mathbf{Q}_l(P')\bigr)
            \\
    &\hspace{4.4cm}
            +
            z^{-1-\alpha}
            D_z\bigl(\mathbf{Q}_l(P')\|\mathbf{Q}_l(P)\bigr)
        \Bigr]dz
    \Biggr)
    \\
    &\leq
    \frac{1}{\alpha-1}
    \log\Biggl(
        1+
        \alpha(\alpha-1)
        \int_1^{z_{\mathrm{thres}}}
        \left(
            z^{\alpha-2}+z^{-1-\alpha}
        \right)
        \delta_l(z)\,dz
    \Biggr).
\end{align*}

We now compute the integral via integration by parts:
\begin{align*}
    &\int_1^{z_{\mathrm{thres}}}
    \left(
        z^{\alpha-2}+z^{-1-\alpha}
    \right)
    \delta_l(z)\,dz
    \\
    &=
    \left(
        \frac{z^{\alpha-1}}{\alpha-1}
        -
        \frac{z^{-\alpha}}{\alpha}
    \right)
    \delta_l(z)
    \Bigg|_{z=1}^{z_{\mathrm{thres}}}
    -
    \int_1^{z_{\mathrm{thres}}}
    \left(
        \frac{z^{\alpha-1}}{\alpha-1}
        -
        \frac{z^{-\alpha}}{\alpha}
    \right)
    \delta_l'(z)\,dz
    \\
    &=
    -\frac{\delta_l(1)}{\alpha(\alpha-1)}
    -
    \int_1^{z_{\mathrm{thres}}}
    \left(
        \frac{z^{\alpha-1}}{\alpha-1}
        -
        \frac{z^{-\alpha}}{\alpha}
    \right)
    \delta_l'(z)\,dz.
\end{align*}

Since
\begin{align*}
\delta_l'(z)
    =
    -\frac{1-c_1}{c_2-1}(1-l),
    \qquad
    1\leq z\leq z_{\mathrm{thres}},
\end{align*}
and
\begin{align*}
\delta_l(1)
    =
    \frac{l(c_2-c_1)-(1-c_1)}{c_2-1},
\end{align*}
we obtain
\begin{align*}
    &\int_1^{z_{\mathrm{thres}}}
    \left(
        z^{\alpha-2}+z^{-1-\alpha}
    \right)
    \delta_l(z)\,dz
    \\
    &=
    \frac{1}{\alpha(\alpha-1)}
    \Biggl[
        -\frac{l(c_2-c_1)-(1-c_1)}{c_2-1}
        \\
    &\hspace{2cm}
        +
        \frac{(1-c_1)(1-l)}{c_2-1}
        \left(
            z_{\mathrm{thres}}^\alpha
            +
            z_{\mathrm{thres}}^{1-\alpha}
            -2
        \right)
    \Biggr]
    \\
    &=
    \frac{1}{\alpha(\alpha-1)}
    \Biggl[
        -\frac{l(c_2-c_1)-(1-c_1)}{c_2-1}
        \\
    &\hspace{2cm}
        +
        \frac{(1-c_1)(1-l)}{c_2-1}
        \left(
            \left(
                \frac{c_2-1}{1-c_1}\frac{l}{1-l}
            \right)^\alpha
            +
            \left(
                \frac{c_2-1}{1-c_1}\frac{l}{1-l}
            \right)^{1-\alpha}
            -2
        \right)
    \Biggr].
\end{align*}

Therefore,
\begin{align*}
    D_\alpha\bigl(\mathbf{Q}_l(P)\|\mathbf{Q}_l(P')\bigr)
    &\leq
    \frac{1}{\alpha-1}
    \log\Biggl[
        \frac{(c_2-c_1)(1-l)}{c_2-1}
        \\
    &\qquad
        +
        \frac{(1-c_1)(1-l)}{c_2-1}
        \Biggl(
            \left(
                \frac{l}{1-l}\frac{c_2-1}{1-c_1}
            \right)^\alpha
            +
            \left(
                \frac{l}{1-l}\frac{c_2-1}{1-c_1}
            \right)^{1-\alpha}
            -2
        \Biggr)
    \Biggr].
\end{align*}
This completes the proof.\subsection{Proof of Theorem~\ref{thm:rdp_multi_priv}}
By the feasibility condition in Step 2 of Algorithm~\ref{alg:rdp_multi_better}, there exists $\alpha^\star>1$ such that
\begin{align*}
    \frac{1}{\alpha^\star}\left(1-\frac{1}{\alpha^\star}\right)^{\alpha^\star-1}e^{-(\alpha^\star-1)\epsilon+m\log h(\alpha^\star,l^\star)}\leq\delta.
\end{align*}
Thus, the $m$-fold composition of $\mathbf{Q}_{l^\star}$ is $(\epsilon,\delta)$-LDP.
\subsection{Proof of Theorem~\ref{thm:prv_sampling}}
The case $l=1$ is immediate: $\mathbf Q_1$ is the identity sampler and $\boldsymbol{\delta}_1(\epsilon)=1$ for all $\epsilon\geq0$. Thus, $\mathbf{Q}_1$ is $(\epsilon,\boldsymbol{\delta}_1(\epsilon))$-LDP. Also, $X$ and $Y$ satisfy $\mathbb{P}(X=-\infty)=\mathbb{P}(Y=\infty)=1$. Then $(X,Y)$ are PRVs of $\boldsymbol{\delta}_1$. Hence, we assume $l\in(\gamma,1)$ below.

We first show that $\mathbf{Q}_l$ is $(\epsilon,\boldsymbol{\delta}_l(\epsilon))$-LDP. Denote $r_1=\frac{c_2-c_1}{c_2-1}(1-l)$ and $r_2=\frac{c_2-c_1}{1-c_1}l$. For a given $\epsilon\geq0$, if $\epsilon\geq\log\frac{l}{1-l}\frac{c_2-1}{1-c_1}$, then
\begin{align*}
    \frac{\mathbf{Q}_l(P)(A)}{\mathbf{Q}_l(P^\prime)(A)}\leq\frac{r_2}{r_1}=\frac{l}{1-l}\frac{c_2-1}{1-c_1}\leq e^\epsilon.
\end{align*}
Since $\boldsymbol{\delta}_l(\epsilon)=0$ for $\epsilon\geq\log\frac{l}{1-l}\frac{c_2-1}{1-c_1}$, the mechanism is $(\epsilon,\boldsymbol{\delta}_l(\epsilon))$-LDP. Next, we turn to the case where $0\leq\epsilon\leq \log\frac{l}{1-l}\frac{c_2-1}{1-c_1}$. We divide the case into two.

\textbf{Case 1:} $\mu(A)\leq\frac{1-c_1}{c_2-c_1}$. Then
\begin{align*}
    e^\epsilon\mathbf{Q}_l(P)(A)+\boldsymbol{\delta}_l(\epsilon)-\mathbf{Q}_l(P^\prime)(A)\geq& e^\epsilon r_1\mu(A)+\boldsymbol{\delta}_l(\epsilon)-r_2\mu(A)\\
    =&(e^\epsilon r_1-r_2)\mu(A)+\boldsymbol{\delta}_l(\epsilon)\\
    \geq& \boldsymbol{\delta}_l(\epsilon)-(r_2-e^\epsilon r_1)\frac{1-c_1}{c_2-c_1}\\
    =&0.
\end{align*}
\textbf{Case 2:} $\mu(A)\geq\frac{1-c_1}{c_2-c_1}$. Then
\begin{align*}
    e^\epsilon\mathbf{Q}_l(P)(A)+\boldsymbol{\delta}_l(\epsilon)-\mathbf{Q}_l(P^\prime)(A)\geq& e^\epsilon r_1\mu(A)+\boldsymbol{\delta}_l(\epsilon)-(1-\mathbf{Q}_l(P^\prime)(A^c))\\
    \geq&e^\epsilon r_1\mu(A)+\boldsymbol{\delta}_l(\epsilon)-(1-r_1\mu(A^c))\\
    =&e^\epsilon r_1\mu(A)+\boldsymbol{\delta}_l(\epsilon)-(1-r_1(1-\mu(A)))\\
    =&r_1(e^\epsilon-1)\mu(A)-1+r_1+\boldsymbol{\delta}_l(\epsilon)\\
    \geq&r_1(e^\epsilon-1)\frac{1-c_1}{c_2-c_1}-1+r_1+\boldsymbol{\delta}_l(\epsilon)\\
    =&0.
\end{align*}
Next, we show $(X,Y)$ are PRVs of $\boldsymbol{\delta}_l$.
First, we show $\boldsymbol{\delta}_l(\epsilon)=\sup_{S}\mathbb{P}(Y\in S)-e^\epsilon\mathbb{P}(X\in S)$:
\begin{align*}
    \sup_S\mathbb{P}(Y\in S)-e^\epsilon\mathbb{P}(X\in S)=&(\mathbb{P}(Y=0)-e^\epsilon \mathbb{P}(X=0))_++\left(\mathbb{P}\left(Y=\log\frac{l(1-\gamma)}{\gamma(1-l)}\right)-e^\epsilon  \mathbb{P}\left(X=\log\frac{l(1-\gamma)}{\gamma(1-l)}\right)\right)_+\\
    =&\left(l-e^\epsilon\frac{(1-c_1)(1-l)}{c_2-1}\right)_+\\
    =&\Bigg\{\begin{matrix}
        0&\textrm{ if }\epsilon\geq \log\frac{l}{1-l}\frac{c_2-1}{1-c_1}\\
        l-\frac{(1-c_1)(1-l)}{c_2-1}e^\epsilon&\textrm{ if }0\leq\epsilon\leq\log\frac{l}{1-l}\frac{c_2-1}{1-c_1}.
    \end{matrix}
\end{align*}
Next, we use the fact that $\boldsymbol{\delta}_l(-\epsilon)=1-e^{-\epsilon}+e^{-\epsilon}\boldsymbol{\delta}_l(\epsilon)$ since
\begin{align*}
\boldsymbol{\delta}_l(-\epsilon)&=\sup_{P,P^\prime,A}\mathbf{Q}_l(P)(A)-e^{-\epsilon}\mathbf{Q}_l(P^\prime)(A)\\
&=\sup_{P,P^\prime,A}\mathbf{Q}_l(P)(A^c)-e^{-\epsilon}\mathbf{Q}_l(P^\prime)(A^c)\\
&=\sup_{P,P^\prime,A}1-e^{-\epsilon}-\mathbf{Q}_l(P)(A)+e^{-\epsilon}\mathbf{Q}_l(P^\prime)(A)\\
&=1-e^{-\epsilon}+e^{-\epsilon}\boldsymbol{\delta}_l(\epsilon).
\end{align*}
Thus,
\begin{align*}
        \boldsymbol{\delta}_l(\epsilon) \coloneqq\begin{cases}
        1-e^\epsilon,&\textrm{ if }\epsilon\leq-\log\frac{l(1-\gamma)}{\gamma(1-l)},\\
        1-\frac{\gamma(1-l)}{1-\gamma}-(1-l)e^\epsilon,&\textrm{ if }-\log\frac{l(1-\gamma)}{\gamma(1-l)}<\epsilon<0,\\
        l-\frac{\gamma(1-l)}{1-\gamma}e^\epsilon,&\textrm{ if }0\leq\epsilon< \log\frac{l(1-\gamma)}{\gamma(1-l)}\\
        0,&\textrm{ if }\epsilon\geq \log\frac{l(1-\gamma)}{\gamma(1-l)}.    
        \end{cases}
\end{align*}
Next, we check the condition on the probability mass function of $X$ and $Y$.
\begin{align*}
    &\mathbb{P}(Y=0)=1-l-\frac{\gamma(1-l)}{1-\gamma}=e^0\mathbb{P}(X=0),\\
    &\mathbb{P}\left(Y=\log\frac{l(1-\gamma)}{\gamma(1-l)}\right)=l=e^{\log\frac{l(1-\gamma)}{\gamma(1-l)}}\mathbb{P}\left(X=\log\frac{l(1-\gamma)}{\gamma(1-l)}\right),\\
    &\mathbb{P}\left(Y=-\log\frac{l(1-\gamma)}{\gamma(1-l)}\right)=\frac{\gamma(1-l)}{1-\gamma}=e^{-\log\frac{l(1-\gamma)}{\gamma(1-l)}}\mathbb{P}\left(X=-\log\frac{l(1-\gamma)}{\gamma(1-l)}\right).
\end{align*}
Also,
\begin{align*}
&\sup_{S}\mathbb{P}(Y\in S)-e^\epsilon\mathbb{P}(X\in S)\\
&=\left(l-\frac{\gamma(1-l)}{1-\gamma}e^\epsilon\right)_++\left(1-l-\frac{\gamma(1-l)}{1-\gamma}\right)(1-e^\epsilon)_++\left(\frac{\gamma(1-l)}{1-\gamma}-e^\epsilon l\right)_+\\
&=\begin{cases}
        1-e^\epsilon,&\textrm{ if }\epsilon\leq-\log\frac{l(1-\gamma)}{\gamma(1-l)},\\
        1-\frac{\gamma(1-l)}{1-\gamma}-(1-l)e^\epsilon,&\textrm{ if }-\log\frac{l(1-\gamma)}{\gamma(1-l)}<\epsilon<0,\\
        l-\frac{\gamma(1-l)}{1-\gamma}e^\epsilon,&\textrm{ if }0\leq\epsilon< \log\frac{l(1-\gamma)}{\gamma(1-l)}\\
        0,&\textrm{ if }\epsilon\geq \log\frac{l(1-\gamma)}{\gamma(1-l)}.    
        \end{cases}
\end{align*}
\subsection{Proof of Theorem~\ref{thm:prvs}}
By \eqref{eq:PRVs_comp}, for a given $\epsilon\geq0$, the $m$-fold composition of the sampling algorithm satisfies $(\epsilon,\delta_{m,l}(\epsilon))$-LDP where
\begin{align*}
    \delta_{m,l}(\epsilon)=&\mathbb{E}\left[(1-e^{\epsilon-Y_1-\cdots-Y_m})_+\right]\\
    =&\sum_{m\geq k\geq \frac{\epsilon}{\log\frac{l}{1-l}\frac{1-\gamma}{\gamma}}}(1-e^{\epsilon-k\log\frac{l}{1-l}\frac{1-\gamma}{\gamma}})\mathbb{P}(N_1-N_2=k)\\
    =&\sum_{k=k_0}^mc_k\mathbb{P}(N_1-N_2=k).
\end{align*}
For $l=1$, the expressions below are understood by continuity, which yields $\boldsymbol{\delta}_{m,1}(\epsilon)=1$.
\subsection{Proof of Theorem~\ref{thm:opt_multi_priv}}
By the definition of $l^\star$ in Algorithm~\ref{alg:opt_multi}, $\boldsymbol{\delta}_{m,l^\star}(\epsilon)\leq \delta$. By Theorem~\ref{thm:prvs}, drawing $m$ i.i.d. samples from $\mathbf{Q}_{l^\star}(P)$ is
$(\epsilon,\boldsymbol{\delta}_{m,l^\star}(\epsilon))$-LDP. Therefore, Algorithm~\ref{alg:opt_multi} is $(\epsilon,\delta)$-LDP.
\section{Proof of Auxiliary Lemmas}\label{sec:auxilary}
\subsection{Proof of Lemma~\ref{lem:min_prob}}
Suppose the inequality does not hold. Thus,
\begin{align*}
\mathbf{Q}(P_I)(A_I)=\mathbf{Q}(P_I)(\cup_{i\in I}B_i)>\frac{ue^{\epsilon}+(t-u)\delta}{ue^\epsilon+t-u},
\end{align*}
holds for every $I\in I_u$. Then
\begin{align*}
\sum_{j\not \in I}\mathbf{Q}(P_I)(B_j)<\frac{(t-u)(1-\delta)}{ue^\epsilon+t-u}.
\end{align*}
Also, for given $I$, let $J\in I_u$ be a disjoint index set, i.e., $I\cap J=\emptyset$. Then the privacy criterion gives
\begin{align*}
\mathbf{Q}(P_{I})(\cup_{j\in J}B_j)\geq e^{-\epsilon}(\mathbf{Q}(P_{J})(\cup_{j\in J}B_j)-\delta)>\frac{u(1-\delta)}{ue^\epsilon+t-u}.
\end{align*}
Summing over every $J\in I_u$ disjoint from $I$, with a total of $\binom{t-u}{u}$ such sets, we have
\begin{align*}
\binom{t-u}{u}\left(\frac{u(1-\delta)}{ue^\epsilon+t-u}\right)&<\sum_{J\cap I=\emptyset}\mathbf{Q}(P_{I})(\cup_{j\in J}B_j)\\
    &=\sum_{j\notin I}
\sum_{\substack{J\in I_u:\,J\cap I=\emptyset\\ j\in J}}
\mathbf{Q}(P_I)(B_j)\\
    &=\sum_{j\not\in I}\binom{t-u-1}{u-1}\mathbf{Q}(P_I)(B_j)\\
    &=\binom{t-u-1}{u-1}\sum_{j\not\in I}\mathbf{Q}(P_I)(B_j)\\
    &<\binom{t-u-1}{u-1}\frac{(t-u)(1-\delta)}{ue^\epsilon+t-u}\\
    &=\binom{t-u}{u}\frac{u(1-\delta)}{ue^\epsilon+t-u},
\end{align*}
which is a contradiction. Thus,
\begin{align*}
\min_{I\in I_u}\mathbf{Q}(P_I)(A_I)\leq\frac{ue^\epsilon+(t-u)\delta}{ue^\epsilon+t-u}.
\end{align*}
Therefore, we are done.
\subsection{Proof of Lemma~\ref{lem:useful_lem}}

The result is trivial for $l=\gamma$, so suppose $l>\gamma$.
Since each term in $g$ is the perspective of the convex
function $f$, the function $g$ is convex on $(0,1)$.
Therefore, the monotonicity of secant slopes gives
\begin{align*}
    \frac{g(\gamma)-g(\gamma/2)}{\gamma/2}
    \leq
    \frac{g(l)-g(\gamma)}{l-\gamma}
    \leq
    \frac{g(c_2\gamma)-g(\gamma)}
         {c_2\gamma-\gamma}.
\end{align*}
Since $g(c_2\gamma)=0$ and $g(\gamma)>0$,
\begin{align*}
    \frac{g(c_2\gamma)-g(\gamma)}
         {c_2\gamma-\gamma}
    =
    -\frac{g(\gamma)}{(c_2-1)\gamma}
    <0.
\end{align*}
Hence,
\begin{align*}
    \frac{g(\gamma)}{(c_2-1)\gamma}(l-\gamma)
    \leq
    g(\gamma)-g(l)
    \leq
    \frac{g(\gamma/2)-g(\gamma)}{\gamma/2}(l-\gamma).
\end{align*}
The result follows by taking
\[
C=\frac{g(\gamma)}{(c_2-1)\gamma},
\qquad
C'=\frac{g(\gamma/2)-g(\gamma)}{\gamma/2}.
\]
\section{Implementation Details of the Rényi-LDP Multi-Sampling Algorithms}\label{sec:impl}
In this section, we provide a detailed explanation of the multi-sampling algorithms based on composition theorems for Rényi-LDP.

$\mathbf{Q}_l$ is $(\alpha,\log h(\alpha,l)/(\alpha-1))$-RLDP by Theorem~\ref{thm:rdp_guarantee}. Then for given $\epsilon\geq0$ and $\delta\in(0,1)$, the $m$-fold composition of $\mathbf{Q}_l$ is $(\epsilon,\delta)$-LDP if
\begin{align*}
    \frac{1}{\alpha}\left(1-\frac{1}{\alpha}\right)^{\alpha-1}e^{-(\alpha-1)\epsilon+m\log h(\alpha,l)}\leq\delta.
\end{align*}
\begin{algorithm}[htp]
\caption{Binary search for the optimal parameter $l$}
\label{alg:rdp_multi_better}
\begin{algorithmic}
    \Input: \textrm{   }Number of samples $m$, privacy parameters
    $\epsilon$ and $\delta$, and tolerance $\tau$.

    \Output: $l^\star$.

    \STATE Set
    $l_d=\frac{1-c_1}{c_2-c_1}$ and
    $l_u=\frac{c_2(1-c_1)}{c_2-c_1}$.

    \REPEAT
        \STATE Set $l_m=\frac{l_u+l_d}{2}$.

        \IF{there exists $\alpha>1$ satisfying
        $\displaystyle
        \frac{1}{\alpha}
        \left(1-\frac{1}{\alpha}\right)^{\alpha-1}
        e^{-(\alpha-1)\epsilon+m\log h(\alpha,l_m)}
        \leq\delta$}

            \STATE Set $l_d=l_m$.

        \ELSE
            \STATE Set $l_u=l_m$.
        \ENDIF

    \UNTIL{$l_u-l_d<\tau$}

    \STATE Set $l^\star=l_d$.\\
    \RETURN $l^\star$.
\end{algorithmic}
\end{algorithm}

Algorithm~\ref{alg:rdp_multi_better} approximates the largest feasible value of $l$, defined as
\begin{align*}
    \max\left\{l\in [\gamma,c_2\gamma]:\exists \alpha>1\textrm{ such that }\frac{1}{\alpha}\left(1-\frac{1}{\alpha}\right)^{\alpha-1}e^{-(\alpha-1)\epsilon+m\log h(\alpha,l)}\leq\delta\right\}
\end{align*}
Algorithm~\ref{alg:rdp_multi_better} indeed solves the optimization problem since $h(\alpha,l)$ increases with respect to $l$. For a fixed $l$, Lemma~\ref{lem:convex condition} shows that the left-hand side of the feasibility condition is convex with respect to $\alpha$ when $c_1+c_2\geq2$, and Assumption~\ref{assump:decomp} implies $c_1+c_2\geq2$. Thus, the feasibility condition can be checked using a standard one-dimensional convex optimization procedure. The derivative of the logarithm of the objective with respect to $\alpha$ is
\begin{align*}
    \log\left(1-\frac{1}{\alpha}\right)
    -\epsilon
    +\frac{m}{h(\alpha,l)}
    \frac{\partial h(\alpha,l)}{\partial\alpha}.
\end{align*}
This derivative tends to $-\infty$ as $\alpha\to1^+$ and to $m\log\left(\frac{l}{1-l}\frac{c_2-1}{1-c_1}\right)-\epsilon$ as $\alpha\to\infty$. Since the logarithm of the objective is strictly convex, if $m\log\left(\frac{l}{1-l}\frac{c_2-1}{1-c_1}\right)-\epsilon\leq0$, the objective is decreasing in $\alpha$ and its infimum is zero. Otherwise, it has a unique minimizer $\alpha^\star>1$, characterized by the vanishing derivative. This motivates
Algorithm~\ref{alg:rdp_multi_better_real}.
\begin{lemma}\label{lem:convex condition}
For any fixed $l\in(\gamma,c_2\gamma)$, if $c_1+c_2\geq2$, then
\[
    \frac{1}{\alpha}
    \left(1-\frac{1}{\alpha}\right)^{\alpha-1}
    e^{-(\alpha-1)\epsilon+m\log h(\alpha,l)}
\]
is convex with respect to $\alpha>1$.
\end{lemma}
\begin{proof}
Since the exponential function is convex and increasing, it is enough to show $-\alpha\log\alpha+(\alpha-1)\log(\alpha-1)-(\alpha-1)\epsilon+m\log h(\alpha,l)$ is convex. The second derivative of the function is $\frac{1}{\alpha-1}-\frac{1}{\alpha}+\frac{m}{h^2}\left(h\frac{\partial^2 h}{\partial\alpha^2}-\left(\frac{\partial h}{\partial\alpha}\right)^2\right)$. We show $h\frac{\partial^2 h}{\partial\alpha^2}-\left(\frac{\partial h}{\partial\alpha}\right)^2\geq0$ if $c_1+c_2\geq2$. Denote
\begin{align*}
    A:=&\frac{1-c_1}{c_2-1}\left(\left(\frac{l}{1-l}\frac{c_2-1}{1-c_1}\right)^\alpha\right),\\
    B:=&\frac{1-c_1}{c_2-1}\left(\left(\frac{l}{1-l}\frac{c_2-1}{1-c_1}\right)^{1-\alpha}\right),\\
    b:=&\log\frac{l}{1-l}\frac{c_2-1}{1-c_1}.
\end{align*}
Then
\begin{align*}
    h(\alpha,l)=&\left(\frac{c_1+c_2-2}{c_2-1}\right)(1-l)+(1-l)(A+B)\\
    \frac{\partial h}{\partial \alpha}=&(1-l)(A-B)b\\
    \frac{\partial^2 h}{\partial \alpha^2}=&(1-l)(A+B)b^2.
\end{align*}
Thus,
\begin{align*}
    h\frac{\partial^2 h}{\partial\alpha^2}-\left(\frac{\partial h}{\partial\alpha}\right)^2=&\left(\frac{c_1+c_2-2}{c_2-1}\right)(1-l)^2(A+B)b^2+(1-l)^2(A+B)^2b^2-(1-l)^2(A-B)^2b^2\\
    =&\left(\frac{c_1+c_2-2}{c_2-1}\right)(1-l)^2(A+B)b^2+(1-l)^2(4AB)b^2\\
    \geq&0.
\end{align*}
\end{proof}

\begin{algorithm}[H]
\caption{Practical optimization of $l$ via Rényi-order search}
\label{alg:rdp_multi_better_real}
\begin{algorithmic}
    \Input: \textrm{   }Number of samples $m$, privacy parameters
    $\epsilon$ and $\delta$, and tolerance $\tau$.

    \Output: $l^\star$.

    \STATE Set
    $l_d=\frac{1-c_1}{c_2-c_1}$ and
    $l_u=\frac{c_2(1-c_1)}{c_2-c_1}$.

    \REPEAT
        \STATE Set $l_m=\frac{l_u+l_d}{2}$.

        \IF{$m\log\left(
        \frac{l_m}{1-l_m}\frac{c_2-1}{1-c_1}
        \right)-\epsilon\leq 0$}

            \STATE Set $l_d=l_m$.

        \ELSE
            \STATE Find $\alpha^\star>1$ satisfying
            \[
            \frac{1}{m}
            \log\left(1-\frac{1}{\alpha^\star}\right)
            +
            \frac{1}{h(\alpha^\star,l_m)}
            \left.
            \frac{\partial h(\alpha,l_m)}{\partial\alpha}
            \right|_{\alpha=\alpha^\star}
            =
            \frac{\epsilon}{m}
            \]
            using binary search.

            \IF{$
            \displaystyle
            \frac{1}{\alpha^\star}
            \left(1-\frac{1}{\alpha^\star}\right)^{\alpha^\star-1}
            e^{-(\alpha^\star-1)\epsilon
            +m\log h(\alpha^\star,l_m)}
            \leq\delta
            $}

                \STATE Set $l_d=l_m$.

            \ELSE
                \STATE Set $l_u=l_m$.
            \ENDIF
        \ENDIF
    \UNTIL{$l_u-l_d<\tau$}

    \STATE Set $l^\star=l_d$.
    \RETURN $l^\star$.
\end{algorithmic}
\end{algorithm}

\clearpage
\section{Details of Experimental Setup (Section~\ref{sec:exp} and Figure~\ref{fig:ring_Gauss})}\label{sec:setup}
In this section, we provide the experimental setups used to generate the figures presented in the paper.

\subsection{Implementation Details for Figure~\ref{fig:ring_Gauss}}\label{subsec:ring_gauss1}
Denote the density of a Gaussian distribution with a mean $u$ and a covariance matrix $\Sigma$ as $\mathcal{N}(u,\Sigma)$. For Figure~\ref{fig:ring_Gauss}, we considered the following set of two-dimensional input distributions:
\begin{align*}
    \mathcal{P}_{\textrm{input}} :=\left\{ \sum_{i=1}^k \lambda_i \mathcal{N}(u_i, \sigma^2I_2) : \lambda_i \geq 0, \sum_{i=1}^k \lambda_i = 1, \lVert u_i \rVert_2 \leq 1,k \in \mathbb{N} \right\}
\end{align*}
where $\sigma^2=0.5$.

For each private sampling algorithm, the hyperparameters were set as follows:
\begin{align*}
p_0(x) &\coloneqq \frac{e^{-\max\{\lVert x \rVert_2 - 1, 0\}^2 / 2\sigma}/(2\pi\sigma^2)}{\int_{\mathbb{R}^2} e^{-\max\{\lVert x \rVert_2 - 1, 0\}^2 / 2\sigma}/(2\pi\sigma^2) , dx}, \\
c_1 &= 0, \\
c_2 &= \int_{\mathbb{R}^2} e^{-\max\{\lVert x \rVert_2 - 1, 0\}^2 / 2\sigma}/(2\pi\sigma^2) , dx.
\end{align*}
Figure~\ref{fig:ring_Gauss} displays the sampling distributions for an input distribution with density $\sum_{j=1}^3 \frac{1}{3} \mathcal{N}\left((\cos\frac{2\pi j}{3}, \sin\frac{2\pi j}{3}),0.5I_2\right)$. 

For the \citet{husain2020local} baseline, we calibrate the sampling distribution at a per-sample privacy budget of $\epsilon/m$. By basic composition, $m$ independent draws from this distribution satisfy $(\epsilon,0)$-LDP.

\subsection{Synthetic Data Experiments}\label{app:synthetic-setup}
\paragraph{Continuous Setting.} For $\sigma > 0$, we consider the setting where the input domain is $\mathcal{X} \coloneqq \mathbb{R}$ and $\mathcal{P}_{\text{input}} \subset \mathcal{P}(\mathbb{R})$ is the class of truncated Gaussian mixture models defined by
\[
\left\{P \in \mathcal{P}(\mathbb{R}) : p(x) = \frac{\sum_{i=1}^s w_i \mathcal{N}(x;u_i, \sigma^2)\mathbf{1}_{[-4,4]}(x)}{\int_{-4}^4 \sum_{i=1}^s w_i \mathcal{N}(x;u_i, \sigma^2)\,dx},\, \sum_{i=1}^s w_i = 1,\, w_i \in [0,1],\, |u_i| \leq 1,\, 1 \leq s \leq 10 \right\}.
\]
In our experiments, we consider two component variances $\sigma^2 = 0.01$ and $\sigma^2=0.03$. Among the two settings, the smaller variance produces narrower Gaussian components and a larger density-ratio bound $c_2$.

The hyperparameters for Algorithms~\ref{alg:pure_multi}--~\ref{alg:opt_multi} were set as:
\begin{align*}
    \mu &\coloneqq \frac{e^{-\max\{|x| - 1, 0\}^2 / 2\sigma^2}}{\int_{-4}^{4} e^{-\max\{|x| - 1, 0\}^2 / 2\sigma^2} \, dx}, \\
    c_1 &= 0, \\
    c_2 &= \frac{\int_{-4}^4 e^{-\max\{|x| - 1, 0\}^2 / 2\sigma^2} \, dx}{\int_{-4}^4 e^{-(x - 1)^2 / 2\sigma^2} \, dx}.
\end{align*}
This setting is similar to the one in Section 5.2 of \citep{park2024exactly}, and the inclusion $\mathcal{P}_{\text{input}} \subset \mathcal{P}_{0, c_2, \mu}$ is established therein.


We generated 100 input distributions $P_1,\ldots,P_{100}$ by sampling the number of mixture components as $s=\min\{1+Z,10\}$, where $Z\sim\operatorname{Poisson}(2)$, sampling the weights $(w_1,\ldots,w_s)\sim\operatorname{Dir}(1,\ldots,1)$, and sampling the component means $u_i\sim\operatorname{Uniform}([-1,1])$ independently for each $i$.

\subsection{Real-World Data Experiments}\label{app:realworld-setup}

\subsubsection{$f$-divergence risk comparison (Figure~\ref{fig:sentiment_f_div})}
Following the synthetic experiments, we evaluate the $f$-divergence risk between the input distribution and the induced sampling distribution on the real-world text dataset \textsc{Sentiment140}. We construct the input distribution by extracting the $50$ most frequent words in the dataset and forming a normalized $50$-ary histogram of their frequencies. We then compare the induced sampling distributions produced by the \emph{Pure}, \emph{Approximate}, \emph{Rényi}, and \emph{PRV} multi-samplers for $m\in\{20,40,\ldots,100\}$ under $(\epsilon,\delta)=(10,10^{-4})$-LDP.

\subsubsection{Top-$k$ Selection}\label{subsec:preproc}

\paragraph{Top-$k$ selection task.}
We evaluate the downstream utility of private samples on the top-$k$ selection problem. Given users' data, the objective is to identify the $k$ most frequent items under local differential privacy. We consider one text dataset (\textsc{Sentiment140}) and three privacy-sensitive location check-in datasets (\textsc{Gowalla}, \textsc{Brightkite}, and \textsc{Foursquare}).

\paragraph{Datasets and preprocessing.}
For text data, we use \textsc{Sentiment140}\footnote{Available at \url{https://www.kaggle.com/datasets/kazanova/sentiment140}} \citep{go2009twitter}. As in the $f$-divergence experiment (Figure~\ref{fig:sentiment_f_div}), we extract the top 50 most frequent words and treat their normalized frequencies as a $50$-ary input distribution.

For location data, we consider check-in datasets \textsc{Gowalla}, \textsc{Brightkite}~\citep{cho2011friendship}, and \textsc{Foursquare}~\citep{yang2014modeling}. Gowalla contains 107{,}092 users and 1{,}280{,}968 locations, Brightkite contains 51{,}406 users and 772{,}966 locations, and Foursquare contains 2{,}293 users and 100{,}191 locations. Following the preprocessing procedure of \citet{topk2}, we cap each user's contribution such that each user contributes at most a single count of $1$ for a given location, even if the user visits the same location multiple times. Aggregating users' contributions yields a location-frequency histogram, and our goal is to identify the top-$k$ most visited locations under LDP. Normalizing the histogram yields the normalized distribution, which we use as the input distribution.


\paragraph{Baseline: private histogram estimation \citep{liu2023algorithms}.}
As a learning-based baseline, we use Algorithm~1 of \citet{liu2023algorithms}, which performs private histogram estimation. For this benchmark, we consider the variant in which the input is a \emph{normalized data distribution} rather than a raw histogram. Following the experimental setup of \citet{liu2023algorithms}, we assume that the clipping constant $C^\star$ used in Algorithm~1 is computed in a differentially private manner with $\varepsilon' = 0.1\varepsilon$. In particular, $C^\star$ is privately estimated using the output perturbation algorithm (Algorithm~2 in \citet{liu2023algorithms}).

The assumption of normalized input distributions is made solely to specify a known upper bound $C_m$ required for privately estimating $C^\star$. Concretely, when the input is normalized we set $C_m=1$. For unnormalized inputs, an equivalent choice is the $\ell_1$-norm of the input. Thus, this normalization assumption does not restrict the power of the baseline algorithm.
These settings are equivalent. Importantly, we do \emph{not} assume $C^\star=1$; rather, we only assume access to a valid upper bound $C_m$, and $C^\star$ is computed privately within this range.

We apply the algorithm of Liu et al. with $n=1$ to match our distribution-input privacy model, in which the entire input distribution is treated as private. Applying their algorithm with multiple users would correspond to a different privacy model that protects individual user contributions rather than the entire aggregated distribution. Nevertheless, their adaptive clipping mechanism was originally designed for the multi-user setting and may not be well suited to our single-owner setting. This limitation should be taken into account when interpreting the experimental comparison.
\paragraph{Evaluation protocol.}
Across all top-$k$ selection experiments in the main body and appendix, we proceed as follows. For each dataset, we construct an input histogram over the top-50 or top-100 most frequent items (words or locations), yielding a $50$-ary or $100$-ary domain. The resulting distribution is provided as input to both our multi-sampling methods and the baseline. In the multi-sampling setting, we generate $m$ samples from an $(\varepsilon,\delta)$-LDP multi-sampling distribution and perform top-$k$ selection by selecting the $k$ most frequent sampled items. For the baseline, we privately estimate the histogram and then extract its top-$k$ elements.
 Accuracy is computed based on the overlap between the recovered and true top-$k$ sets. 
 Each configuration is evaluated over 100 independent trials, and error bars indicate 95\% confidence intervals.
 Note that the privacy parameter used to privately estimate the optimal clipping constant in the baseline is set to $\varepsilon' = 0.1\varepsilon$, exactly following \citet{liu2023algorithms}. As in the baseline, we do not account for $\varepsilon'$ in the overall privacy composition; thus, both the baseline and the proposed $m$-samplers are compared under the same reported privacy level $\varepsilon$, without disadvantaging the baseline.
Figures~\ref{fig:top-k-sentiment} and~\ref{fig:top-k-brightkite} report top-$k$ selection results for $k\in\{1,3\}$ under $(\epsilon,\delta)$-LDP with $\epsilon\in\{1,10^{0.5},10,10^{1.5},10^2\}$ and $\delta=10^{-5}$, using $m=200$ private samples. Additional results for other parameter settings and for all four datasets are provided in Appendix~\ref{app:top-k}.

\subsubsection{Rare-Mode Coverage}
\label{app:rare-mode-setup}

We evaluate rare-mode coverage on \textsc{Sentiment140} and the
\textsc{Brightkite}, \textsc{Gowalla}, and \textsc{Foursquare}
check-in datasets.
For \textsc{Sentiment140}, we retain the $d=50$ most frequent words
and normalize their aggregate frequencies to obtain the target
distribution $P$. For each check-in dataset, we retain the $d=100$
most frequent locations and normalize their frequencies in the same
way.

For a rare fraction $\rho\in\{0.02,0.05\}$, we define
$\mathcal{R}_{\rho}$ as the bottom $\rho$ fraction of the
positive-probability coordinates of $P$. For \textsc{Sentiment140} with $d=50$, the nominal rare fractions
$\rho\in\{0.02,0.05\}$ correspond, under our ceiling convention,
to rare sets containing $1$ and $3$ words, respectively.
For a sampling distribution
$Q$, the expected rare-mode coverage after $m$ independent samples is
\[
\operatorname{RMC}(Q,m)
=
\frac{1}{|\mathcal{R}_{\rho}|}
\sum_{j\in\mathcal{R}_{\rho}}
\left[1-(1-Q_j)^m\right].
\]
Similar to the main body experiments, we measure preservation of rare-mode coverage using the relative
rare-mode coverage error
$\operatorname{RRMCE}(Q,P,m)
=
\frac{
\left|
\operatorname{RMC}(Q,m)
-
\operatorname{RMC}(P,m)
\right|
}{
\operatorname{RMC}(P,m)
}.$
Thus, $\operatorname{RRMCE}=0$ corresponds to exact preservation of
the target expected rare-mode coverage, with smaller values indicating
better preservation.

We evaluate
$m\in\{50,100,200,500\}$, $
\epsilon\in\{1,10^{0.5},10,10^{1.5},10^2\}$,
with $\delta=10^{-4}$.
We compare all four sampling methods---\emph{Pure},
\emph{Approximate}, \emph{R\'enyi}, and \emph{PRV}---with the
private-histogram baseline of \citet{liu2023algorithms}.

For the four sampling methods, the induced sampling distribution is
deterministic for fixed $P$, $m$, $\epsilon$, and $\delta$, and the
corresponding rare-mode coverage is evaluated analytically. For the
private-histogram baseline, we generate a private histogram, truncate
negative entries to zero, normalize the resulting vector to obtain a
probability distribution, and evaluate the same expected coverage
functional. The same released private histogram is used for all values
of $m$ and both rare-set fractions for a fixed privacy-noise trial.
Sampling from the released private histogram is post-processing and
therefore incurs no additional privacy cost.

The histogram baseline is averaged over $100$ independent
privacy-noise trials, and error bars denote $95\%$ confidence intervals.
Results for selected datasets and parameter settings are reported in
the main text, while additional results across all four real-world
datasets, both rare-set fractions, and all sample sizes are provided in
Appendix~\ref{app:rare-mode}.

\section{Additional Experiments on $f$-Divergence Risks}\label{app:f-div}
\subsection{$f$-Divergence Risks Comparison in Discrete Setting.}\label{app:f-div-discrete}
\paragraph{Discrete setting.} In this section, we consider the case where the input domain is $\mathcal{X} \coloneqq \{1, 2, \ldots, d\}$ and the input distribution space is $\mathcal{P}_{\text{input}} \coloneqq \mathcal{P}(\mathcal{X})$, the set of all discrete distributions over $\mathcal{X}$. We randomly generated 100 input distributions $P_1, \ldots, P_{100}$ from a $d$-dimensional Dirichlet distribution $\text{Dir}(1, \ldots, 1)$. For each $P_i$ and private $m$-sampling algorithm $\mathbf{Q}_m$, we computed the $f$-divergence risk $D_f(P_i \| \mathbf{Q}_m(P_i))$. We report the largest observed $f$-divergence risks over 100 randomly generated $d$-ary distributions, with $d\in\{10,20,30,40,50,60,70,80,90,100\}$. We consider privacy levels $(\epsilon,10^{-4})$-LDP with $\epsilon\in\{1,2,5,10\}$.

\begin{figure}[htp]
    \centering
    \includegraphics[width=0.65\textwidth]{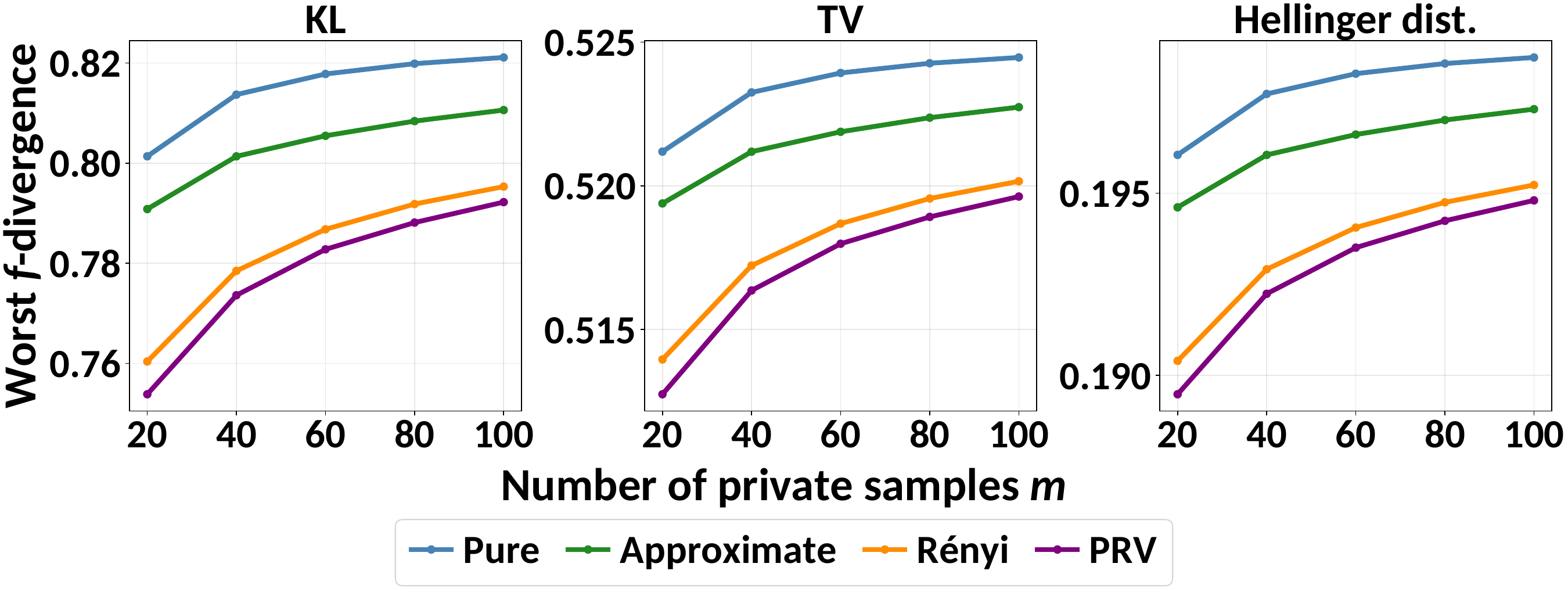}
    \caption{$f$-divergence risks under $(1.0,10^{-4})$-LDP for $10$-ary distributions.}
    \label{fig:fdiv_eps1_k10}
\end{figure}

\begin{figure}[htp]
    \centering
    \includegraphics[width=0.65\textwidth]{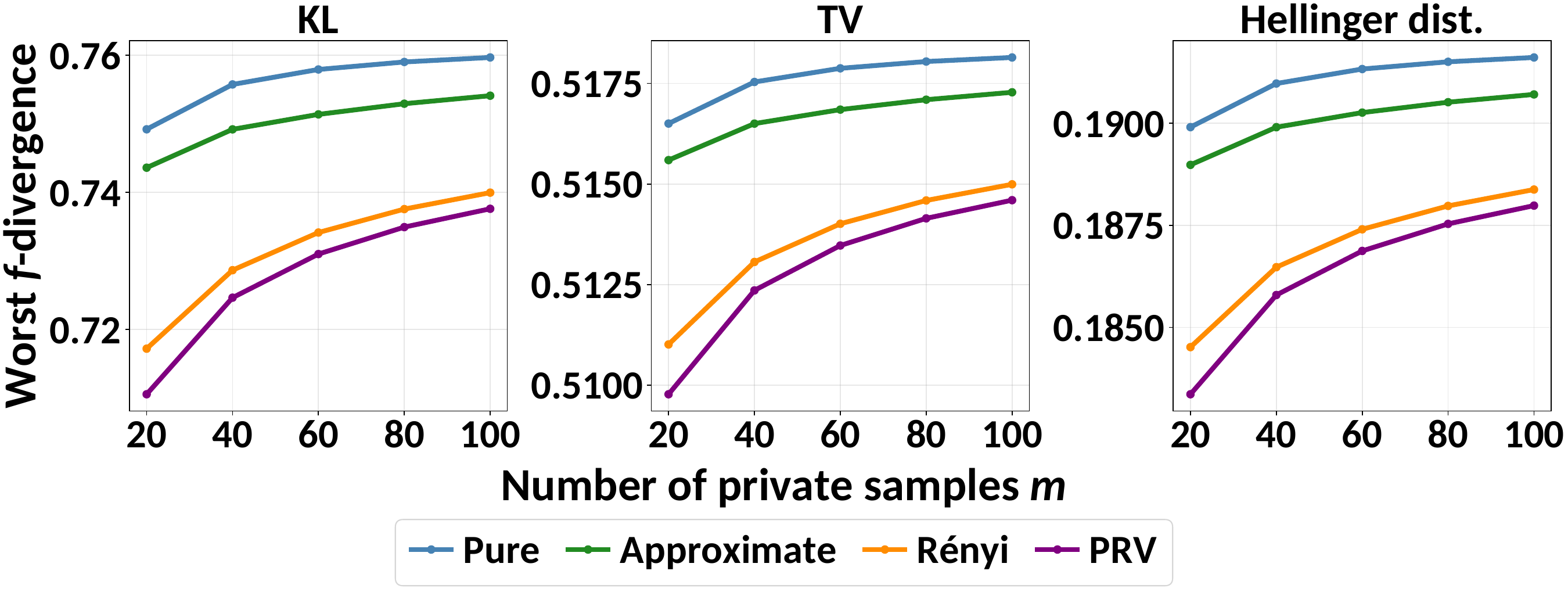}
    \caption{$f$-divergence risks under $(1.0,10^{-4})$-LDP for $20$-ary distributions.}
    \label{fig:fdiv_eps1_k20}
\end{figure}

\begin{figure}[htp]
    \centering
    \includegraphics[width=0.65\textwidth]{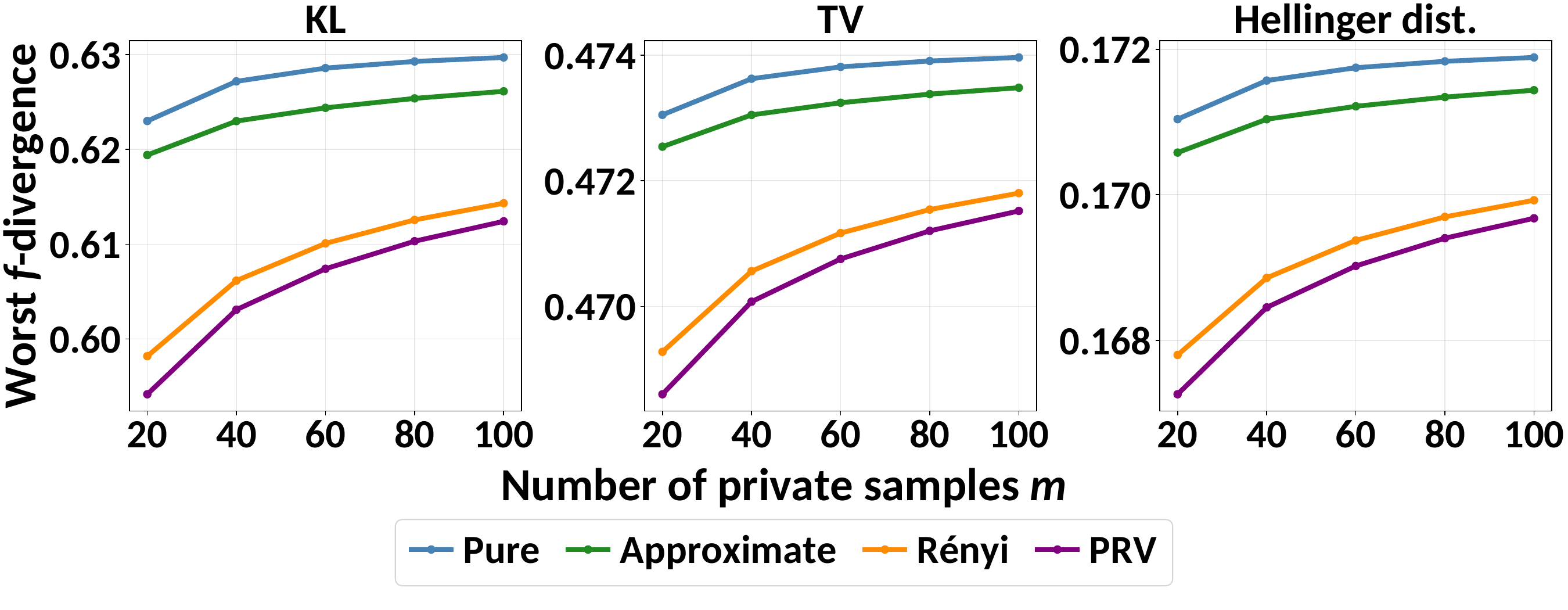}
    \caption{$f$-divergence risks under $(1.0,10^{-4})$-LDP for $30$-ary distributions.}
    \label{fig:fdiv_eps1_k30}
\end{figure}

\begin{figure}[htp]
    \centering
    \includegraphics[width=0.65\textwidth]{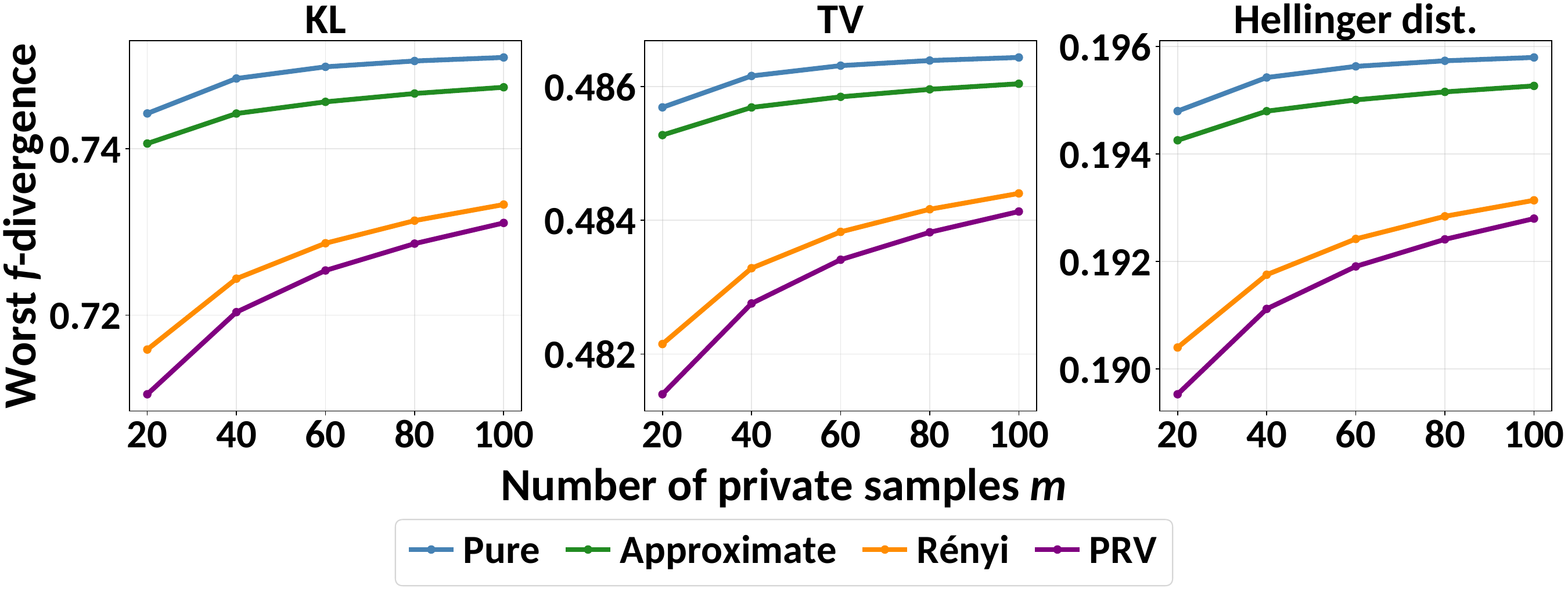}
    \caption{$f$-divergence risks under $(1.0,10^{-4})$-LDP for $40$-ary distributions.}
    \label{fig:fdiv_eps1_k40}
\end{figure}

\begin{figure}[htp]
    \centering
    \includegraphics[width=0.65\textwidth]{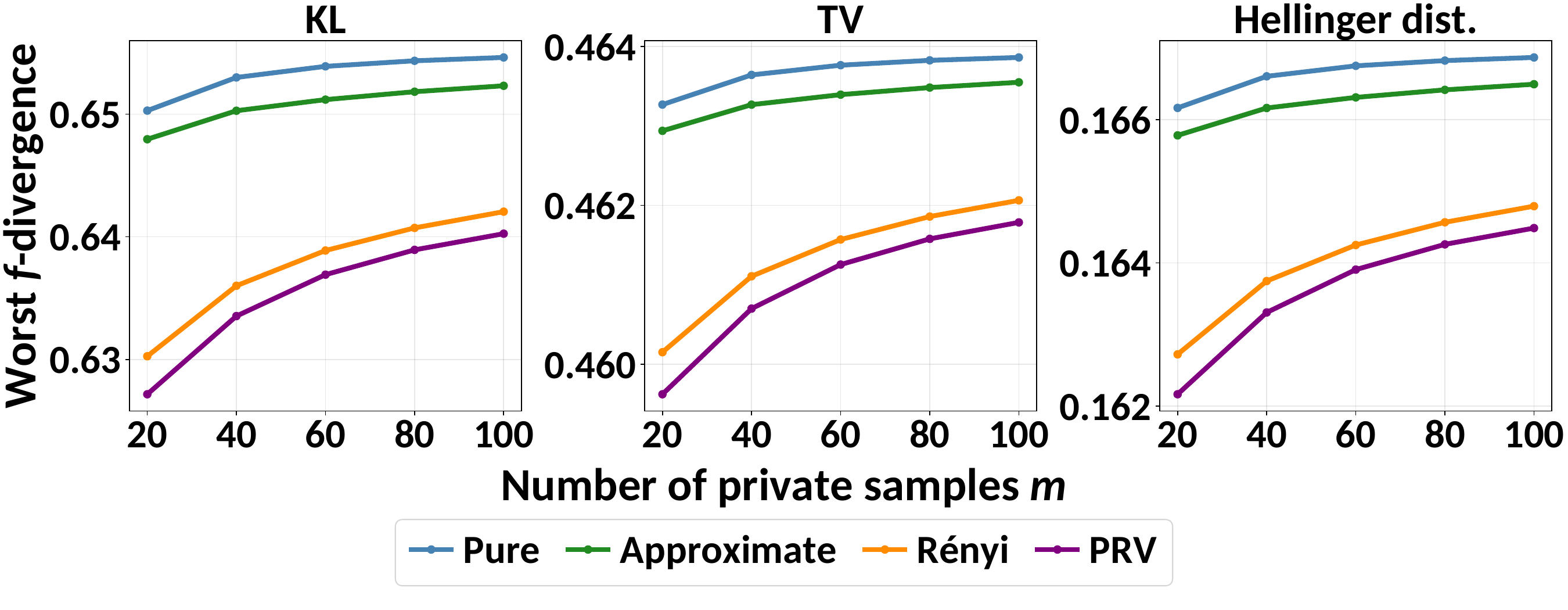}
    \caption{$f$-divergence risks under $(1.0,10^{-4})$-LDP for $50$-ary distributions.}
    \label{fig:fdiv_eps1_k50}
\end{figure}

\begin{figure}[htp]
    \centering
    \includegraphics[width=0.65\textwidth]{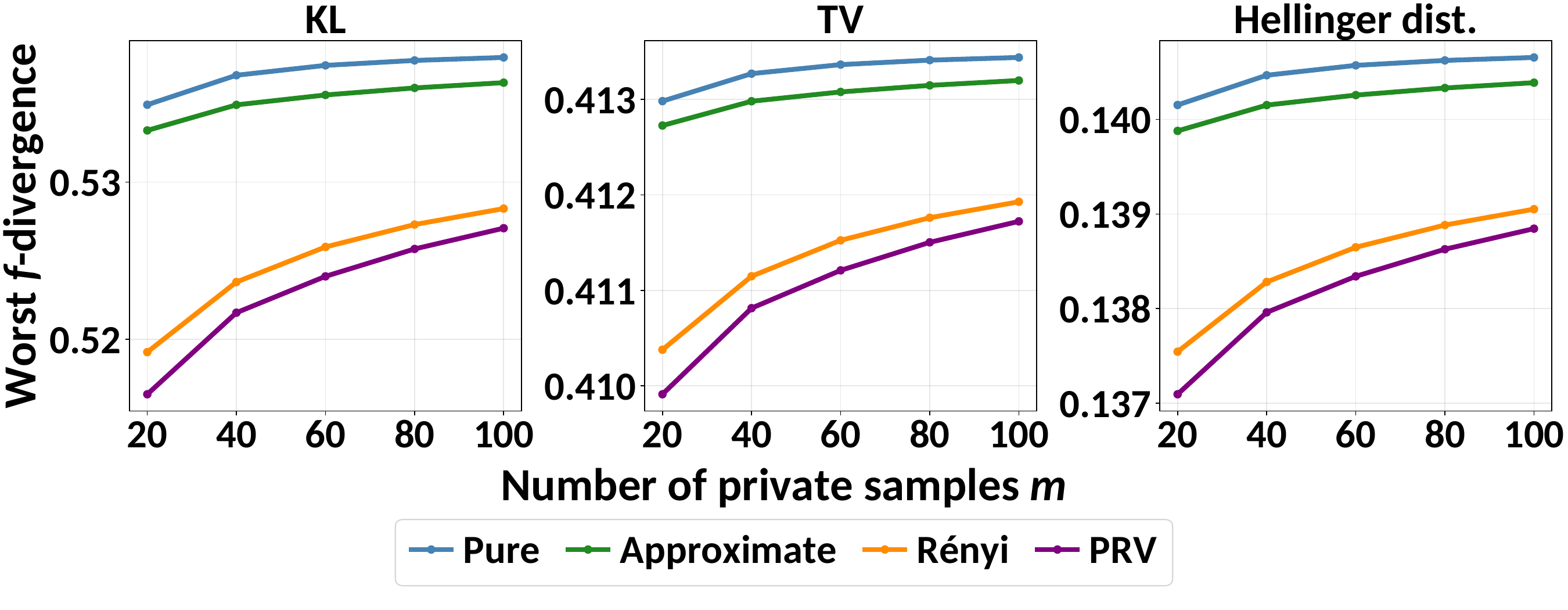}
    \caption{$f$-divergence risks under $(1.0,10^{-4})$-LDP for $60$-ary distributions.}
    \label{fig:fdiv_eps1_k60}
\end{figure}

\begin{figure}[htp]
    \centering
    \includegraphics[width=0.65\textwidth]{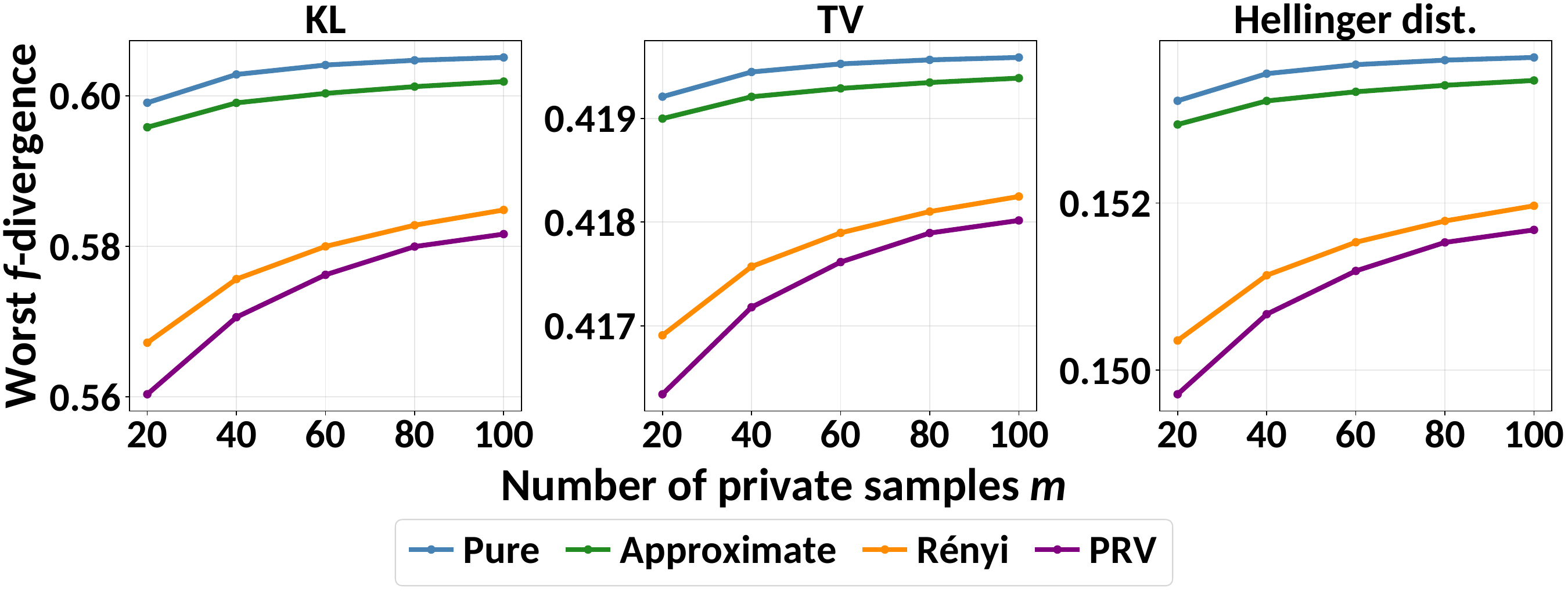}
    \caption{$f$-divergence risks under $(1.0,10^{-4})$-LDP for $70$-ary distributions.}
    \label{fig:fdiv_eps1_k70}
\end{figure}

\begin{figure}[htp]
    \centering
    \includegraphics[width=0.65\textwidth]{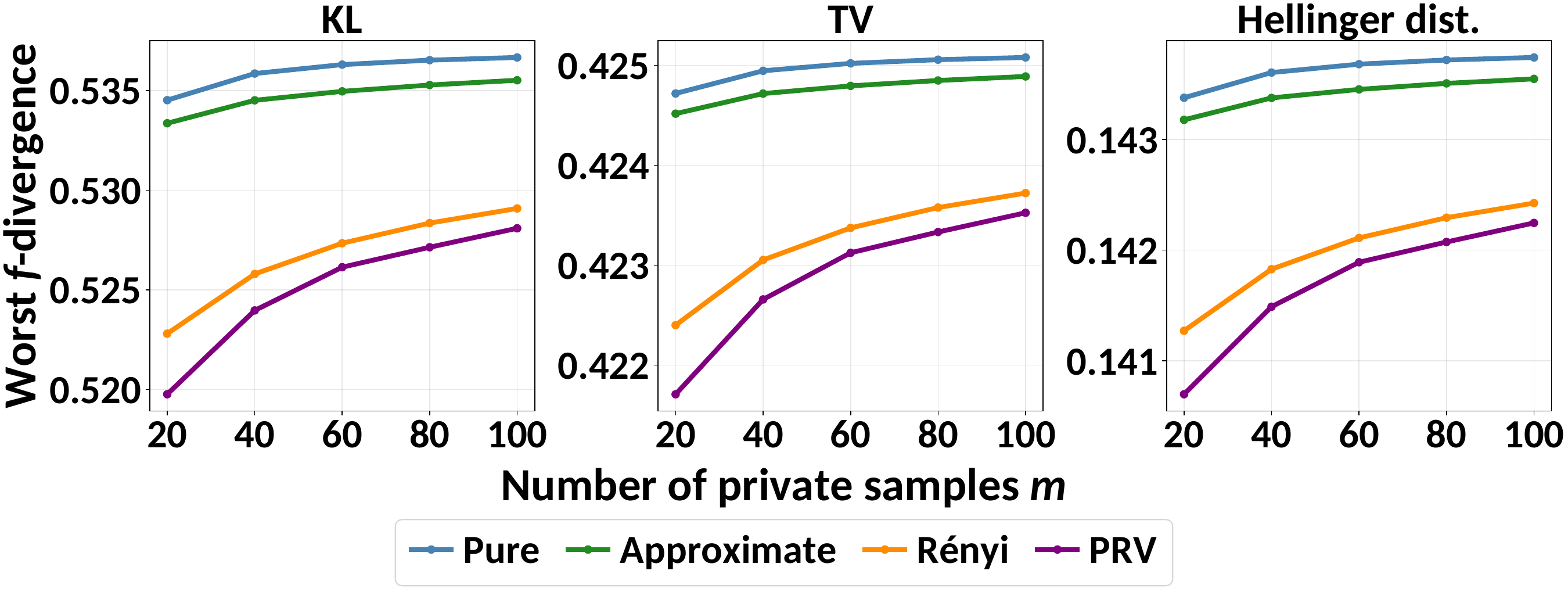}
    \caption{$f$-divergence risks under $(1.0,10^{-4})$-LDP for $80$-ary distributions.}
    \label{fig:fdiv_eps1_k80}
\end{figure}

\begin{figure}[htp]
    \centering
    \includegraphics[width=0.65\textwidth]{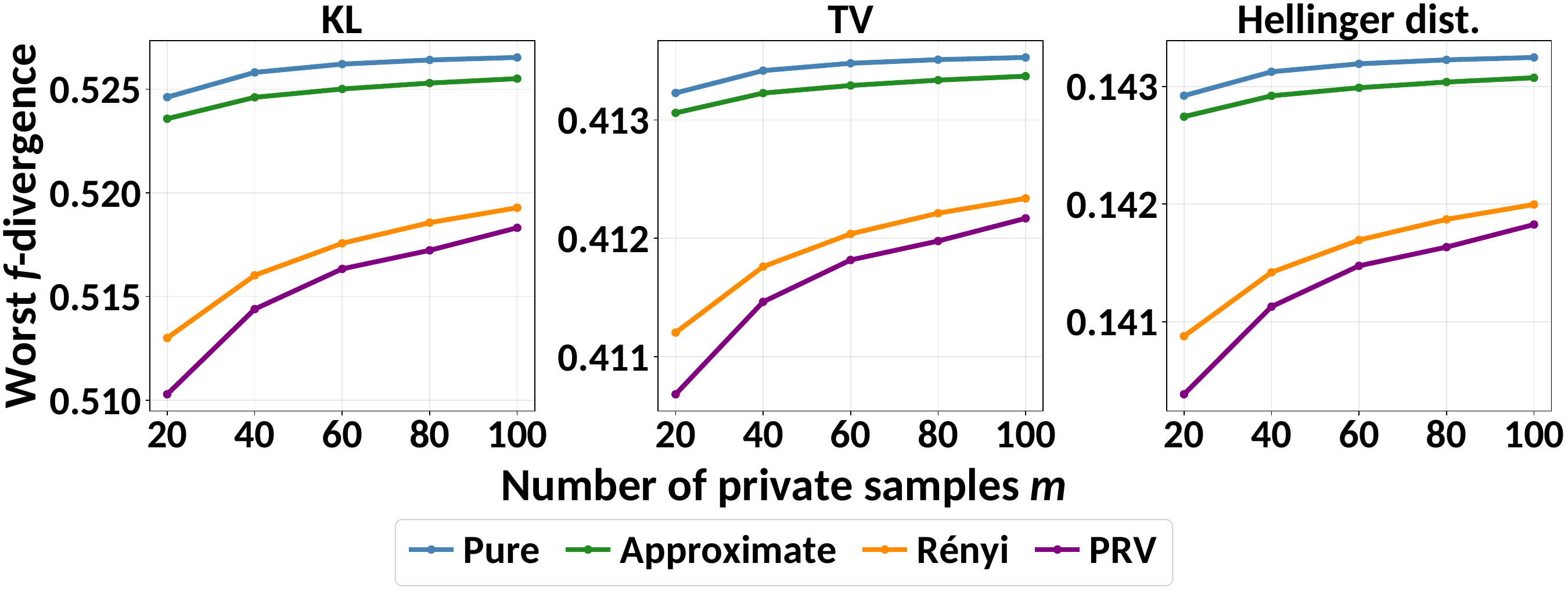}
    \caption{$f$-divergence risks under $(1.0,10^{-4})$-LDP for $90$-ary distributions.}
    \label{fig:fdiv_eps1_k90}
\end{figure}

\begin{figure}[htp]
    \centering
    \includegraphics[width=0.65\textwidth]{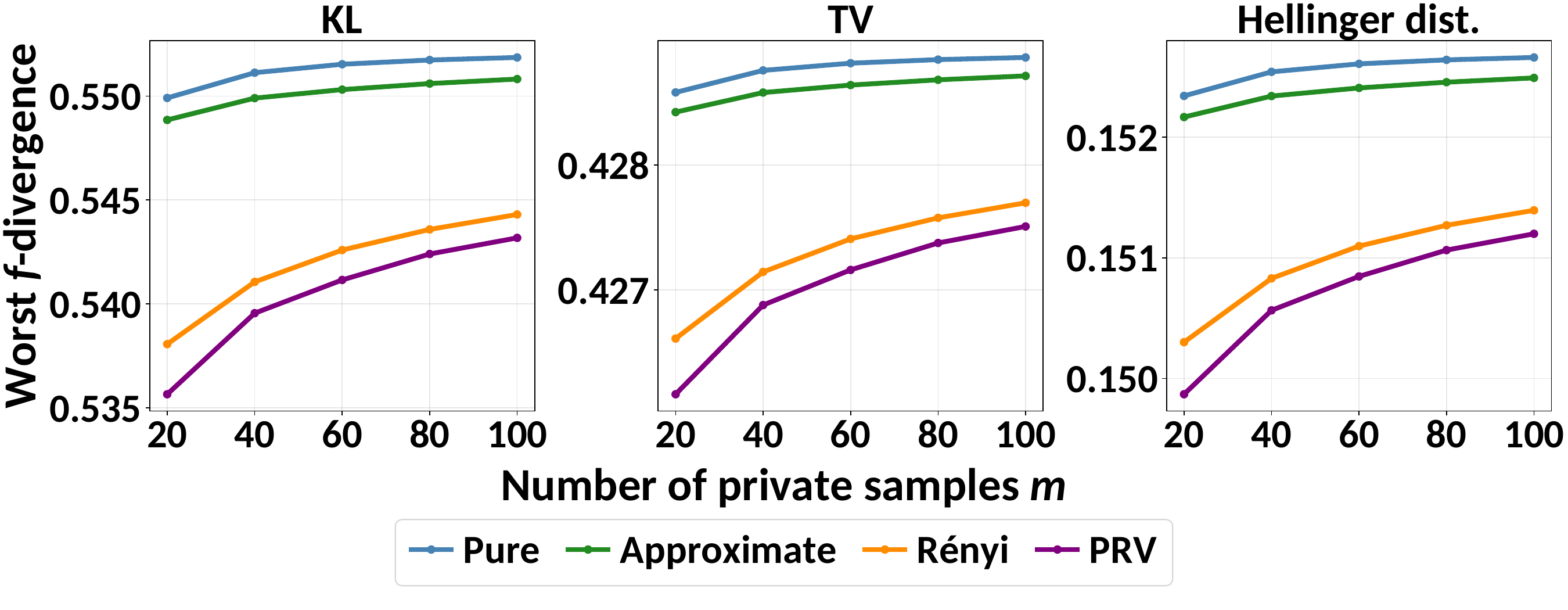}
    \caption{$f$-divergence risks under $(1.0,10^{-4})$-LDP for $100$-ary distributions.}
    \label{fig:fdiv_eps1_k100}
\end{figure}

\begin{figure}[htp]
    \centering
    \includegraphics[width=0.65\textwidth]{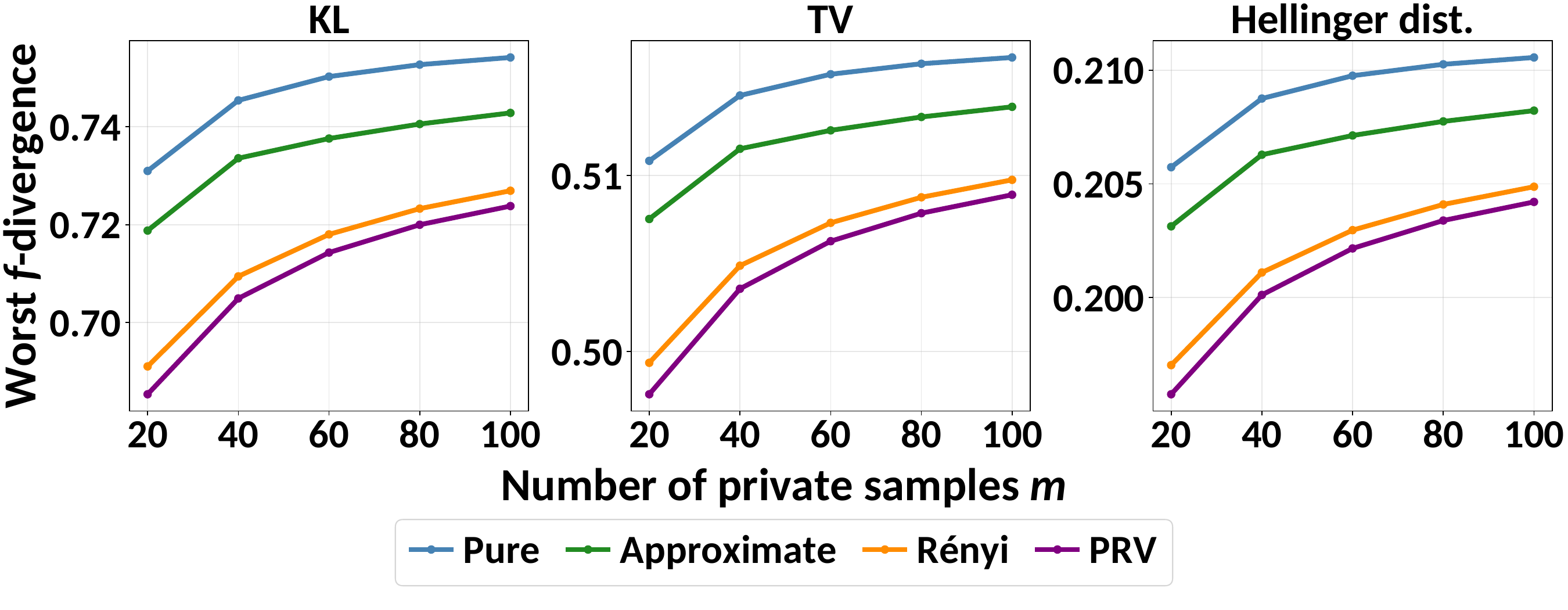}
    \caption{$f$-divergence risks under $(2.0,10^{-4})$-LDP for $10$-ary distributions.}
    \label{fig:fdiv_eps2_k10}
\end{figure}

\begin{figure}[htp]
    \centering
    \includegraphics[width=0.65\textwidth]{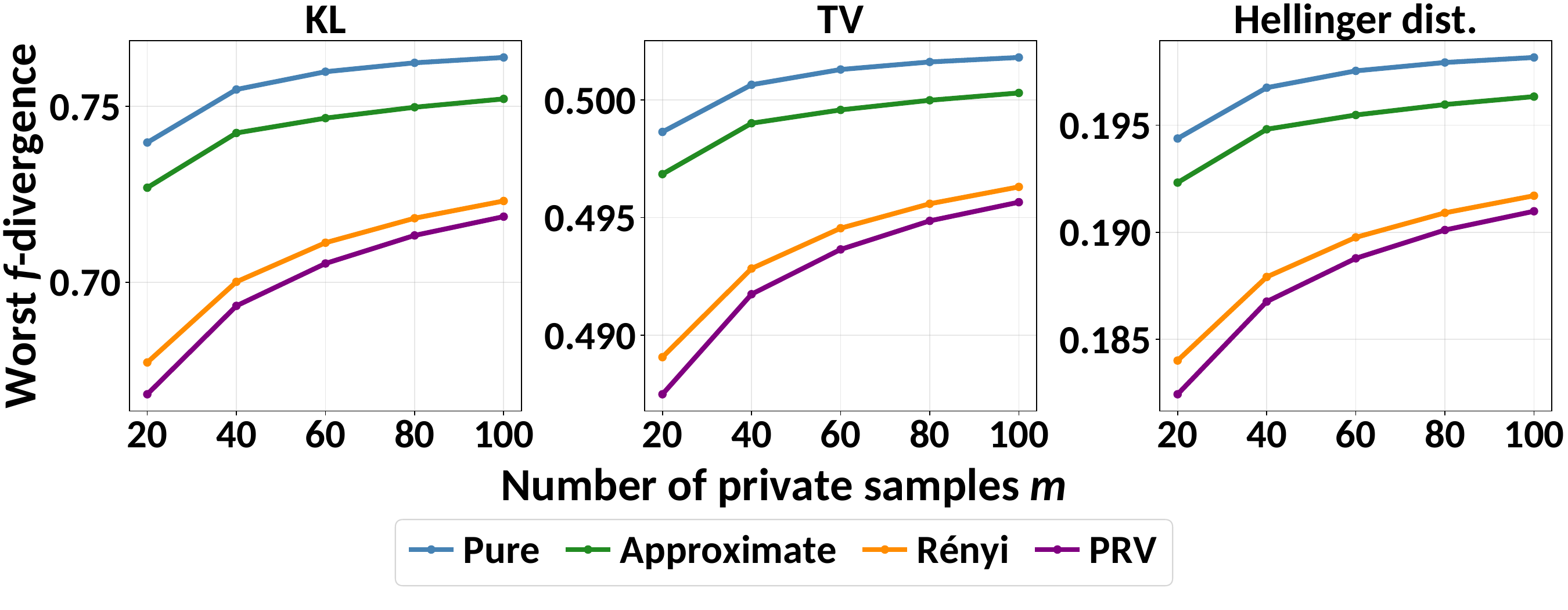}
    \caption{$f$-divergence risks under $(2.0,10^{-4})$-LDP for $20$-ary distributions.}
    \label{fig:fdiv_eps2_k20}
\end{figure}

\begin{figure}[htp]
    \centering
    \includegraphics[width=0.65\textwidth]{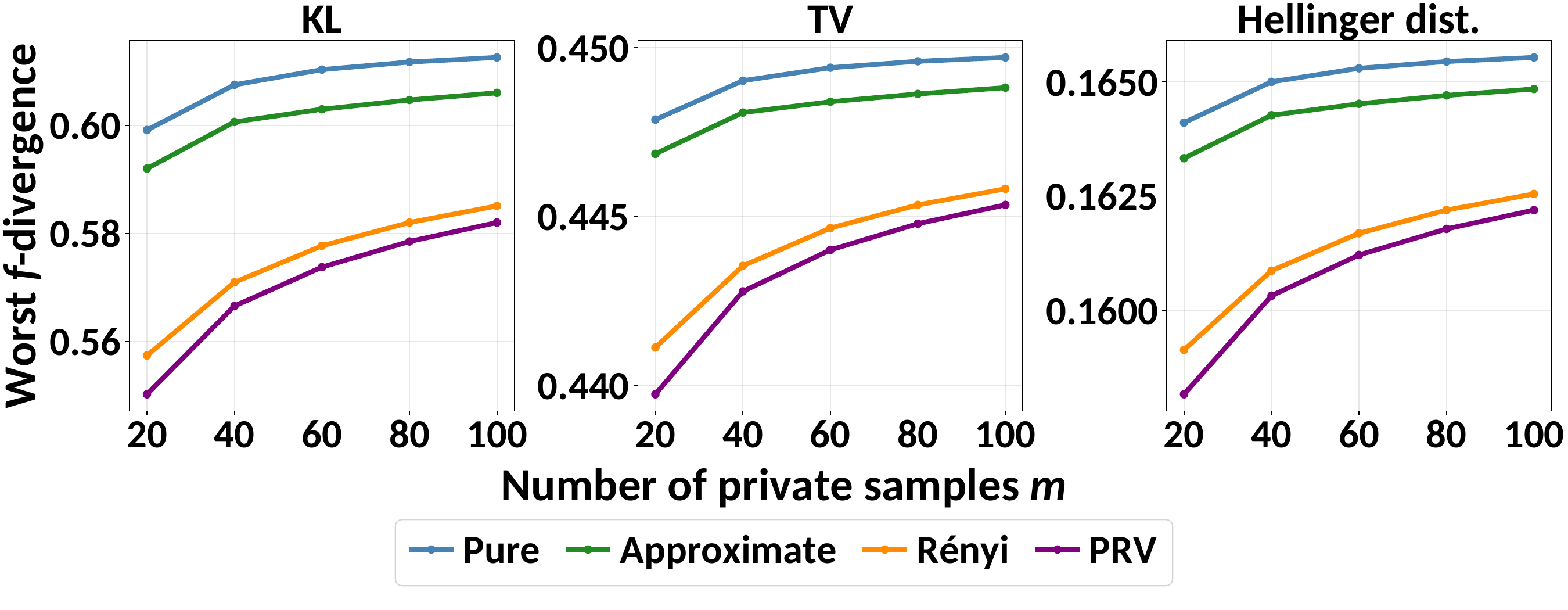}
    \caption{$f$-divergence risks under $(2.0,10^{-4})$-LDP for $30$-ary distributions.}
    \label{fig:fdiv_eps2_k30}
\end{figure}

\begin{figure}[htp]
    \centering
    \includegraphics[width=0.65\textwidth]{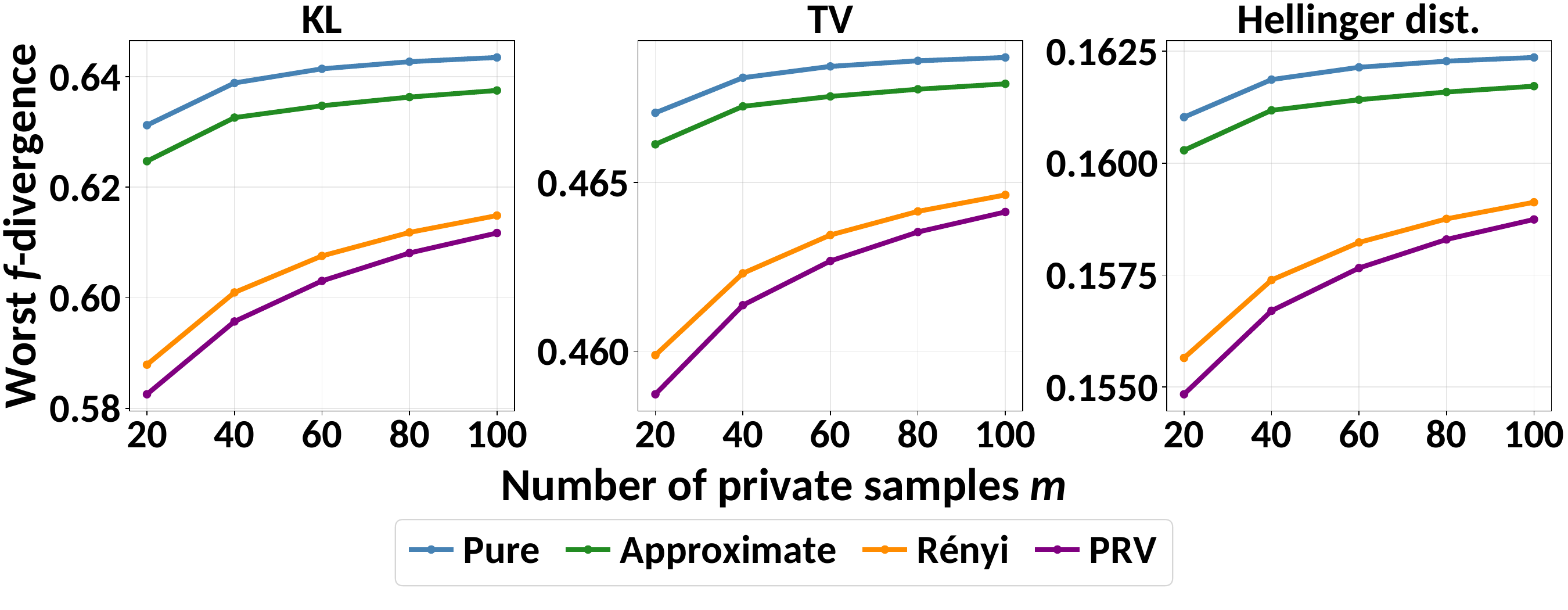}
    \caption{$f$-divergence risks under $(2.0,10^{-4})$-LDP for $40$-ary distributions.}
    \label{fig:fdiv_eps2_k40}
\end{figure}

\begin{figure}[htp]
    \centering
    \includegraphics[width=0.65\textwidth]{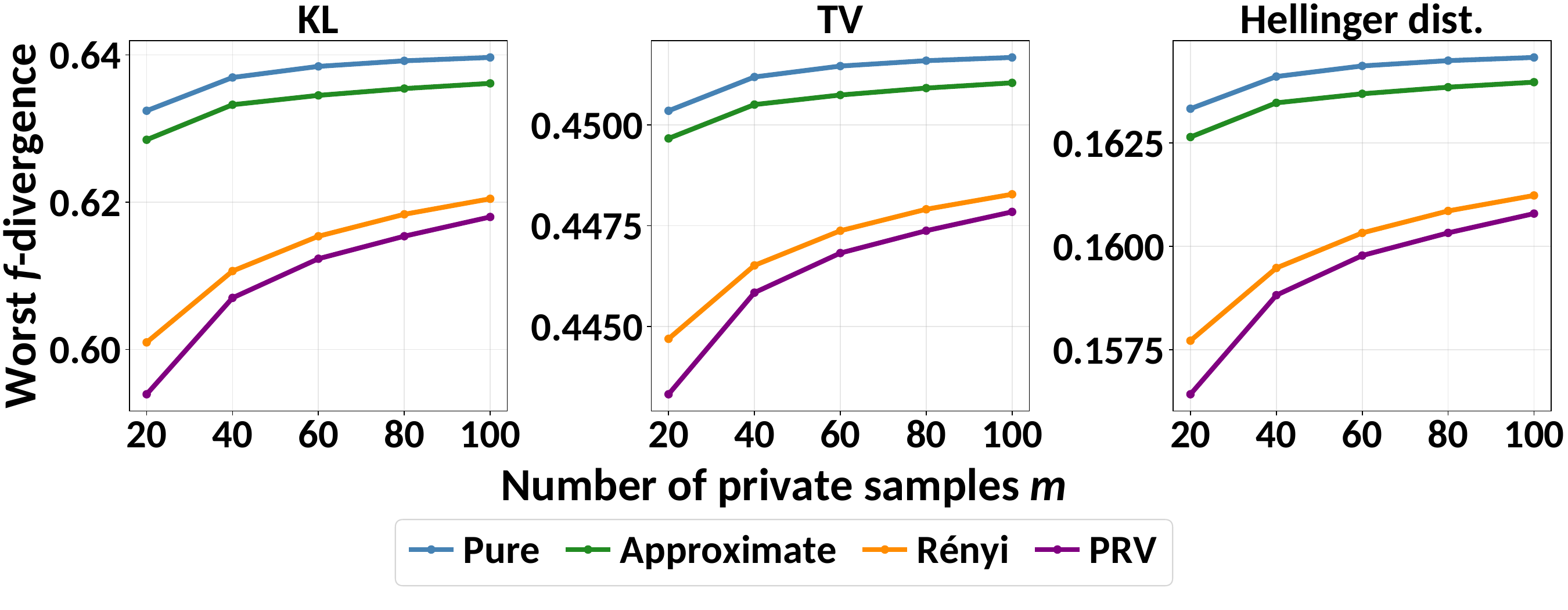}
    \caption{$f$-divergence risks under $(2.0,10^{-4})$-LDP for $50$-ary distributions.}
    \label{fig:fdiv_eps2_k50}
\end{figure}

\begin{figure}[htp]
    \centering
    \includegraphics[width=0.65\textwidth]{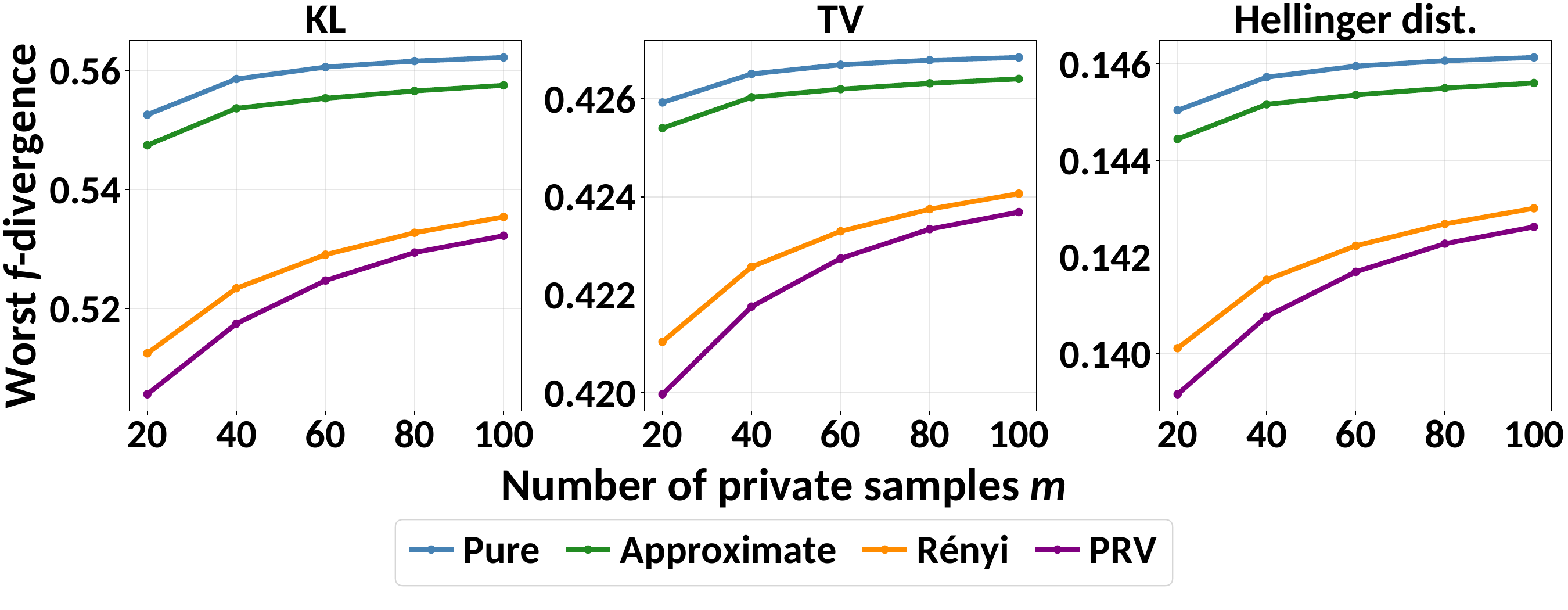}
    \caption{$f$-divergence risks under $(2.0,10^{-4})$-LDP for $60$-ary distributions.}
    \label{fig:fdiv_eps2_k60}
\end{figure}

\begin{figure}[htp]
    \centering
    \includegraphics[width=0.65\textwidth]{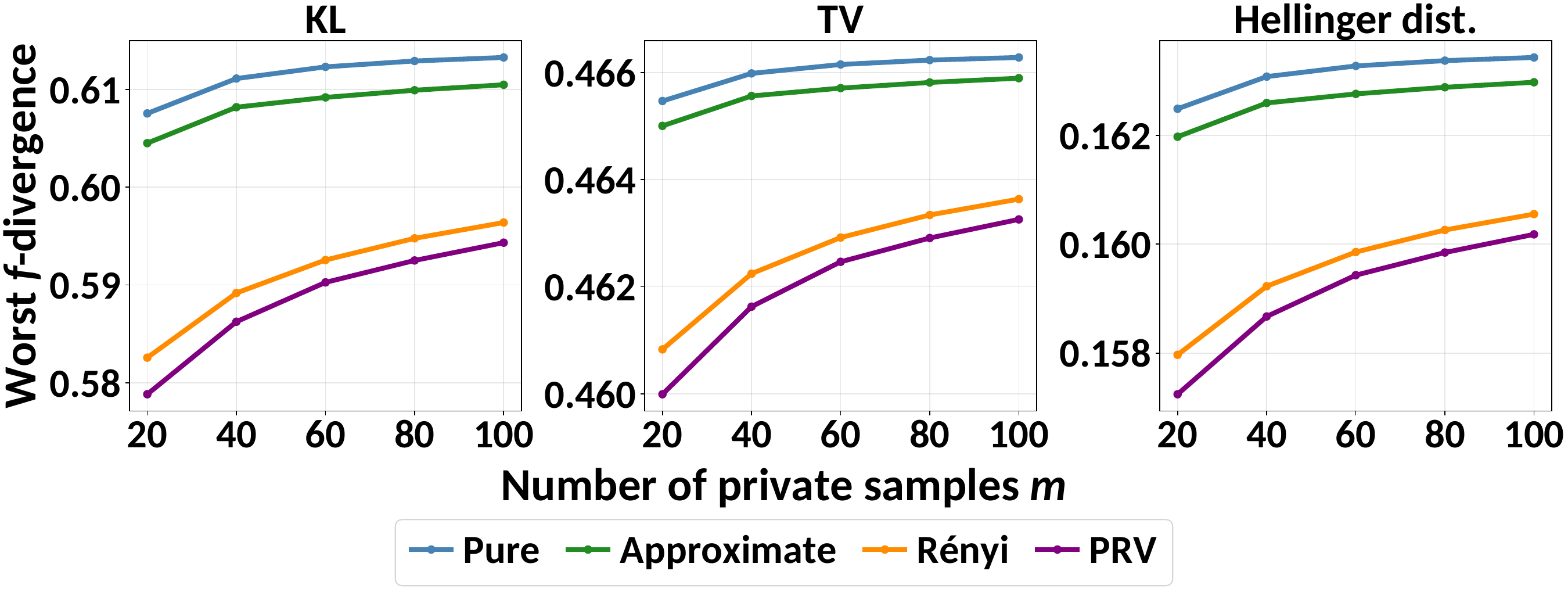}
    \caption{$f$-divergence risks under $(2.0,10^{-4})$-LDP for $70$-ary distributions.}
    \label{fig:fdiv_eps2_k70}
\end{figure}

\begin{figure}[htp]
    \centering
    \includegraphics[width=0.65\textwidth]{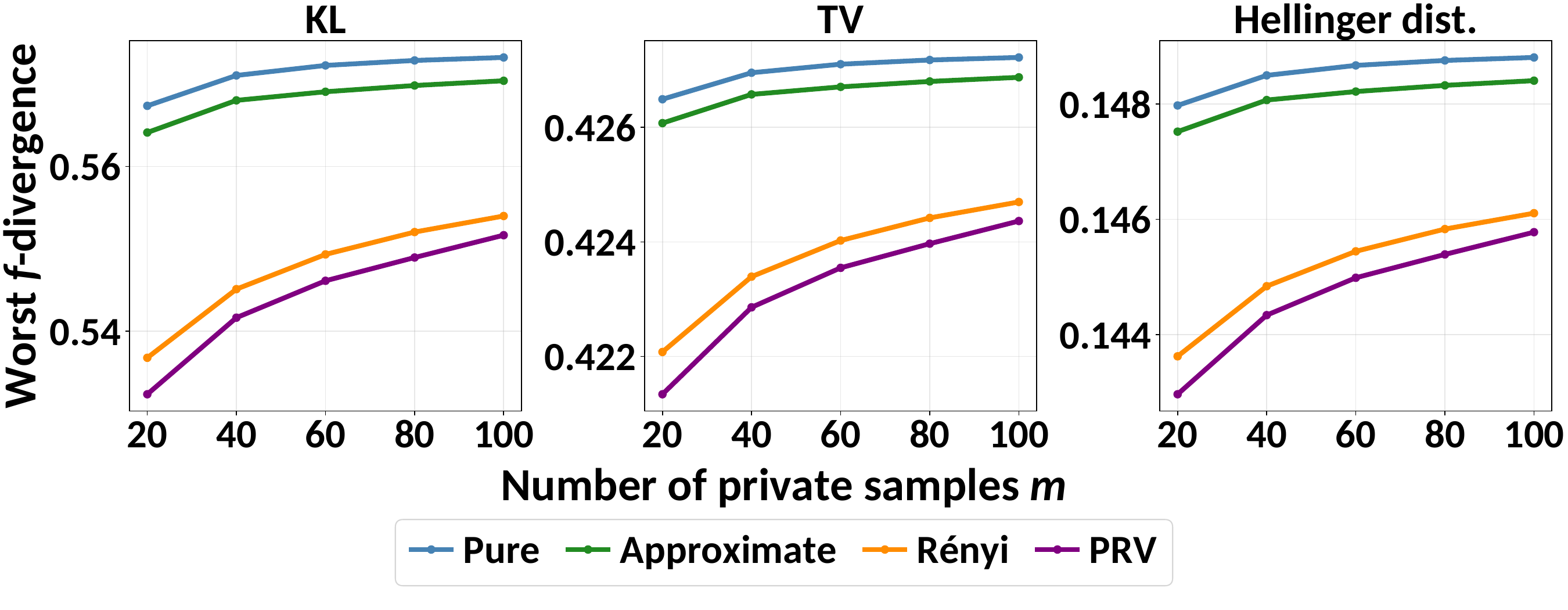}
    \caption{$f$-divergence risks under $(2.0,10^{-4})$-LDP for $80$-ary distributions.}
    \label{fig:fdiv_eps2_k80}
\end{figure}

\begin{figure}[htp]
    \centering
    \includegraphics[width=0.65\textwidth]{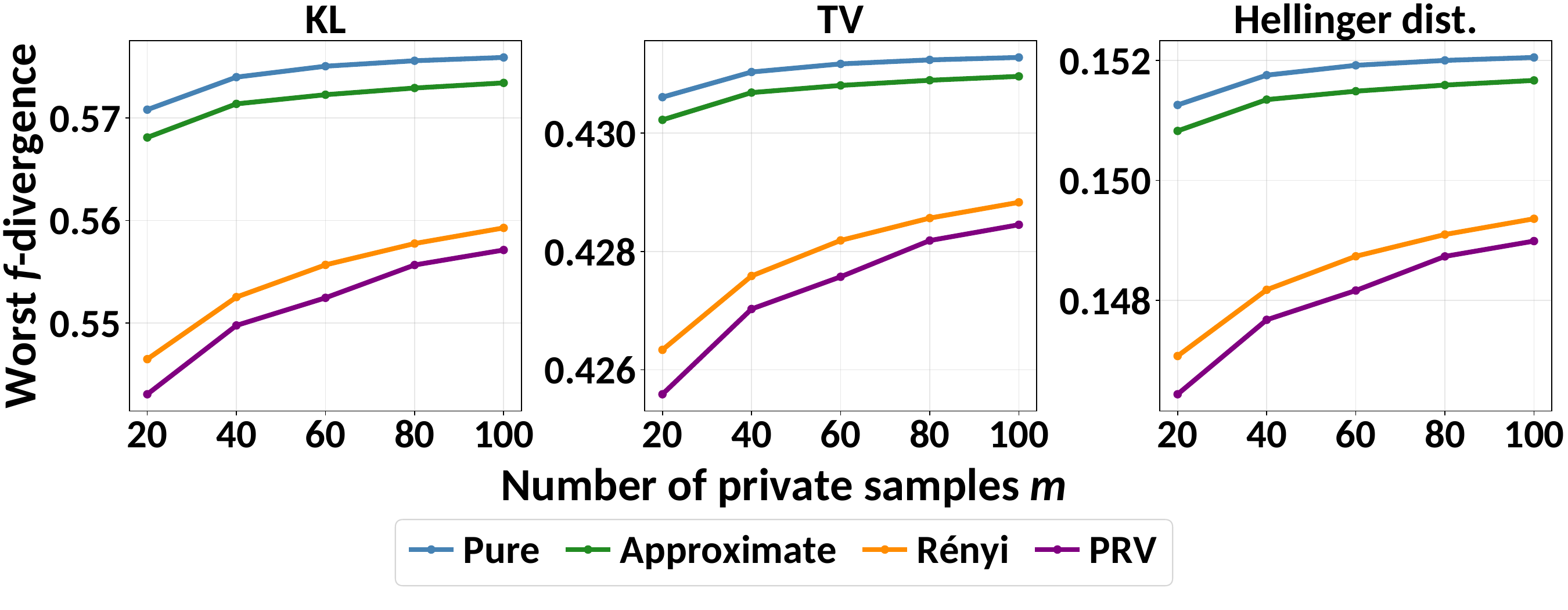}
    \caption{$f$-divergence risks under $(2.0,10^{-4})$-LDP for $90$-ary distributions.}
    \label{fig:fdiv_eps2_k90}
\end{figure}

\begin{figure}[htp]
    \centering
    \includegraphics[width=0.65\textwidth]{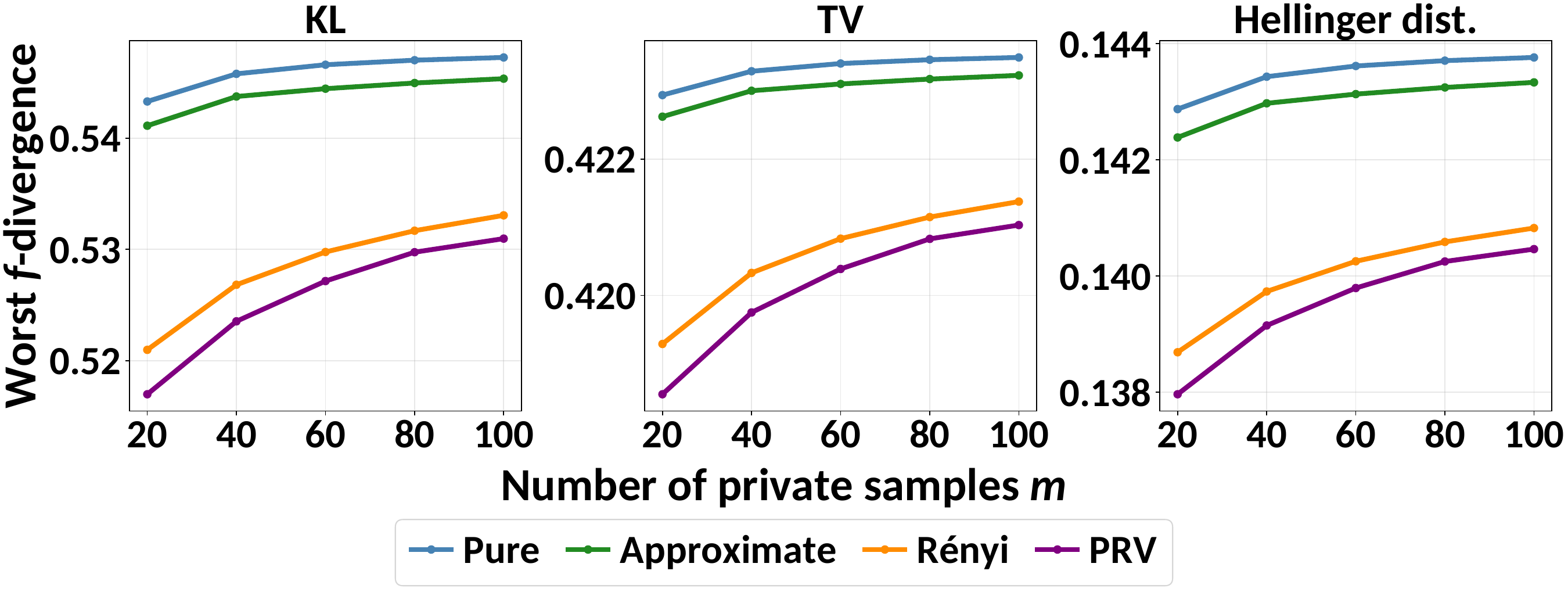}
    \caption{$f$-divergence risks under $(2.0,10^{-4})$-LDP for $100$-ary distributions.}
    \label{fig:fdiv_eps2_k100}
\end{figure}

\begin{figure}[htp]
    \centering
    \includegraphics[width=0.65\textwidth]{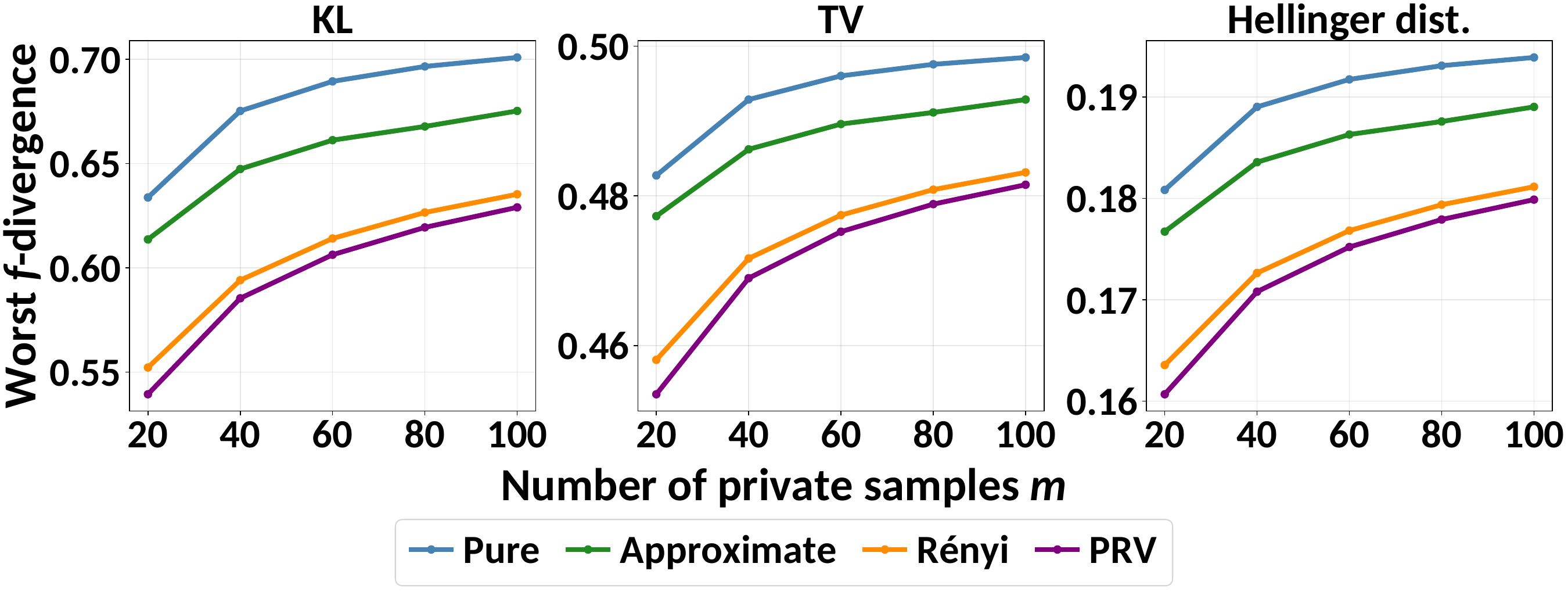}
    \caption{$f$-divergence risks under $(5.0,10^{-4})$-LDP for $10$-ary distributions.}
    \label{fig:fdiv_eps5_k10}
\end{figure}

\begin{figure}[htp]
    \centering
    \includegraphics[width=0.65\textwidth]{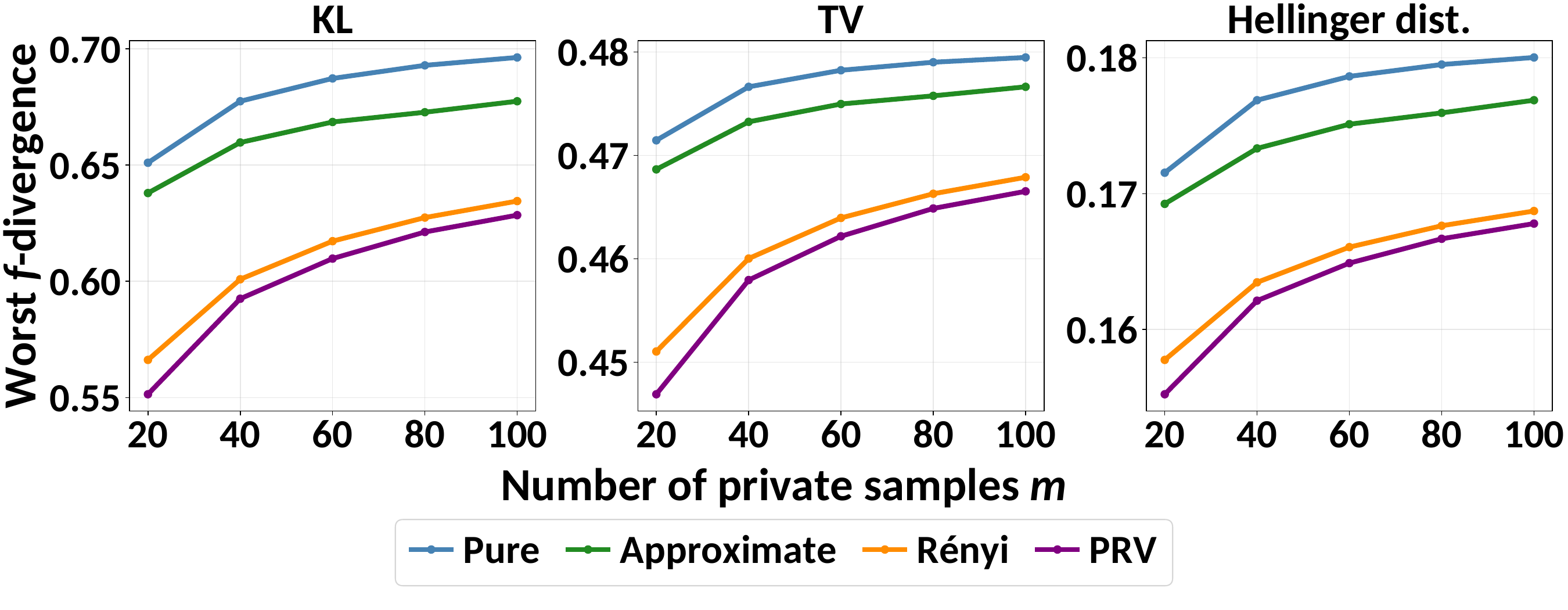}
    \caption{$f$-divergence risks under $(5.0,10^{-4})$-LDP for $20$-ary distributions.}
    \label{fig:fdiv_eps5_k20}
\end{figure}

\begin{figure}[htp]
    \centering
    \includegraphics[width=0.65\textwidth]{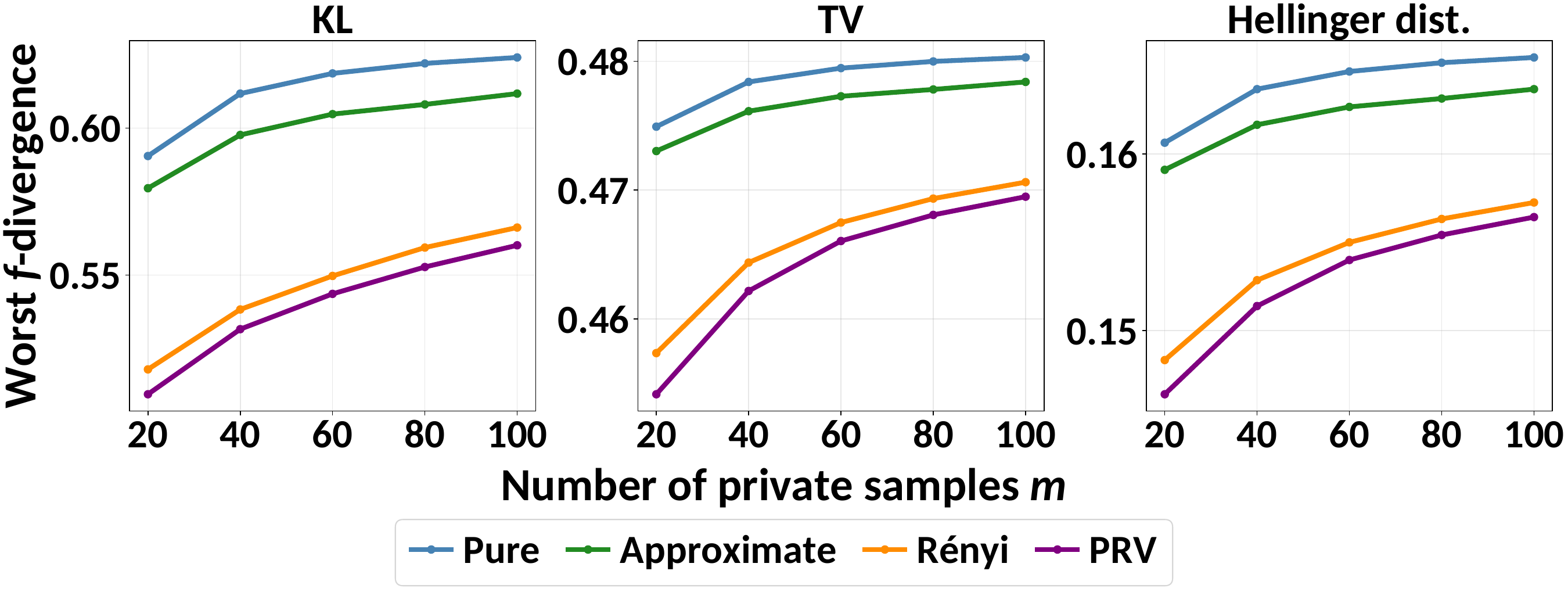}
    \caption{$f$-divergence risks under $(5.0,10^{-4})$-LDP for $30$-ary distributions.}
    \label{fig:fdiv_eps5_k30}
\end{figure}

\begin{figure}[htp]
    \centering
    \includegraphics[width=0.65\textwidth]{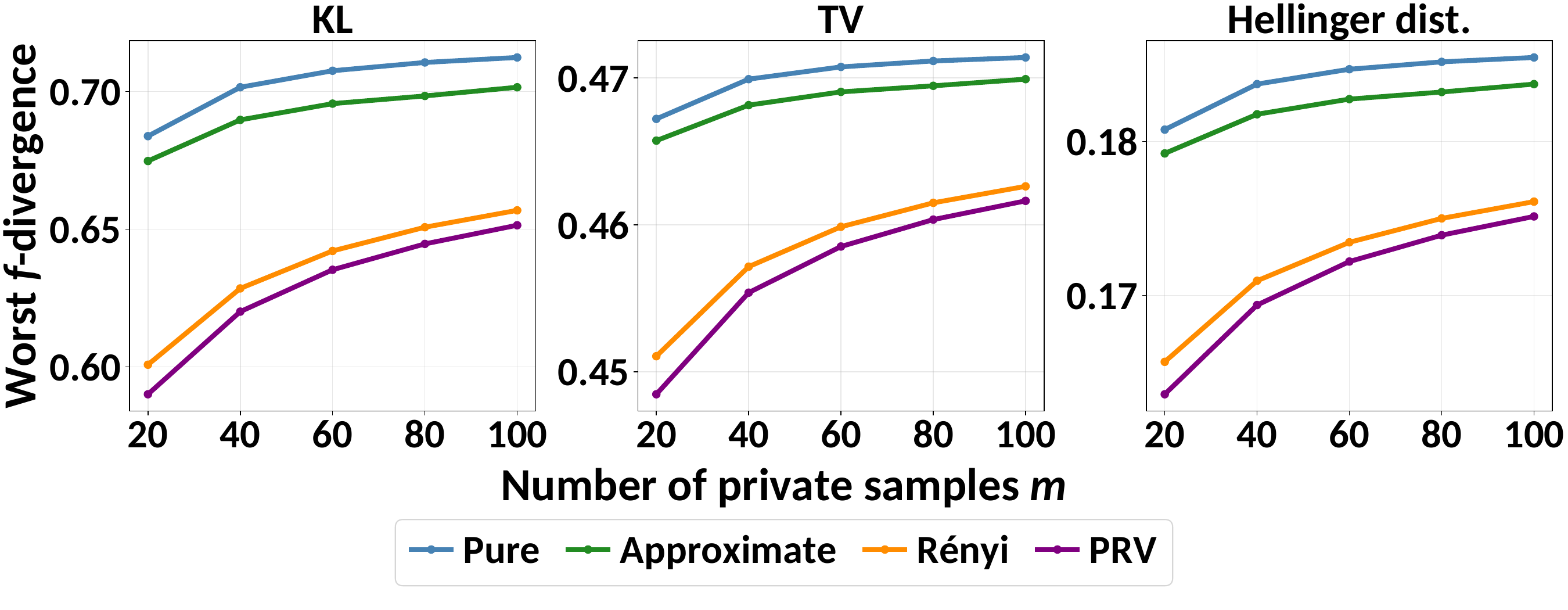}
    \caption{$f$-divergence risks under $(5.0,10^{-4})$-LDP for $40$-ary distributions.}
    \label{fig:fdiv_eps5_k40}
\end{figure}

\begin{figure}[htp]
    \centering
    \includegraphics[width=0.65\textwidth]{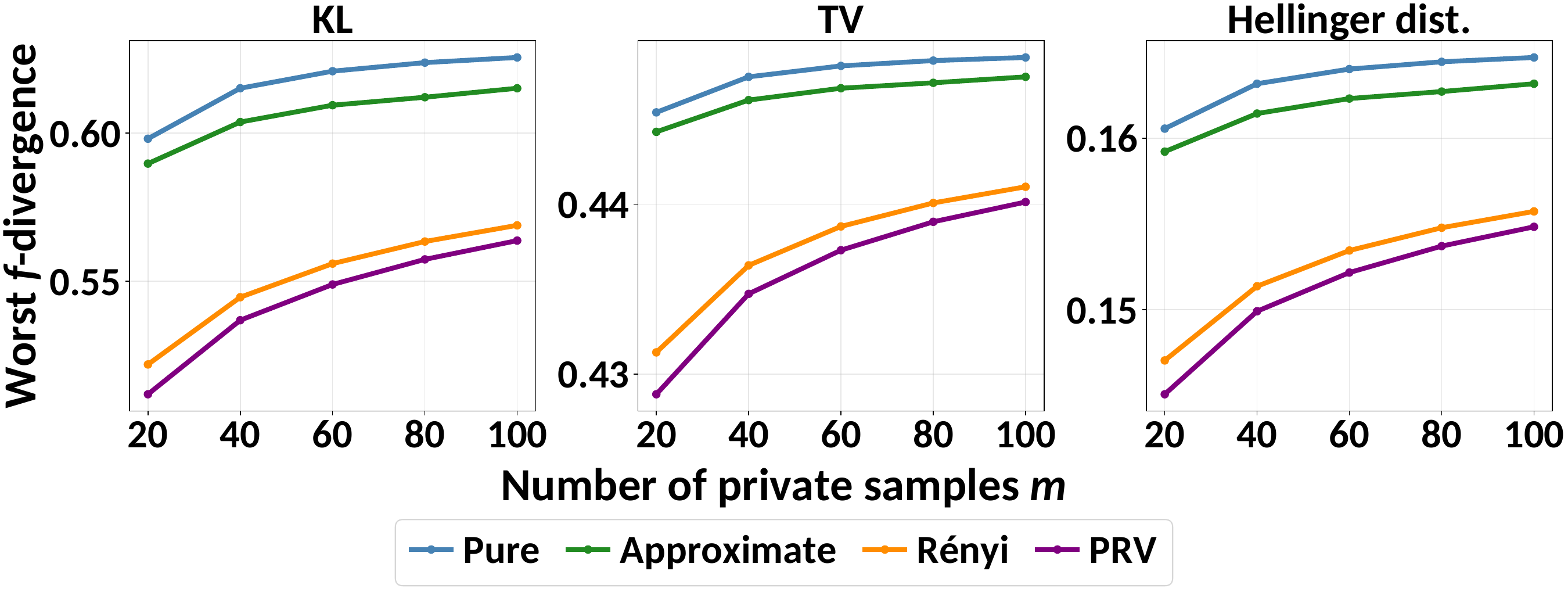}
    \caption{$f$-divergence risks under $(5.0,10^{-4})$-LDP for $50$-ary distributions.}
    \label{fig:fdiv_eps5_k50}
\end{figure}

\begin{figure}[htp]
    \centering
    \includegraphics[width=0.65\textwidth]{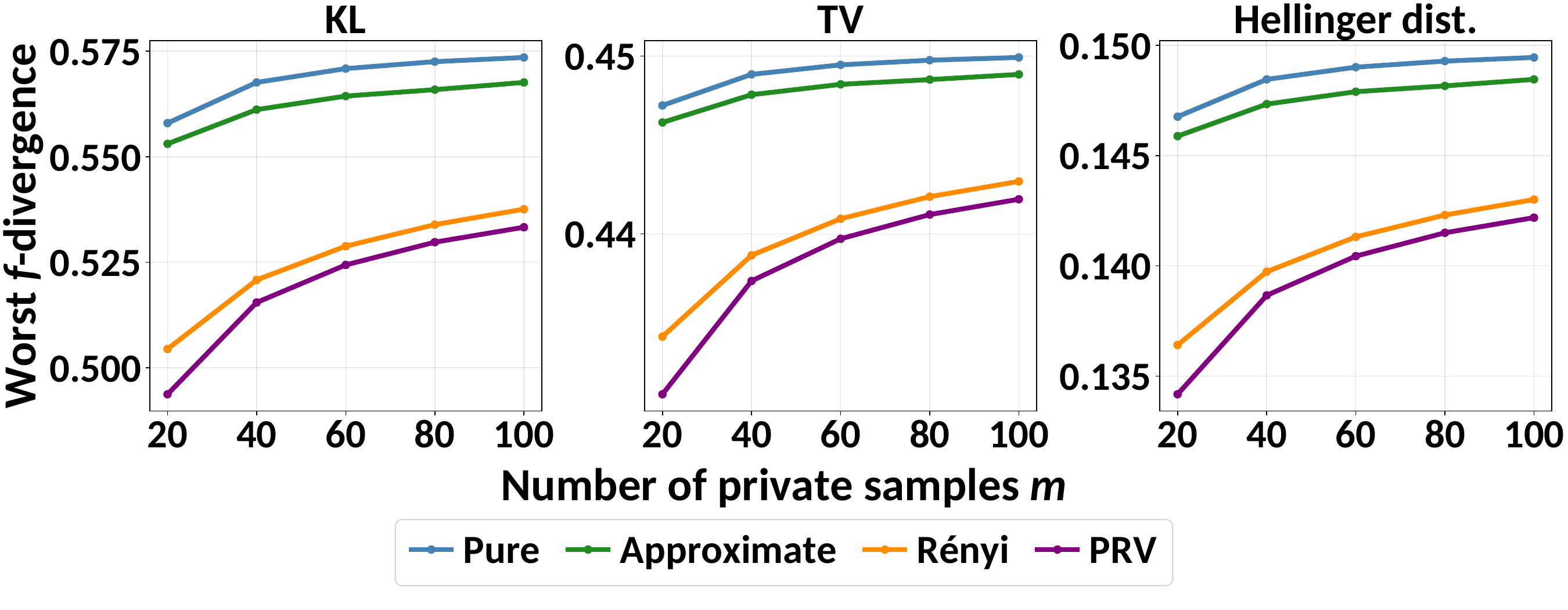}
    \caption{$f$-divergence risks under $(5.0,10^{-4})$-LDP for $60$-ary distributions.}
    \label{fig:fdiv_eps5_k60}
\end{figure}

\begin{figure}[htp]
    \centering
    \includegraphics[width=0.65\textwidth]{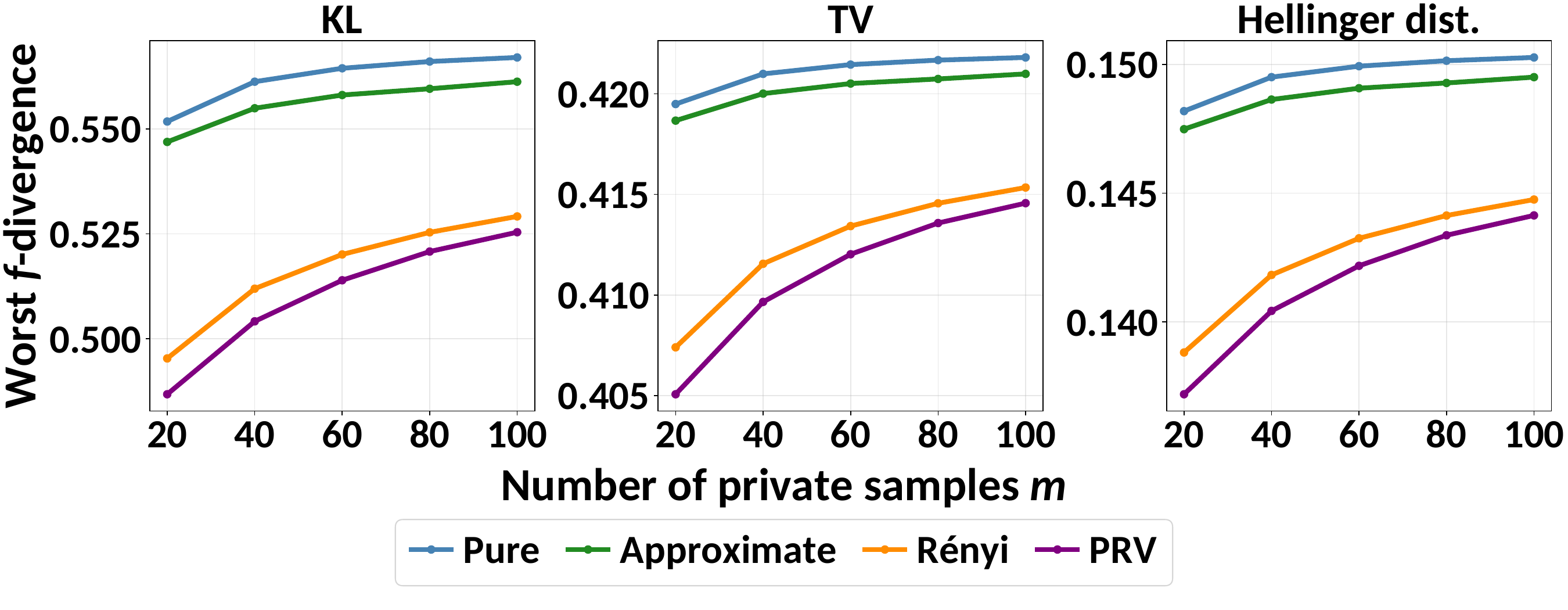}
    \caption{$f$-divergence risks under $(5.0,10^{-4})$-LDP for $70$-ary distributions.}
    \label{fig:fdiv_eps5_k70}
\end{figure}

\begin{figure}[htp]
    \centering
    \includegraphics[width=0.65\textwidth]{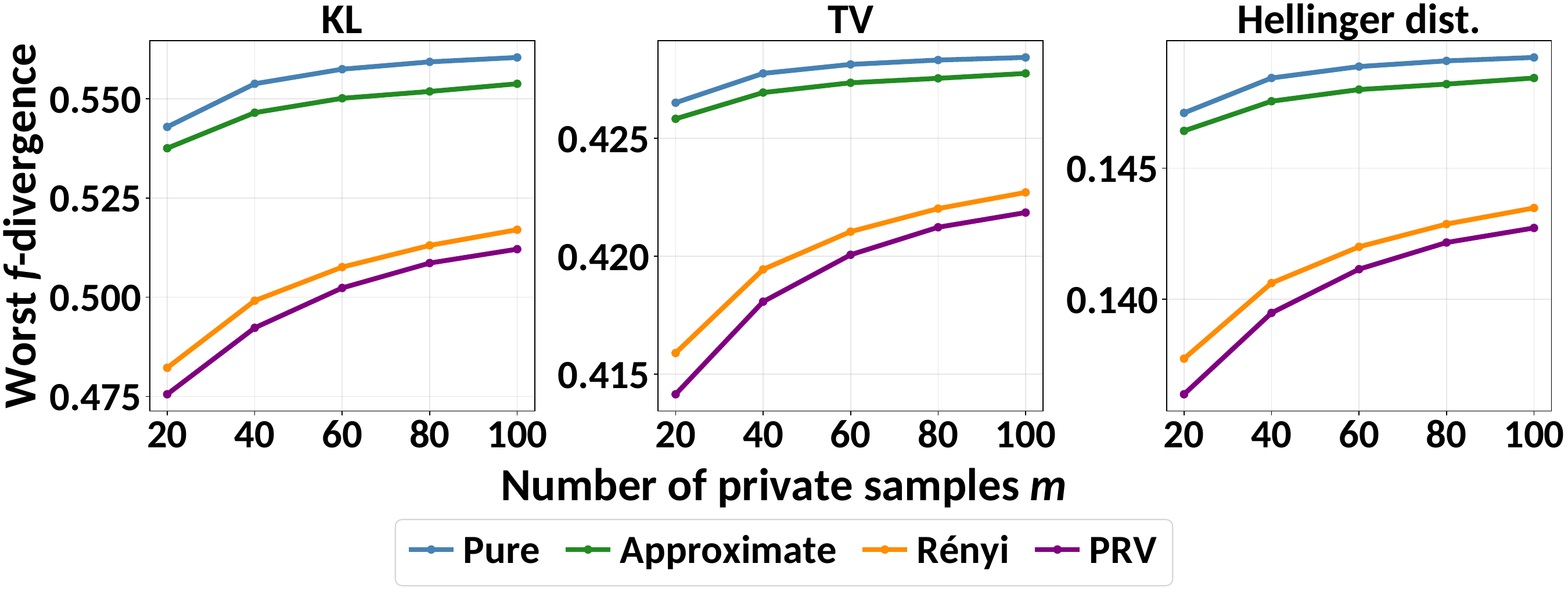}
    \caption{$f$-divergence risks under $(5.0,10^{-4})$-LDP for $80$-ary distributions.}
    \label{fig:fdiv_eps5_k80}
\end{figure}

\begin{figure}[htp]
    \centering
    \includegraphics[width=0.65\textwidth]{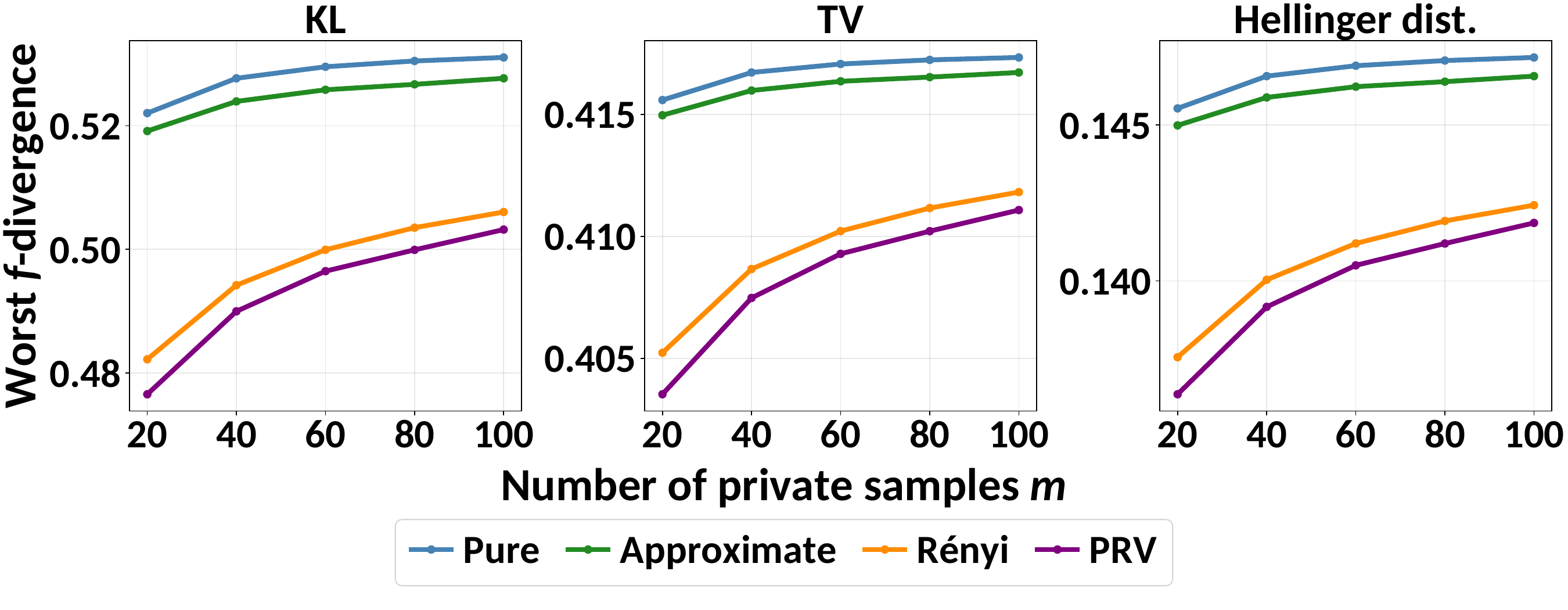}
    \caption{$f$-divergence risks under $(5.0,10^{-4})$-LDP for $90$-ary distributions.}
    \label{fig:fdiv_eps5_k90}
\end{figure}

\begin{figure}[htp]
    \centering
    \includegraphics[width=0.65\textwidth]{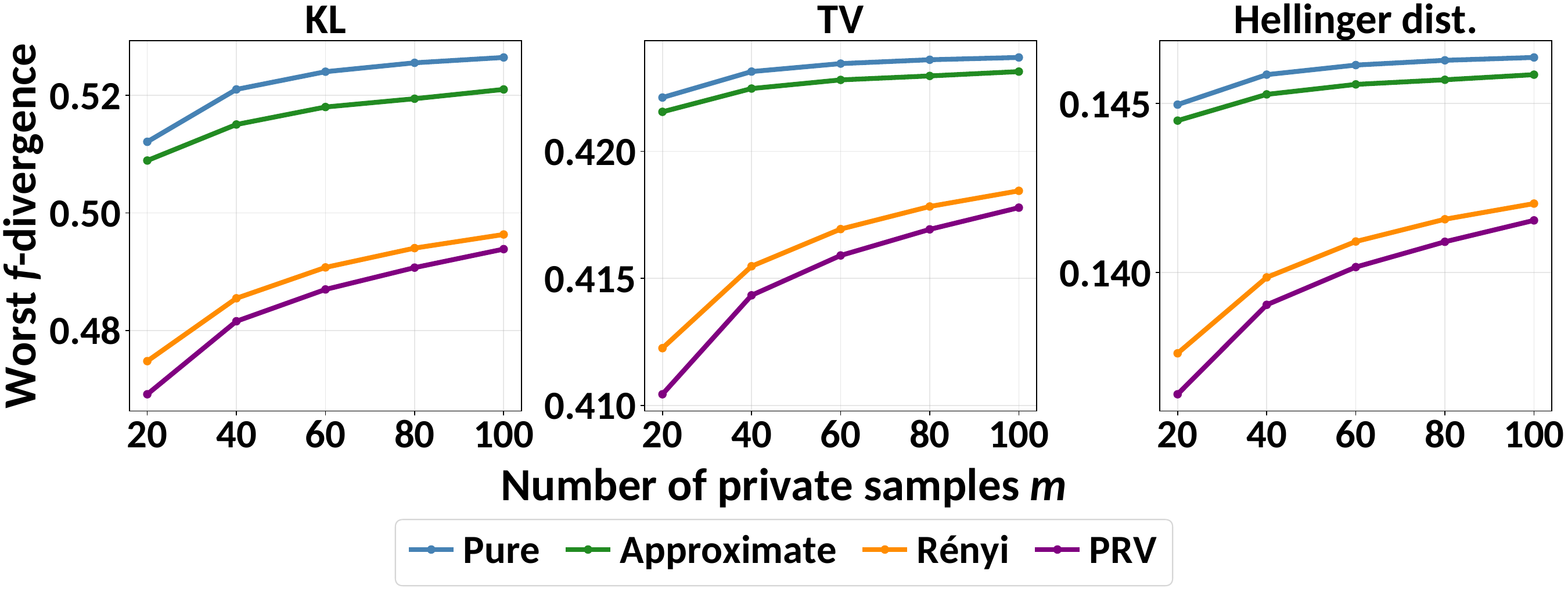}
    \caption{$f$-divergence risks under $(5.0,10^{-4})$-LDP for $100$-ary distributions.}
    \label{fig:fdiv_eps5_k100}
\end{figure}

\begin{figure}[htp]
\centering\includegraphics[width=0.65\textwidth]{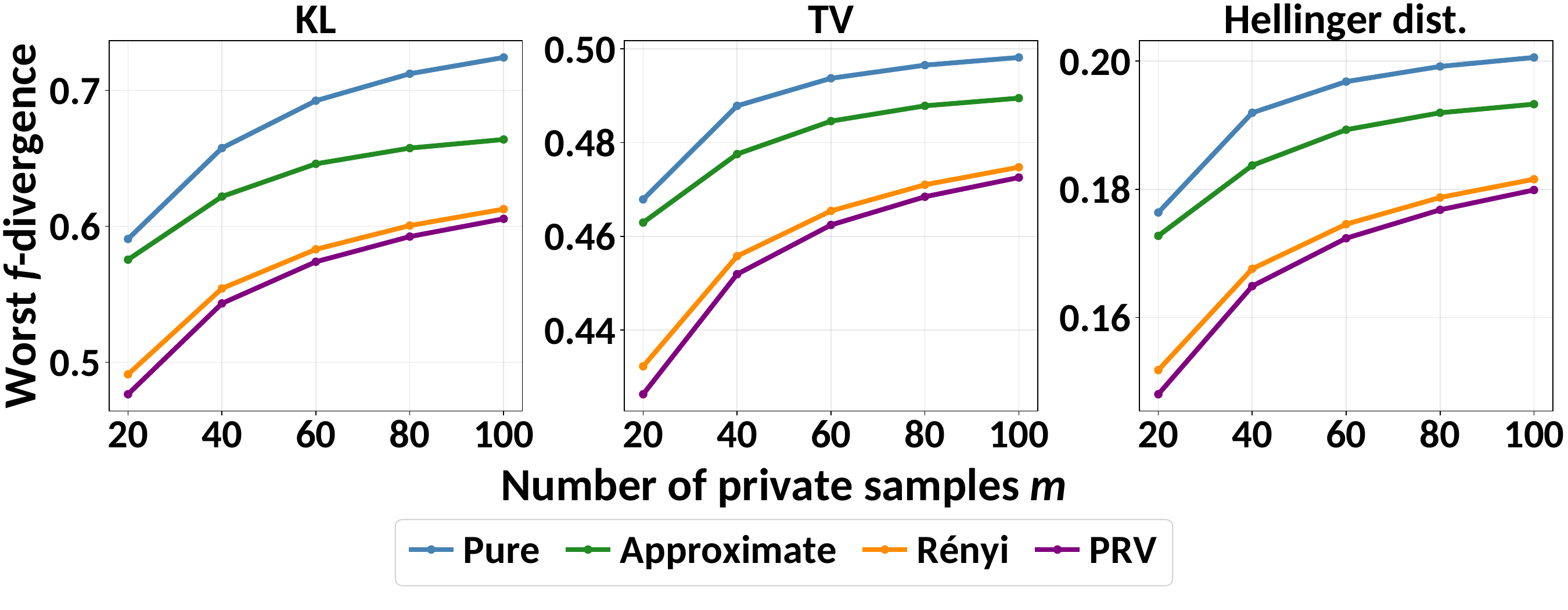}
\caption{$f$-divergence risks under $(10,10^{-4})$-LDP for 10-ary distributions.}
\label{fig:f_div_array}
\end{figure}

\begin{figure}[htp]
    \centering
    \includegraphics[width=0.65\textwidth]{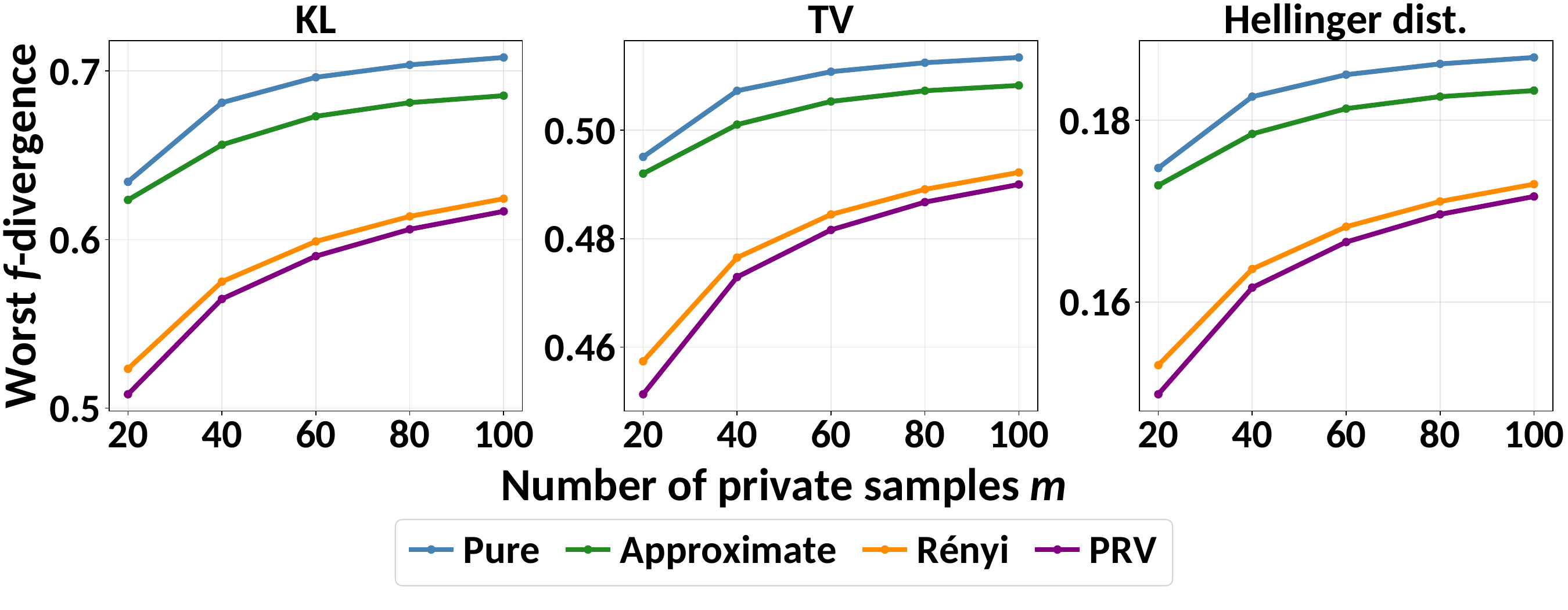}
    \caption{$f$-divergence risks under $(10.0,10^{-4})$-LDP for $20$-ary distributions.}
    \label{fig:fdiv_eps10_k20}
\end{figure}

\begin{figure}[htp]
    \centering
    \includegraphics[width=0.65\textwidth]{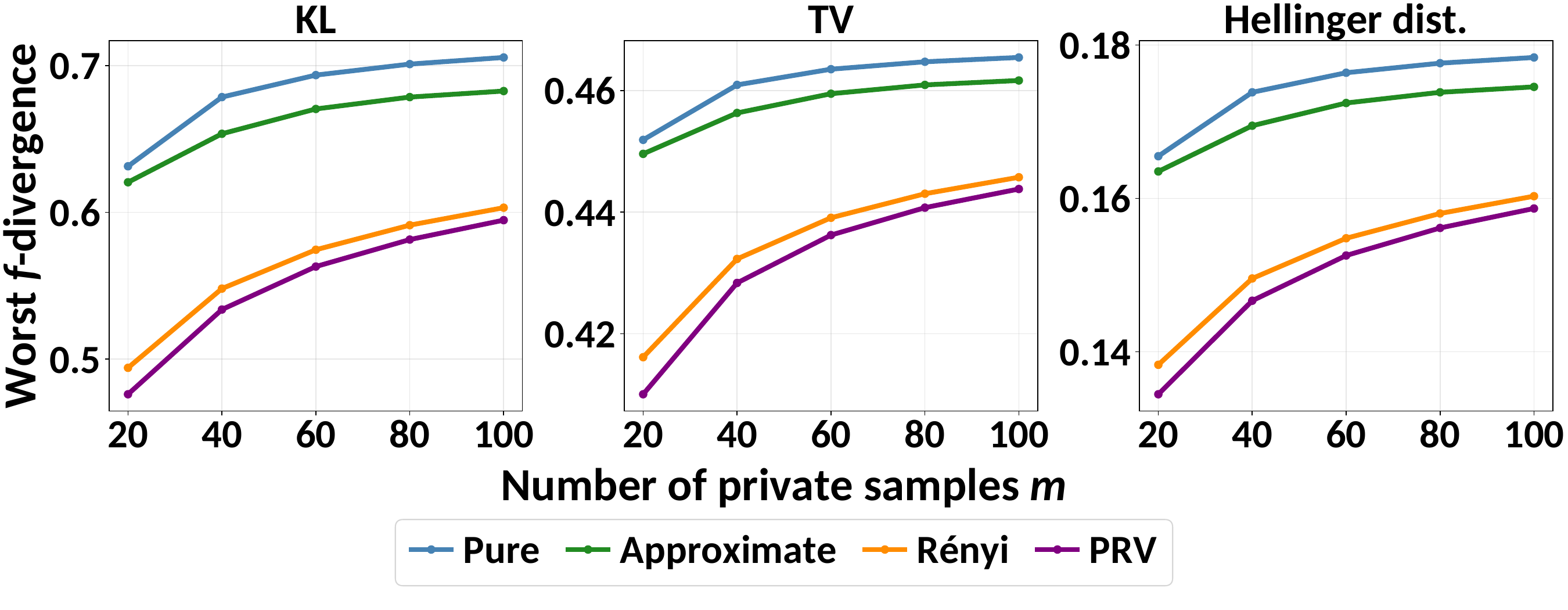}
    \caption{$f$-divergence risks under $(10.0,10^{-4})$-LDP for $30$-ary distributions.}
    \label{fig:fdiv_eps10_k30}
\end{figure}

\begin{figure}[htp]
    \centering
    \includegraphics[width=0.65\textwidth]{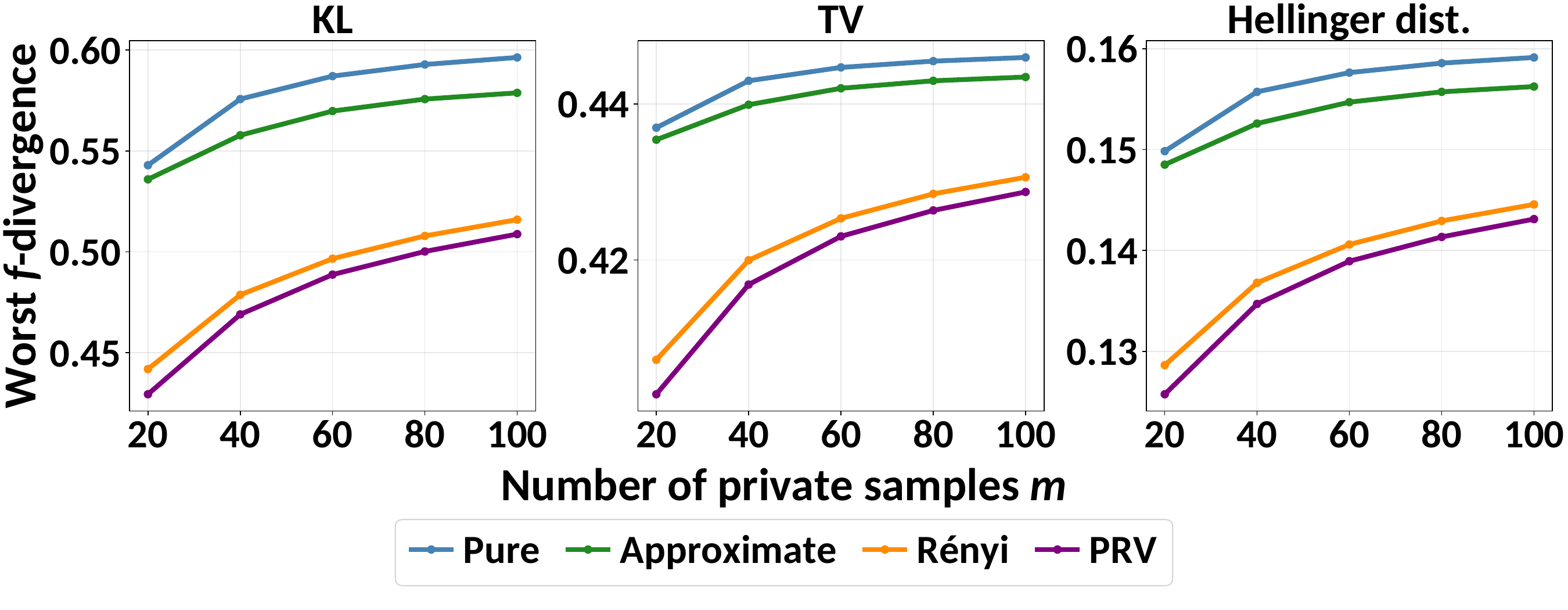}
    \caption{$f$-divergence risks under $(10.0,10^{-4})$-LDP for $40$-ary distributions.}
    \label{fig:fdiv_eps10_k40}
\end{figure}

\begin{figure}[htp]
    \centering
    \includegraphics[width=0.65\textwidth]{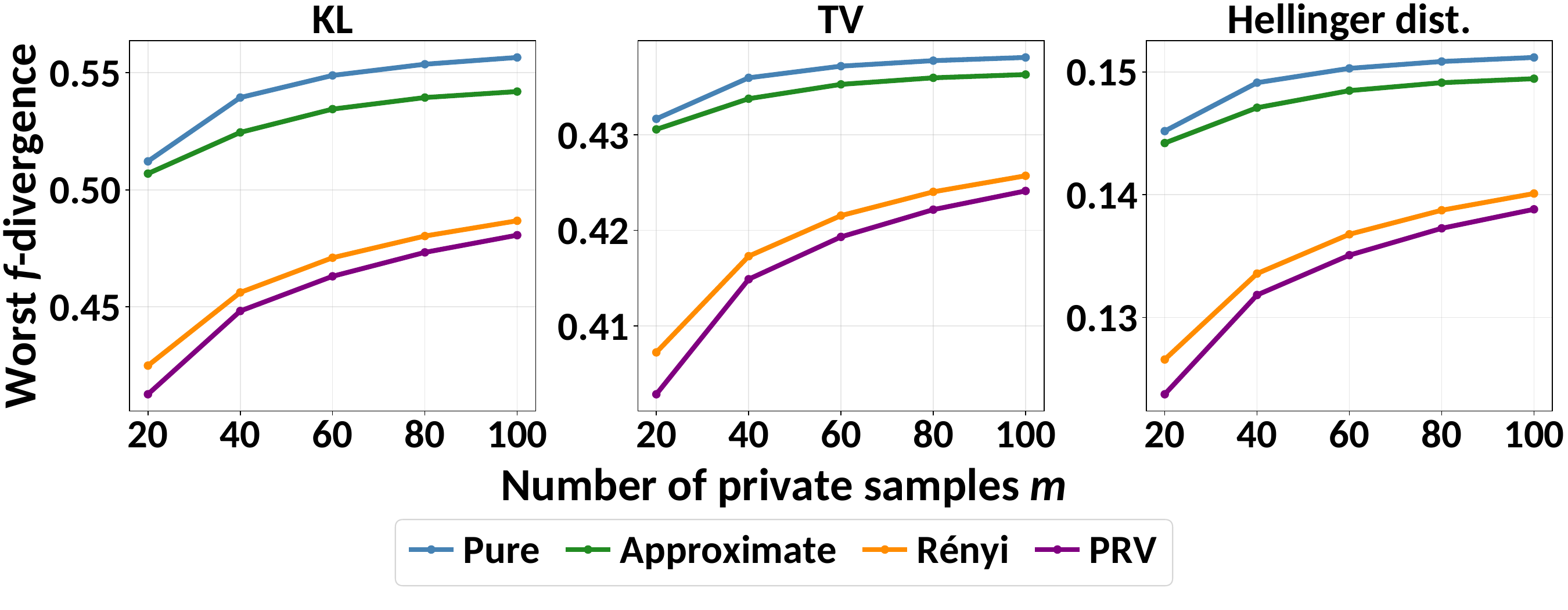}
    \caption{$f$-divergence risks under $(10.0,10^{-4})$-LDP for $50$-ary distributions.}
    \label{fig:fdiv_eps10_k50}
\end{figure}

\begin{figure}[htp]
    \centering
    \includegraphics[width=0.65\textwidth]{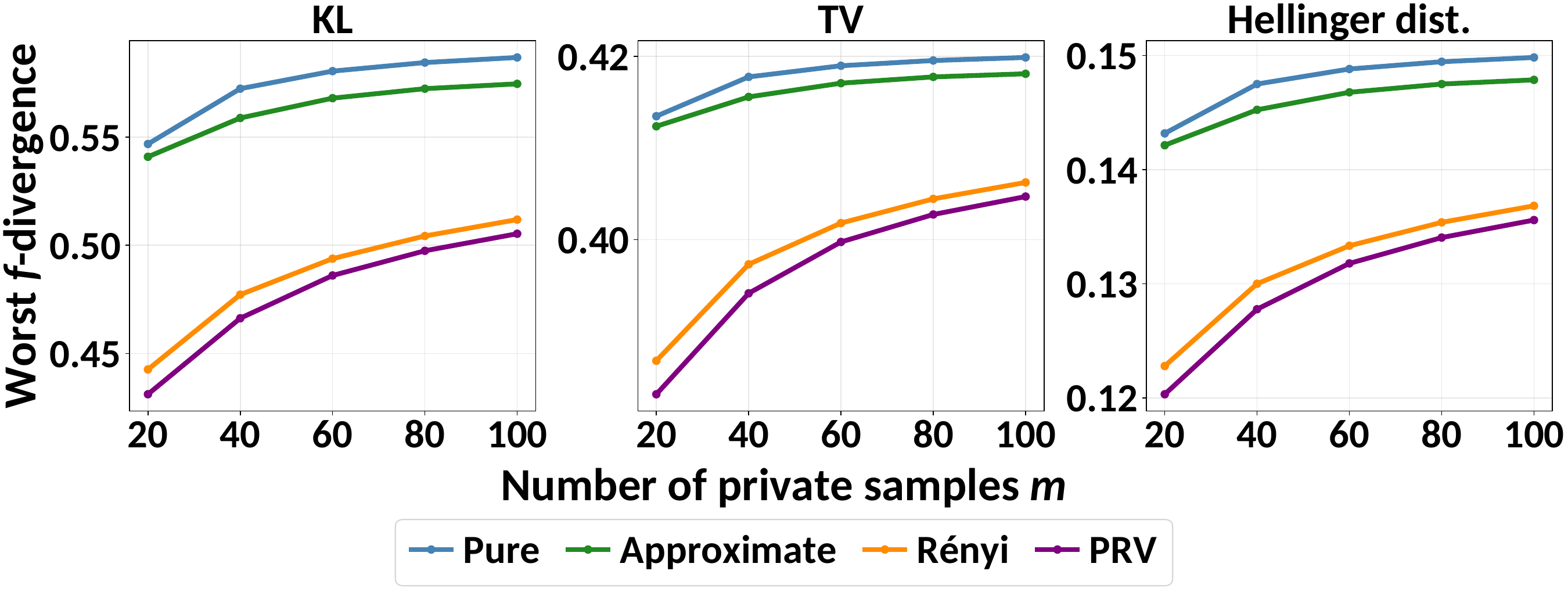}
    \caption{$f$-divergence risks under $(10.0,10^{-4})$-LDP for $60$-ary distributions.}
    \label{fig:fdiv_eps10_k60}
\end{figure}

\begin{figure}[htp]
    \centering
    \includegraphics[width=0.65\textwidth]{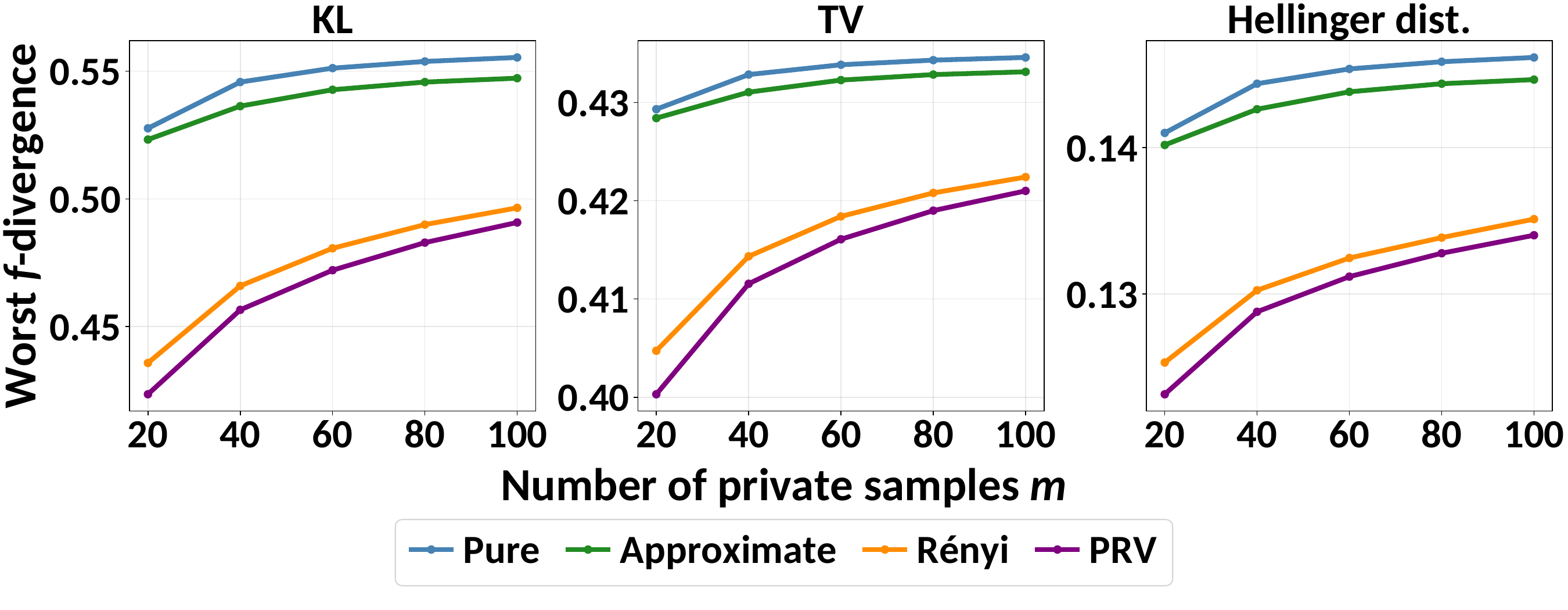}
    \caption{$f$-divergence risks under $(10.0,10^{-4})$-LDP for $70$-ary distributions.}
    \label{fig:fdiv_eps10_k70}
\end{figure}

\begin{figure}[htp]
    \centering
    \includegraphics[width=0.65\textwidth]{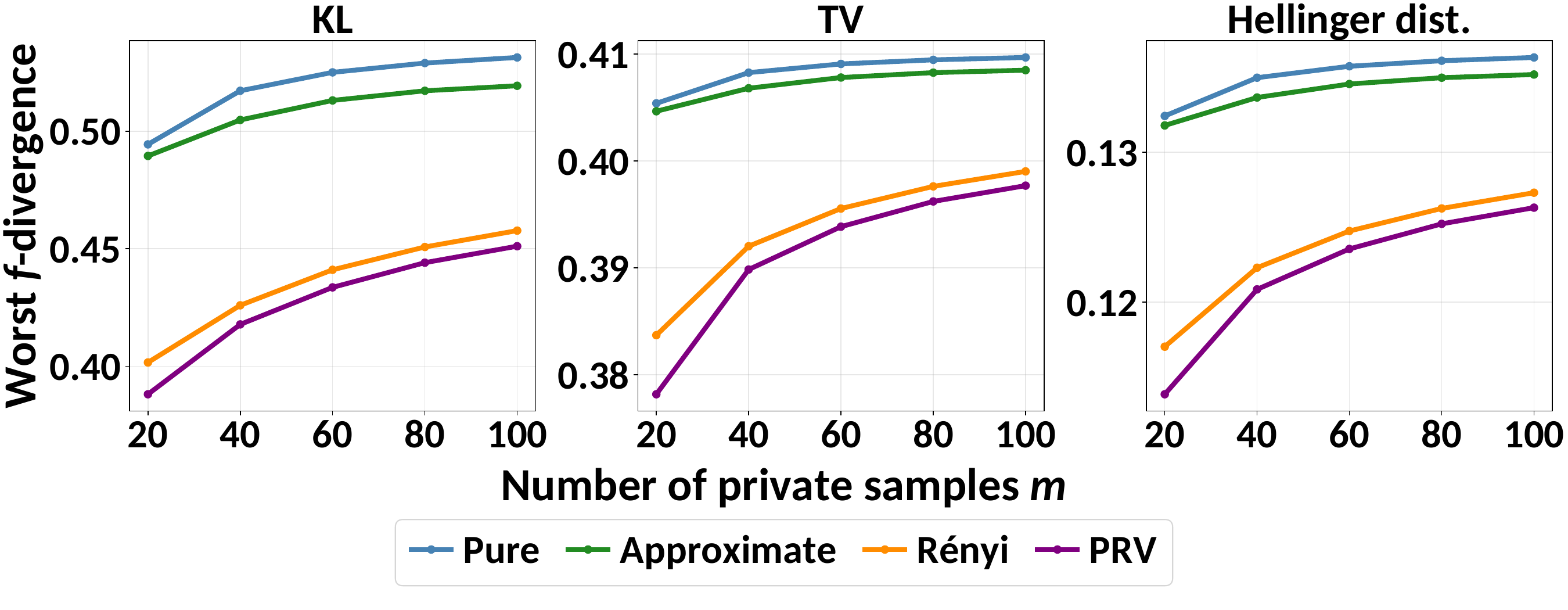}
    \caption{$f$-divergence risks under $(10.0,10^{-4})$-LDP for $80$-ary distributions.}
    \label{fig:fdiv_eps10_k80}
\end{figure}

\begin{figure}[htp]
    \centering
    \includegraphics[width=0.65\textwidth]{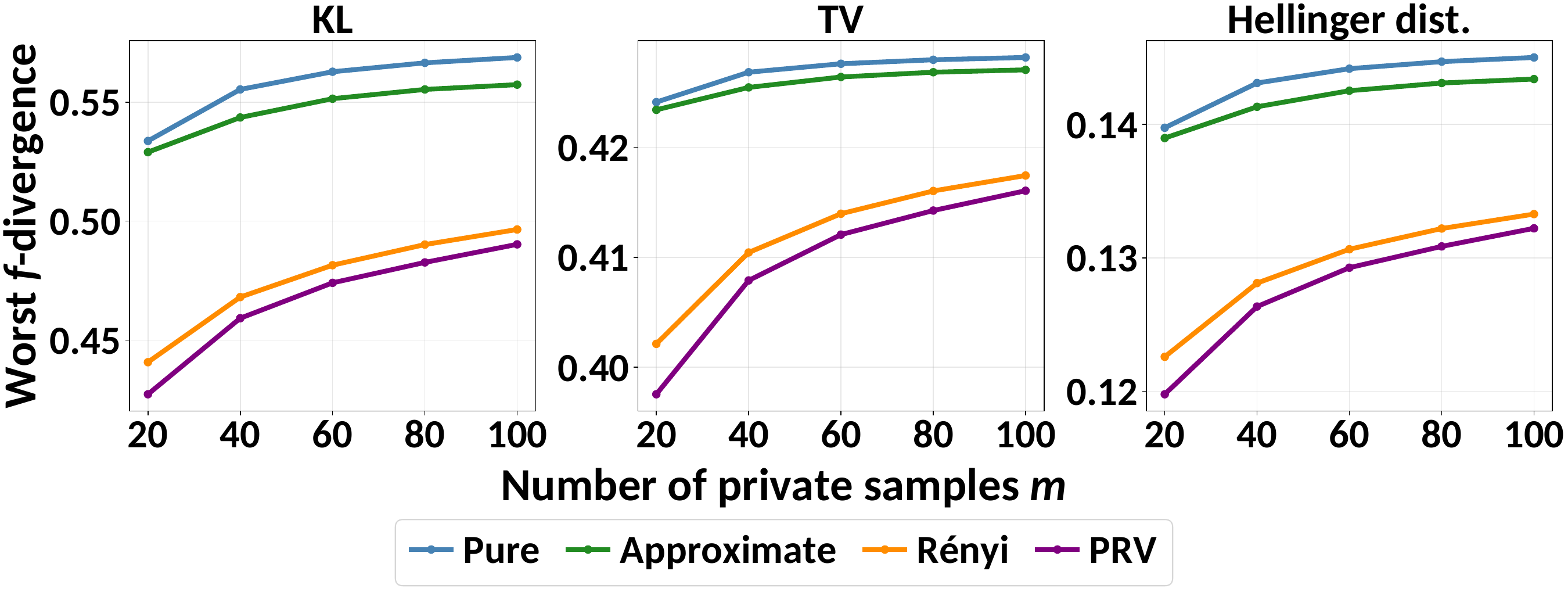}
    \caption{$f$-divergence risks under $(10.0,10^{-4})$-LDP for $90$-ary distributions.}
    \label{fig:fdiv_eps10_k90}
\end{figure}

\begin{figure}[H]
    \centering
    \includegraphics[width=0.65\textwidth]{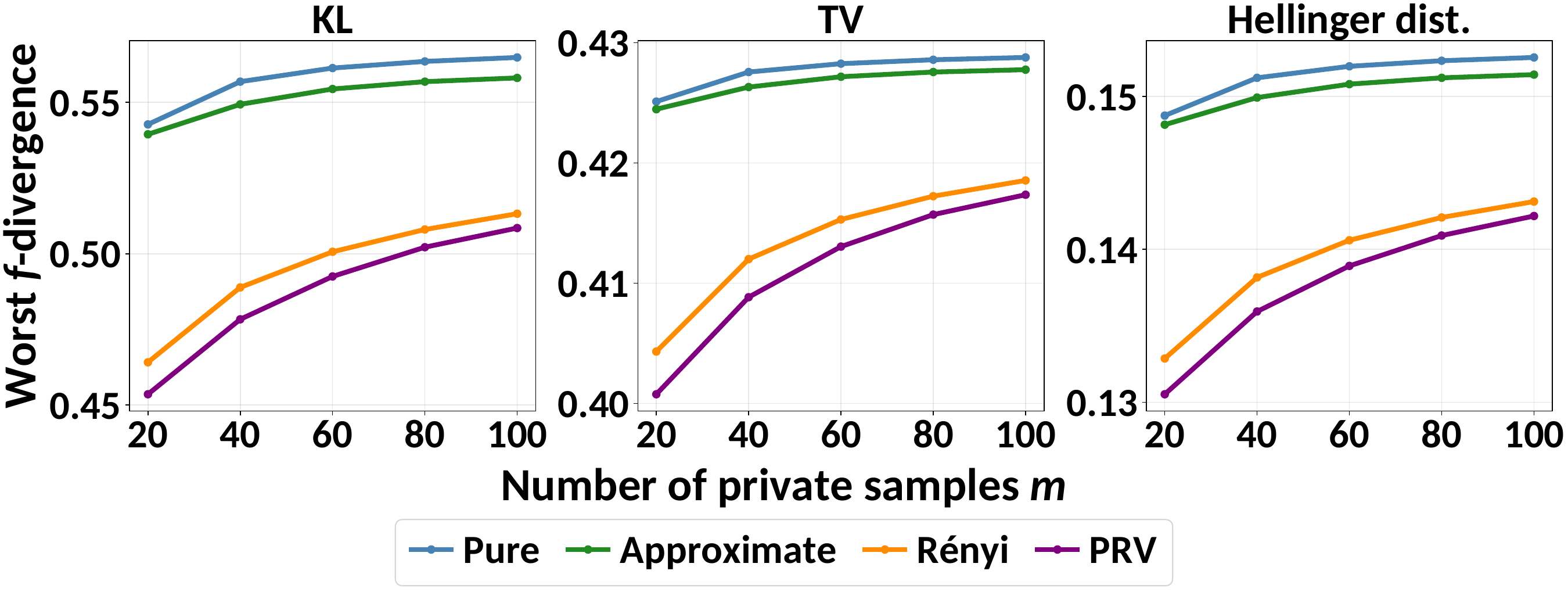}
    \caption{$f$-divergence risks under $(10.0,10^{-4})$-LDP for $100$-ary distributions.}
    \label{fig:fdiv_eps10_k100}
\end{figure}

Figures~\ref{fig:fdiv_eps1_k10}--\ref{fig:fdiv_eps1_k100} correspond to $(\epsilon,\delta)$-LDP with $\epsilon=1$ and $\delta=10^{-4}$, for varying domain sizes $d\in\{10,20,\dots,100\}$.
Similarly, Figures~\ref{fig:fdiv_eps2_k10}--\ref{fig:fdiv_eps2_k100}, \ref{fig:fdiv_eps5_k10}--\ref{fig:fdiv_eps5_k100}, and \ref{fig:f_div_array}--\ref{fig:fdiv_eps10_k100} correspond to $\epsilon\in\{2,5,10\}$, respectively (with $\delta=10^{-4}$). 

The same qualitative trend is observed throughout: \emph{PRV} and \emph{Rényi} consistently achieve the lowest risks, outperforming \emph{Approximate}, and all methods improve over \emph{Pure}. 

\paragraph{Discussion of results.}
Across Figures~\ref{fig:fdiv_eps1_k10}--\ref{fig:fdiv_eps10_k100}, the proposed multi-samplers consistently improve upon the Pure baseline over the considered domain sizes and privacy levels. In particular, the R\'enyi and PRV mechanisms generally attain the lowest empirical worst-case $f$-divergence risks, while the Approximate mechanism also improves over Pure in nearly all reported settings. The advantage persists across KL divergence, total variation distance, and squared Hellinger distance, indicating that the improvement is not tied to a particular choice of discrepancy measure. Overall, these results complement the continuous experiments in the main text and demonstrate that the utility gains of tighter approximate-LDP composition also extend to finite-alphabet distributions.

\clearpage
\subsection{$f$-Divergence Risks Comparison under Different Distributions and $\epsilon$ in Continuous Setting.}\label{app:f-div-continuous}
\begin{figure}[htp]
    \centering
    \includegraphics[width=0.65\textwidth]{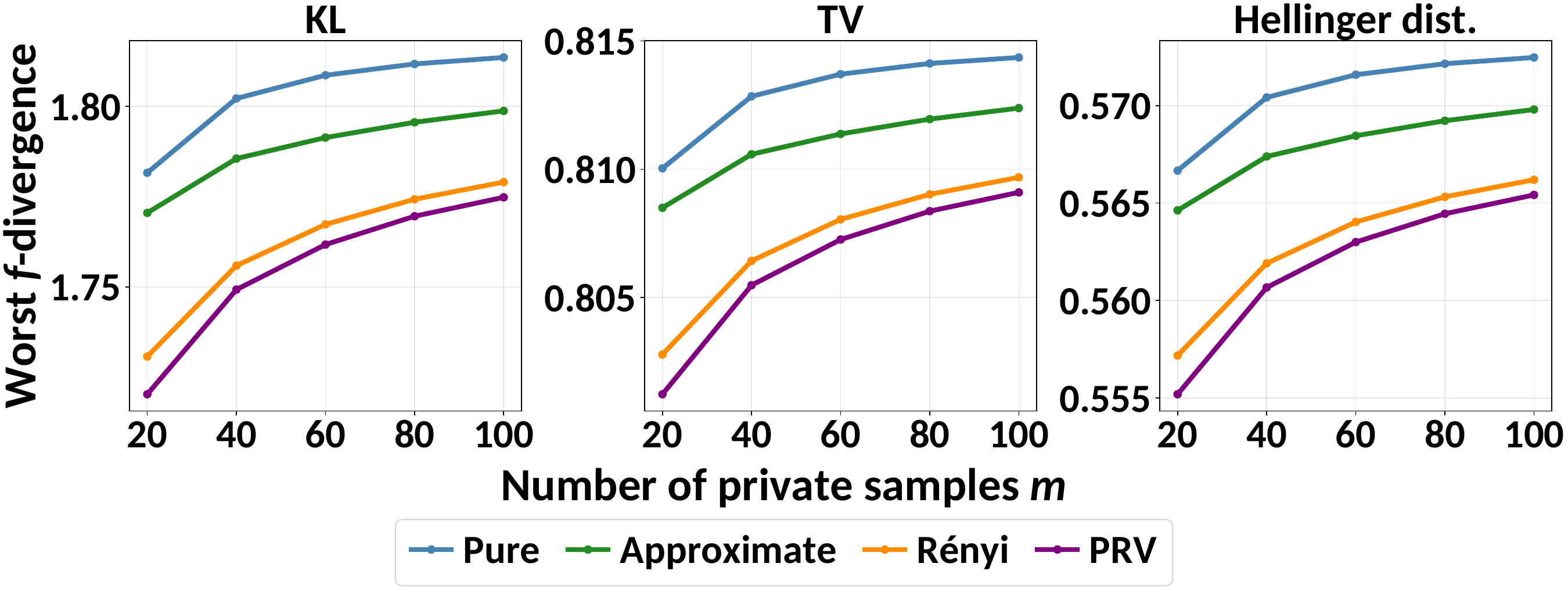}
    \caption{$f$-divergence risks for 1D Gaussian mixture synthetic histograms (continuous). $\varepsilon=1.0$, $\sigma^2 =0.01$.}
    \label{fig:fdiv_cont_eps1_var001}
\end{figure}

\begin{figure}[htp]
    \centering
    \includegraphics[width=0.65\textwidth]{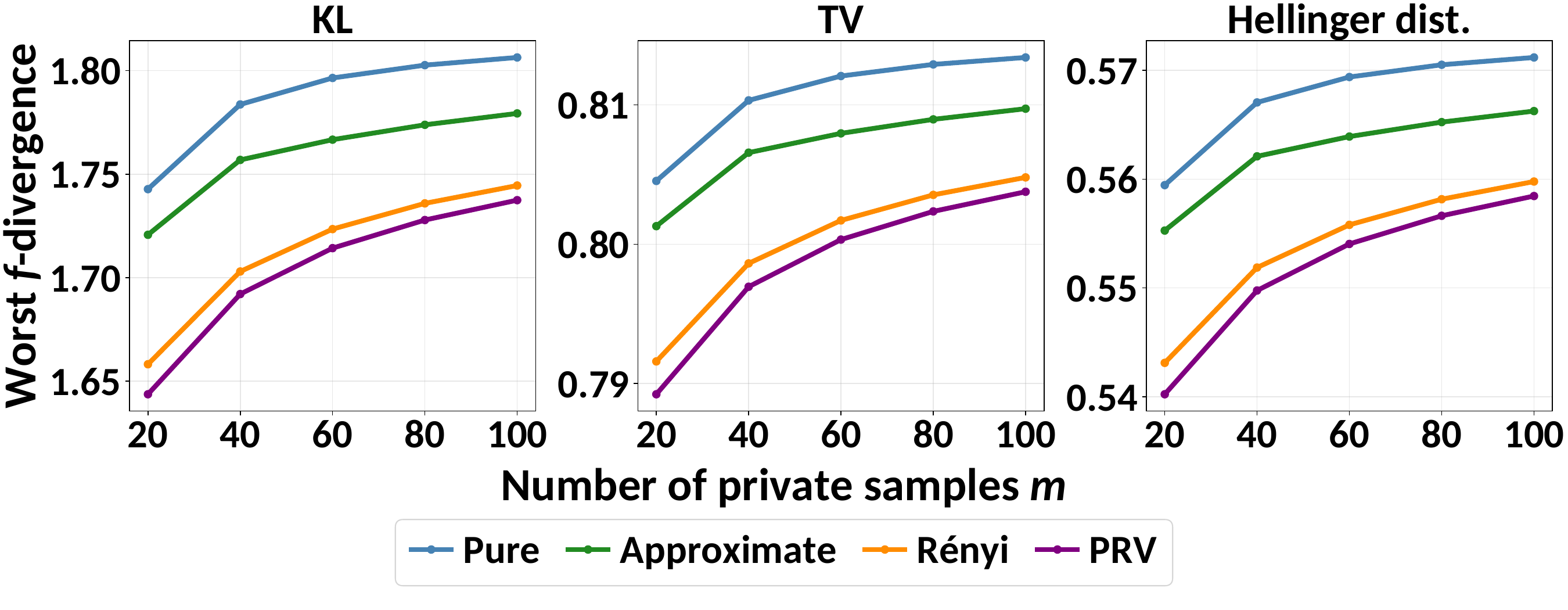}
    \caption{$f$-divergence risks for 1D Gaussian mixture synthetic histograms (continuous). $\varepsilon=2.0$, $\sigma^2 =0.01$.}
    \label{fig:fdiv_cont_eps2_var001}
\end{figure}

\begin{figure}[htp]
    \centering
    \includegraphics[width=0.65\textwidth]{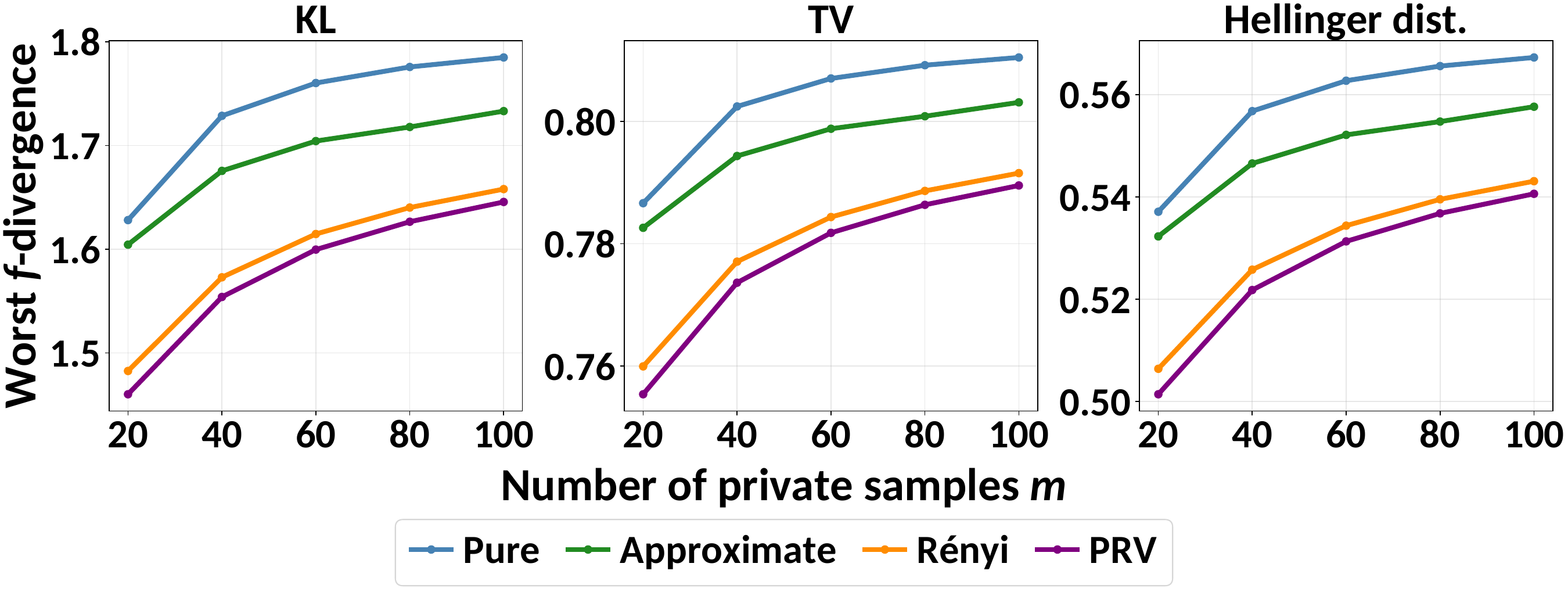}
    \caption{$f$-divergence risks for 1D Gaussian mixture synthetic histograms (continuous). $\varepsilon=5.0$, $\sigma^2 =0.01$.}
    \label{fig:fdiv_cont_eps5_var001}
\end{figure}

\begin{figure}[htp]
    \centering
    \includegraphics[width=0.65\textwidth]{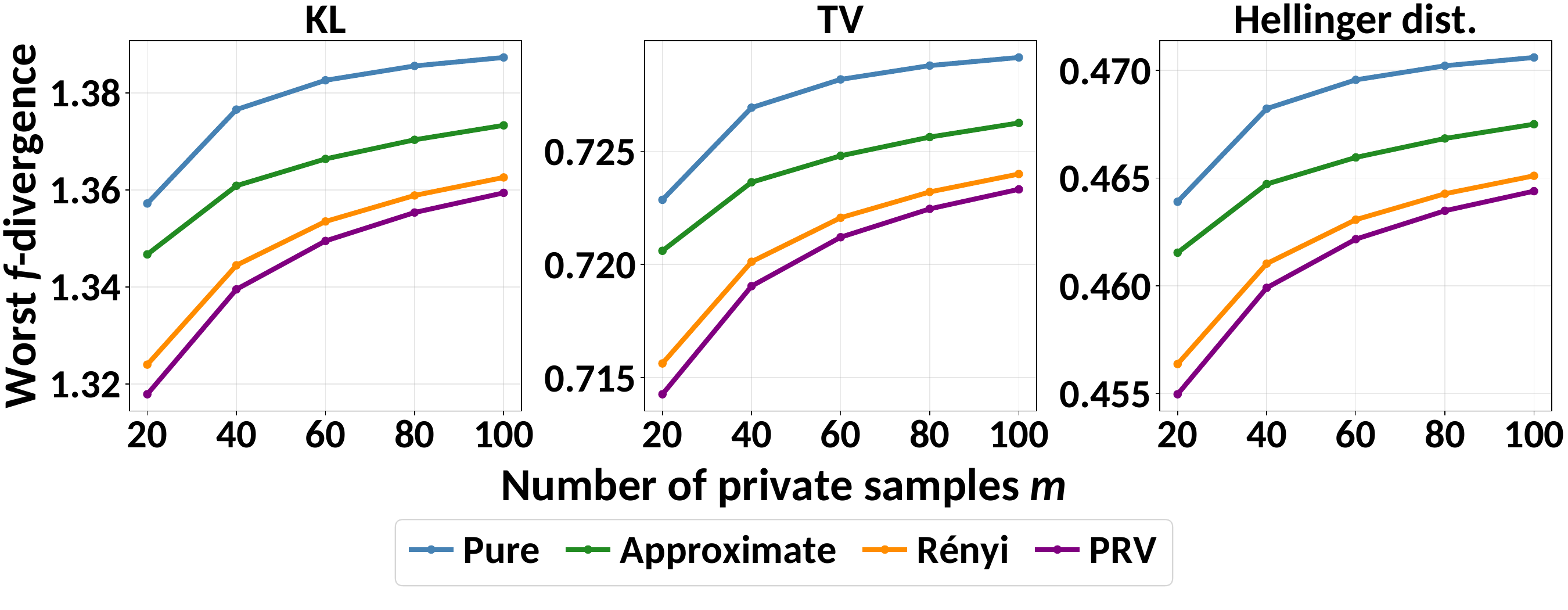}
    \caption{$f$-divergence risks for 1D Gaussian mixture synthetic histograms (continuous). $\varepsilon=1.0$, $\sigma^2 =0.03$.}
    \label{fig:fdiv_cont_eps1_var003}
\end{figure}

\begin{figure}[htp]
    \centering
    \includegraphics[width=0.65\textwidth]{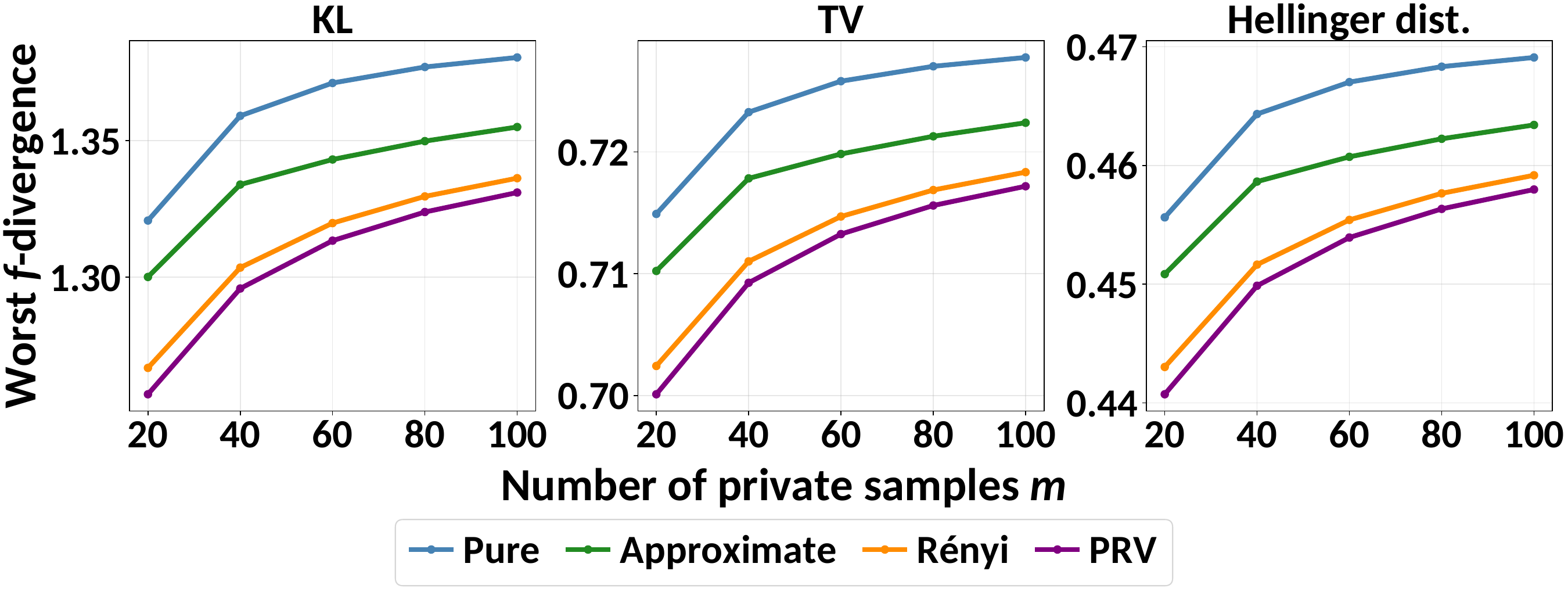}
    \caption{$f$-divergence risks for 1D Gaussian mixture synthetic histograms (continuous). $\varepsilon=2.0$, $\sigma^2 =0.03$.}
    \label{fig:fdiv_cont_eps2_var003}
\end{figure}

\begin{figure}[htp]
    \centering
    \includegraphics[width=0.65\textwidth]{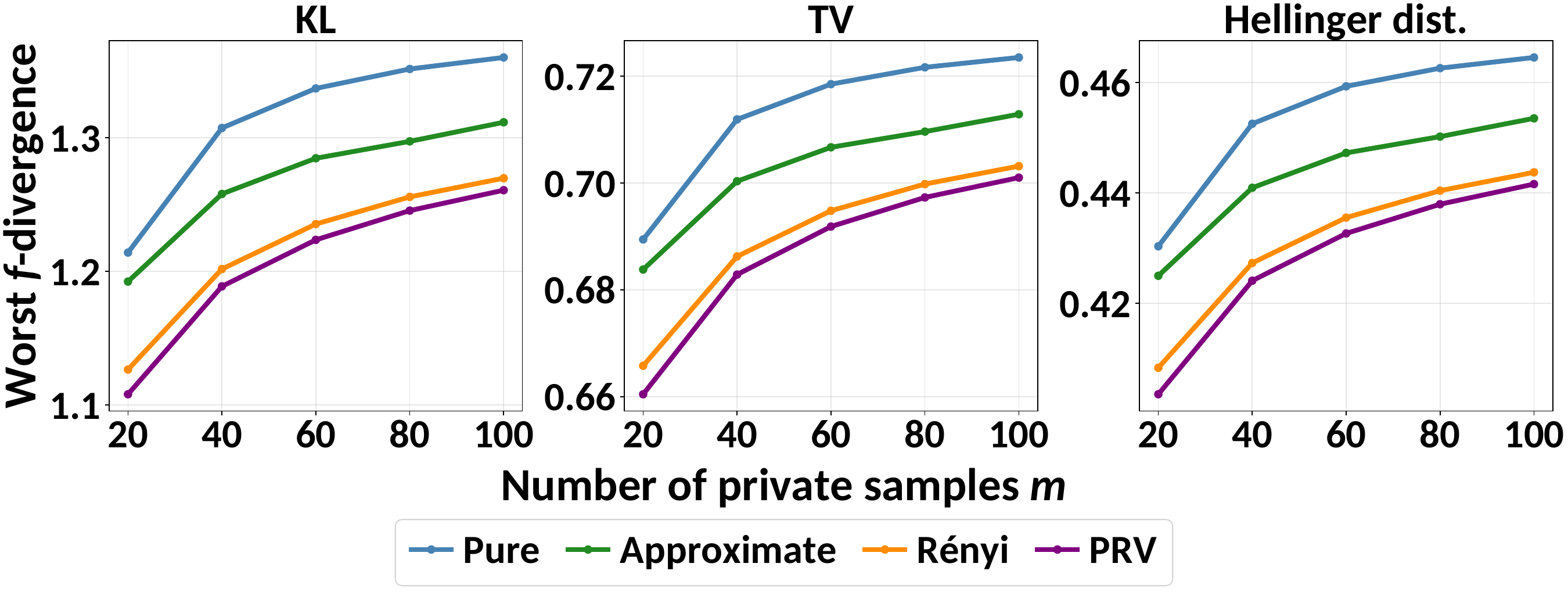}
    \caption{$f$-divergence risks for 1D Gaussian mixture synthetic histograms (continuous). $\varepsilon=5.0$, $\sigma^2 =0.03$.}
    \label{fig:fdiv_cont_eps5_var003}
\end{figure}

\begin{figure}[htpb]
    \centering
    \includegraphics[width=0.65\textwidth]{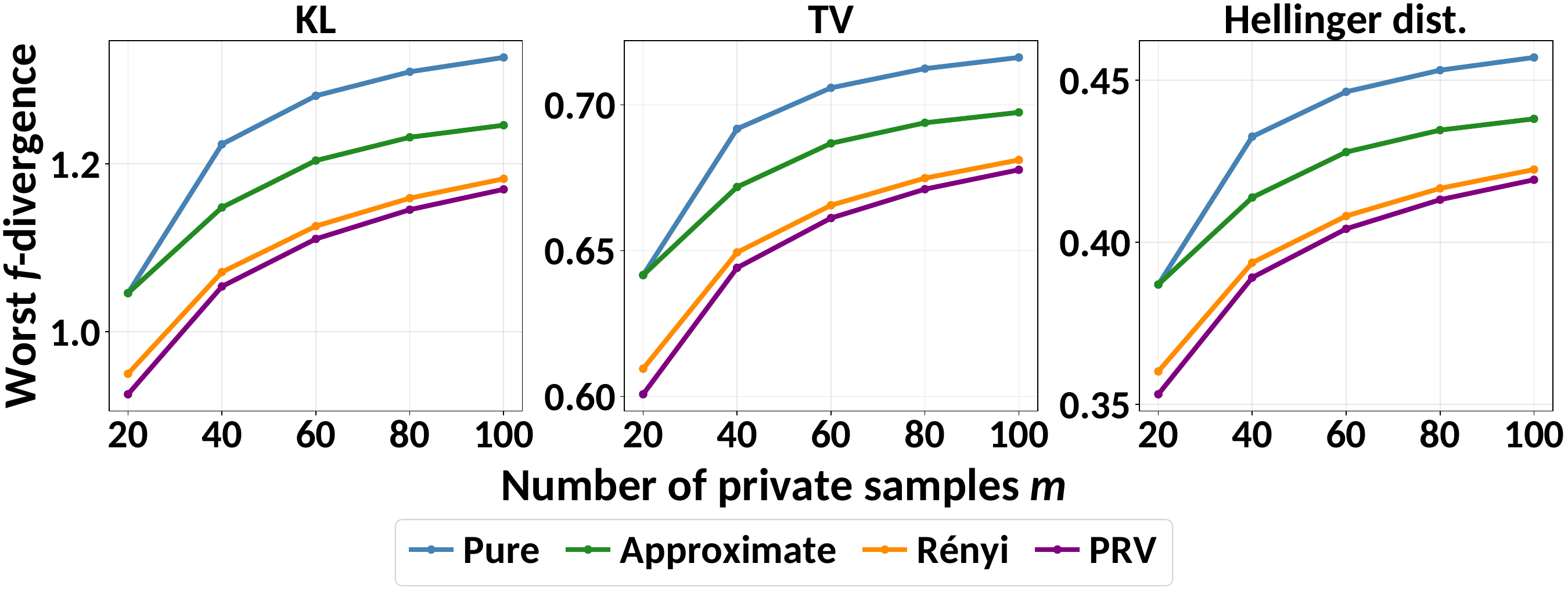}
    \caption{$f$-divergence risks for 1D Gaussian mixture synthetic histograms (continuous). $\varepsilon=10.0$, $\sigma^2 =0.03$.}
    \label{fig:fdiv_cont_eps10_var003}
\end{figure}

In this section, we measure the largest observed $f$-divergence risks over 100 randomly generated Gaussian-mixture input distributions, using the input-distribution generation procedure described in Appendix~\ref{app:synthetic-setup}, with $\sigma^2 \in \{0.01, 0.03\}$, under $(1,10^{-4})$-, $(2,10^{-4})$-, $(5,10^{-4})$-, and $(10,10^{-4})$-LDP. Figures~\ref{fig:fdiv_cont_eps1_var001}–\ref{fig:fdiv_cont_eps5_var001} correspond to $\sigma^2=0.01$, and Figures~\ref{fig:fdiv_cont_eps1_var003}–\ref{fig:fdiv_cont_eps10_var003} correspond to $\sigma^2=0.03$. Note that the corresponding figure for $\sigma^2=0.01$ and $\varepsilon=10$ appears in the main body (Figure~\ref{fig:f_div_gauss}).


Consistent with the trends in Section~\ref{subsec:synth}, Algorithm~\ref{alg:rdp_multi} generally achieves the lowest $f$-divergence risk, followed closely by Algorithm~\ref{alg:opt_multi}, across divergence measures and sample sizes, for a broad range of privacy parameters, number of samples, and input variances.  Moreover, Algorithm \ref{alg:approx_multi} also outperforms Algorithm \ref{alg:pure_multi}, validating our theoretical results.

\section{Additional Experiments on Top-$k$ Selection: Real-World Datasets}\label{app:top-k}

\begin{figure}[htpb]
    \centering  \includegraphics[width=0.65\textwidth]{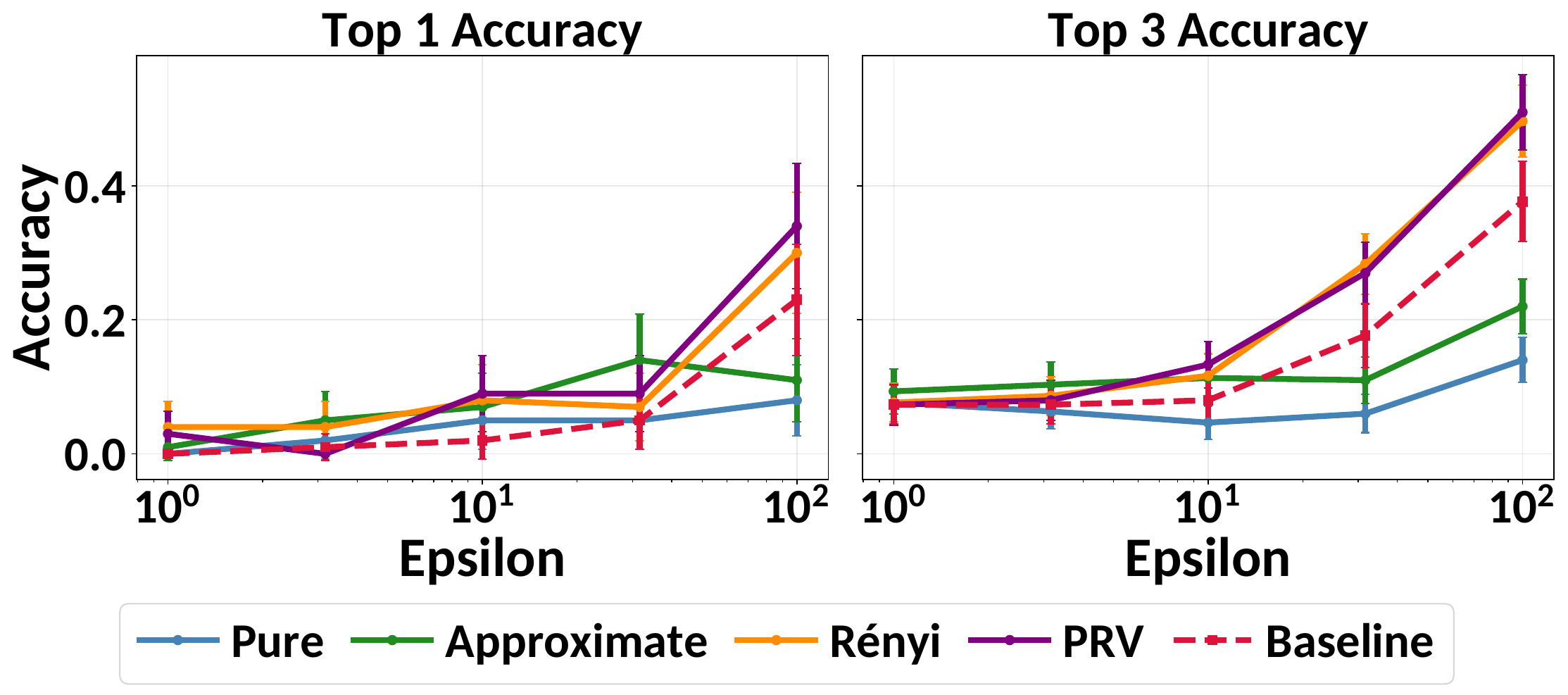}
    \caption{Top-$k$ selection on \textsc{Foursquare} with $k=1$ (left), $k=3$ (right), $\delta=10^{-5}$, and $m=200$.}
    \label{fig:top-k-foursquare}  
\end{figure}

\begin{figure}[htpb]
    \centering \includegraphics[width=0.65\textwidth]{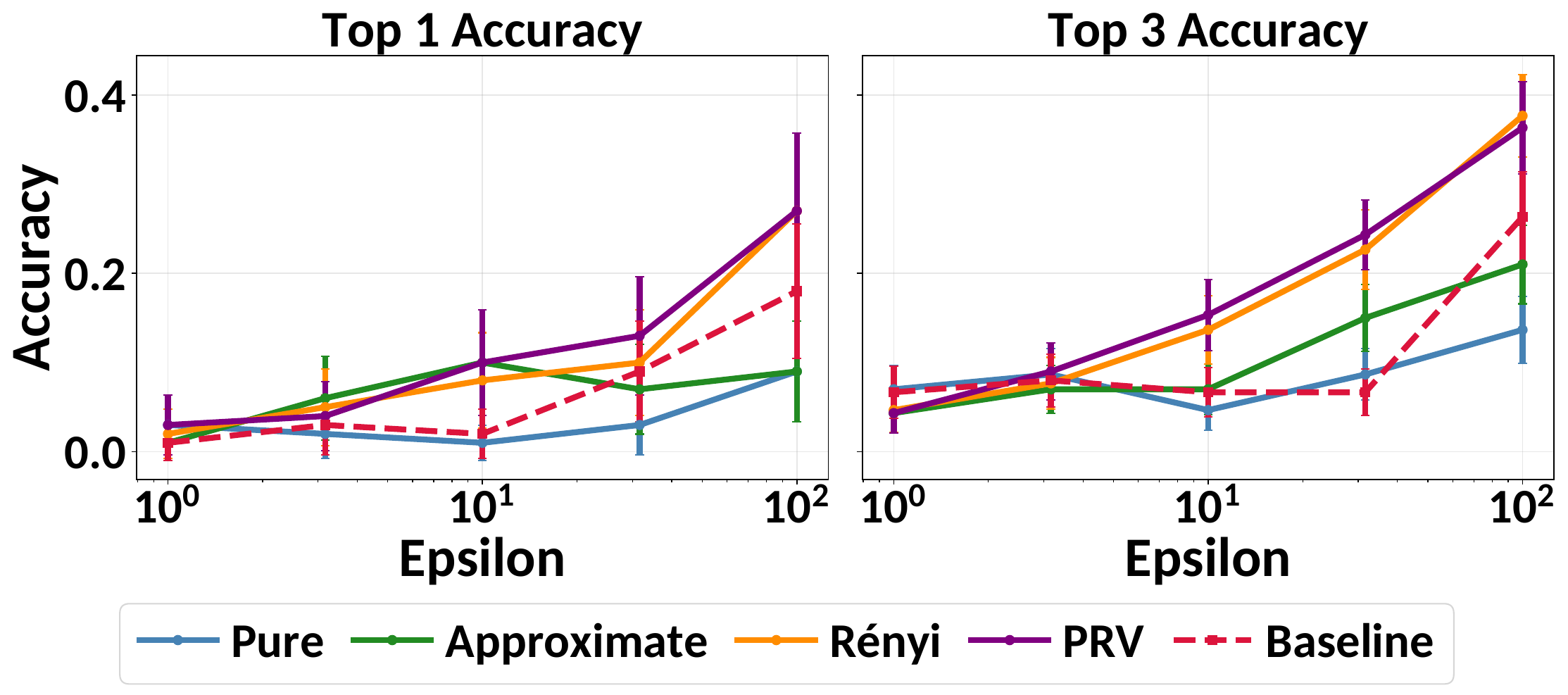}
    \caption{Top-$k$ selection on \textsc{Gowalla} with $k=1$ (left), $k=3$ (right), $\delta=10^{-5}$, and $m=200$.}
    \label{fig:top-k-gowalla}  
\end{figure}

In this section, we provide additional top-$k$ selection experiments that complement the main-text results in Figures~\ref{fig:top-k-sentiment} and~\ref{fig:top-k-brightkite}. We report results on additional real-world datasets, including \textsc{Foursquare} and \textsc{Gowalla} (Figures~\ref{fig:top-k-foursquare} and~\ref{fig:top-k-gowalla}), where we use $m=200$ private samples and $\delta=10^{-5}$. We further study the robustness of the proposed sampling-based approach by varying the number of released samples $m$, the selection parameter $k$, and the privacy failure probability $\delta$, across multiple real-world datasets described in Appendix~\ref{app:realworld-setup}. Together, these experiments provide a more comprehensive view of the proposed method across privacy regimes, selection granularities, and sample sizes.

\begin{figure}[htpb]
    \centering
    \includegraphics[width=0.65\textwidth]{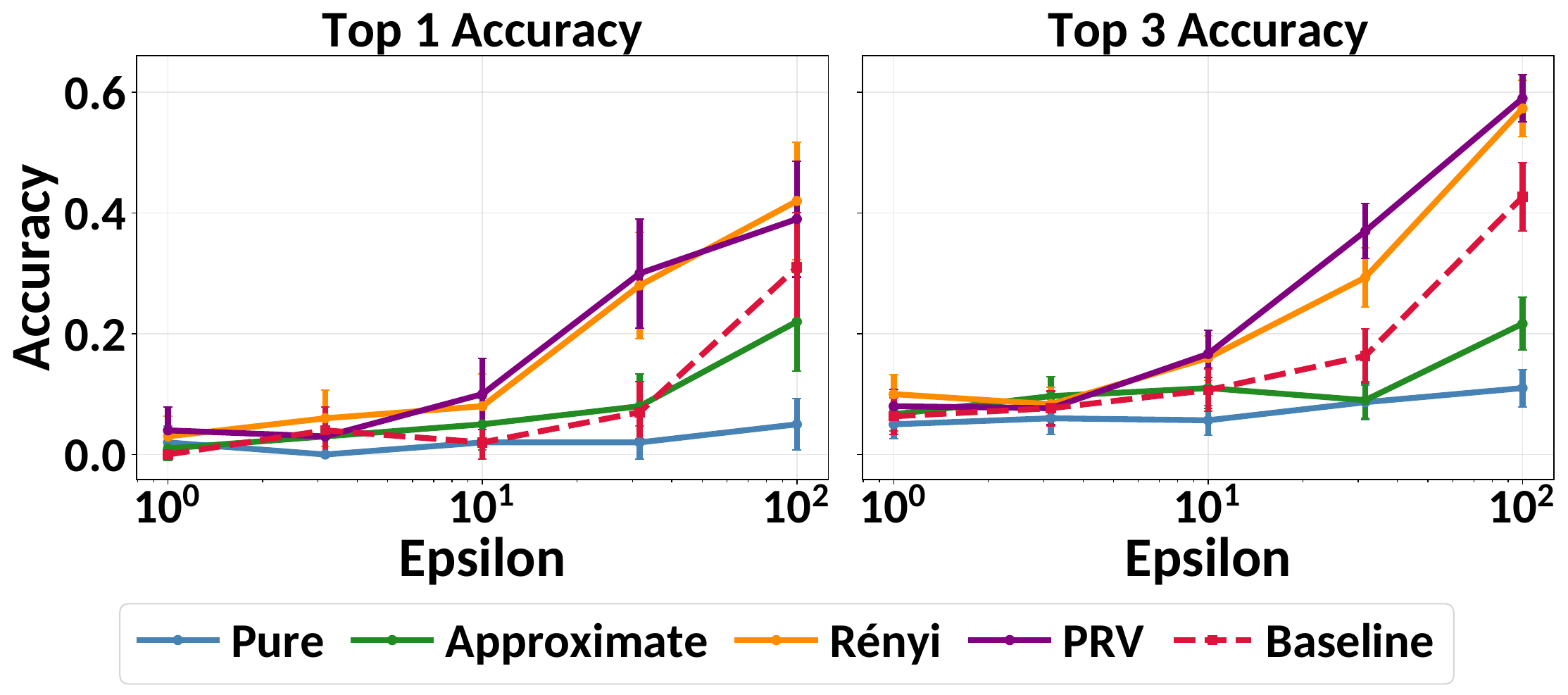}
    \caption{Top-$k$ selection on \textsc{Sentiment140} with $k=1$ (left), $k=3$ (right), $\delta = 10^{-4}$, and $m=200$ (support size $50$).}
    \label{fig:top-k-sentiment-appendixH1}
\end{figure}

\begin{figure}[htpb]
    \centering
    \includegraphics[width=0.65\textwidth]{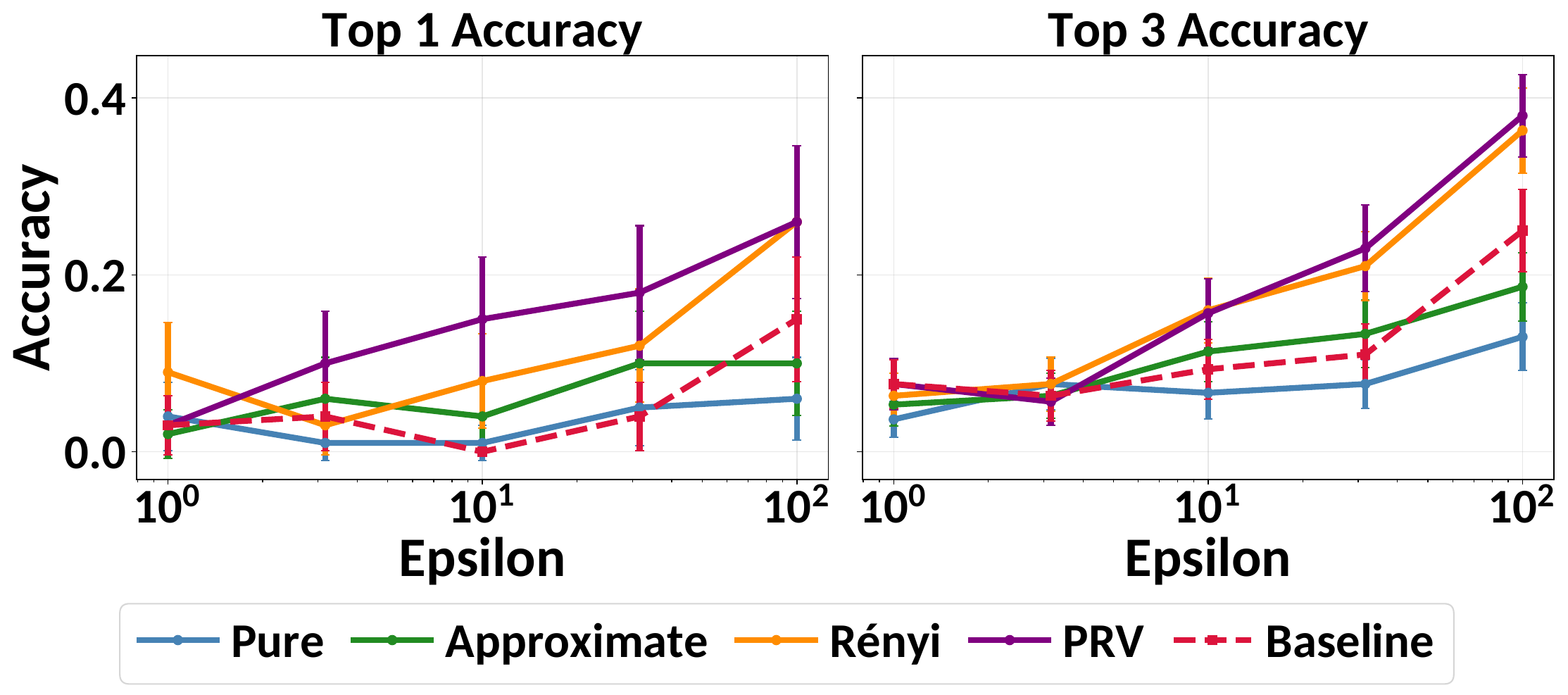}
    \caption{Top-$k$ selection on \textsc{Gowalla} with $k=1$ (left), $k=3$ (right), $\delta = 10^{-4}$, and $m=200$ (support size $50$).}
    \label{fig:top-k-gowalla-appendixH1}
\end{figure}

\begin{figure}[htpb]
    \centering
    \includegraphics[width=0.65\textwidth]{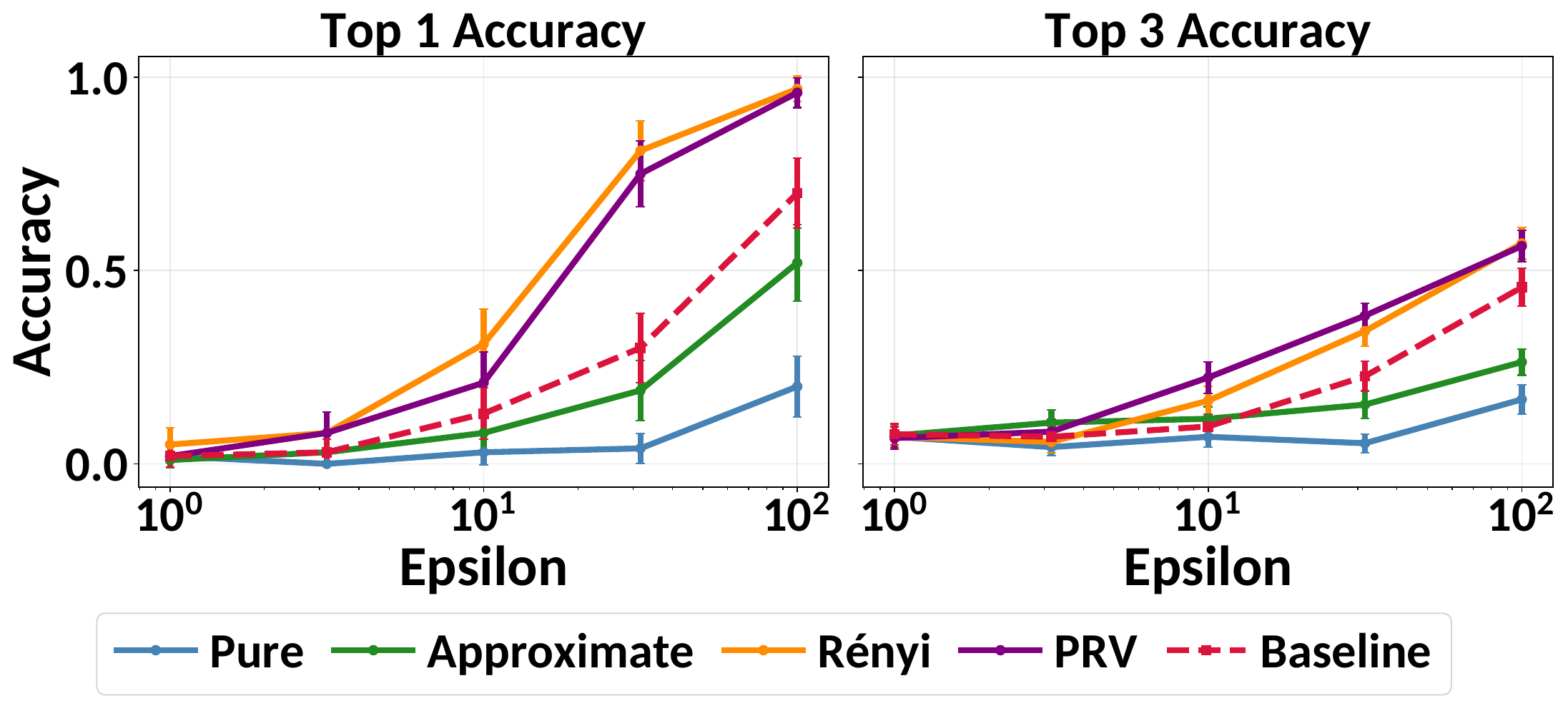}
    \caption{Top-$k$ selection on \textsc{Brightkite} with $k=1$ (left), $k=3$ (right), $\delta = 10^{-4}$, and $m=200$ (support size $50$).}
    \label{fig:top-k-brightkite-appendixH1}
\end{figure}

\begin{figure}[htpb]
    \centering
    \includegraphics[width=0.65\textwidth]{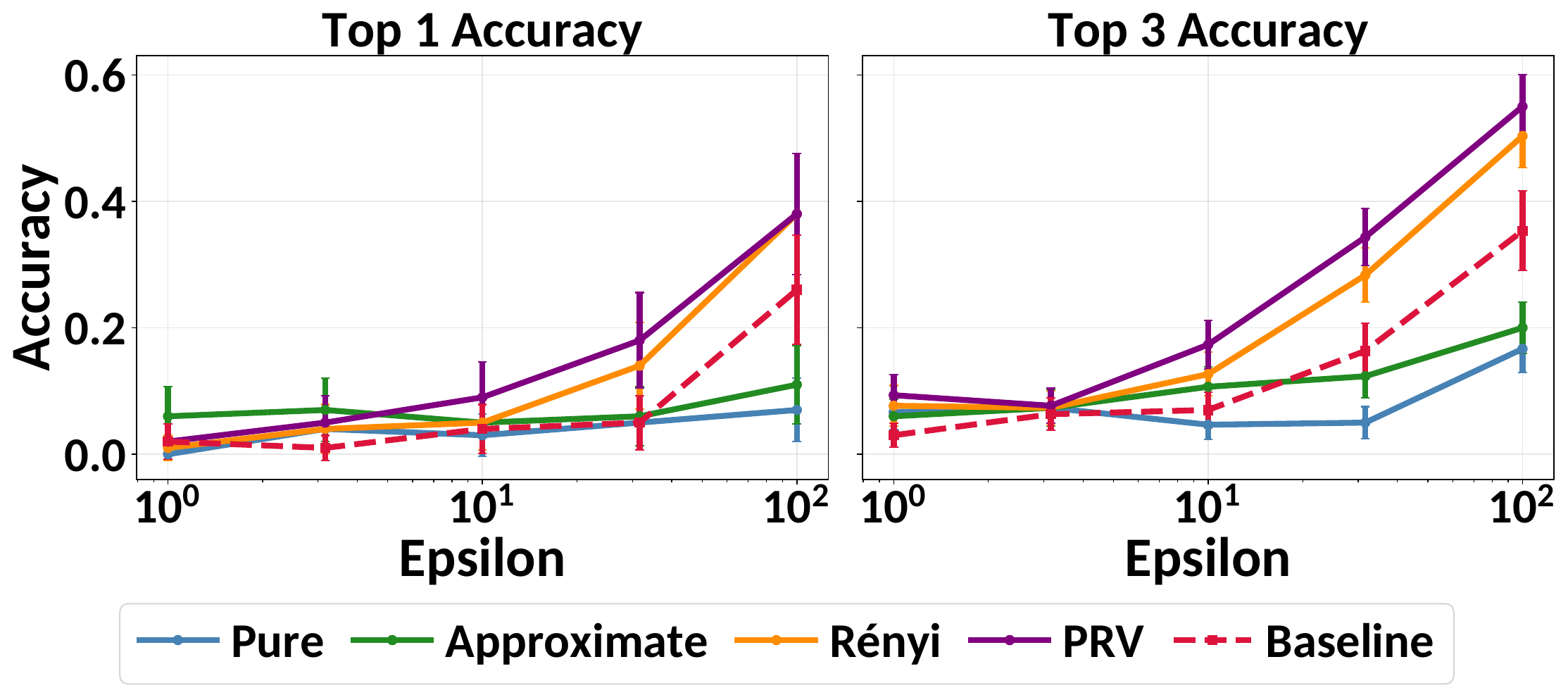}
    \caption{Top-$k$ selection on \textsc{Foursquare (TSMC 2014)} with $k=1$ (left), $k=3$ (right), $\delta = 10^{-4}$, and $m=200$ (support size $50$).}
    \label{fig:top-k-foursquare-tsmc2014--appendixH1}
\end{figure}

\paragraph{Top-$k$ selection with $m=200$, $\delta = 10^{-4}$, support size $50$ ($k\in\{1,3\}$).}
To see the same experiments as in the main body under a different privacy parameter $\delta$, see Figures~\ref{fig:top-k-sentiment-appendixH1}--\ref{fig:top-k-foursquare-tsmc2014--appendixH1}.

\begin{figure}[htpb]
    \centering
    \includegraphics[width=0.65\textwidth]{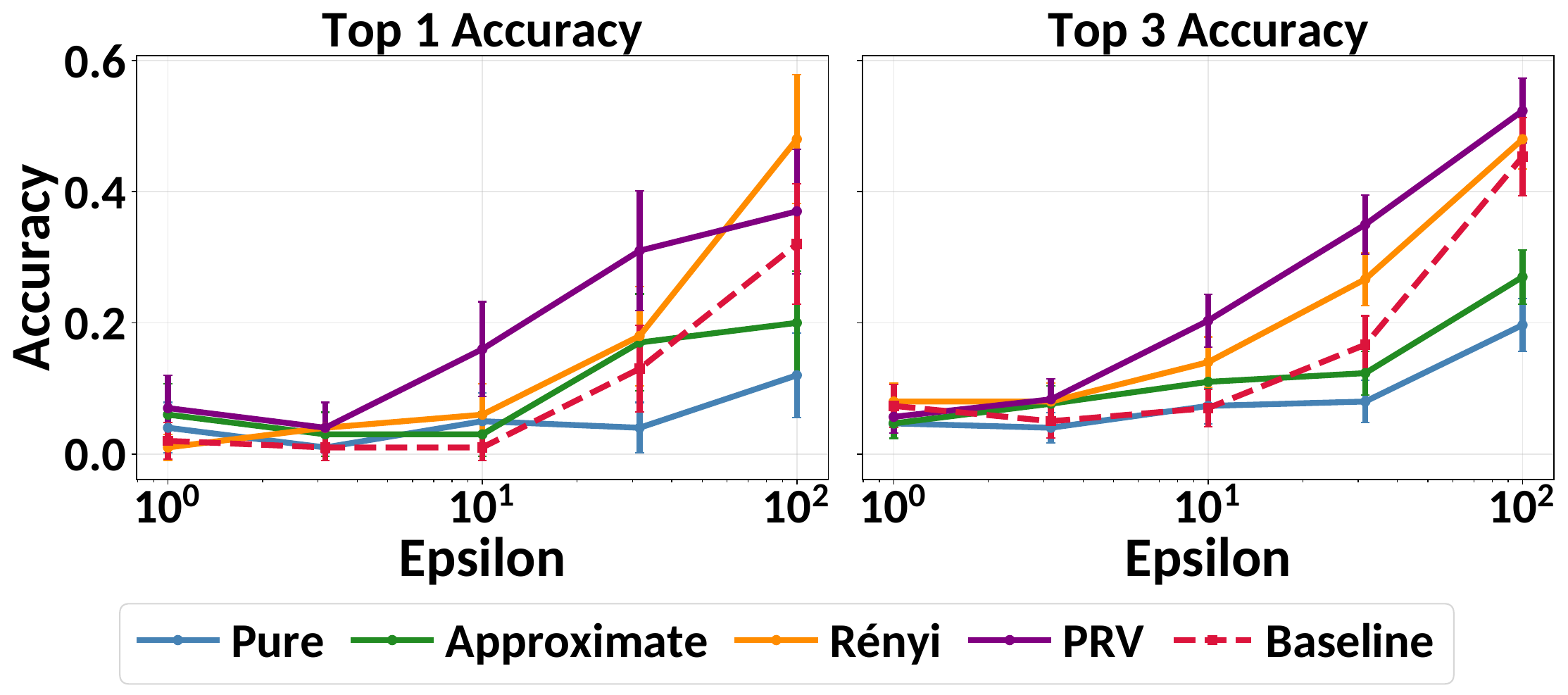}
    \caption{Top-$k$ selection on \textsc{Sentiment140} with $k=1$ (left), $k=3$ (right), $\delta = 10^{-5}$, and $m=100$ (support size $50$).}
    \label{fig:top-k-sentiment-appendixH2}
\end{figure}

\begin{figure}[htpb]
    \centering
    \includegraphics[width=0.65\textwidth]{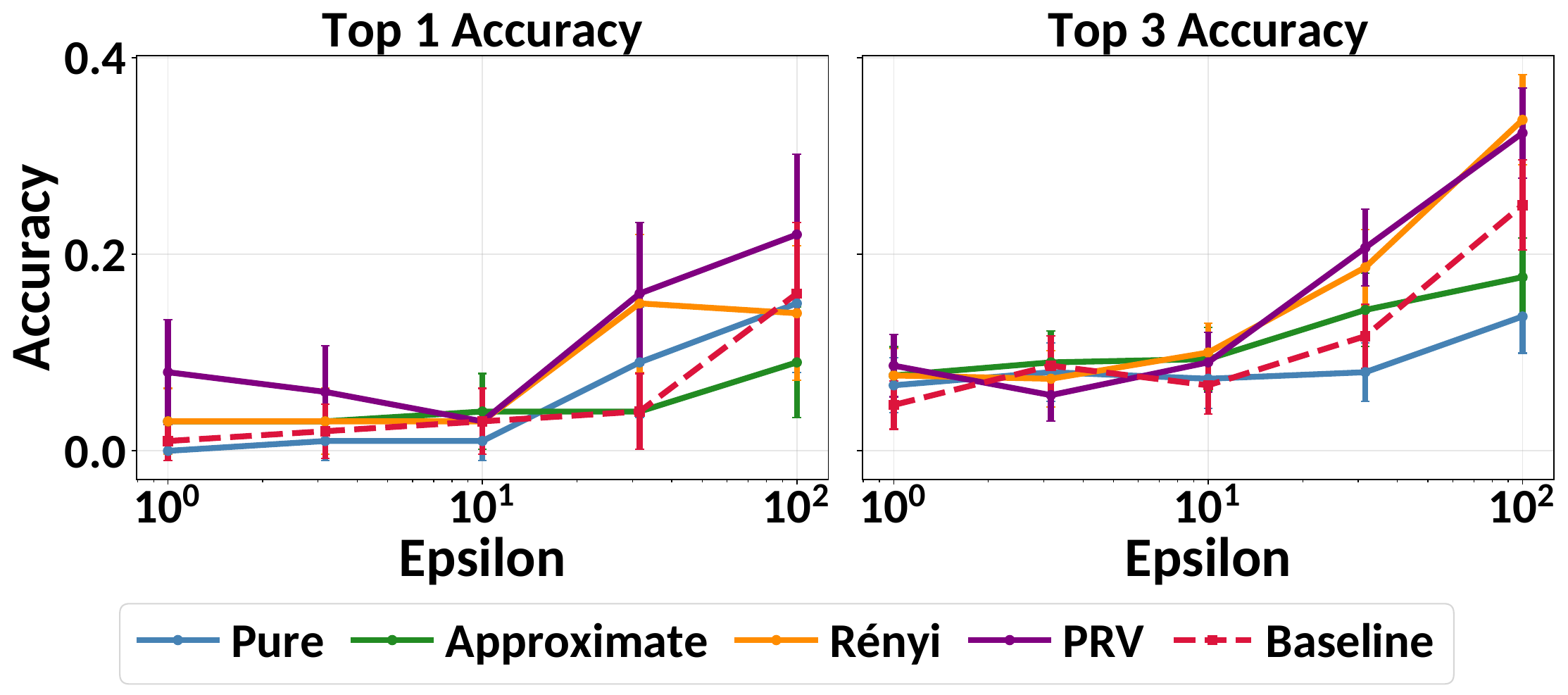}
    \caption{Top-$k$ selection on \textsc{Gowalla} with $k=1$ (left), $k=3$ (right), $\delta = 10^{-5}$, and $m=100$ (support size $50$).}
    \label{fig:top-k-gowalla-appendixH2}
\end{figure}

\begin{figure}[htpb]
    \centering
    \includegraphics[width=0.65\textwidth]{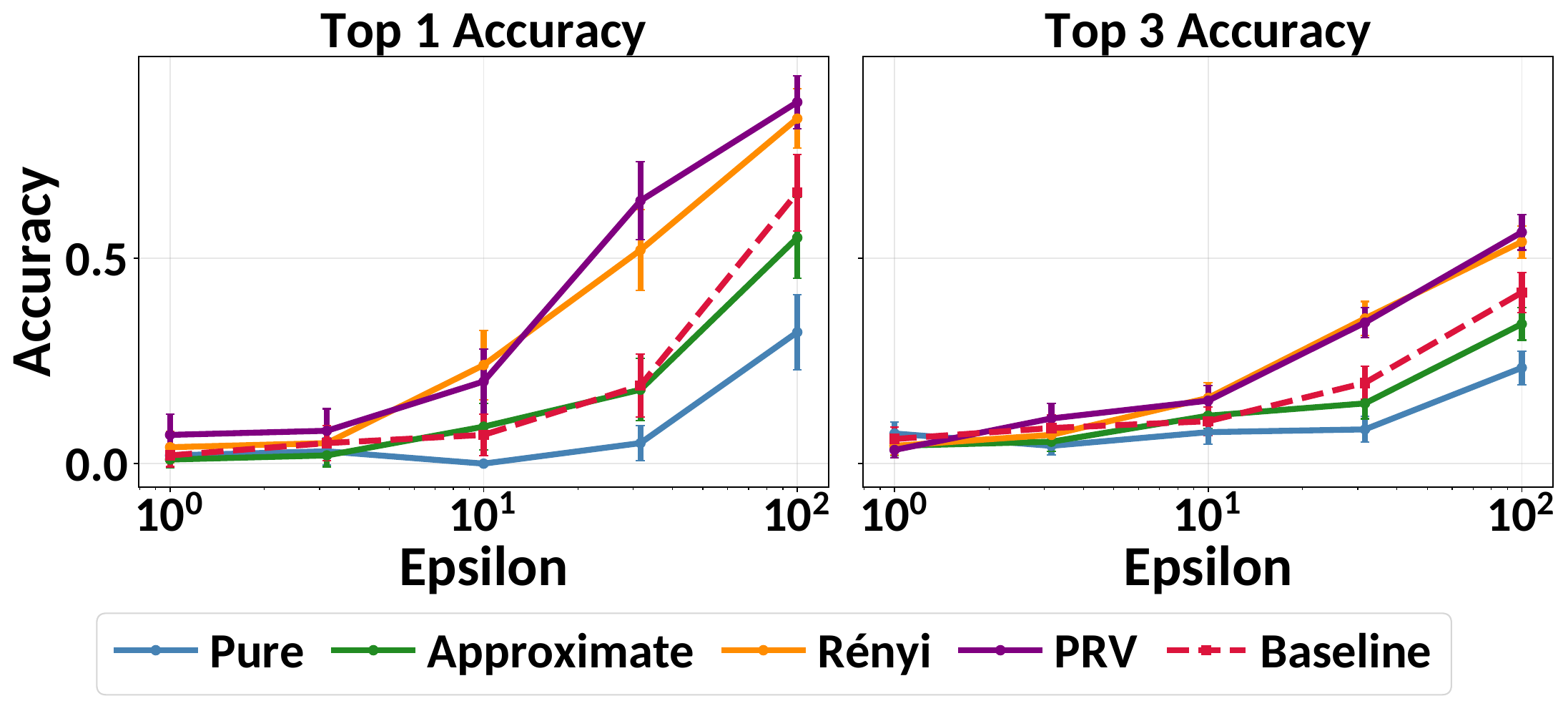}
    \caption{Top-$k$ selection on \textsc{Brightkite} with $k=1$ (left), $k=3$ (right), $\delta = 10^{-5}$, and $m=100$ (support size $50$).}
    \label{fig:top-k-brightkite-appendixH2}
\end{figure}

\begin{figure}[htpb]
    \centering
    \includegraphics[width=0.65\textwidth]{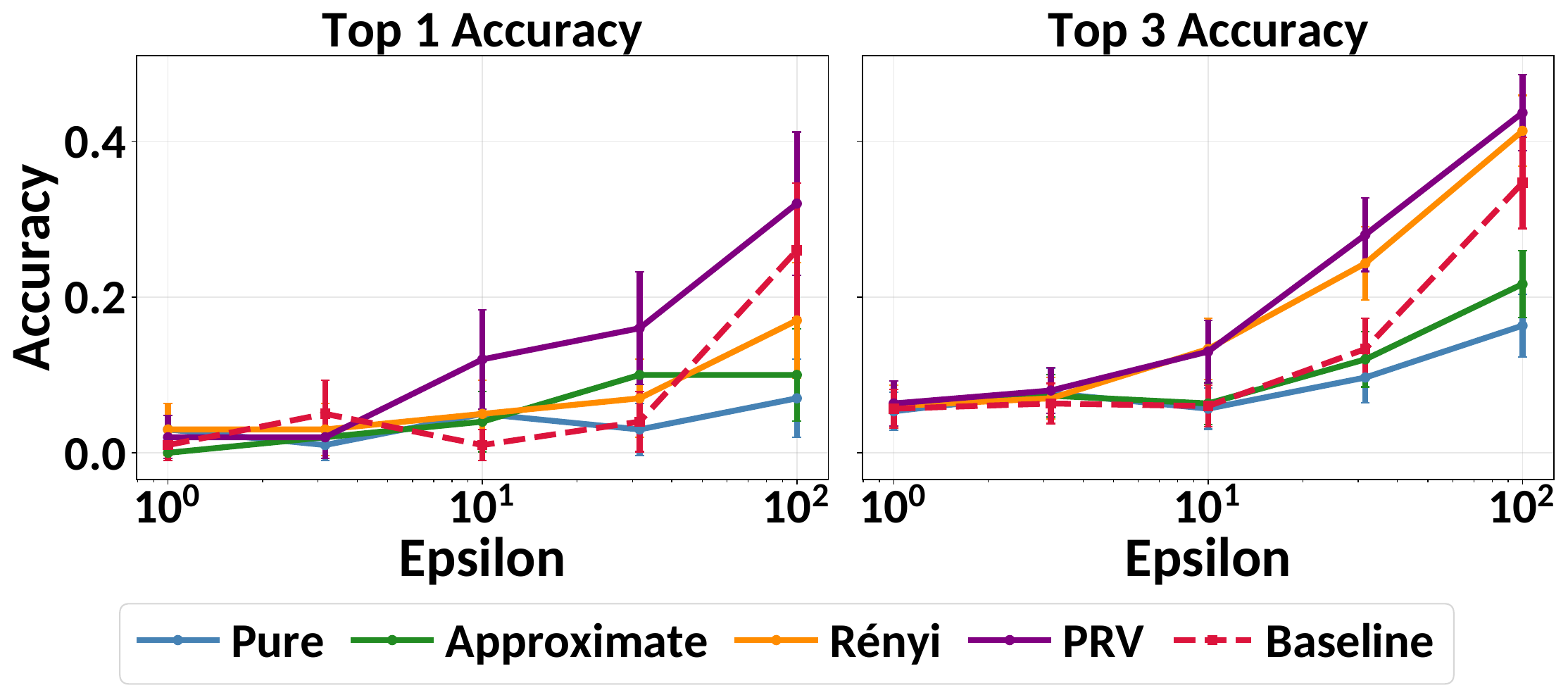}
    \caption{Top-$k$ selection on \textsc{Foursquare (TSMC 2014)} with $k=1$ (left), $k=3$ (right), $\delta = 10^{-5}$, and $m=100$ (support size $50$).}
    \label{fig:top-k-foursquare-tsmc2014--appendixH2}
\end{figure}

\paragraph{Top-$k$ selection with $m=100$, $\delta = 10^{-5}$, support size $50$ ($k\in\{1,3\}$).}
To see the same experiments as in the main body under a different sample size $m$, see Figures~\ref{fig:top-k-sentiment-appendixH2}--\ref{fig:top-k-foursquare-tsmc2014--appendixH2}.


\begin{figure}[htpb]
    \centering
    \includegraphics[width=0.65\textwidth]{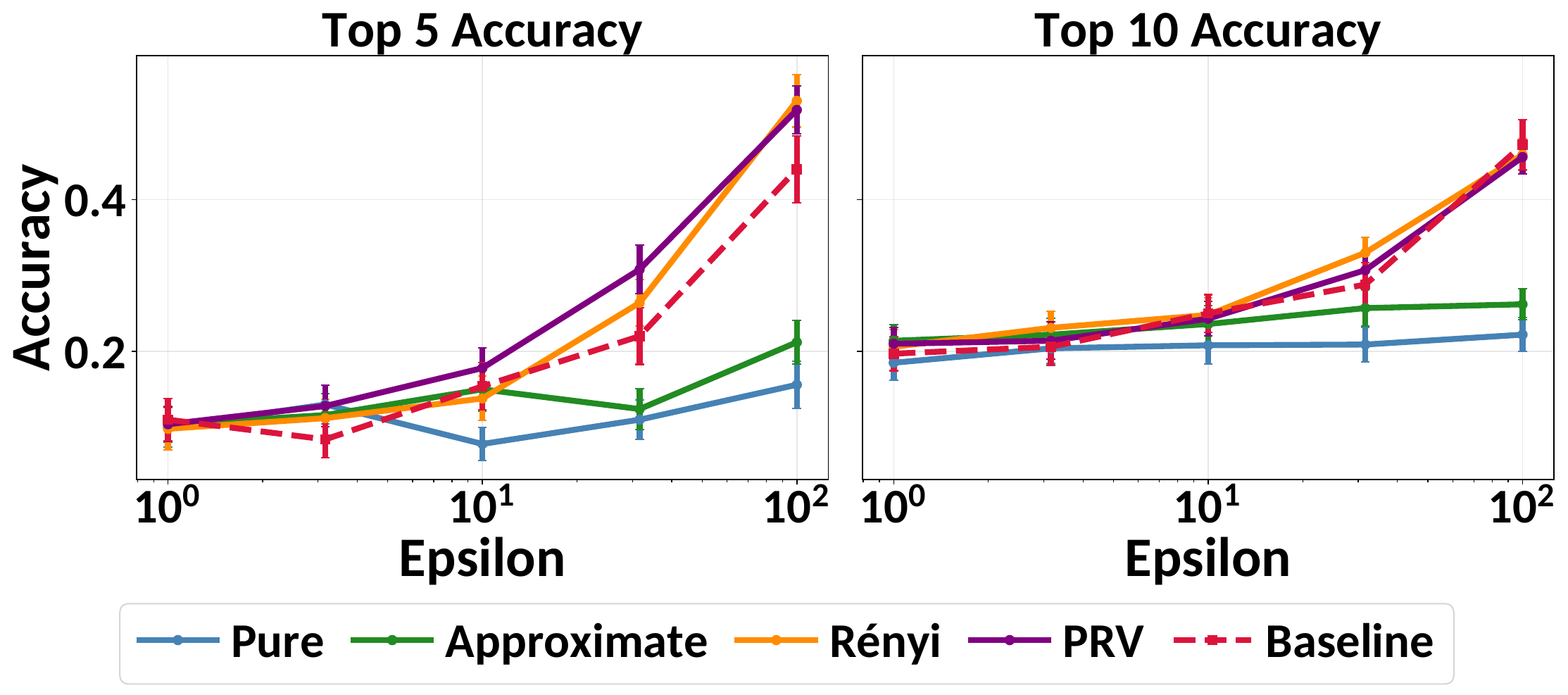}
    \caption{Top-$k$ selection on \textsc{Sentiment140} with $k=5$ (left), $k=10$ (right), $\delta = 10^{-5}$, and $m=200$ (support size $50$).}
    \label{fig:top-k-sentiment-appendixH3}
\end{figure}

\begin{figure}[htpb]
    \centering
    \includegraphics[width=0.65\textwidth]{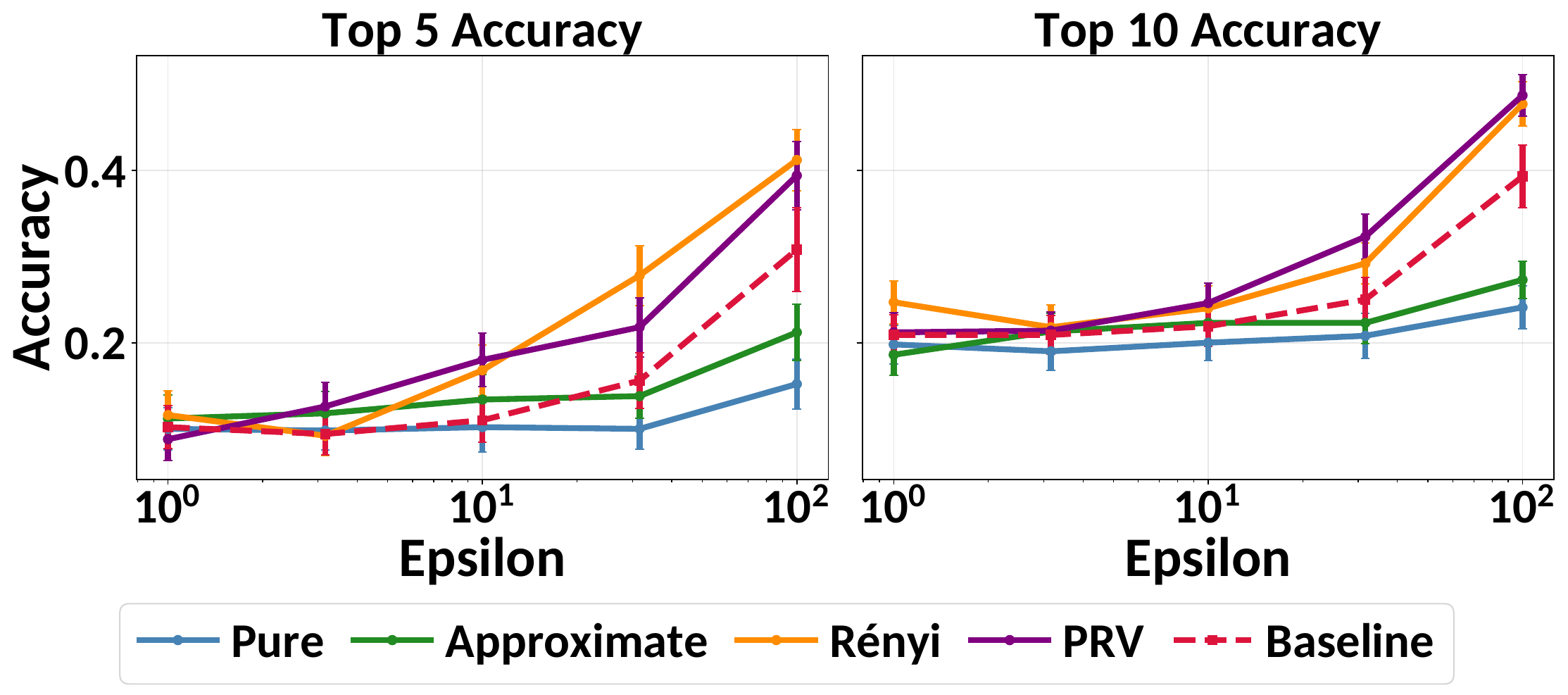}
    \caption{Top-$k$ selection on \textsc{Gowalla} with $k=5$ (left), $k=10$ (right), $\delta = 10^{-5}$, and $m=200$ (support size $50$).}
    \label{fig:top-k-gowalla-appendixH3}
\end{figure}

\begin{figure}[htpb]
    \centering
    \includegraphics[width=0.65\textwidth]{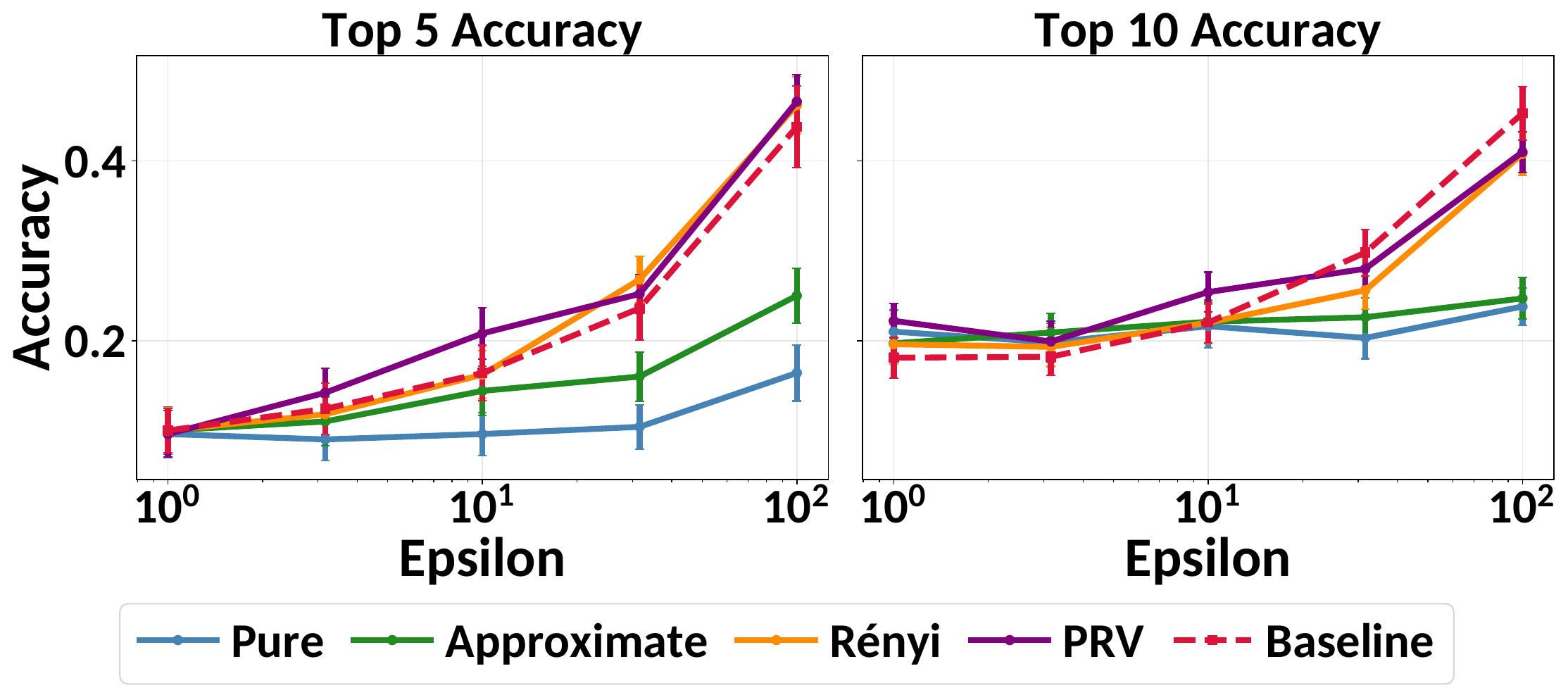}
    \caption{Top-$k$ selection on \textsc{Brightkite} with $k=5$ (left), $k=10$ (right), $\delta = 10^{-5}$, and $m=200$ (support size $50$).}
    \label{fig:top-k-brightkite-appendixH3}
\end{figure}

\begin{figure}[htpb]
    \centering
    \includegraphics[width=0.65\textwidth]{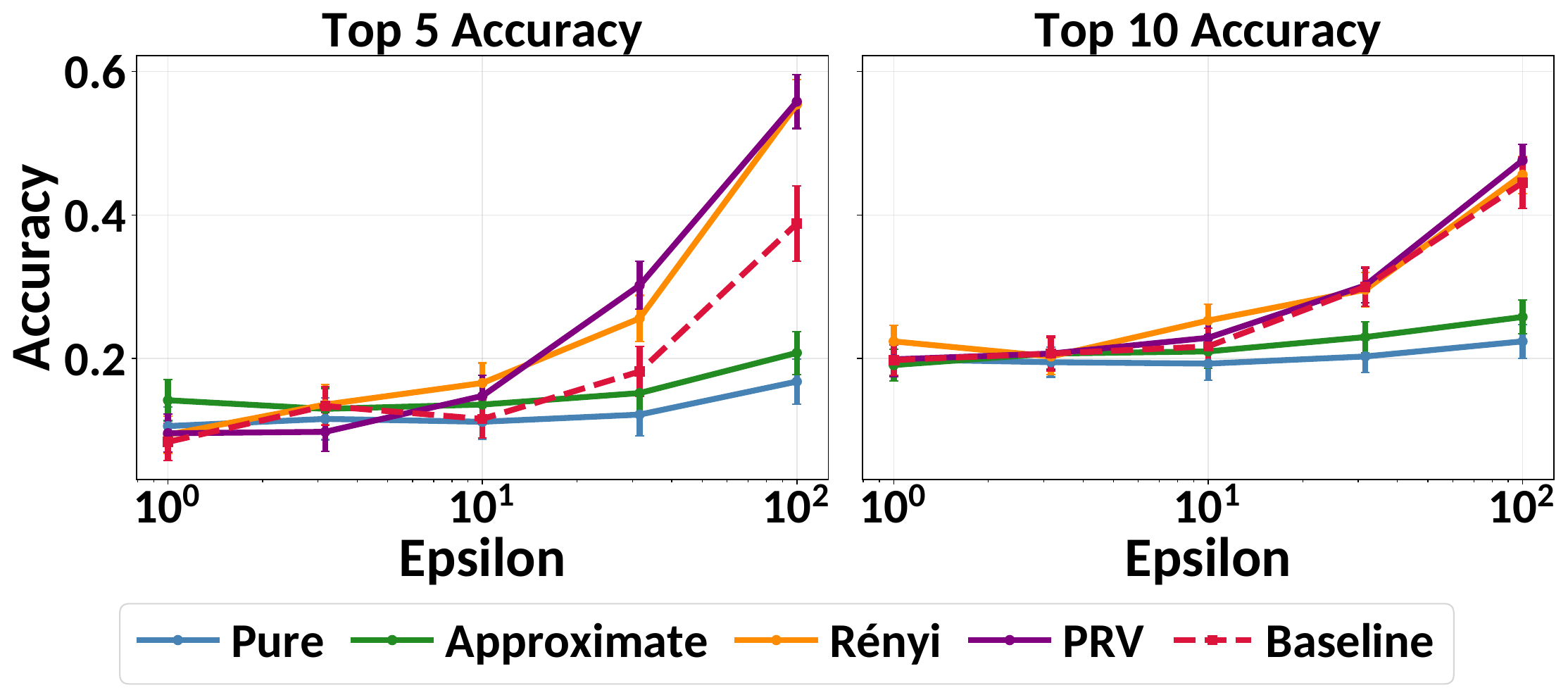}
    \caption{Top-$k$ selection on \textsc{Foursquare (TSMC 2014)} with $k=5$ (left), $k=10$ (right), $\delta = 10^{-5}$, and $m=200$ (support size $50$).}
    \label{fig:top-k-foursquare-tsmc2014--appendixH3}
\end{figure}

\paragraph{Top-$k$ selection with $m=200$, $\delta = 10^{-5}$, support size $50$ ($k\in\{5,10\}$).}
To see the same experiments as in the main body under a different top-$k$ parameter (here $k\in\{5,10\}$ instead of $k\in\{1,3\}$), see Figures~\ref{fig:top-k-sentiment-appendixH3}--\ref{fig:top-k-foursquare-tsmc2014--appendixH3}.

\begin{figure}[htpb]
    \centering
    \includegraphics[width=0.65\textwidth]{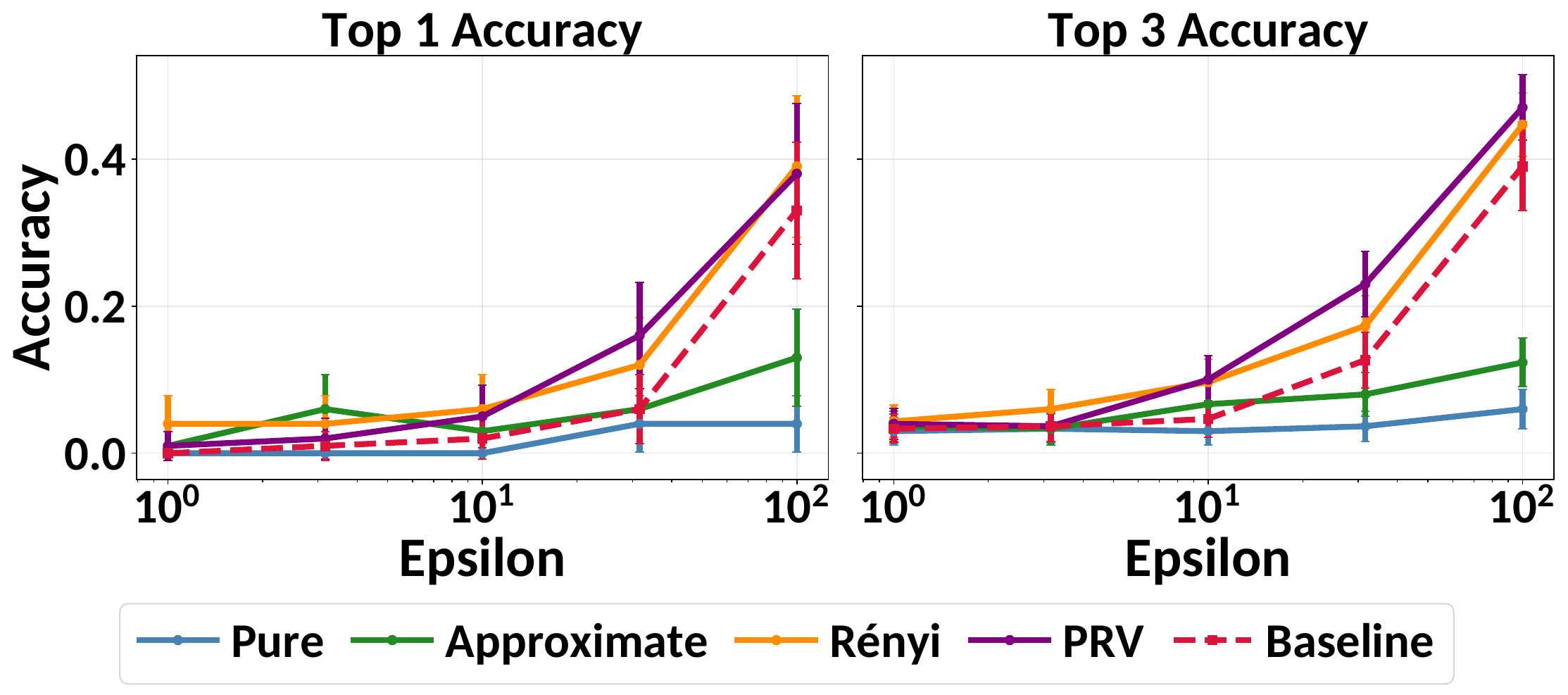}
    \caption{Top-$k$ selection on \textsc{Sentiment140} with $k=1$ (left), $k=3$ (right), $\delta = 10^{-5}$, and $m=200$ (support size $100$).}
    \label{fig:top-k-sentiment-appendixH4}
\end{figure}

\begin{figure}[htpb]
    \centering
    \includegraphics[width=0.65\textwidth]{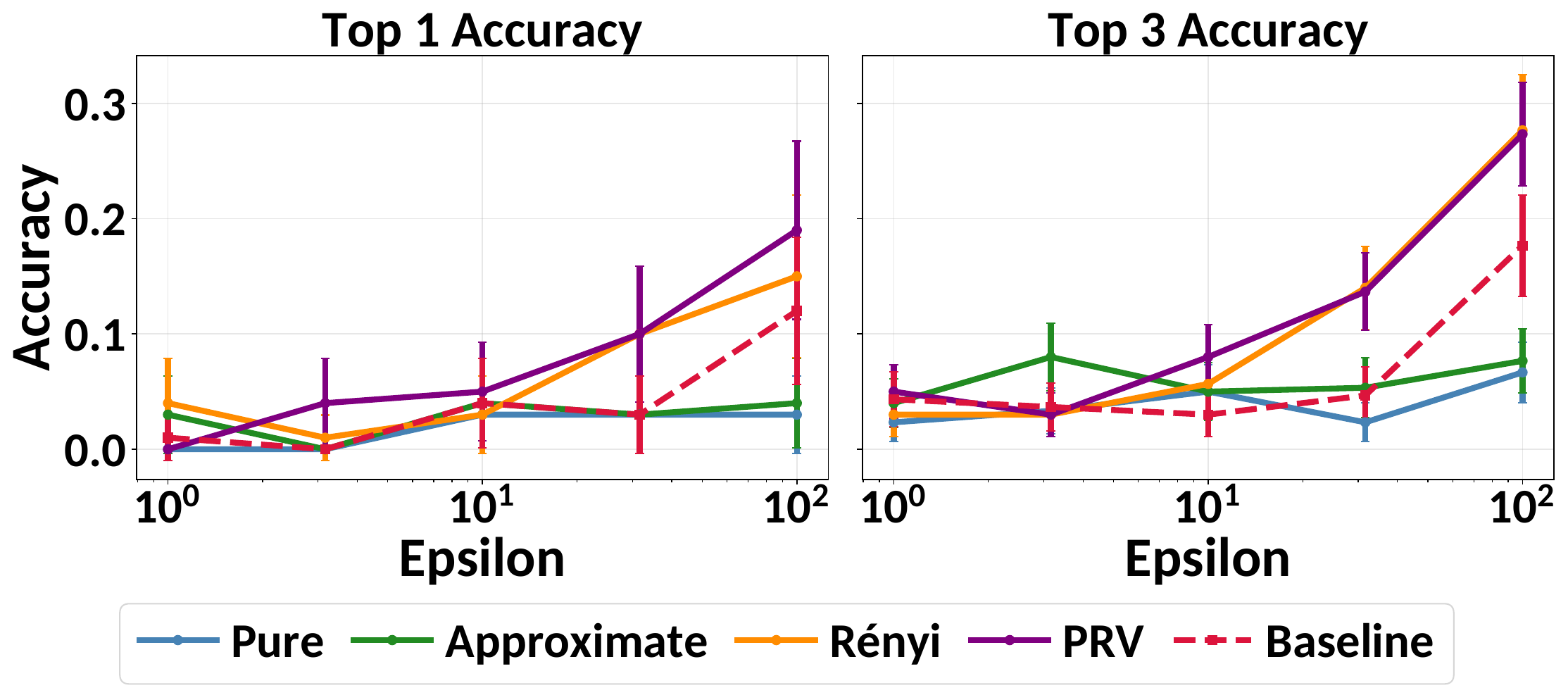}
    \caption{Top-$k$ selection on \textsc{Gowalla} with $k=1$ (left), $k=3$ (right), $\delta = 10^{-5}$, and $m=200$ (support size $100$).}
    \label{fig:top-k-gowalla-appendixH4}
\end{figure}

\begin{figure}[htpb]
    \centering
    \includegraphics[width=0.65\textwidth]{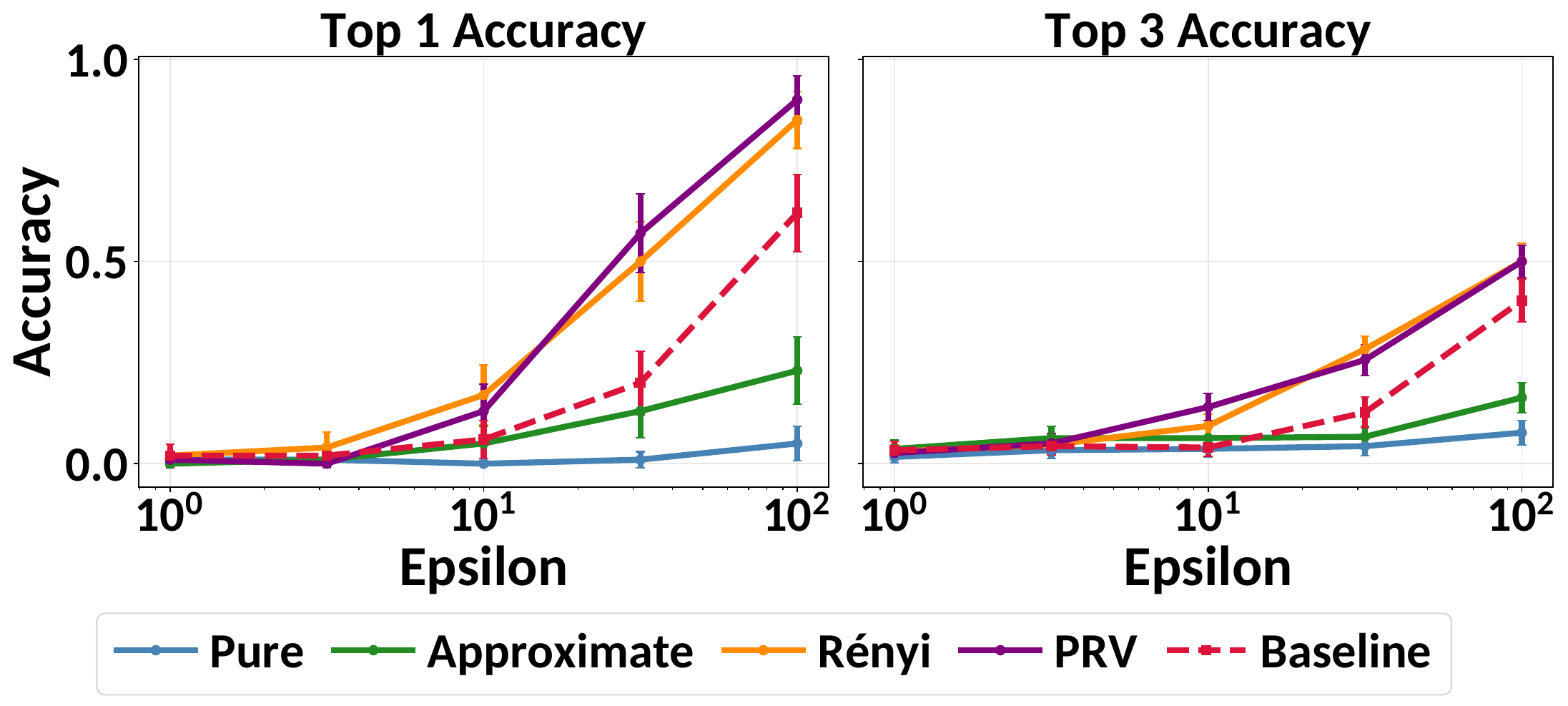}
    \caption{Top-$k$ selection on \textsc{Brightkite} with $k=1$ (left), $k=3$ (right), $\delta = 10^{-5}$, and $m=200$ (support size $100$).}
    \label{fig:top-k-brightkite-appendixH4}
\end{figure}

\begin{figure}[htpb]
    \centering
    \includegraphics[width=0.65\textwidth]{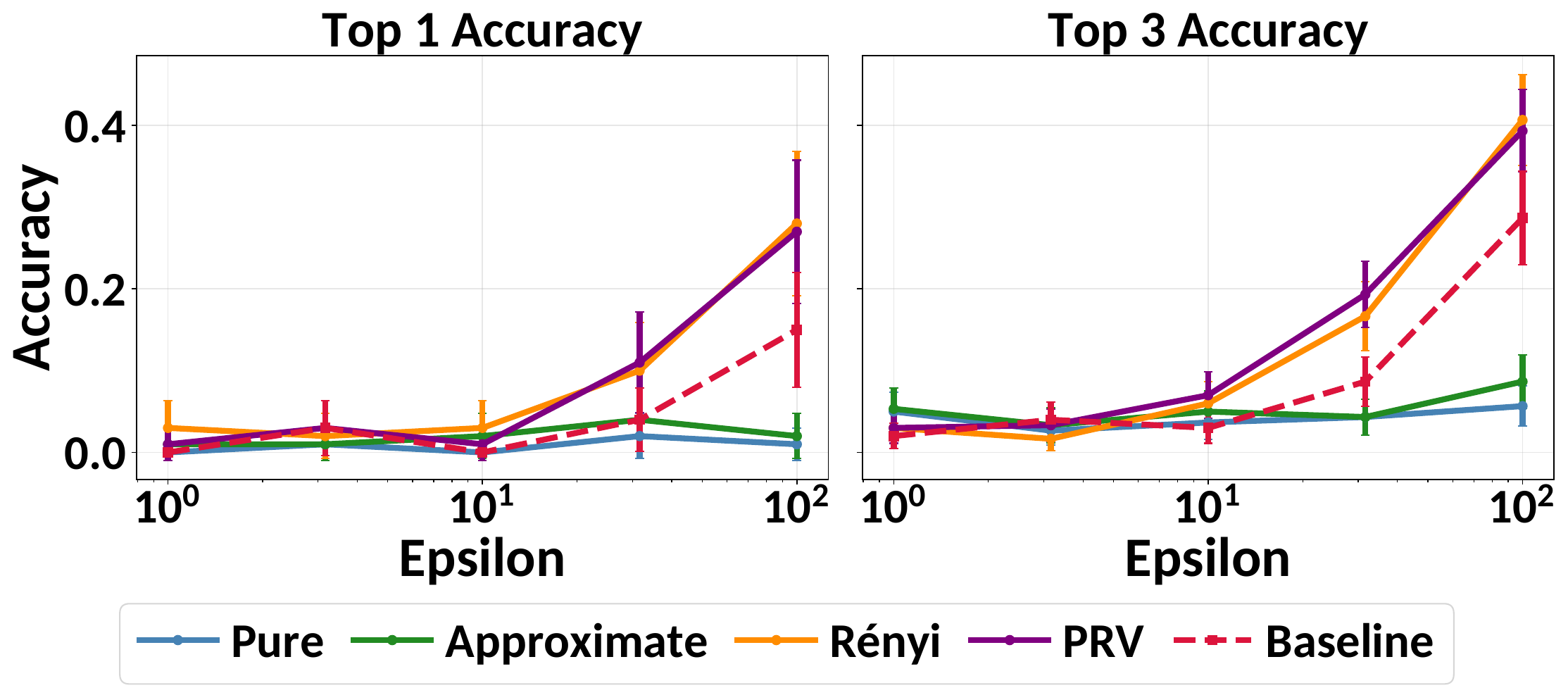}
    \caption{Top-$k$ selection on \textsc{Foursquare (TSMC 2014)} with $k=1$ (left), $k=3$ (right), $\delta = 10^{-5}$, and $m=200$ (support size $100$).}
    \label{fig:top-k-foursquare-tsmc2014--appendixH4}
\end{figure}

\paragraph{Top-$k$ selection with $m=200$, $\delta = 10^{-5}$, support size $100$ ($k\in\{1,3\}$).}
To see the same experiments as in the main body under a different support size (here $100$ instead of $50$), see Figures~\ref{fig:top-k-sentiment-appendixH4}--\ref{fig:top-k-foursquare-tsmc2014--appendixH4}.

In this section, we reported additional results for top-$k$ selection on four datasets (\textsc{Gowalla}, \textsc{Brightkite}, \textsc{Sentiment140}, and \textsc{Foursquare}), across different values of $\delta$, different sample sizes $m$, different support sizes, and different choices of $k$ in the top-$k$ selection task.
Similar to Figures~\ref{fig:top-k-sentiment} and~\ref{fig:top-k-brightkite} in the main body, \emph{PRV} and \emph{R\'enyi} are the best-performing methods, consistently outperforming the baseline across nearly all parameter settings and across all four datasets.

\section{Additional Experiments on Rare-Mode Coverage: Real-World Datasets}\label{app:rare-mode}


We provide additional rare-mode coverage results that complement
Figures~\ref{fig:rrmce-gowalla-2-m50-100} and~\ref{fig:rrmce-foursquare-2-m50-100} in the main text. The experimental setup, datasets,
preprocessing procedure, evaluation metric, privacy parameters, and
baseline construction are described in Appendix~\ref{app:rare-mode-setup}.

Here, we report additional rare-mode coverage results for all four
real-world datasets---\textsc{Sentiment140}, \textsc{Brightkite},
\textsc{Gowalla}, and \textsc{Foursquare}. We include both rare-set
fractions $\rho\in\{0.02,0.05\}$, sample sizes
$m\in\{50,100,200,500\}$, and all four sampling mechanisms---
\emph{Pure}, \emph{Approximate}, \emph{R\'enyi}, and \emph{PRV}---
together with the private-histogram baseline.

\begin{figure}[htp]
    \centering
\includegraphics[width=0.65\columnwidth]{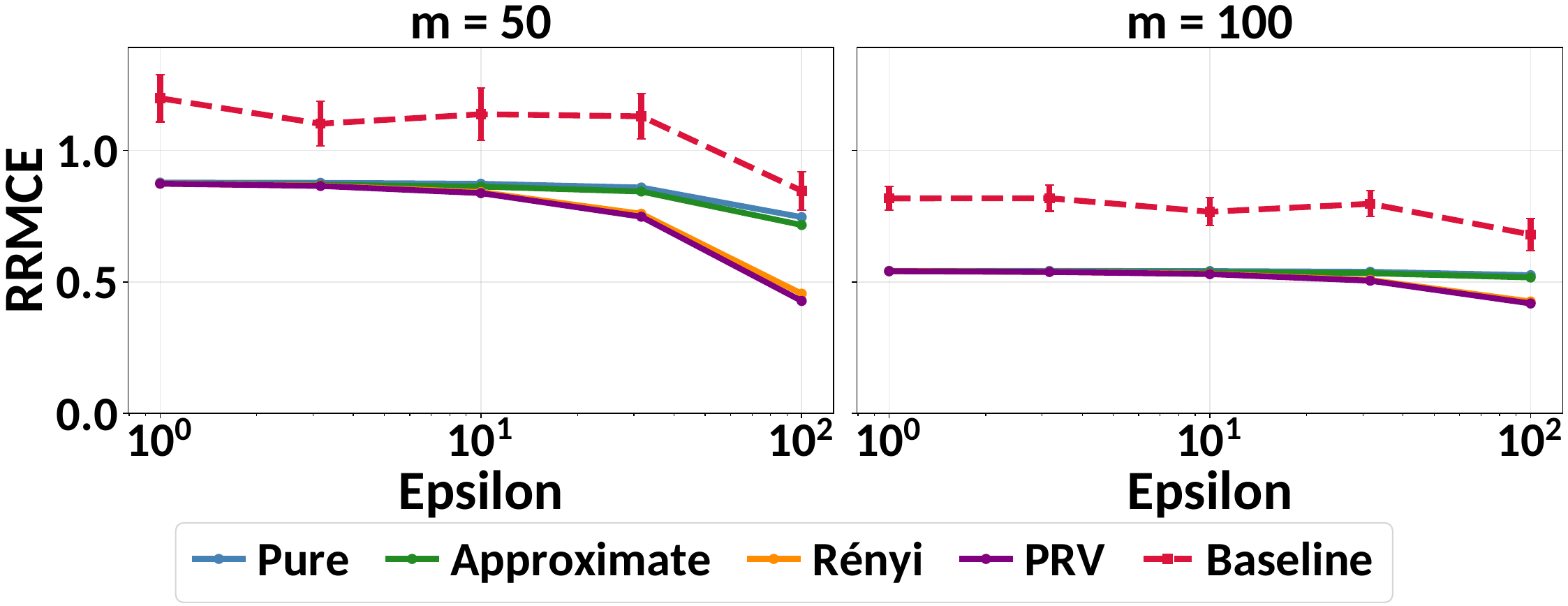}
    \caption{\small Relative rare-mode coverage error on
    \textsc{Sentiment140} with support size $d=50$ and the rare set
    defined as the bottom $2\%$ of positive-probability categories.
    RRMCE is shown for $m=50$ (left) and $m=100$ (right) under
    $(\epsilon,10^{-4})$-LDP.}
    \label{fig:rrmce-sentiment-2-m50-100}
\end{figure}

\begin{figure}[htp]
    \centering
\includegraphics[width=0.65\columnwidth]{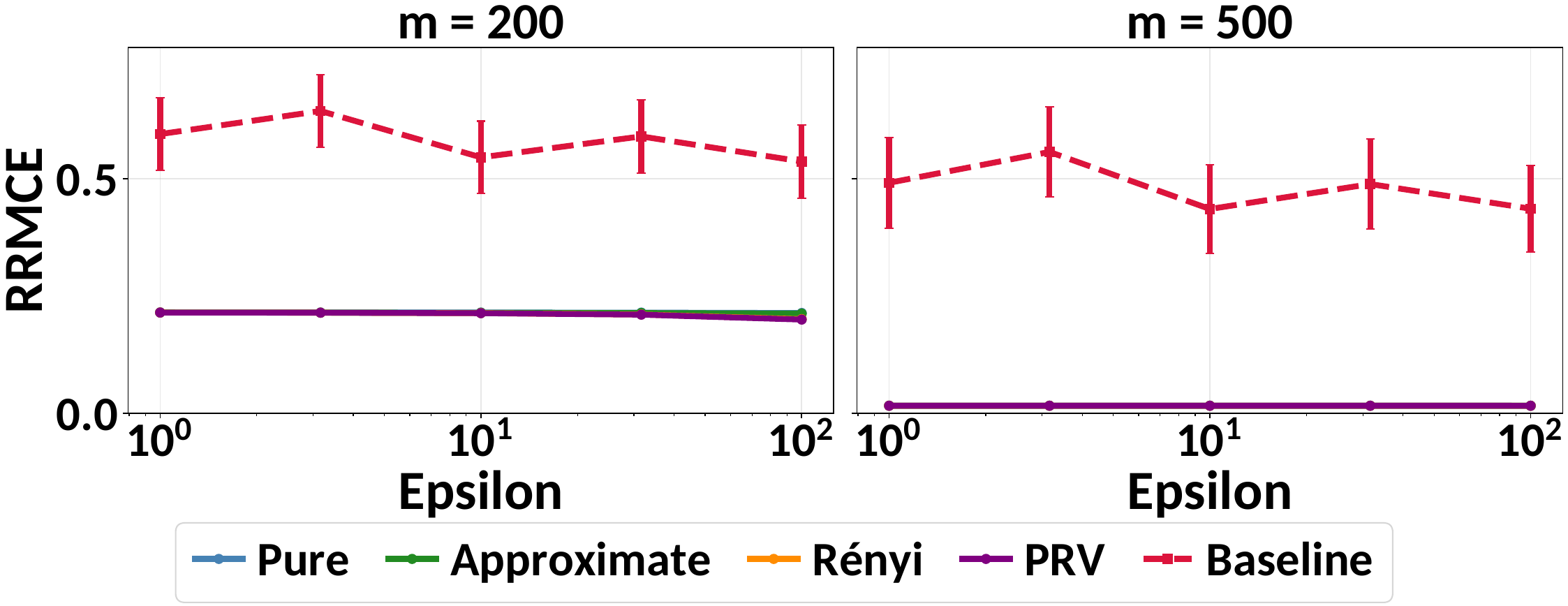}
    \caption{\small Relative rare-mode coverage error on
    \textsc{Sentiment140} with support size $d=50$ and the rare set
    defined as the bottom $2\%$ of positive-probability categories.
    RRMCE is shown for $m=200$ (left) and $m=500$ (right) under
    $(\epsilon,10^{-4})$-LDP.}
    \label{fig:rrmce-sentiment-2-m200-500}
\end{figure}

\begin{figure}[htp]
    \centering  \includegraphics[width=0.65\columnwidth]{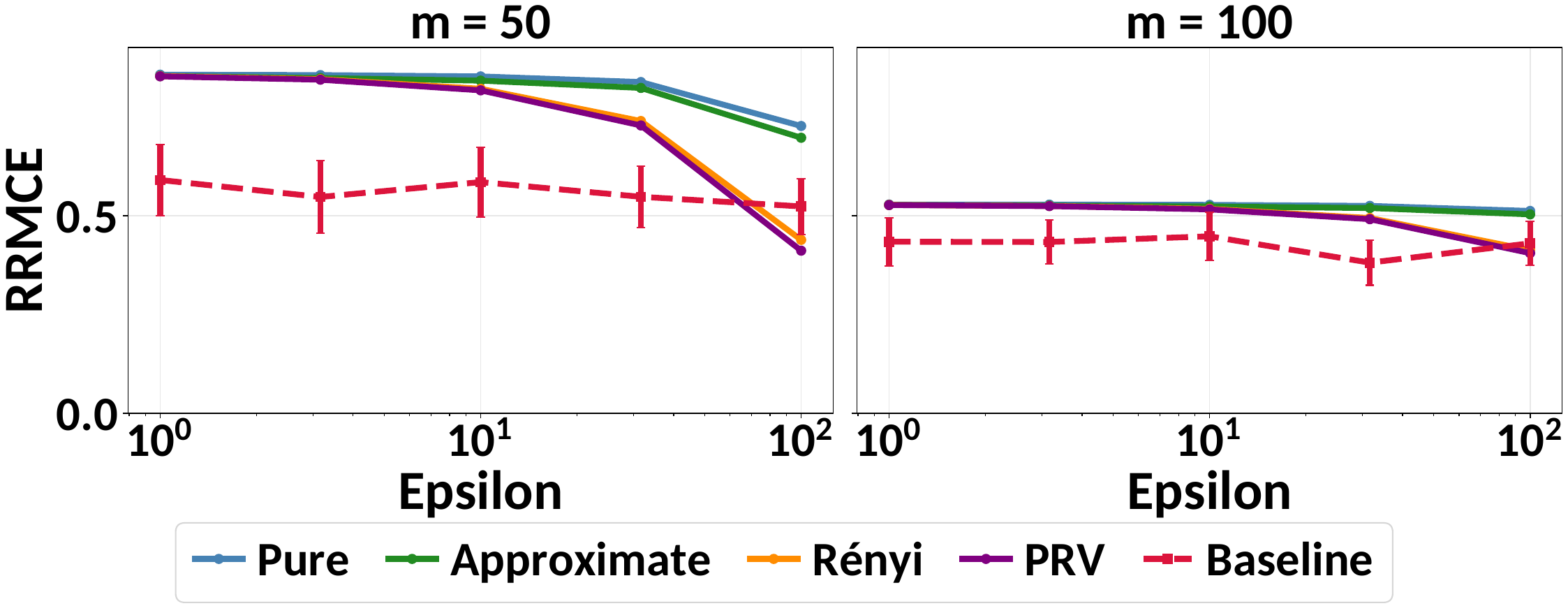}
    \caption{\small Relative rare-mode coverage error on
    \textsc{Sentiment140} with support size $d=50$ and the rare set
    defined as the bottom $5\%$ of positive-probability categories.
    RRMCE is shown for $m=50$ (left) and $m=100$ (right) under
    $(\epsilon,10^{-4})$-LDP.}
    \label{fig:rrmce-sentiment-5-m50-100}
\end{figure}

\begin{figure}[htp]
    \centering  \includegraphics[width=0.65\columnwidth]{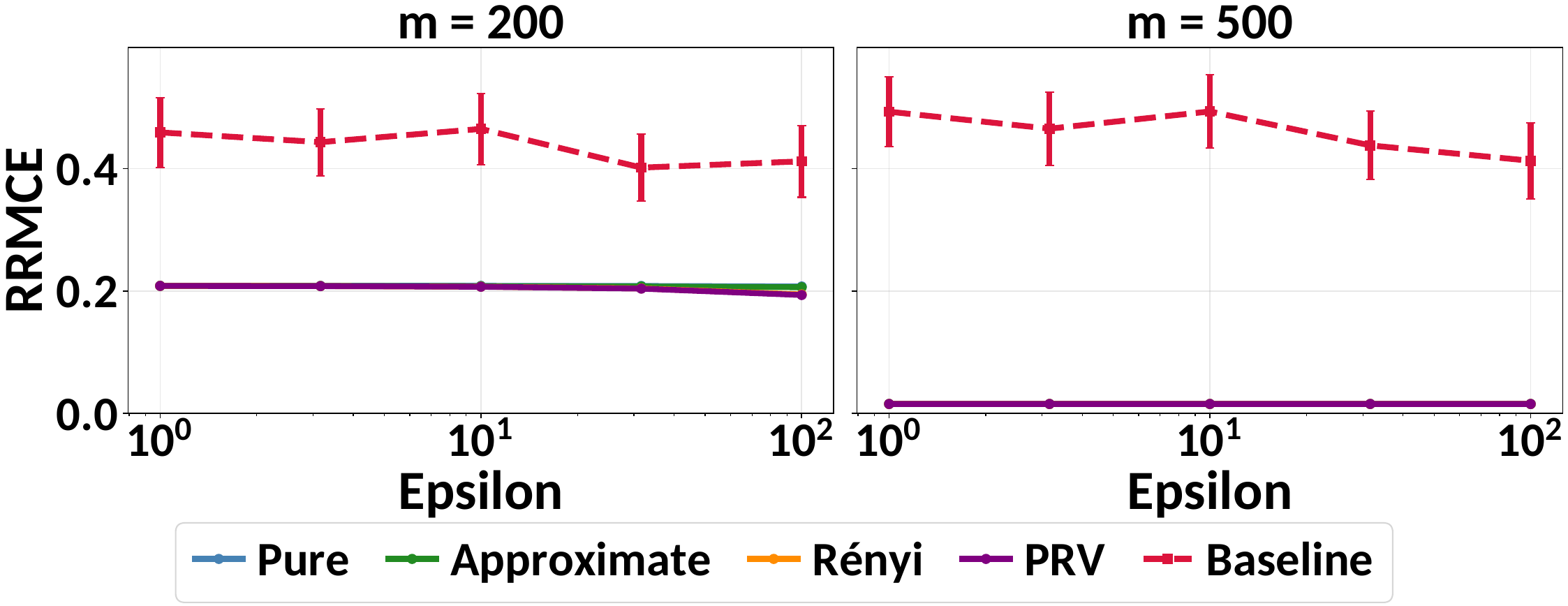}
    \caption{\small Relative rare-mode coverage error on
    \textsc{Sentiment140} with support size $d=50$ and the rare set
    defined as the bottom $5\%$ of positive-probability categories.
    RRMCE is shown for $m=200$ (left) and $m=500$ (right) under
    $(\epsilon,10^{-4})$-LDP.}
    \label{fig:rrmce-sentiment-5-m200-500}
\end{figure}

\begin{figure}[htp]
    \centering
    \includegraphics[width=0.65\columnwidth]{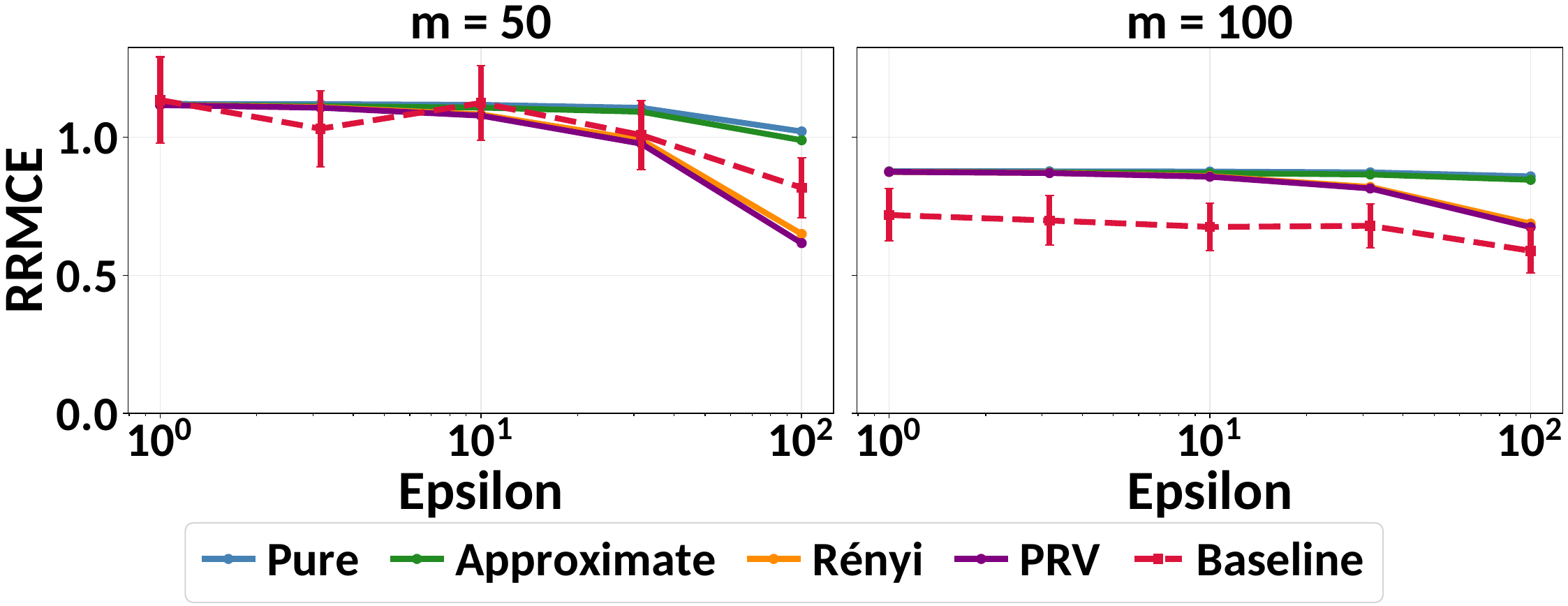}
    \caption{\small Relative rare-mode coverage error on \textsc{Brightkite} with the rare set defined as the bottom $2\%$ of positive-probability categories. RRMCE is shown for $m=50$ (left) and $m=100$ (right) under $(\epsilon,10^{-4})$-LDP.}
    \label{fig:rrmce-brightkite-2-m50-100}
\end{figure}

\begin{figure}[htp]
    \centering
    \includegraphics[width=0.65\columnwidth]{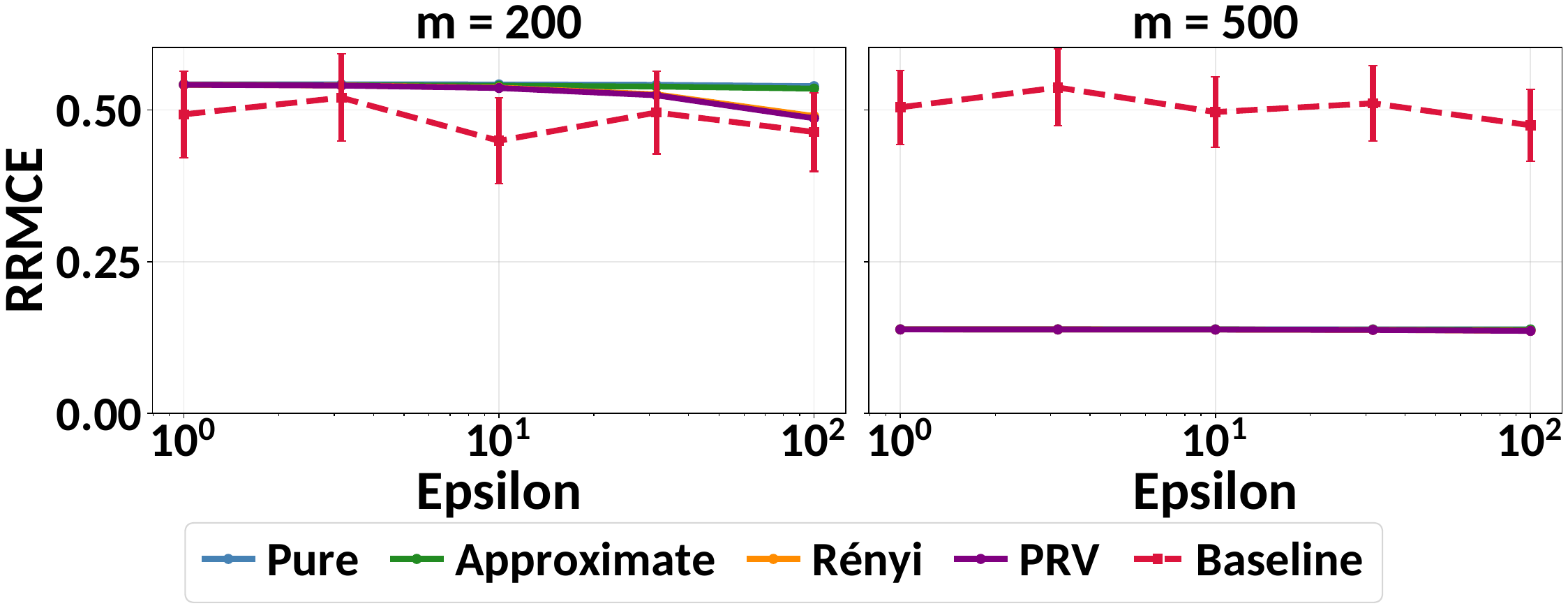}
    \caption{\small Relative rare-mode coverage error on \textsc{Brightkite} with the rare set defined as the bottom $2\%$ of positive-probability categories. RRMCE is shown for $m=200$ (left) and $m=500$ (right) under $(\epsilon,10^{-4})$-LDP.}
    \label{fig:rrmce-brightkite-2-m200-500}
\end{figure}

\begin{figure}[htp]
    \centering
    \includegraphics[width=0.65\columnwidth]{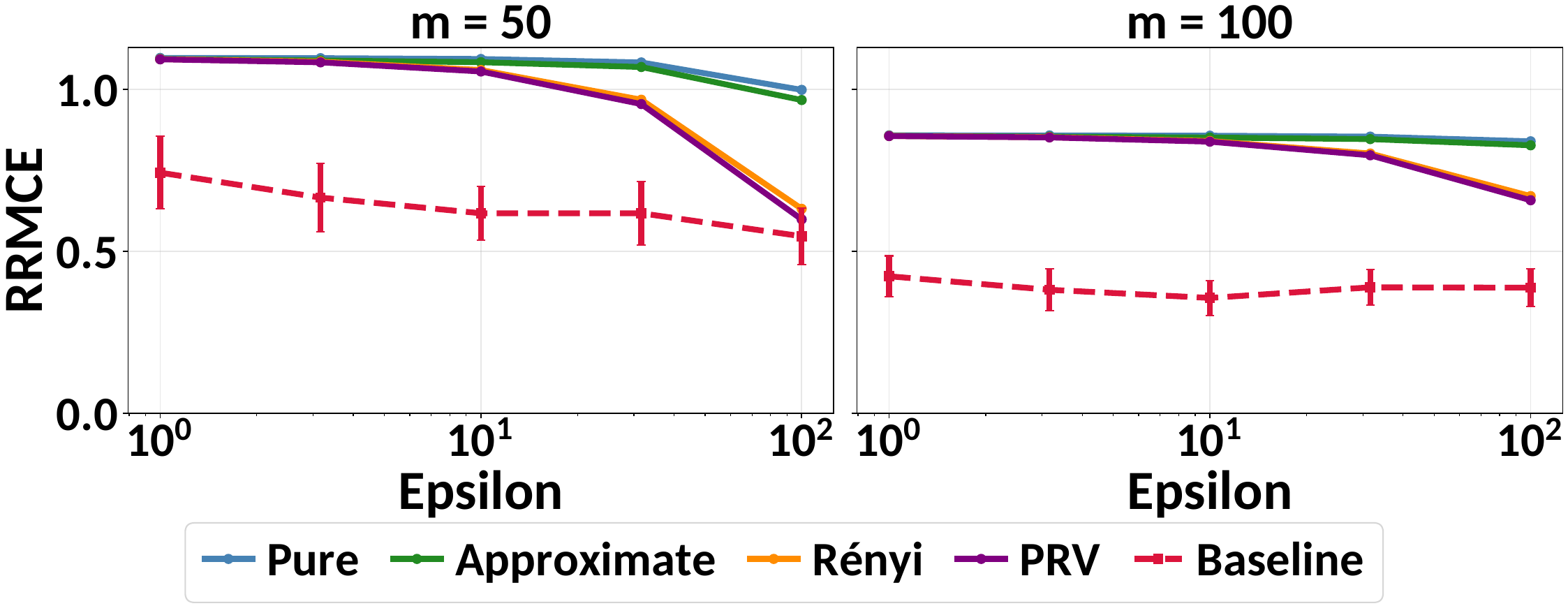}
    \caption{\small Relative rare-mode coverage error on \textsc{Brightkite} with the rare set defined as the bottom $5\%$ of positive-probability categories. RRMCE is shown for $m=50$ (left) and $m=100$ (right) under $(\epsilon,10^{-4})$-LDP.}
    \label{fig:rrmce-brightkite-5-m50-100}
\end{figure}

\begin{figure}[htp]
    \centering
    \includegraphics[width=0.65\columnwidth]{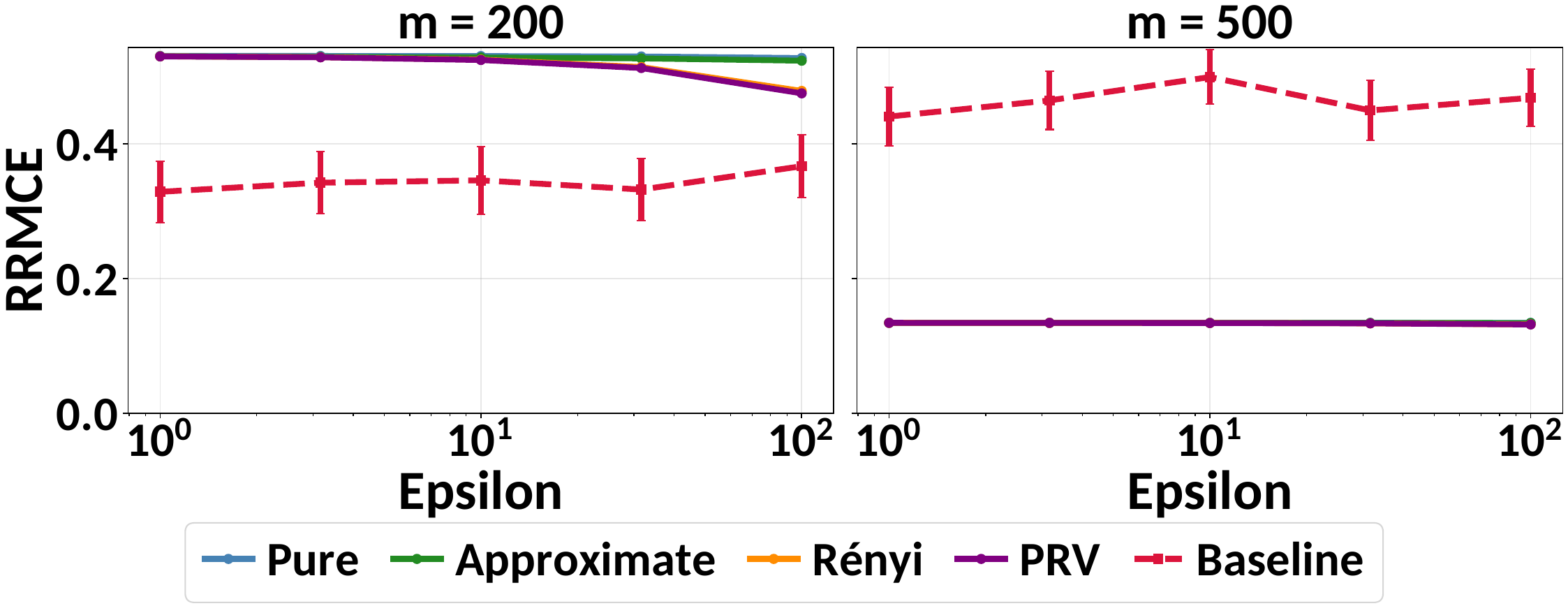}
    \caption{\small Relative rare-mode coverage error on \textsc{Brightkite} with the rare set defined as the bottom $5\%$ of positive-probability categories. RRMCE is shown for $m=200$ (left) and $m=500$ (right) under $(\epsilon,10^{-4})$-LDP.}
    \label{fig:rrmce-brightkite-5-m200-500}
\end{figure}


\begin{figure}[htp]
    \centering
    \includegraphics[width=0.65\columnwidth]{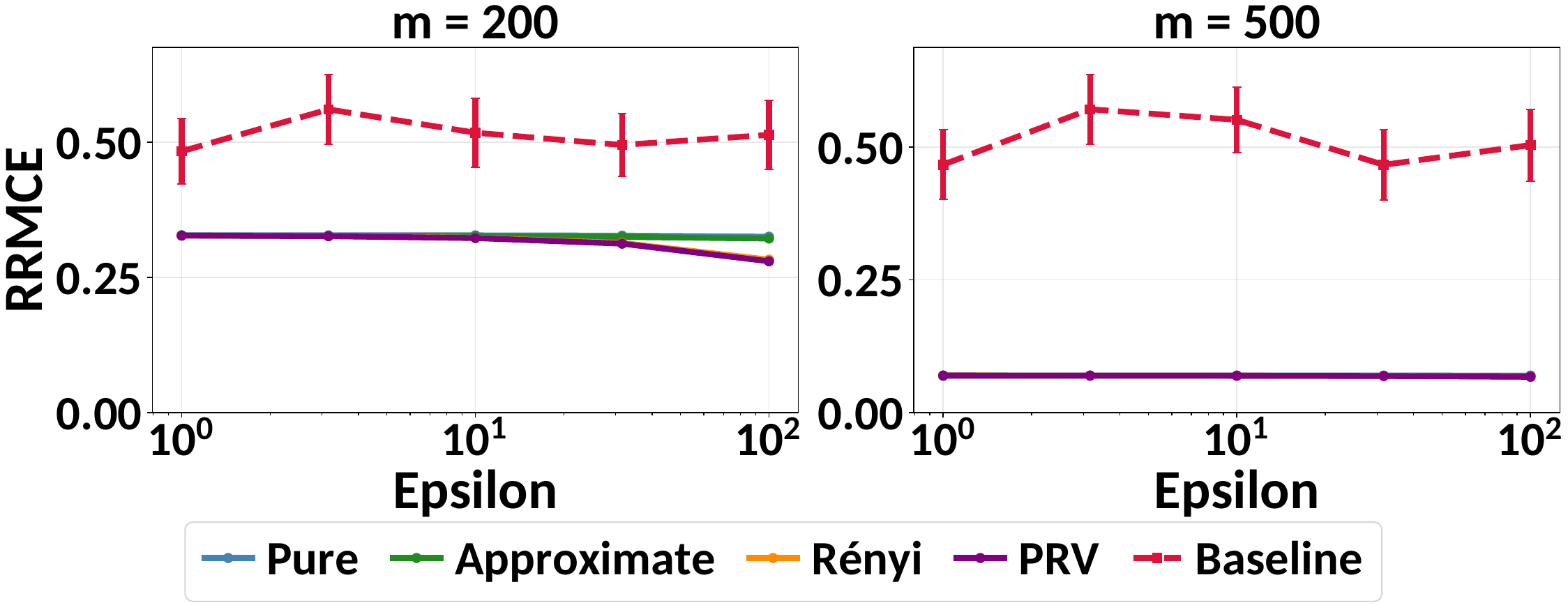}
    \caption{\small Relative rare-mode coverage error on \textsc{Gowalla} with the rare set defined as the bottom $2\%$ of positive-probability categories. RRMCE is shown for $m=200$ (left) and $m=500$ (right) under $(\epsilon,10^{-4})$-LDP.}
    \label{fig:rrmce-gowalla-2-m200-500}
\end{figure}

\begin{figure}[htp]
    \centering
    \includegraphics[width=0.65\columnwidth]{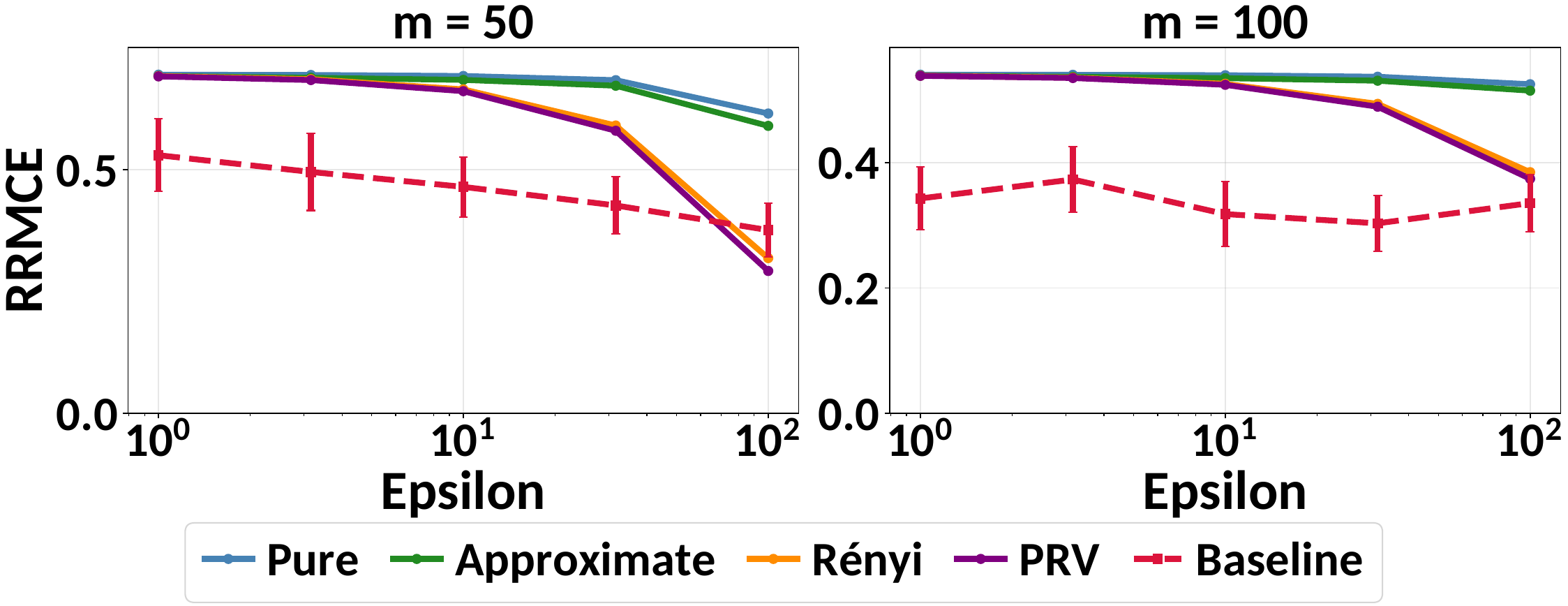}
    \caption{\small Relative rare-mode coverage error on \textsc{Gowalla} with the rare set defined as the bottom $5\%$ of positive-probability categories. RRMCE is shown for $m=50$ (left) and $m=100$ (right) under $(\epsilon,10^{-4})$-LDP.}
    \label{fig:rrmce-gowalla-5-m50-100}
\end{figure}

\begin{figure}[htp]
    \centering
    \includegraphics[width=0.65\columnwidth]{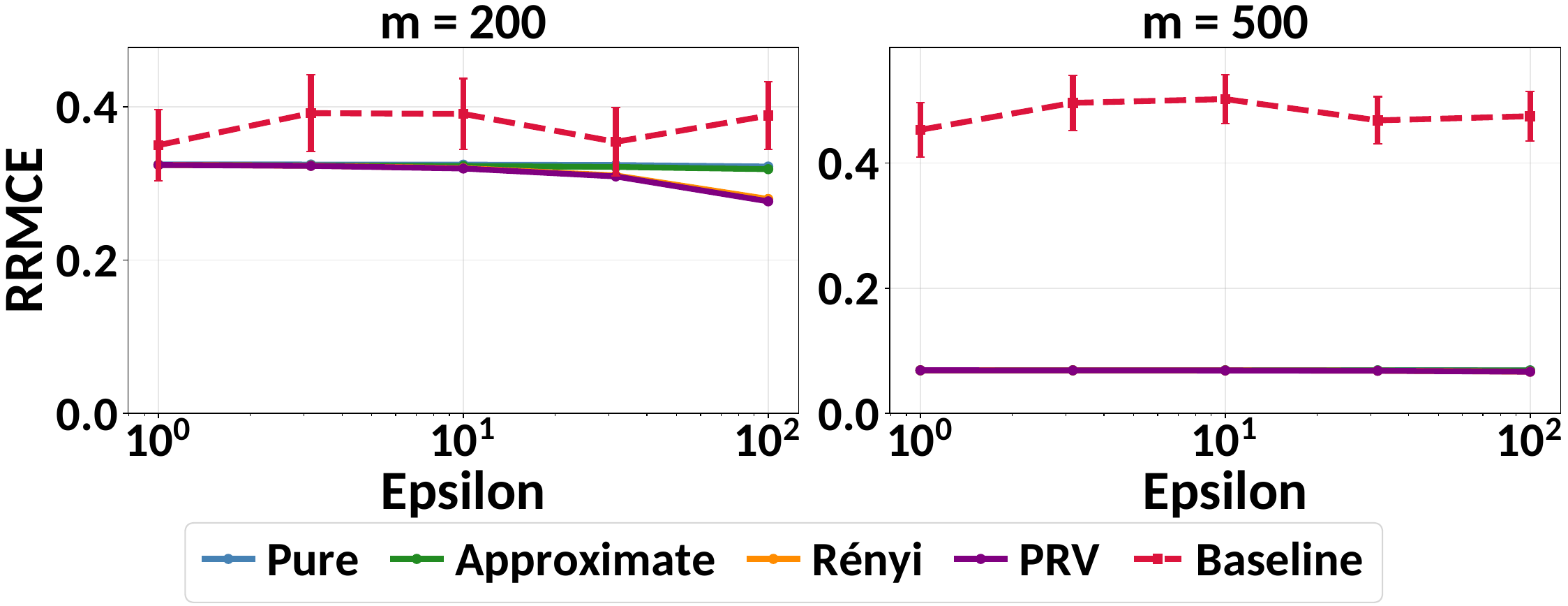}
    \caption{\small Relative rare-mode coverage error on \textsc{Gowalla} with the rare set defined as the bottom $5\%$ of positive-probability categories. RRMCE is shown for $m=200$ (left) and $m=500$ (right) under $(\epsilon,10^{-4})$-LDP.}
    \label{fig:rrmce-gowalla-5-m200-500}
\end{figure}


\begin{figure}[H]
    \centering
    \includegraphics[width=0.65\columnwidth]{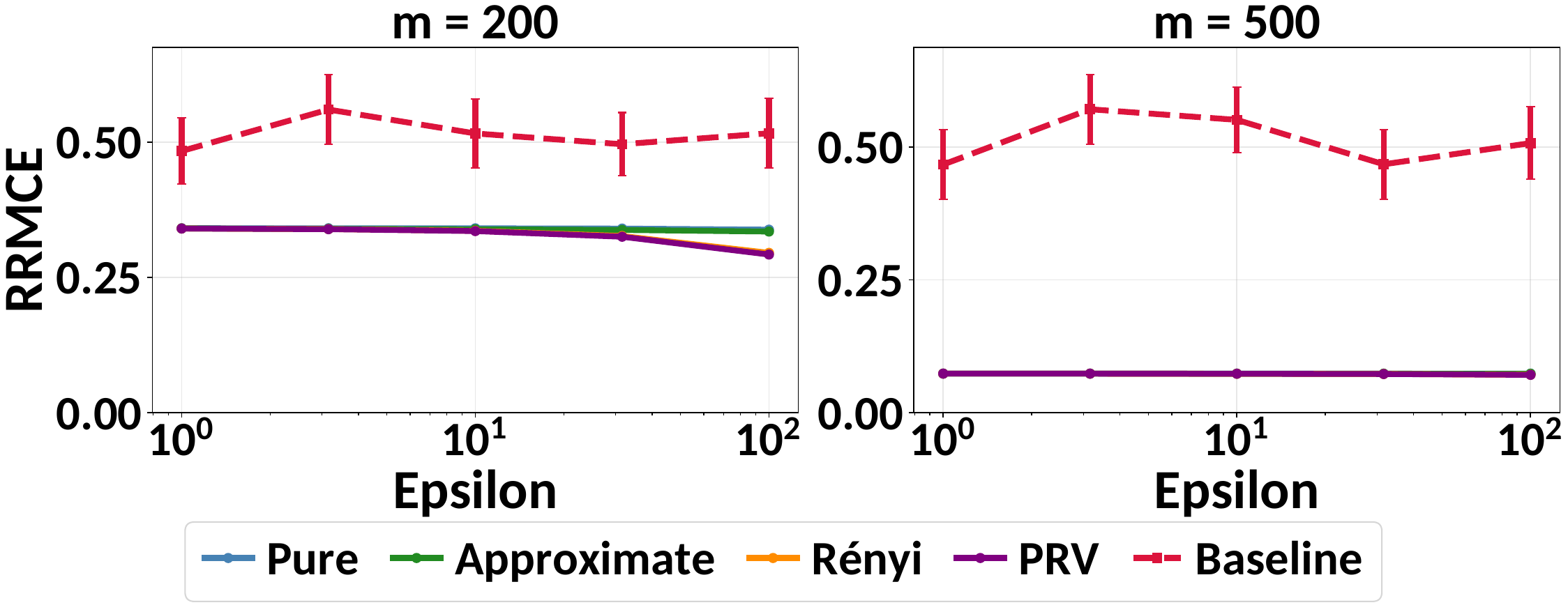}
    \caption{\small Relative rare-mode coverage error on \textsc{Foursquare} with the rare set defined as the bottom $2\%$ of positive-probability categories. RRMCE is shown for $m=200$ (left) and $m=500$ (right) under $(\epsilon,10^{-4})$-LDP.}
    \label{fig:rrmce-foursquare-2-m200-500}
\end{figure}

\begin{figure}[H]
    \centering
    \includegraphics[width=0.65\columnwidth]{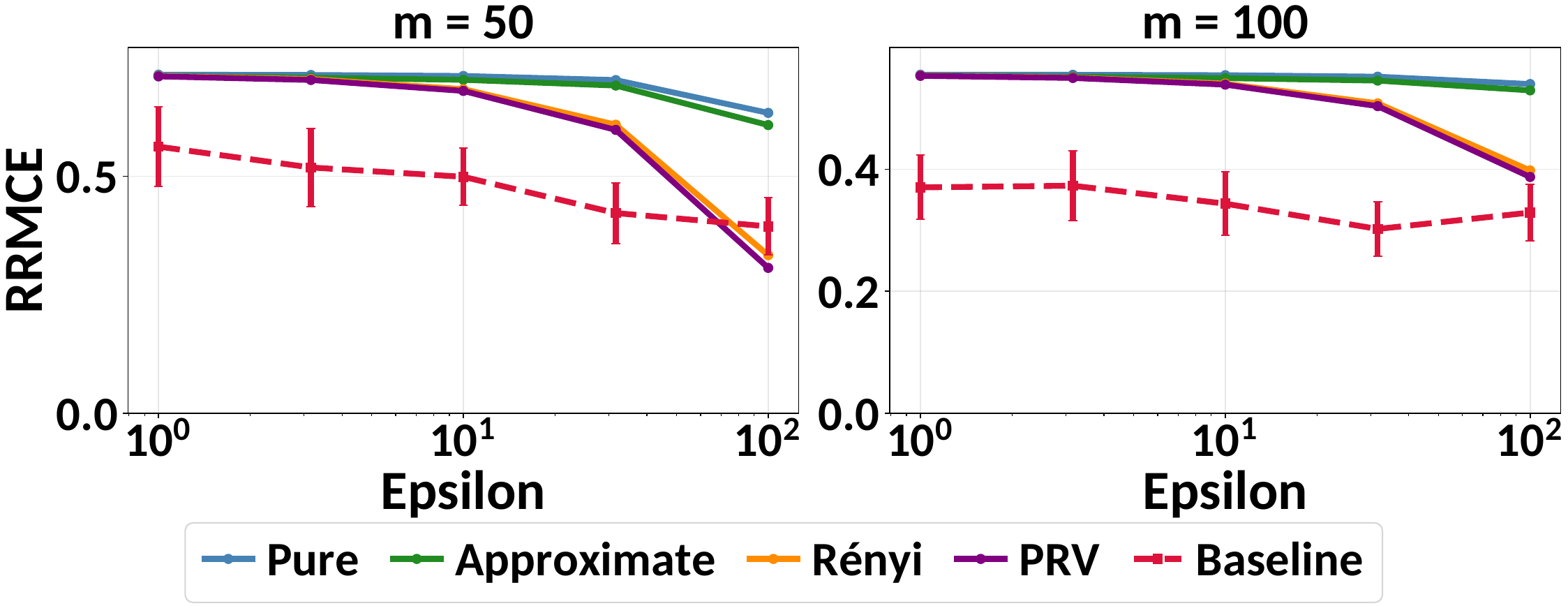}
    \caption{\small Relative rare-mode coverage error on \textsc{Foursquare} with the rare set defined as the bottom $5\%$ of positive-probability categories. RRMCE is shown for $m=50$ (left) and $m=100$ (right) under $(\epsilon,10^{-4})$-LDP.}
    \label{fig:rrmce-foursquare-5-m50-100}
\end{figure}

\begin{figure}[H]
    \centering
    \includegraphics[width=0.65\columnwidth]{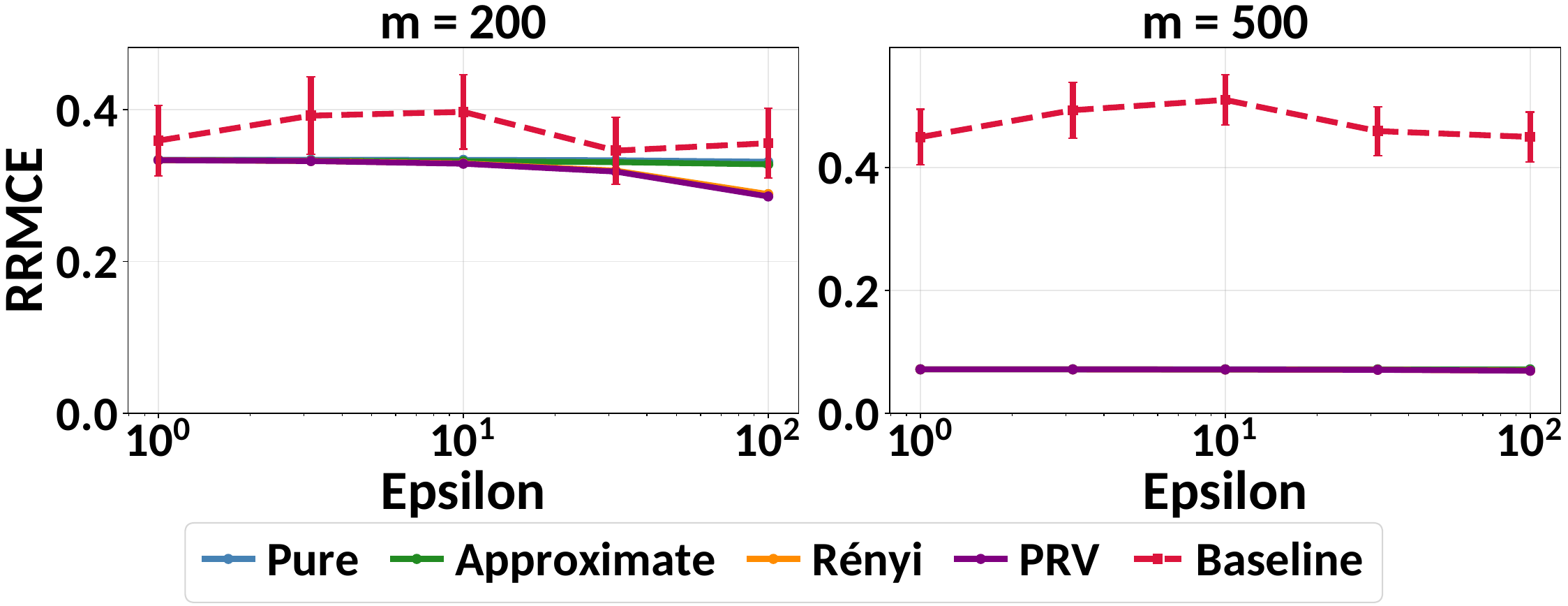}
    \caption{\small Relative rare-mode coverage error on \textsc{Foursquare} with the rare set defined as the bottom $5\%$ of positive-probability categories. RRMCE is shown for $m=200$ (left) and $m=500$ (right) under $(\epsilon,10^{-4})$-LDP.}
    \label{fig:rrmce-foursquare-5-m200-500}
\end{figure}

\paragraph{Discussion of results.}
For smaller values of $m$, RRMCE mainly reflects how well the total probability mass assigned to the rare set is preserved. Therefore, the private-histogram baseline can occasionally perform competitively or better. As $m$ increases, rare-mode coverage becomes more sensitive to
whether individual rare categories retain nonzero probability; in this
regime, \emph{R\'enyi} and \emph{PRV} show a clearer advantage over the
histogram baseline, particularly at $m=500$. Also, the RRMCE curve is flat for large $m$. This may be due to the upward clipping, which may overestimate the probabilities of rare categories.

The same qualitative behavior is observed for both the $2\%$ and $5\%$
rare sets. The $5\%$ setting includes more low-probability categories
and changes the absolute RRMCE values, but the advantage of our samplers
at larger $m$ remains consistent.

\clearpage
\section{Ablation study}\label{appendix:ablation}
\subsection{Misspecification of $(c_1,c_2)$}\label{sec:misspec}
In this section, we empirically examine the sensitivity of the proposed single-sampler to misspecification of the density-ratio bounds $(c_1,c_2)$. Let $(c_1^{\mathrm{true}},c_2^{\mathrm{true}})$ denote valid bounds for the actual input class, and let $(c_1^{\mathrm{spec}},c_2^{\mathrm{spec}})$ denote the bounds used to calibrate the sampler. Importantly, misspecifying these bounds does not invalidate the $(\epsilon,\delta)$-LDP guarantee. Indeed, as shown in the proof of Theorem~\ref{thm:approx_priv}, the privacy guarantee follows from the output clipping range determined by the specified bounds and does not require the input distribution to belong to $\mathcal{P}_{c_1^{\mathrm{spec}},c_2^{\mathrm{spec}},\mu}$. Misspecification can nevertheless change the clipping range and hence the utility of the sampler.

Let $\mathbf{Q}_{\epsilon,\delta}^{\mathrm{true}}$ and $\mathbf{Q}_{\epsilon,\delta}^{\mathrm{spec}}$ denote the samplers calibrated using the true and specified density-ratio bounds, respectively. To measure the resulting utility change, we use the same finite collection $\mathcal{S}$ of randomly generated input distributions for both samplers and define
\[
\widehat{R}_f(\mathbf{Q})
:=
\max_{P\in\mathcal{S}}
D_f\!\left(
P\middle\|
\mathbf{Q}(P)
\right),
\qquad
\widehat{\rho}_f
:=
\frac{
\widehat{R}_f(\mathbf{Q}_{\epsilon,\delta}^{\mathrm{spec}})
}{
\widehat{R}_f(\mathbf{Q}_{\epsilon,\delta}^{\mathrm{true}})
}.
\]
Our goal is to measure sensitivity of the utility due to the misspecification of density bounds. We therefore report the absolute relative deviation $|\widehat{\rho}_f-1|$ in Table~\ref{tab:misspecification}.

In the experiment, we construct $\mathcal{S}$ from 100 randomly generated distributions in $\mathcal{P}_{c_1^{\mathrm{true}},c_2^{\mathrm{true}},\mu}$. Specifically, we set $c_1^{\mathrm{true}}=1/d$, $c_2^{\mathrm{true}}=d$, and $\mu=(1/d,\ldots,1/d)$ for $d\in\{10,50\}$. For each random input distribution, we draw $Y=(Y_1,\ldots,Y_d)\sim\operatorname{Dir}(1,\ldots,1)$ and set
\[
P_i
=
\frac{1}{d^2}
+
\left(1-\frac{1}{d}\right)Y_i,
\qquad i\in[d].
\]
Then $\sum_{i=1}^d P_i=1$ and $dP_i\in[1/d,d]$, so $P\in\mathcal{P}_{1/d,d,u_d}$. For each $p\in\{10,20,30\}$, we consider all four combinations
\[
c_1^{\mathrm{spec}}
=
c_1^{\mathrm{true}}(1\pm p/100),
\qquad
c_2^{\mathrm{spec}}
=
c_2^{\mathrm{true}}(1\pm p/100),
\]
thereby covering both conservative and non-conservative misspecification of either density bound.

Across all tested settings, misspecification by up to $30\%$ changes the empirical worst-case $f$-divergence risk by at most $11.0\%$. The sensitivity is substantially smaller in most settings; for $10\%$ misspecification, the absolute relative deviation is at most $4.07\%$ across all tested divergences and parameter choices. These results suggest that the utility of the proposed sampler is reasonably robust to moderate errors in the density-ratio bounds.
\begin{table}[htp]
\centering
\caption{Sensitivity to misspecified density-ratio bounds.}
\label{tab:misspecification}
\begin{tabular}{cccccc}
\toprule
$(c_1^{\mathrm{true}},c_2^{\mathrm{true}})$ & $(c_1^{\mathrm{spec}},c_2^{\mathrm{spec}})$ & $(\epsilon,\delta)$ & $|\widehat{\rho}_{\mathrm{TV}}-1|$ & $|\widehat{\rho}_{\mathrm{KL}}-1|$ & $|\widehat{\rho}_{\mathrm{Hel}}-1|$ \\
\midrule
$(0.1,10)$ & $(0.09,9)$ & $(1,10^{-4})$ & 0.0141 & 0.0348 & 0.0285 \\
$(0.1,10)$ & $(0.09,11)$ & $(1,10^{-4})$ & 0.0128 & 0.033 & 0.0264 \\
$(0.1,10)$ & $(0.11,9)$ & $(1,10^{-4})$ & 0.0151 & 0.0372 & 0.0303 \\
$(0.1,10)$ & $(0.11,11)$ & $(1,10^{-4})$ & 0.0157 & 0.0407 & 0.0325 \\
$(0.1,10)$ & $(0.08,8)$ & $(1,10^{-4})$ & 0.00729 & 0.0185 & 0.0155 \\
$(0.1,10)$ & $(0.08,12)$ & $(1,10^{-4})$ & 0.0237 & 0.062 & 0.0493 \\
$(0.1,10)$ & $(0.12,8)$ & $(1,10^{-4})$ & 0.00944 & 0.0237 & 0.0198 \\
$(0.1,10)$ & $(0.12,12)$ & $(1,10^{-4})$ & 0.0292 & 0.0772 & 0.0611 \\
$(0.1,10)$ & $(0.07,7)$ & $(1,10^{-4})$ & 0.00106 & 0.00236 & 0.00131 \\
$(0.1,10)$ & $(0.07,13)$ & $(1,10^{-4})$ & 0.033 & 0.0879 & 0.0694 \\
$(0.1,10)$ & $(0.13,7)$ & $(1,10^{-4})$ & 0.00239 & 0.00631 & 0.00569 \\
$(0.1,10)$ & $(0.13,13)$ & $(1,10^{-4})$ & 0.0408 & 0.11 & 0.0865 \\
$(0.02,50)$ & $(0.018,45)$ & $(1,10^{-4})$ & 0.00387 & 0.0115 & 0.0103 \\
$(0.02,50)$ & $(0.018,55)$ & $(1,10^{-4})$ & 0.00306 & 0.0193 & 0.00901 \\
$(0.02,50)$ & $(0.022,45)$ & $(1,10^{-4})$ & 0.00372 & 0.0112 & 0.00988 \\
$(0.02,50)$ & $(0.022,55)$ & $(1,10^{-4})$ & 0.00319 & 0.0201 & 0.00938 \\
$(0.02,50)$ & $(0.016,40)$ & $(1,10^{-4})$ & 0.00867 & 0.0205 & 0.0216 \\
$(0.02,50)$ & $(0.016,60)$ & $(1,10^{-4})$ & 0.00563 & 0.0363 & 0.0168 \\
$(0.02,50)$ & $(0.024,40)$ & $(1,10^{-4})$ & 0.00833 & 0.0199 & 0.0208 \\
$(0.02,50)$ & $(0.024,60)$ & $(1,10^{-4})$ & 0.00586 & 0.0379 & 0.0175 \\
$(0.02,50)$ & $(0.014,35)$ & $(1,10^{-4})$ & 0.0148 & 0.0295 & 0.0328 \\
$(0.02,50)$ & $(0.014,65)$ & $(1,10^{-4})$ & 0.00781 & 0.0515 & 0.0235 \\
$(0.02,50)$ & $(0.026,35)$ & $(1,10^{-4})$ & 0.0142 & 0.0288 & 0.032 \\
$(0.02,50)$ & $(0.026,65)$ & $(1,10^{-4})$ & 0.00813 & 0.0538 & 0.0246 \\
$(0.1,10)$ & $(0.09,9)$ & $(0.1,10^{-4})$ & 0.00102 & 0.00392 & 0.00264 \\
$(0.1,10)$ & $(0.09,11)$ & $(0.1,10^{-4})$ & 0.000874 & 0.00337 & 0.00225 \\
$(0.1,10)$ & $(0.11,9)$ & $(0.1,10^{-4})$ & 0.00106 & 0.00404 & 0.00271 \\
$(0.1,10)$ & $(0.11,11)$ & $(0.1,10^{-4})$ & 0.00107 & 0.00412 & 0.00276 \\
$(0.1,10)$ & $(0.08,8)$ & $(0.1,10^{-4})$ & 0.00081 & 0.00312 & 0.00216 \\
$(0.1,10)$ & $(0.08,12)$ & $(0.1,10^{-4})$ & 0.0016 & 0.00618 & 0.00413 \\
$(0.1,10)$ & $(0.12,8)$ & $(0.1,10^{-4})$ & 0.000878 & 0.00338 & 0.00231 \\
$(0.1,10)$ & $(0.12,12)$ & $(0.1,10^{-4})$ & 0.00196 & 0.00759 & 0.00507 \\
$(0.1,10)$ & $(0.07,7)$ & $(0.1,10^{-4})$ & 0.000539 & 0.00212 & 0.00154 \\
$(0.1,10)$ & $(0.07,13)$ & $(0.1,10^{-4})$ & 0.00221 & 0.00857 & 0.00573 \\
$(0.1,10)$ & $(0.13,7)$ & $(0.1,10^{-4})$ & 0.000652 & 0.00254 & 0.0018 \\
$(0.1,10)$ & $(0.13,13)$ & $(0.1,10^{-4})$ & 0.00272 & 0.0106 & 0.00704 \\
$(0.02,50)$ & $(0.018,45)$ & $(0.1,10^{-4})$ & 0.000245 & 0.000786 & 0.000658 \\
$(0.02,50)$ & $(0.018,55)$ & $(0.1,10^{-4})$ & 0.000193 & 0.00224 & 0.000827 \\
$(0.02,50)$ & $(0.022,45)$ & $(0.1,10^{-4})$ & 0.000235 & 0.000772 & 0.000635 \\
$(0.02,50)$ & $(0.022,55)$ & $(0.1,10^{-4})$ & 0.0002 & 0.00233 & 0.000861 \\
$(0.02,50)$ & $(0.016,40)$ & $(0.1,10^{-4})$ & 0.000551 & 0.00124 & 0.00137 \\
$(0.02,50)$ & $(0.016,60)$ & $(0.1,10^{-4})$ & 0.000353 & 0.00412 & 0.00152 \\
$(0.02,50)$ & $(0.024,40)$ & $(0.1,10^{-4})$ & 0.000529 & 0.0012 & 0.00132 \\
$(0.02,50)$ & $(0.024,60)$ & $(0.1,10^{-4})$ & 0.000367 & 0.00429 & 0.00158 \\
$(0.02,50)$ & $(0.014,35)$ & $(0.1,10^{-4})$ & 0.000944 & 0.00183 & 0.00229 \\
$(0.02,50)$ & $(0.014,65)$ & $(0.1,10^{-4})$ & 0.000489 & 0.00572 & 0.00211 \\
$(0.02,50)$ & $(0.026,35)$ & $(0.1,10^{-4})$ & 0.000907 & 0.00178 & 0.00221 \\
$(0.02,50)$ & $(0.026,65)$ & $(0.1,10^{-4})$ & 0.000509 & 0.00595 & 0.00219 \\
\bottomrule
\end{tabular}
\end{table}
\subsection{Effect of Relaxing Single-Sampler Privacy}\label{sec:privacy_relaxation}
In this subsection, we examine how much of the utility improvement comes from relaxing the privacy requirement of the underlying single-sampler from pure LDP to approximate LDP. To isolate this effect, we compare the optimal pure-LDP single-sampler of \citet{park2024exactly} and our optimal approximate-LDP single-sampler, both calibrated using the same optimal composition theorem to satisfy the target $(\epsilon,\delta)$-LDP guarantee for $m$ samples. For $d=10$, $\varepsilon=1$, $m=100$ we generate 100 random distributions from $\mathrm{Dir}(0,1,\ldots,0.1)$ and compare maximum KL-divergence risks.
\begin{table}[ht]
\centering
\caption{Maximum KL-divergence risk under $(1,\delta)$-LDP.}
\label{tab:privacy_relaxation}
\begin{tabular}{cc|cc}
\hline
$m$ & $\delta$ & Pure DP & Approximate DP \\
\hline
100 & $10^{-1}$ & 0.6572 & 0.6559 \\
100 & $10^{-2}$ & 1.0020 & 1.0018 \\
100 & $10^{-3}$ & 0.7870 & 0.7870 \\
100 & $10^{-4}$ & 0.9102 & 0.9102 \\
\hline
\end{tabular}
\end{table}
The results are reported in Table~\ref{tab:privacy_relaxation}. The utility improvement obtained by relaxing the single-sampler privacy requirement is relatively small and generally increases with $\delta$. In particular, the improvement is negligible at $\delta=10^{-4}$ across the evaluated settings. These results highlight the importance of tighter privacy accounting for further improving the utility of private multi-sampling.
\clearpage
\section{Computational complexity and numerical stability}\label{appendix:comp}
In this section, we analyze the computational complexity and numerical stability of the proposed methods.
\paragraph{Computational complexity.}
All four sampling algorithms first compute a scalar parameter $l^\star$, construct the corresponding sampling distribution $\mathbf{Q}_{l^\star}(P)$, and generate $m$ i.i.d. samples. Since $l^\star$ depends only on $(m,\varepsilon,\delta,c_1,c_2)$, privacy calibration is performed only once and can be reused for different input distributions $P$. Moreover, all four algorithms share the same clipping-based sampling construction. Thus, their computational costs differ primarily in the privacy calibration step.

For fixed numerical accuracy and search ranges, the privacy calibration costs of Algorithms~\ref{alg:pure_multi}--\ref{alg:opt_multi} are respectively $O(1)$, $O(m^2)$, $O(1)$, and $O(m^2)$. Algorithm 1 computes $l^\star$ using a closed-form expression. Algorithm 2 evaluates $O(m)$ candidate indices, each requiring the computation of a binomial sum with $O(m)$ terms. Algorithm 3 performs two nested binary searches, where each iteration requires only $O(1)$ arithmetic operations and the numbers of iterations are independent of $m$. Algorithm 4 performs a binary search in which each iteration computes the privacy curve in (5) by directly evaluating a multinomial sum with $O(m^2)$ terms.

For discrete distributions over $d$ categories, constructing $\mathbf{Q}_{l^\star}(P)$ requires computing the normalization constant and the $d$ sampling probabilities. Our current implementation determines the normalization constant by examining candidate breakpoints, which takes $O(d^2)$ time in the worst case. In our experiments, we generate the frequency vector of $m$ samples directly using `np.random.multinomial`, without explicitly drawing and storing the individual samples. This can be implemented using $O(d)$ binomial random variates. Thus, under the standard constant-cost model for binomial sampling, the overall complexity of sampler construction and frequency generation is $O(d^2)$, apart from privacy calibration.

For continuous distributions, our implementation computes the normalization constant using bisection, where each iteration requires numerical integration. Thus, the computational cost is $O(B_rN_{\mathrm{quad}}C_{\mathrm{eval}})$, where $B_r$ is the number of bisection iterations, $N_{\mathrm{quad}}$ is the number of density evaluations required per numerical integration, and $C_{\mathrm{eval}}$ is the cost of a density evaluation. The integration cost depends on the dimension and the underlying density, so a general complexity bound cannot be given without additional assumptions. Once the normalization constant is computed, the sampling density can be evaluated directly.
\paragraph{Numerical stability.} We evaluate the numerical stability of privacy calibration and sampler construction. To evaluate the numerical stability of privacy calibration, we first calculate the clipping parameter $l$ of $(\varepsilon,\delta)$-LDP $m$-samplers for given privacy parameters $\varepsilon$ and $\delta$. Then, we check the stability of the clipping parameter $l$ and the privacy guarantee of the $m$ private samples generated by the proposed samplers $\mathbf{Q}_l$. For example, in Algorithm 4, we evaluate the privacy guarantee for the full $m$-sample release using $\delta_{m,l}(\varepsilon)$.

The stability of these values is evaluated by comparing them with those obtained using 70-digit high-precision reference calculations. Specifically, we independently calculate the clipping parameter $l^{\mathrm{HP}}$ using high-precision arithmetic and compare it with the original parameter $l$. We also compare the privacy guarantees at the same parameter $l$. Next, we evaluate the numerical stability of sampler construction by measuring the total variation distance between the sampling distributions obtained from $\mathbf{Q}_l$ using double-precision arithmetic and $\mathbf{Q}_{l^{\mathrm{HP}}}$ using high-precision arithmetic.

For the experiment, we considered $m\in\{10,50,100,200,500\}$, $d\in\{10,50\}$, $\varepsilon\in\{1,10\}$, and $\delta=10^{-4}$. For each $d$, we generated 100 independent distributions from $\operatorname{Dirichlet}(1,\ldots,1)$. Table~\ref{tab:numerical_stability} reports the maximum absolute errors in the privacy guarantee and the maximum total variation distance between the sampling distributions.

\begin{table}[ht]
\centering
\caption{Numerical stability of the proposed algorithms.}
\label{tab:numerical_stability}
\begin{tabular}{c|cc}
\hline
Algorithm & Privacy guarantee & Sampling distribution \\
\hline
Pure & $1.12\times10^{-25}$ & $2.51\times10^{-16}$ \\
Approximate & $1.35\times10^{-17}$ & $2.60\times10^{-16}$ \\
R\'enyi & $4.60\times10^{-18}$ & $2.68\times10^{-16}$ \\
PRV & $5.01\times10^{-18}$ & $3.05\times10^{-16}$ \\
\hline
\end{tabular}
\end{table}
As shown in Table~\ref{tab:numerical_stability}, the errors in privacy accounting are negligible for all four algorithms, with a maximum absolute discrepancy of $1.35\times10^{-17}$. The sampling distributions also exhibit errors close to machine precision, with a maximum total variation distance of $3.05\times10^{-16}$. Overall, the proposed algorithms show little sensitivity to numerical precision across the tested configurations.

\paragraph{Runtime.} Private multi-sampling consists of two steps: constructing a private sampling distribution and drawing samples from it. Since our samplers use the same sampling procedure in the second step, we compare only the time required to construct the private sampling distribution, including privacy calibration. We generate 100 random discrete distributions from $\operatorname{Dir}(1,\ldots,1)$ with $d=10$ and construct private sampling distributions for $m\in\{10,100,200,500,1000\}$. Privacy calibration is performed independently in each trial without caching. Table~\ref{tab:runtime} reports the mean runtime over 100 trials, with 95\% confidence interval half-widths in parentheses.

The runtimes of the Approximate and PRV samplers increase with $m$, consistent with their computational complexity, whereas those of the Pure and Rényi samplers remain relatively stable. The runtime of the private histogram baseline is independent of $m$. Even for $m=1000$, all evaluated methods require less than 0.14 seconds on average. Moreover, since privacy calibration is independent of the input distribution $P$, its result can be reused across different inputs, substantially reducing the computational cost of subsequent sampler constructions.

\begin{table}[ht]
\centering
\caption{Mean runtime in milliseconds under $(1,10^{-4})$-LDP
with $d=10$.}
\label{tab:runtime}
\setlength{\tabcolsep}{4pt}
\begin{tabular}{c|ccccc}
\hline
$m$ & Pure & Approximate & R\'enyi & PRV & \cite{liu2023algorithms} \\
\hline
10   & 0.188 (0.061) & 0.310 (0.089) & 2.18 (0.21)
     & 1.01 (0.074) & 0.885 (0.093) \\
100  & 0.226 (0.081) & 1.00 (0.11) & 1.49 (0.031)
     & 5.53 (0.10) & 0.885 (0.093) \\
200  & 0.116 (0.008) & 1.39 (0.033) & 1.55 (0.050)
     & 12.0 (0.36) & 0.885 (0.093) \\
500  & 0.291 (0.12) & 3.98 (0.17) & 1.51 (0.041)
     & 51.8 (2.6) & 0.885 (0.093) \\
1000 & 0.119 (0.0064) & 10.9 (0.79) & 1.61 (0.074)
     & 131 (1.2) & 0.885 (0.093) \\
\hline
\end{tabular}
\end{table}

\end{document}